\documentclass[12pt]{article}
\usepackage{amsfonts}
\usepackage{amssymb}
\usepackage{graphicx}
\usepackage{setspace}
\usepackage[authoryear,round,sort]{natbib}
\usepackage{amsmath}
\usepackage{amsthm}
\usepackage{palatino}
\usepackage{subcaption}
\usepackage{mathrsfs}
\usepackage{xcolor}
\usepackage{booktabs}
\usepackage{float}
\usepackage{indentfirst}
\usepackage{caption}
\usepackage[ruled,linesnumbered]{algorithm2e}

\usepackage{titlesec}
\titlespacing{\section}{0pt}{1.5ex plus .5ex minus .2ex}{0.5ex plus .2ex}
\titlespacing{\subsection}{0pt}{1ex plus .5ex minus .2ex}{0.3ex plus .2ex}
\titlespacing{\subsubsection}{0pt}{1ex plus .3ex minus .2ex}{0.3ex}

\usepackage[hyperindex,breaklinks]{hyperref}
\hypersetup{colorlinks=true,
	linkcolor=red,
	citecolor=blue,
	filecolor=magenta,
	urlcolor=cyan
}

\makeatletter
\g@addto@macro\normalsize{%
  \setlength\abovedisplayskip{4pt plus 2pt minus 2pt}%
  \setlength\belowdisplayskip{4pt plus 2pt minus 2pt}%
  \setlength\abovedisplayshortskip{0pt plus 2pt}%
  \setlength\belowdisplayshortskip{2pt plus 2pt}%
}
\makeatother
\usepackage{threeparttable}

\usepackage[left = 1in, right = 1in, top = 1in, bottom = 1in]{geometry}

\newtheorem{lemma}{Lemma}
\newtheorem{theorem}{Theorem}
\newtheorem{proposition}{Proposition}
\newtheorem{corollary}{Corollary}
\newtheorem{remark}{Remark}
\newtheorem{assumption}{Assumption}

\newcommand{\cE}{{\cal E}}
\newcommand{\cF}{{\cal F}}
\newcommand{\cR}{{\cal R}}

\newcommand{\F}{\mathrm{F}}
\newcommand{\rank}{\operatorname{rank}}
\newcommand{\diag}{\operatorname{diag}}
\newcommand{\Cov}{\operatorname{Cov}}
\newcommand{\Var}{\operatorname{Var}}

\def\E{\mathbb{E}}
\def\P{\mathbb{P}}
\def\R{\mathbb{R}}
\def\vec{\hbox{\rm vec}}

\newcommand{\tablesize}{\setstretch{1}\scriptsize\setlength{\tabcolsep}{4pt}}
\newcommand{\smalltablesize}{\setstretch{1}\footnotesize}

\def\spacingset#1{\renewcommand{\baselinestretch}%
{#1}\small\normalsize} \spacingset{1}

\title{Estimation and Inference for Matrix Factor Models with Unknown Loading Groups}
\author{Bin Chen\thanks{University of Rochester. Email: {binchen@rochester.edu} } \and Yuefeng Han\thanks{University of Notre Dame. Email: {yuefeng.han@nd.edu}} \and Tiantian Ji\thanks{University of Rochester. Email: {tji2@ur.rochester.edu} }\and Ke Xu\thanks{University of Notre Dame. Email: {kxu6@nd.edu}}}

\date{December 9, 2026}

\begin{document}

\maketitle
\begin{abstract}
\spacingset{1.3}
This paper develops a matrix factor model with latent group structure for high-dimensional matrix-valued time series. Rows and columns may belong to unknown groups, where factor loadings are common within each group. The loading
spaces determine the group memberships, and averaging within groups yields
a smaller matrix factor model with the same factors. We use these
properties to recover memberships from estimated loading spaces and
re-estimate the model from block averages.
Under suitable separation and regularity conditions, the memberships are recovered exactly with probability approaching one, and the estimator then coincides with the oracle estimator based on the true groups. Its convergence rates involve the numbers of groups in place of the matrix dimensions. We further establish asymptotic normality for the estimated group-level loading vectors and latent factor matrices, with no adjustment needed for the clustering step. Simulation studies confirm the theoretical results. Applications to U.S. exports and multinational macroeconomic data illustrate the proposed method and yield economically interpretable groups.
\bigskip
\\
\noindent \textit{JEL Classifications}: \textit{C13, C32, C55}

\bigskip

\noindent \textit{Keywords:} Asymptotic normality, Factor models, Group, High-dimensional, Matrix time series.
\bigskip

\end{abstract}

\spacingset{1.75}

\section{Introduction} \label{sec:intro}

Matrix factor models represent a $p_1\times p_2$ matrix-valued time series
$\{X_t\}_{t=1}^T$ through a small factor matrix and
separate row and column loading matrices \citep{wang2019factor,yu2024dynamic,han2022rank,chen2025modewise}. Additional rows improve the estimates of the factors and the column loadings, but not of the row loadings. Given the factors and column
loadings, each row loading is estimated from the $p_2T$ entries of its own
row, with error of order $(p_2T)^{-1/2}$ \citep{chen2021statistical,yu2022projected}.
This matters most in unbalanced panels. In the monthly U.S. export data
of Section~\ref{sec:empirical}, with 140 products and 14 destination
countries, each product loading is learned from only 14 series.

This paper shows that a long dimension can improve the estimation of
its own loadings when units share common exposures. Our model allows grouping in either or both
dimensions, with $g_1$ row groups and $g_2$ column groups. Memberships
are unknown, and units in each group share a loading vector. A loading
vector shared by $n$ rows is estimated from $np_2T$ entries, not $p_2T$, so the number of rows now adds information about
each loading. The factor ranks describe the dimension of common
variation, while the groups describe which units respond to that
variation in the same way. The loading groups also differ from observed classifications. Products in the same commodity category may have different factor exposures,
while products in different categories may share the same loading vector.

Two properties of this structure drive our approach. First, the loading matrices alone determine the memberships. Two rows belong to the same group if and
only if the corresponding rows of any orthonormal basis of the
column space of the row loading matrix coincide, and similarly for columns. The memberships can therefore be
recovered by clustering the rows of an estimated basis, separately in each
dimension and without fixing its rotation. Second, averaging within row--column blocks yields an exact $g_1\times g_2$ matrix factor model with the same factors and a smaller idiosyncratic
variance. Our procedure
follows these two properties: we estimate the loading matrices without using
the groups, cluster their rows, and re-estimate the loadings and factors
from the block averages. The numbers of
groups are chosen by an information criterion.

With strong factors and up to logarithmic terms, the leading stochastic terms in the error bounds for the
loading matrices without and with grouping are \(\sqrt{\frac{p_1+p_2}{p_1p_2T}}\) and \(
\sqrt{\frac{g_1+g_2}{p_1p_2T}}\),
respectively. The group counts replace the matrix dimensions in the
numerator, while the signal strength remains that of the full panel. With $p_1\asymp p_2\asymp p$ and
bounded group counts, the leading term falls from $(pT)^{-1/2}$ to
$p^{-1}T^{-1/2}$. With row grouping
alone, the second numerator is $g_1+p_2$, so the reduction in the
leading term can be large when $p_1$ is large relative to both
$g_1$ and $p_2$. The general bounds allow weak factors and growing
numbers of groups.

The gain does not require knowledge of the groups. Under conditions linking group separation to
loading matrix estimation accuracy, the global
$k$-means solution recovers the memberships exactly with probability tending to
one, and the estimator then coincides, up to
group labels, with the oracle estimator based on the true groups.

We further derive a uniform rate for the normalized factor estimates over the
observed times. For inference, after rotation alignment, we establish asymptotic
normality for rows of the estimated group-level loading matrices and for
the normalized factor matrix at a fixed time. The leading factor
error is the block-averaged noise projected onto the two loading spaces. The normalization $\{p_1p_2/(g_1g_2)\}^{1/2}$ equals the
square root of the average block size. Neither limit requires distinct signal eigenvalues or an adjustment for
the clustering step. They complement inference for
unrestricted and generalized matrix factor models
\citep{chen2021statistical,KongZhang2026}.

Simulations show gains in estimating the loading matrices and the common components
under different signal strengths,
group structures, and forms of idiosyncratic dependence.
In the empirical application with export data, 25 estimated product groups retain $98\%$ of the
in-sample $R^2$ of the unrestricted model.
Grouping the same products by their 42 two-digit Harmonized System
categories retains $64\%$.
In the multinational macroeconomic panel,
short- and long-term interest rates form separate indicator groups,
and Canada and the United States form one country group.

Our method is related to three lines of the literature. The first imposes known structure on the loadings. \citet{tsai2010constrained} and
\citet{chen2020constrained} study factor models with linear constraints
specified by the researcher.
We instead learn the group structure from the data and pool observations with common exposures. The second introduces groups through factors. \citet{bai2016} study panel
regressions with unknown memberships and grouped interactive
effects. \citet{andreou2019} develop inference for common and
group-specific factors with observed memberships, while
\citet{ZhangEtAl2025} introduce global and local factors in a
multilevel matrix factor model, and \citet{zhang2024factor,HeEtAl2025} cluster vector and matrix time series through cluster-specific factors.
These specifications allow
heterogeneous loadings within groups. Our groups share the loadings themselves, and
distinct groups can be driven by the same factors. Differences between
units in the same group then contain no common component, which fails
under heterogeneous within-group loadings. The third is latent grouped heterogeneity in
panel data. \citet{BonhommeManresa2015} study group-specific
time-varying effects, while \citet{su2016identifying} study
regression coefficients that are common within unknown groups. Our model
gives the group-specific time series a
low-dimensional factor representation and combines it with separate
groups for rows and columns.

\textbf{Notation.}
For a positive integer $m$, let $[m]:=\{1,\ldots,m\}$.
The norm $\|\cdot\|_2$ denotes the Euclidean norm for vectors
and the spectral norm for matrices, while $\|\cdot\|_{\mathrm F}$
denotes the Frobenius norm. Let $I_m$, $e_i$, and
$\mathbb S^{m-1}$ denote the identity matrix, the $i$th canonical
basis vector, and the unit sphere, respectively. Write
$\mathbb O^{m\times r}:=\{Q\in\mathbb R^{m\times r}:Q^\top Q=I_r\}$
for the Stiefel manifold.
For a matrix $M$, $\operatorname{LSVD}_r(M)$ denotes a choice of
its leading $r$ left singular vectors, $\sigma_j(M)$ its $j$th largest
singular value, and $\operatorname{vec}(M)$ its column-stacking
vectorization. For symmetric $M$, $\lambda_{\min}(M)$ and
$\lambda_{\max}(M)$ denote its smallest and largest eigenvalues.
For nonnegative sequences, write $a_T\lesssim b_T$
if $a_T\leq Cb_T$ for a constant $C>0$, $a_T\asymp b_T$ if both
$a_T\lesssim b_T$ and $b_T\lesssim a_T$, and $a_T\ll b_T$ if $a_T/b_T\to0$.

The remainder of the paper is organized as follows.
Section~\ref{sec:model} introduces the model and its two key
properties, and
Section~\ref{sec:method} presents the estimation procedure.
Section~\ref{sec:theory} establishes theoretical results.
Sections~\ref{section:simulation} and~\ref{sec:empirical}
present the simulations and empirical applications, respectively. Section~\ref{sec:conclusion} concludes. Proofs and further results are provided in the Supplementary Material.

\section{Group Matrix Factor Model} \label{sec:model}

This section introduces the model and isolates two properties of
its group structure. They are the basis of the estimation procedure
in Section~\ref{sec:method}.

We impose group structure on the row and column loadings of the
matrix factor model studied by \citet{chen2021statistical}:
\begin{equation}
X_t=G_1A_1F_tA_2^\top G_2^\top+E_t,
\qquad t=1,\ldots,T,
\label{eq:model}
\end{equation}
where $X_t\in\mathbb R^{p_1\times p_2}$ is observed,
$F_t\in\mathbb R^{r_1\times r_2}$ is a latent factor matrix, and
$E_t\in\mathbb R^{p_1\times p_2}$ is an idiosyncratic error matrix.
For dimension $j=1,2$, let $\theta_{ji}\in[g_j]$ denote the group of
unit $i\in[p_j]$. The membership matrix
$G_j\in\{0,1\}^{p_j\times g_j}$ has entries
$(G_j)_{ik}=\mathbf1\{\theta_{ji}=k\}$, and
$A_j\in\mathbb R^{g_j\times r_j}$ collects the group-level loading
vectors. We assume that $A_j$ has full column rank and every group
is nonempty, so that $r_j\le g_j\le p_j$. Write
\(
L=G_1A_1,\) \(R=G_2A_2,\) and \(D_j=G_j^\top G_j=\operatorname{diag}(n_{j,1},\ldots,n_{j,g_j}),
\)
where $n_{j,k}$ is the size of group $k$ in dimension $j$.

Units in the same row or column group share a loading vector.
To describe the resulting structure, let
$C_t=A_1F_tA_2^\top\in\mathbb R^{g_1\times g_2}$. Then
\begin{equation}
X_t=G_1C_tG_2^\top+E_t,\qquad
(G_1C_tG_2^\top)_{im}
=(C_t)_{\theta_{1i},\theta_{2m}}.
\label{eq:block_signal_model}
\end{equation}
The common component is constant within each row--column block and
has at most $g_1g_2$ distinct time series, all generated by the
$r_1r_2$ entries of $F_t$. Grouping restricts factor exposures
while keeping a common latent factor process.

Grouping reduces the number of loading
coefficients from $p_1r_1+p_2r_2$ to $g_1r_1+g_2r_2$. The unknown
memberships are additional discrete parameters. Group sizes also
enter the strength of the individual-level loadings through
\(
L^\top L=A_1^\top D_1A_1,\) and \(
R^\top R=A_2^\top D_2A_2.
\)
The contribution of a group to loading strength depends
jointly on its size and loading vector. Section~\ref{sec:theory}
states the strength and group-size conditions.

Grouping need not be imposed in both dimensions.
Setting $G_2=I_{p_2}$ gives row-only grouping, with
$g_2=p_2$, $D_2=I_{p_2}$, and $A_2=R$; column-only grouping
is analogous. Setting both membership matrices to identity
recovers the unrestricted matrix factor model.

\smallskip
\noindent\textbf{Property 1: the loading matrices determine the memberships.}
For the individual-level loading matrices, let
$U_1=\operatorname{LSVD}_{r_1}(L)$ and
$U_2=\operatorname{LSVD}_{r_2}(R)$. Define
\begin{equation}
B_j:=A_j(A_j^\top D_jA_j)^{-1/2},\qquad
U_j=G_jB_jO_j,\qquad j=1,2,
\label{eq:population_embeddings_model}
\end{equation}
for some $O_j\in\mathbb O^{r_j\times r_j}$.
This representation follows from $B_j^\top D_jB_j=I_{r_j}$.
Hence rows of $U_j$ coincide within groups.
The rows of $B_j$ are the population centers for clustering the rows
of $U_j$. The weighting by $D_j$ accounts for the repetition of each
group-level loading vector in the individual-level data.

For a dimension with $g_j<p_j$, we require
distinct rows in $A_j$. Since $(A_j^\top D_jA_j)^{-1/2}O_j$ is
nonsingular,
\begin{equation}
\theta_{ji}=\theta_{j\ell}
\quad\Longleftrightarrow\quad
U_j(i,:)=U_j(\ell,:)
\quad\Longleftrightarrow\quad
(e_i-e_\ell)^\top U_jU_j^\top(e_i-e_\ell)=0.
\label{eq:membership_identification_model}
\end{equation}
Thus the individual-level loading matrix determines the group
partition up to labels.
The last expression in \eqref{eq:membership_identification_model}
is the squared distance between rows $i$ and $\ell$ of $U_j$.
Since Euclidean distances are invariant to a common orthogonal
rotation, clustering the rows of an estimated loading matrix does not
require fixing its orientation. Rows and columns can also be clustered separately.
Distinctness excludes observationally
equivalent subdivisions with identical loadings. This identification
statement is conditional on the loading matrices. Recovery from noisy
data requires the signal, noise, and separation conditions in
Section~\ref{sec:theory}.
Separation is needed only in a grouped dimension.

\smallskip
\noindent \textbf{Property 2: block averages follow a smaller factor model with the same factors.}
Given the memberships, averaging within blocks yields
\begin{equation}
\begin{aligned}
Y_t^*&:=D_1^{-1}G_1^\top X_tG_2D_2^{-1}
       =A_1F_tA_2^\top+\widetilde E_t,\qquad
\widetilde E_t:=D_1^{-1}G_1^\top E_tG_2D_2^{-1}.
\end{aligned}
\label{eq:oracle_aggregation_model}
\end{equation}
Thus the block-averaged series follows a $g_1\times g_2$ matrix factor
model with loading matrices $A_1,A_2$ and the same factors $F_t$.
With weak dependence
among errors within blocks, averaging attenuates the
idiosyncratic variation. Specifically, the bilinear variance bound
in Assumption~\ref{assum:group_noise_tail_uv} implies
$\operatorname{Var}\{(\widetilde E_t)_{k\ell}\}
\le\overline\sigma_E^2/(n_{1,k}n_{2,\ell})$.
Put differently, block averaging is an orthogonal projection of
$X_t$ onto the matrices that are constant within blocks. The projection
retains the entire common component but only $g_1g_2$ of the $p_1p_2$
dimensions of the noise. This is the source of the gain from grouping. In
Theorem~\ref{thm:group_reestimation_rate}, the error bound for the
loading matrices depends on the numbers of groups $(g_1,g_2)$ in place
of the dimensions $(p_1,p_2)$, while the signal strength remains that
of the full panel.

\begin{remark}
\label{rem:loading_groups}
In models with global and group-specific factors,
units in the same group share factor processes but may have
different loadings \citep{bai2016,andreou2019}.
Our groups instead share loading vectors.
Writing $S_t=G_1A_1F_tA_2^\top G_2^\top$, two rows in the
same group satisfy
\(
S_t(i,:)=S_t(i',:)\) and \(
X_t(i,:)-X_t(i',:)
=E_t(i,:)-E_t(i',:),
\)
with analogous identities for columns.
These equalities explain
why block averaging preserves the shared signal. They generally
fail when within-group loadings differ. Loading groups can
therefore remain distinct even when driven by the same factor
space, and equality of loading vectors is invariant to
nonsingular changes of factor coordinates.
\end{remark}

\noindent \textbf{Identification and estimation targets.}
Identification involves both factor coordinates and group labels.
For
nonsingular $Q_j\in\mathbb R^{r_j\times r_j}$,
\(
A_1F_tA_2^\top
=(A_1Q_1)(Q_1^{-1}F_tQ_2^{-\top})(A_2Q_2)^\top.
\)
Hence, the loading matrices and factors are not separately
identified. Replacing $(G_j,A_j)$ by $(G_j\Pi_j,\Pi_j^\top A_j)$,
for a permutation matrix $\Pi_j$, also leaves the common component
unchanged. Comparisons of group-level quantities require a common
labeling.

The clustering and re-estimation stages use different loading matrices. Clustering uses the individual-level loading matrices $G_jA_j$, whereas re-estimation from \eqref{eq:oracle_aggregation_model} uses the group-level loading matrices $A_j$. For the latter, define
\begin{equation}
\begin{aligned}
U_{A,j}&:=A_j(A_j^\top A_j)^{-1/2},\quad j=1,2,\qquad
F_t^\sharp:=(A_1^\top A_1)^{1/2}F_t(A_2^\top A_2)^{1/2}.
\end{aligned}
\label{eq:group_normalization_model}
\end{equation}
Then $U_{A,j}^\top U_{A,j}=I_{r_j}$ and
$A_1F_tA_2^\top=U_{A,1}F_t^\sharp U_{A,2}^\top$.
The loading spaces are invariant to nonsingular changes of factor
coordinates. After aggregation, we estimate their orthonormal bases
$U_{A,j}$ and the normalized factors $F_t^\sharp$ up to orthogonal
rotations.

\begin{remark}
The model connects to grouped time-varying effects
\citep{BonhommeManresa2015}. In the vector case, these effects
take the form $S=GH^\top$, where
$H\in\mathbb R^{T\times g}$ contains the group-specific time
series. A grouped loading model represents them as $H=FA^\top$,
with $F\in\mathbb R^{T\times r}$ and
$A\in\mathbb R^{g\times r}$. When $r<g$, the series share a
lower-dimensional factor space; when $r=g$ and $A$ is
nonsingular, any collection of group series admits this
representation. Similarly, if $g_1=r_1$ and $g_2=r_2$ in
\eqref{eq:model}, both $A_j$ can be absorbed into $F_t$, leaving
an unrestricted block-level process $C_t$. When $g_j>r_j$,
the factor representation also reduces dimension in that mode.
Group numbers therefore describe the partitions, while factor
dimensions describe common variation across blocks.
\end{remark}

\section{Method} \label{sec:method}

Properties 1 and 2 suggest a three-stage procedure. In the
first stage, we obtain the
individual-level loading matrices by iterative projection
\citep{han2024tensor}. This stage does not use the group
structure. In the second stage, we recover memberships by applying the
$k$-means criterion to the rows of the estimated bases
\citep{MacQueen1967,Lloyd1982}. By Property 1, this requires no
rotation alignment, and each dimension is clustered on its own. In
the third stage, we form $Y_t$, the
feasible analogue of $Y_t^*$ in
\eqref{eq:oracle_aggregation_model}, using $\hat G_j$ in place of
$G_j$, and apply iterative projection to the aggregated series.
By Property 2, this is the first-stage problem again, for a
$g_1\times g_2$ matrix with less noise.
Algorithm~\ref{alg:group_matrix_factor} gives the complete procedure
for given ranks and numbers of groups.

\SetAlgorithmName{Algorithm}{algorithm}{List of Algorithms}
\begin{algorithm}[!htb]
\small
\caption{Estimation of the group matrix factor model}
\label{alg:group_matrix_factor}
\SetKwInOut{Input}{Input}
\SetKwInOut{Output}{Output}

\Input{Observations $\{X_t\}_{t=1}^T$;
integers $1\leq r_j\leq g_j\leq p_j$, $j=1,2$;
tolerance $\varepsilon>0$; integer iteration limit $M\geq1$.}

\textbf{Stage 1. Estimate the individual-level loading matrices.}
Compute the initial estimates
\begin{align}
\hat U_1^{(0)}=\operatorname{LSVD}_{r_1}\Big(\frac1T\sum_{t=1}^T X_tX_t^\top\Big),\qquad
\hat U_2^{(0)}=\operatorname{LSVD}_{r_2}\Big(\frac1T\sum_{t=1}^T X_t^\top X_t\Big).
\label{eq:method_spectral_initialization}
\end{align}

\For{$s=1,\ldots,M$}{
Update sequentially, where by convention $X_{t,1}=X_t$, $X_{t,2}=X_t^\top$ and $\hat U_3^{(s-1)}=\hat U_1^{(s)}$:
\begin{equation}
\hat U_j^{(s)}
 =\operatorname{LSVD}_{r_j}
   \!\Big(\frac1T\sum_{t=1}^T X_{t,j}\hat U_{j+1}^{(s-1)}\hat U_{j+1}^{(s-1)\top}X_{t,j}^\top\Big),\qquad j=1,2.
\label{eq:method_iter_updates}
\end{equation}

\textbf{break if}
$\max_{j=1,2}
\|\hat U_j^{(s)}\hat U_j^{(s)\top} - \hat U_j^{(s-1)}\hat U_j^{(s-1)\top}\|_{\mathrm F}
\leq\varepsilon$\;
}
Set $\hat U_j=\hat U_j^{(s)}$, $j=1,2$,
at the last completed iteration.

\textbf{Stage 2. Recover group memberships.}
For $j=1,2$ with $g_j<p_j$, choose
\begin{equation}
\hat\theta_j\in
\underset{\substack{\theta\in[g_j]^{p_j}\\
\{\,\theta_i:i\in[p_j]\,\}=[g_j]}}
{\operatorname{argmin}}
\ \min_{c_1,\ldots,c_{g_j}\in\mathbb R^{r_j}}
\sum_{i=1}^{p_j}
\|\hat U_j(i,:)-c_{\theta_i}^\top\|_2^2,
\label{eq:method_kmeans}
\end{equation}
and set
$(\hat G_j)_{ik}=\mathbf1\{\hat\theta_{ji}=k\}$.
If $g_j=p_j$, set $\hat G_j=I_{p_j}$ directly.

\textbf{Stage 3. Re-estimate the group-level model.}
Set $D_{\hat G_j}=\hat G_j^\top\hat G_j$ and compute
\begin{equation}
Y_t=D_{\hat G_1}^{-1}\hat G_1^\top
X_t\hat G_2D_{\hat G_2}^{-1},
\qquad t\in[T].
\label{eq:method_group_aggregate}
\end{equation}

Apply Stage 1 to $\{Y_t\}_{t=1}^T$ in place of $\{X_t\}_{t=1}^T$,
with the same ranks $(r_1,r_2)$.
Denote the resulting loading matrices by $\hat U_{A,1},\hat U_{A,2}$.
Compute
\begin{equation}
\hat F_t=\hat U_{A,1}^\top Y_t\hat U_{A,2},
\qquad
\hat S_t=\hat G_1\hat U_{A,1}\hat F_t
\hat U_{A,2}^\top\hat G_2^\top,
\quad t\in[T].
\label{eq:method_factor_common_component}
\end{equation}

\Output{$\hat G_1,\hat G_2$; $\hat U_{A,1},\hat U_{A,2}$; $\{\hat F_t,\hat S_t\}_{t=1}^T$.}
\end{algorithm}

The factor
estimator $\hat F_t$ targets $F_t^\sharp$ up to left and right orthogonal
rotations, whereas the fitted common component $\hat S_t$ is invariant
to these rotations and to group-label permutations. For one-sided
grouping,
clustering is omitted in the ungrouped dimension.
When the memberships are recovered exactly, the third stage
coincides with the oracle estimator based on the
true groups up to group labels. Theorem~\ref{thm:membership_recovery_exact} shows that this occurs with
probability tending to one.

\smallskip
\noindent \textbf{Choice of ranks and numbers of groups.}
We select the ranks by eigenvalue ratios \citep{AhnHorenstein2013,han2022rank}.
Holding the selected ranks $(\hat r_1,\hat r_2)$ fixed,
let $\hat S_t(g_1,g_2)$ denote the fitted common component
from Algorithm~\ref{alg:group_matrix_factor} for a candidate pair
$(g_1,g_2)$. We minimize the BIC-type criterion
\begin{align}
\operatorname{BIC}(g_1,g_2)
={}&\frac{1}{Tp_1p_2}\sum_{t=1}^T
\|X_t-\hat S_t(g_1,g_2)\|_{\mathrm F}^2 +(g_1\hat r_1+g_2\hat r_2)
\frac{\log(Tp_1p_2)}{Tp_1p_2},
\label{eq:method_group_selection}
\end{align}
over a prescribed set of pairs satisfying $\hat r_j\le g_j\le p_j$. The penalty increases with the number of group-level loading coefficients.
Information criteria are also used to select the number of groups
in panel models \citep{BonhommeManresa2015}.
For row-only grouping, $g_2=p_2$ is fixed. The empirical application
uses the equivalent criterion
\begin{align}
\operatorname{BIC}_1(g_1)
=\frac{1}{Tp_1p_2}\sum_{t=1}^T
\|X_t-\hat S_t(g_1,p_2)\|_{\mathrm F}^2 +(g_1\hat r_1+\hat r_2) \frac{\log(Tp_1p_2)}{Tp_1p_2}.
\label{eq:method_row_group_selection}
\end{align}
This differs from \eqref{eq:method_group_selection} only by a constant
independent of $g_1$ and therefore gives the same minimizer.
Column-only grouping is treated analogously. Section~\ref{sec:theory} treats the ranks and numbers of groups as given and considers a global minimizer of the $k$-means
criterion over nonempty groups.

\section{Theoretical Analysis} \label{sec:theory}

The theoretical analysis follows the three stages of the procedure.
Theorems~\ref{thm:initialization_error}
and~\ref{thm:iterative_projection_recursion_rate} bound the error of the
first stage. When this error is small relative to the separation between
groups, $k$-means recovers the memberships exactly
(Theorem~\ref{thm:membership_recovery_exact}), and the final estimator
coincides with the oracle estimator based on the true groups.
Theorem~\ref{thm:group_reestimation_rate} gives its rate, in which the
numbers of groups replace the matrix dimensions.
Theorems~\ref{thm:asymp_normality_group_A1A2}
and~\ref{thm:single_time_factor_CLT} give limiting distributions that need
no adjustment for the clustering step.
Throughout, the ranks are fixed, whereas the matrix dimensions and the numbers of groups may increase with $T$. The loading and membership matrices are deterministic.

We retain the notation in Section~\ref{sec:model}. In particular,
$L=G_1A_1$, $R=G_2A_2$, and $U_1,U_2$ are orthonormal bases of their
column spaces. The group-level targets $U_{A,j}$ and $F_t^\sharp$ are
defined in \eqref{eq:group_normalization_model}. Comparisons of their
estimators allow for group-label permutations and orthogonal rotations.
None of the results requires distinct nonzero signal eigenvalues.

\subsection{Assumptions}

We impose the following assumptions for the group matrix factor model. Assumptions~\ref{assum:group_noise_tail_uv}--\ref{assum:group_loading_strength} are standard in matrix factor models. Assumptions~\ref{assum:group_membership} and~\ref{assum:group_separation} are specific to the group structure.

\begin{assumption}[Noise]
\label{assum:group_noise_tail_uv}
The noise process \(\{E_t:t\in\mathbb Z\}\) is mean zero and independent of the factor process \(\{F_t:t\in\mathbb Z\}\). There exists a constant \(\overline\sigma_E>0\) such that for all
$u\in\R^{p_1}$ and $v\in\R^{p_2}$, $\E\left(u^\top E_tv \right)^2  \le \overline{\sigma}_E^2 \|u\|_2^2\|v\|_2^2$.
Moreover, there exist constants $C_{0},c_{0}>0$ and $0<\vartheta_{0e}\le 2$ such that for all
$u\in\mathbb S^{p_1-1}$, $v\in\mathbb S^{p_2-1}$, and all $x\ge 0$,
\begin{equation}
\sup_{t\ge 1}\P\left( \left|u^\top E_t v\right|\ge \overline{\sigma}_E\, x \right)
\le C_{0} \exp\{-c_{0} x^{\vartheta_{0e}}\}.
\end{equation}
The noise process $\{E_t:t\in\mathbb Z\}$ is stationary and strongly $\alpha$-mixing with
\begin{equation}
\alpha_E(h)\le \exp\{-c_{2} h^{\vartheta_{1e}}\},
\quad h\ge 1,
\end{equation}
for some constants $c_{2}>0$ and $\vartheta_{1e}>0$, where
\begin{align*}
\alpha_{E}(h) := \sup_{t \in [0, +\infty)} \big\{|\P(A \cap B) - \P(A)\P(B)| : A \in \cF(E_s, s \le t), B \in \cF(E_s, s \geq t + h) \big\}.
\end{align*}
\end{assumption}

Assumption~\ref{assum:group_noise_tail_uv} permits cross-sectional dependence among the error terms, in line with noise conditions widely adopted in the factor model literature \citep{bai2002,bai2003inferential,lam2011,lam2012factor,wang2019factor}. It imposes exponential-type tail decay on $E_t$, which enables the use of large deviation arguments. Such a tail condition is standard in the analysis of ultrahigh-dimensional data \citep{chen2026estimation,chen2026diffusion}; the special case $\vartheta_{0e}=2$ reduces to a sub-Gaussian requirement. Relaxing this to a finite-moment condition is conceivable but would require a substantially more involved theoretical treatment. We maintain the current form to keep the exposition focused on the core ideas.

\begin{assumption}[Factors]
\label{assum:group_factor_tail_uv}
Let \(r_1\) and \(r_2\) be fixed. There exist constants $0<\underline{\sigma}_F\le \overline{\sigma}_F<\infty$ such that for all
$u\in\R^{r_1}$ and $v\in\R^{r_2}$,
\begin{align}\label{eq:factor_mode1_second_moment}
r_2\underline{\sigma}_F^2 \|u\|_2^2
\le \E\|F_t^\top u\|_2^2
&\le r_2\overline{\sigma}_F^2 \|u\|_2^2, \qquad
r_1\underline{\sigma}_F^2 \|v\|_2^2
\le \E\|F_tv\|_2^2
\le r_1\overline{\sigma}_F^2 \|v\|_2^2.
\end{align}
Moreover, there exist constants $C_{0},c_{0}>0$ and $0<\vartheta_{0f}\le 2$ such that for all
$u\in\mathbb S^{r_1-1}$, $v\in\mathbb S^{r_2-1}$, and all $x\ge 0$,
\begin{equation}
\sup_{t\ge 1}\P\left( \left|u^\top F_t v\right|\ge \overline{\sigma}_F \, x \right)
\le C_{0} \exp\{-c_{0} x^{\vartheta_{0f}}\}.
\end{equation}
The factor process $\{F_t:t\in\mathbb Z\}$ is stationary and strongly $\alpha$-mixing with
\begin{equation}
\alpha_F(h)\le \exp\{-c_{1} h^{\vartheta_{1f}}\},
\quad h\ge 1,
\end{equation}
for some constants $c_{1}>0$ and $\vartheta_{1f}>0$, where
\begin{align*}
\alpha_{F}(h) := \sup_{t \in [0, +\infty)} \big\{|\P(A \cap B) - \P(A)\P(B)| : A \in \cF(F_s, s \le t), B \in \cF(F_s, s \geq t + h) \big\}.
\end{align*}
\end{assumption}

As in \cite{wang2019factor,han2024tensor,han2024cp}, temporal dependence is allowed through the dynamics of the latent factors and the observed matrices. We impose exponentially decaying \(\alpha\)-mixing conditions on both \(\{F_t\}\) and \(\{E_t\}\) because the later analysis requires uniform concentration not only for the projected factor quadratic forms, but also for the projected noise quadratic forms and the factor--noise cross terms.

\begin{assumption}[Factor loading strength]
\label{assum:group_loading_strength}
For some constant $\delta_0$ with $0\leqslant \delta_0\leqslant 1$, assume that \(p_1^{(1-\delta_0)/2} \lesssim \sigma_{r_1}(L) \leqslant \|L\|_{2} \lesssim p_1^{(1-\delta_0)/2}\) and \(p_2^{(1-\delta_0)/2} \lesssim \sigma_{r_2}(R) \leqslant \|R\|_{2} \lesssim p_2^{(1-\delta_0)/2}.\)
\end{assumption}

The parameter $\delta_0$ quantifies the factor strength in the sense that the leading singular values of
$L$ (resp.\ $R$) scale as $p_1^{(1-\delta_0)/2}$ (resp.\ $p_2^{(1-\delta_0)/2}$).
In particular, $\delta_0=0$ corresponds to the classical strong factor model (pervasive regime) as in \citet{chen2021statistical} and \citet{yu2022projected}, where the signal
eigenvalues grow linearly in the corresponding dimension. When $\delta_0>0$, the model allows for weak factors whose
contribution grows more slowly with $p_1$ or $p_2$.
For simplicity, we assume that $L$ and $R$ have a homogeneous scaling governed by the
same $\delta_0$. When factors of different strengths
coexist, it is often possible (and sometimes preferable) to estimate the strongest factors first, remove their
contribution, and then reapply the same procedure to the residuals to recover weaker factors; see, e.g.,
\cite{lam2012factor} for a two-step estimation scheme in the presence of strong and weak factors.

\begin{assumption}[Membership and group sizes]
\label{assum:group_membership}
Each row of \(G_1\) (respectively, \(G_2\)) contains exactly one entry equal to \(1\) and all remaining
entries equal to \(0\).
Let
\begin{equation}
\label{eq:D1_D2_main}
D_1:=G_1^\top G_1=\operatorname{diag}(n_{1,1},\ldots,n_{1,g_1}),
\quad
D_2:=G_2^\top G_2=\operatorname{diag}(n_{2,1},\ldots,n_{2,g_2}).
\end{equation}
There exist universal positive constants $0 < c_1 < 1 < c_2$ such that \(c_1 p_1/g_1 \le n_{1,k} \le c_2 p_1/g_1,\) \(c_1 p_2/g_2 \le n_{2,\ell} \le c_2 p_2/g_2,\) \(\forall k\in[g_1], \ell \in [g_2].\)
\end{assumption}

Assumption~\ref{assum:group_membership} imposes a ``balanced group'' condition, ensuring that each group contains sufficiently many members for consistent recovery of its centroid. The one-hot membership structure and the requirement that all group sizes remain nondegenerate are natural in latent-group models. These conditions are analogous to cluster identifiability conditions in factor-based clustering methods, such as \citet{zhang2024factor}. In our setting, they also ensure that the subsequent group aggregation step preserves a sufficiently large effective sample size for re-estimation and single-time inference.
The Supplementary Material relaxes
Assumption~\ref{assum:group_membership} to unbalanced groups with
$n_{j,\min}\le n_{j,k}\le n_{j,\max}$ for all $k\in[g_j]$, $j=1,2$, and gives
the corresponding versions of
Theorems~\ref{thm:membership_recovery_exact}--\ref{thm:single_time_factor_CLT}.

\begin{remark}%
\label{rem:A_scale_from_LR}
Since $L^\top L = A_1^\top D_1 A_1$ and $R^\top R = A_2^\top D_2 A_2$,
Assumptions~\ref{assum:group_loading_strength} and \ref{assum:group_membership} imply
that, for \(j=1,2\), \(\lambda_{\min}(A_j^\top A_j)\asymp \lambda_{\max}(A_j^\top A_j) \asymp g_jp_j^{-\delta_0}\).
\end{remark}

\begin{assumption}[Separation of population group centers]
\label{assum:group_separation}
Let \(b_{1,k}^\top\) and \(b_{2,\ell}^\top\) denote the \(k\)th row of \(B_1\) and
the \(\ell\)th row of \(B_2\), respectively. Assume that the distinct population group centers are
separated:
\begin{equation}
\label{eq:center_separation_main}
\Delta_1:=\min_{k\ne k'}\|b_{1,k}-b_{1,k'}\|_2>0,
\quad
\Delta_2:=\min_{\ell\ne \ell'}\|b_{2,\ell}-b_{2,\ell'}\|_2>0,
\end{equation}
where \(\Delta_1, \Delta_2\) may depend on $p_1,p_2,g_1,g_2,\delta_0$, and $B_1,B_2$ are defined in \eqref{eq:population_embeddings_model}.
\end{assumption}

Assumption~\ref{assum:group_separation} is the geometric bridge from loading matrix estimation to membership recovery. The lower bounds in \eqref{eq:center_separation_main} ensure that the centers remain distinguishable under perturbation by the estimation error.

\subsection{First Stage: Initialization and Iterative Refinement}

The first stage estimates $U_1$ and $U_2$ without using the group
structure.
Define the effective tail exponents
\begin{equation}
\label{eq:effective_tail_exponents}
\frac1{\vartheta_f}=\frac1{\vartheta_{1f}}+\frac{2}{\vartheta_{0f}},
\quad
\frac1{\vartheta_e}=\frac1{\vartheta_{1e}}+\frac{2}{\vartheta_{0e}},
\quad
\frac1{\vartheta_{fe}}
=
\frac1{\min\{\vartheta_{1e},\vartheta_{1f}\}}
+\frac1{\vartheta_{0e}}+\frac1{\vartheta_{0f}}.
\end{equation}
We first consider the spectral initialization \((\hat U_1^{(0)},\hat U_2^{(0)})\) in
\eqref{eq:method_spectral_initialization}.

\begin{theorem}
\label{thm:initialization_error}
Suppose Assumptions~\ref{assum:group_noise_tail_uv}, \ref{assum:group_factor_tail_uv}, \ref{assum:group_loading_strength} hold. Assume
\begin{equation}
\label{eq:log_dimension_condition}
(\log(p_1+p_2))^{\max\{2/\vartheta_{fe},2/\vartheta_{e} \} -1} \le C_0 T.
\end{equation}
In an event with probability at least \(1-T^{-c}\), we have
\begin{equation}
\label{eq:init_error_U1}
\big\|\hat U_i^{(0)}\hat U_i^{(0)\top} - U_iU_i^\top\big\|_{2}  \le C \varepsilon_{i,T}^{(0)},\quad i=1,2,
\end{equation}
where \(C_0,C,c>0\) are constants, and \(\varepsilon_{i,T}^{(0)} := (p_1p_2)^{\delta_0} \sqrt{\frac{\log\{T(p_1+p_2)\}}{T}} + \frac{(p_1p_2)^{\delta_0}}{p_i},\) \(i=1,2.\)
\end{theorem}

Theorem~\ref{thm:initialization_error} gives a nonasymptotic bound for the spectral initialization, which improves with the factor strength (smaller $\delta_0$). Condition \eqref{eq:log_dimension_condition} is imposed to simplify the presentation here and below. Theorem~\ref{thm:initialization_error_appendix} in the Supplementary
Material gives the bound without it, retaining the additional tail and mixing terms.

Next, we refine the two loading matrices by the alternating updates in \eqref{eq:method_iter_updates}.

\begin{theorem}
\label{thm:iterative_projection_recursion_rate}
Suppose Assumptions~\ref{assum:group_noise_tail_uv}, \ref{assum:group_factor_tail_uv}, \ref{assum:group_loading_strength} and \eqref{eq:log_dimension_condition} hold.
Let \(\hat U_1,\hat U_2\) be the estimators in Algorithm~\ref{alg:group_matrix_factor}.
The following statement holds for certain numerical constants \(C_1>0\) and $0<\rho<1$: If
$\big\| \hat U_i^{(0)}\hat U_i^{(0)\top}-U_iU_i^\top \big\|_2 \leq C_1\varepsilon_{i,T}^{(0)}\le \rho$ for $i=1,2$,
then, with probability at least \(1-T^{-c}\), after \(M\geq
\max\left\{ 0,\, \left\lceil \log (\max_{i=1,2}\varepsilon_{i,T}^{(0)}/ \varepsilon_T^{\mathrm{iter}} ) / \log(1/\rho) \right\rceil
\right\}\) iterations, we have
\begin{align*}
\max_{1\le i\le 2} \|\hat U_i\hat U_i^{\top}-U_iU_i^\top\|_2 \le C\varepsilon_T^{\mathrm{iter}},
\end{align*}
where \(\varepsilon_T^{\mathrm{iter}} := \frac{(p_1+ p_2)^{1/2}} {(p_1p_2)^{(1-\delta_0)/2}} \sqrt{\frac{\log\{T(p_1+p_2)\}}{T}} + \frac{p_1+ p_2} {(p_1p_2)^{1-\delta_0}} \sqrt{\frac{\log\{T(p_1+p_2)\}}{T}} +  \frac{1}{(p_1p_2)^{1-\delta_0}}.\)
\end{theorem}

Theorem~\ref{thm:iterative_projection_recursion_rate} shows that, under a sufficiently strong signal-to-noise ratio so that \(\rho<1\), iterative projection improves upon the spectral initialization and reaches a sharper statistical error bound after logarithmically many iterations. The error bound \(\varepsilon_T^{\mathrm{iter}}\) contains both a stochastic fluctuation component from the projected sample moments and a deterministic bias component induced by the projected noise covariance.

\subsection{Exact Membership Recovery and Oracle Re-estimation}

By Property 1, the rows of $U_j$ take one of \(g_j\) group-specific values in dimension \(j\), while the estimated rows fluctuate around these centers according to the loading matrix estimation error. As in spectral clustering, once this error is small relative to the separation between centers, \(k\)-means recovers the memberships up to label permutation.

\begin{theorem}[Exact membership recovery]
\label{thm:membership_recovery_exact}
Suppose Assumptions~\ref{assum:group_noise_tail_uv}, \ref{assum:group_factor_tail_uv}, \ref{assum:group_loading_strength}, \ref{assum:group_membership}, \ref{assum:group_separation} hold, together with the conditions of Theorem~\ref{thm:iterative_projection_recursion_rate}.
Let \(\hat\theta_j\) be any global minimizer of the \(k\)-means criterion \eqref{eq:method_kmeans}, \(j=1,2\).
Suppose that, for \(j=1,2\), $C\sqrt{g_j}\,\varepsilon_T^{\mathrm{iter}}\le \Delta_j $.
Then, in an event $\mathcal C$ with probability at least \(1- T^{-c}\), there exist permutations
\(\phi_j:[g_j]\to[g_j]\) such that
\begin{equation}
\hat\theta_{ji}=\phi_j(\theta_{ji}), \quad \text{for all }  i=1,\ldots,p_j,\quad j=1,2.
\end{equation}

\end{theorem}

Theorem~\ref{thm:membership_recovery_exact} gives exact recovery, not
merely a vanishing misclassification rate. Under a weaker separation
condition, Theorem~\ref{thm:membership_recovery_poly} in the Supplementary
Material bounds the proportion of misclassified units.

\begin{remark}
Since $U_j=G_jB_jO_j$ for some orthogonal $O_j$, the population $k$-means centers are the rows of $B_j$ (up to rotation, which affects neither $k$-means nor $\Delta_j$), not the rows of $A_j$.
Taking traces in $B_j^\top D_jB_j=I_{r_j}$ gives $\sum_{k=1}^{g_j} n_{j,k}\,\|b_{j,k}\|_2^2=r_j$, $j=1,2$.
This identity fixes the scale of the centers but not their minimum separation: it is compatible with arbitrarily small $\Delta_j$, and a volume argument shows that $g_j$ points in $\mathbb{R}^{r_j}$ with pairwise distances at least $\Delta_j$ satisfy $\sum_k\|b_{j,k}\|_2^2\gtrsim\Delta_j^2g_j^{1+2/r_j}$, hence $\Delta_j\lesssim p_j^{-1/2}g_j^{-1/r_j}$.
Thus $\Delta_j\asymp p_j^{-1/2}$ is impossible when $g_j\to\infty$ with $r_j$ fixed.
We therefore retain $\Delta_j$ as a primitive quantity in Assumption~\ref{assum:group_separation}.
In asymptotic form, the condition of Theorem~\ref{thm:membership_recovery_exact} reads $\sqrt{g_j}\,\varepsilon_T^{\mathrm{iter}}/\Delta_j\to0$, which links the number of groups, the center separation, and, through $\varepsilon_T^{\mathrm{iter}}$, the dimensions, factor strength, tail behavior, and sample size.
\end{remark}

We now turn to the third stage. In the exact-recovery event
\(\mathcal C\) in Theorem~\ref{thm:membership_recovery_exact}, there exist permutation matrices
\(\Pi_1\in\mathbb R^{g_1\times g_1}\) and
\(\Pi_2\in\mathbb R^{g_2\times g_2}\) such that
\(
\hat G_1=G_1\Pi_1,\ \hat G_2=G_2\Pi_2.
\)
By \eqref{eq:oracle_aggregation_model} and \eqref{eq:group_normalization_model}, the oracle block averages satisfy
\begin{equation} \label{eq:group_level_model_main}
Y_t^* = U_{A,1}F_t^\sharp U_{A,2}^\top+\widetilde E_t,
\end{equation}
and \eqref{eq:method_group_aggregate} gives
\begin{equation}
\label{eq:group_aggregate_permutation_equivariance}
Y_t=\Pi_1^\top Y_t^*\Pi_2,\qquad t\in[T].
\end{equation}

Thus, on $\mathcal C$, the third stage coincides, up to group labels,
with the oracle estimator computed from \eqref{eq:group_level_model_main},
and the unknown memberships incur no loss.
The third-stage estimators operate in dimensions $(g_1,g_2)$ rather than $(p_1,p_2)$, and the variance of the aggregated noise is reduced by the factor $g_1g_2/(p_1p_2)$. The rates below explicitly
track the tradeoff between this block-noise reduction and the possibly growing
group-level dimensions.

\begin{theorem}[Group-level re-estimation]
\label{thm:group_reestimation_rate}
Suppose Assumptions~\ref{assum:group_noise_tail_uv}, \ref{assum:group_factor_tail_uv}, \ref{assum:group_loading_strength},
\ref{assum:group_membership}, and \ref{assum:group_separation} hold. Assume also the conditions of Theorem~\ref{thm:membership_recovery_exact} hold.
Then in an event with probability at least $1- T^{-c}$,
\begin{align}
\label{eq:group_reest_A1_rate}
\max_{1\le i\le2}\big\|\hat U_{A,i}\hat U_{A,i}^\top-U_{A,i}U_{A,i}^\top\big\|_{2}
&\le
C \varepsilon_T^{\mathrm{gp}} ,
\end{align}
where
\begin{align*}
\varepsilon_{T}^{\mathrm{gp}}
&:=\frac{ (g_1+g_2)^{1/2} } { (p_1p_2)^{(1-\delta_0)/2}} \sqrt{\frac{\log\{T(g_1+g_2)\}}{T}} +
\frac{ g_1+g_2 } { (p_1p_2)^{1-\delta_0}} \sqrt{\frac{\log\{T(g_1+g_2)\}}{T}} + \frac{ 1} {(p_1p_2)^{1-\delta_0}}.
\end{align*}
Moreover, since $\|F_t^\sharp\|_{2} \asymp \sqrt{g_1g_2} (p_1 p_2)^{-\delta_0/2}$, there exist orthogonal matrices
$R_1\in\mathbb O^{r_1\times r_1}$ and $R_2\in\mathbb O^{r_2\times r_2}$ such that, for each $t\in[T]$, the factor estimator $\hat F_t$ in \eqref{eq:method_factor_common_component} satisfies
\begin{equation}
\label{eq:group_reest_Ft_rate}
(g_1g_2)^{-1/2} (p_1 p_2)^{\delta_0/2} \big\|R_1\hat F_tR_2^\top-F_t^\sharp\big\|_2
= O_{\P} \left(
 \varepsilon_{T}^{\mathrm{gp}} +\frac{\varepsilon_T^{\mathrm{gp}} (g_1+g_2)^{1/\vartheta_{0e}}} {(p_1p_2)^{(1-\delta_0)/2}} + \frac{ 1} {(p_1p_2)^{(1-\delta_0)/2}} \right).
\end{equation}

\end{theorem}

Theorem~\ref{thm:group_reestimation_rate} makes the gain from pooling
explicit. The bound does not involve the first-stage error
$\varepsilon_T^{\mathrm{iter}}$, which matters only through the recovery
condition of Theorem~\ref{thm:membership_recovery_exact}. Compared with $\varepsilon_T^{\mathrm{iter}}$ in
Theorem~\ref{thm:iterative_projection_recursion_rate}, the dimensions
$p_1+p_2$ are replaced by the numbers of groups $g_1+g_2$, while the
denominators, which measure the signal strength of the full panel, are
unchanged. The first term is thus reduced by the factor
$\{(g_1+g_2)/(p_1+p_2)\}^{1/2}$, up to a logarithmic term. For
example, when $p_1\asymp p_2$, $\delta_0=0$ and $g_1,g_2$ are bounded, it is
of order $p_1^{-1}T^{-1/2}$ instead of $(p_1T)^{-1/2}$, up to logarithmic
factors. The last term,
the deterministic bias, is the same in both bounds.

\begin{corollary}[Uniform rate for factor re-estimator]
\label{cor:group_reestimation_Ft_rate}
Suppose the conditions of Theorem~\ref{thm:group_reestimation_rate} hold. Then, with
probability at least $1-T^{-c}$, the normalized factor estimation error satisfies
\begin{align*}
&(g_1g_2)^{-1/2}(p_1p_2)^{\delta_0/2}\max_{t\in[T]}\big\|R_1\hat F_tR_2^\top-F_t^\sharp\big\|_2\\
&\quad\le
C\varepsilon_T^{\mathrm{gp}}(\log T)^{1/\vartheta_{0f}}
+\frac{C\varepsilon_T^{\mathrm{gp}} (g_1+g_2+\log T)^{1/\vartheta_{0e}}} {(p_1p_2)^{(1-\delta_0)/2}}
+\frac{C(\log T)^{1/\vartheta_{0e}} } {(p_1p_2)^{(1-\delta_0)/2}}.
\end{align*}

\end{corollary}
The second term in Corollary~\ref{cor:group_reestimation_Ft_rate} is dominated by the first when $(g_1+g_2+\log T)^{2/\vartheta_{0e}}\lesssim(p_1p_2)^{1-\delta_0}$.

\subsection{Statistical Inference}

We now derive the limiting distributions of the group-level loading rows and of the factors.
Let $U_{A,1}^\perp$ and $U_{A,2}^\perp$ be orthonormal complements of $U_{A,1}$ and $U_{A,2}$, respectively, and define
$P_k^{\perp}:=U_{A,k}^\perp U_{A,k}^{\perp,\top}=I_{g_k}-U_{A,k}U_{A,k}^\top$, $k=1,2$.
Also define $\Omega_{A,1}^*:=\E(F_t^\sharp F_t^{\sharp,\top})$, $\Omega_{A,2}^*:=\E(F_t^{\sharp,\top}F_t^\sharp)$.
Let the rotation matrices be
\begin{equation}
\label{eq:rotation_alignment_main}
R_1\in\arg\min_{Q\in\mathbb O^{r_1\times r_1}}\|\hat U_{A,1}-U_{A,1} Q\|_{\F},
\quad
R_2\in\arg\min_{Q\in\mathbb O^{r_2\times r_2}}\|\hat U_{A,2}-U_{A,2} Q\|_{\F}.
\end{equation}
The Procrustes rotations in \eqref{eq:rotation_alignment_main} are taken to be their polar
representatives: if
\(
U_{A,k}^\top\hat U_{A,k}=\widetilde U_k\widetilde\Lambda_k\widetilde V_k^\top
\)
is a singular value decomposition, set $R_k=\widetilde U_k\widetilde V_k^\top$, $k=1,2$.
For $i\in[g_1]$ and $j\in[g_2]$, define the first-order terms in the expansions of the aligned row errors $R_1(\hat U_{A,1}^\top-R_1^\top U_{A,1}^\top)e_i\in\mathbb R^{r_1}$ and $R_2(\hat U_{A,2}^\top-R_2^\top U_{A,2}^\top)e_j\in\mathbb R^{r_2}$ as
\begin{equation}
\label{eq:psi1psi2_def_main}
\psi_{1,t,T}(i)
:=
(\Omega_{A,1}^*)^{-1}F_t^\sharp U_{A,2}^\top \widetilde E_t^\top P_1^{\perp}e_i ,
\quad
\psi_{2,t,T}(j)
:=
(\Omega_{A,2}^*)^{-1}F_t^{\sharp,\top} U_{A,1}^\top \widetilde E_tP_2^{\perp}e_j ,
\end{equation}
respectively. Define the corresponding covariance matrices
\begin{equation}
\label{eq:long_run_cov_main}
\begin{aligned}
\Sigma_{1,i,T}
&:=
\frac1T\Var\!\left\{\sum_{t=1}^T\psi_{1,t,T}(i)\right\}
=
\frac1T\sum_{s=1}^T\sum_{t=1}^T
\Cov\!\big(\psi_{1,s,T}(i),\psi_{1,t,T}(i)\big),\\
\Sigma_{2,j,T}
&:=
\frac1T\Var\!\left\{\sum_{t=1}^T\psi_{2,t,T}(j)\right\}
=
\frac1T\sum_{s=1}^T\sum_{t=1}^T
\Cov\!\big(\psi_{2,s,T}(j),\psi_{2,t,T}(j)\big).
\end{aligned}
\end{equation}
The next theorem shows that, after normalization by the covariance matrices in \eqref{eq:long_run_cov_main}, the rows of the group-level loading matrices are asymptotically normal.

\begin{theorem}[Row-wise asymptotic normality]
\label{thm:asymp_normality_group_A1A2}
Suppose Assumptions~\ref{assum:group_noise_tail_uv}, \ref{assum:group_factor_tail_uv}, \ref{assum:group_loading_strength},
\ref{assum:group_membership}, and \ref{assum:group_separation} hold. Assume also the conditions of Theorem~\ref{thm:membership_recovery_exact} hold. Suppose that there exists $c>0$ such that
\begin{equation}
\label{eq:CLT_nondegeneracy_conditions}
\lambda_{\min}\!\left\{
(\Omega_{A,1}^*)^{1/2}\Sigma_{1,i,T}(\Omega_{A,1}^*)^{1/2}
\right\}
\ge\frac{c\,g_1g_2}{p_1p_2},
\qquad
\lambda_{\min}\!\left\{
(\Omega_{A,2}^*)^{1/2}\Sigma_{2,j,T}(\Omega_{A,2}^*)^{1/2}
\right\}
\ge\frac{c\,g_1g_2}{p_1p_2}.
\end{equation}
Assume further that
\begin{equation}
\label{eq:loading_CLT_sample_signal_gap2}
\big\{T+(g_1+g_2)^{2}\log\{T(g_1+g_2)\}\big\}\,(p_1p_2)^{-(1-\delta_0)}
\longrightarrow0 .
\end{equation}
Then, for $1\le i\le g_1$ and $1\le j\le g_2$,
\begin{align*}
\sqrt{T}\,\Sigma_{1,i,T}^{-1/2}R_1
\big(\hat U_{A,1}^\top-R_1^\top U_{A,1}^\top\big)e_i
&\overset{d}{\rightarrow}
\mathcal N(0,I_{r_1}) ,\\
\sqrt{T}\,\Sigma_{2,j,T}^{-1/2}R_2
\big(\hat U_{A,2}^\top-R_2^\top U_{A,2}^\top\big)e_j
&\overset{d}{\rightarrow}
\mathcal N(0,I_{r_2}).
\end{align*}
\end{theorem}

Theorem~\ref{thm:asymp_normality_group_A1A2} shows that the estimated memberships can be treated as known in inference. On the exact-recovery event, the estimator coincides with its oracle counterpart, so the limit needs no adjustment for the clustering step.

Condition \eqref{eq:CLT_nondegeneracy_conditions} is the grouped analogue of
the nondegenerate score covariance in
\citet[Assumption F4]{bai2003inferential} and \citet[Assumption B]{bai2023},
and of the covariance normalizations in \citet[Theorem 2]{chen2021statistical}.
To see what it requires, write
\begin{equation}
\label{eq:score_regression_form}
\psi_{1,t,T}(i)=(\Omega_{A,1}^*)^{-1}F_t^\sharp\,\eta_{1,t}(i),
\qquad
\eta_{1,t}(i):=U_{A,2}^\top\widetilde E_t^\top P_1^{\perp}e_i\in\R^{r_2},
\end{equation}
which is the score of a least-squares regression of the $i$th row of $Y_t^*$
on $F_t^\sharp$: $(\Omega_{A,1}^*)^{-1}$ is the inverse design matrix, and
$\eta_{1,t}(i)$ is the group-averaged noise of row $i$, projected off the columns of
$U_{A,1}$ and compressed to the $r_2$ column-factor directions. Thus
$(\Omega_{A,1}^*)^{1/2}\Sigma_{1,i,T}(\Omega_{A,1}^*)^{1/2}$ is the sandwich
covariance of this regression with the design matrix divided out, and
\eqref{eq:CLT_nondegeneracy_conditions} compares it with the variance of a
group average, $g_1g_2/(p_1p_2)$. The normalization is needed because
the eigenvalues of $\Omega_{A,k}^*$, of order $g_1g_2(p_1p_2)^{-\delta_0}$ by
Remark~\ref{rem:A_scale_from_LR}, depend on the group numbers and the factor
strength, whereas the standardized matrix does not:
Assumptions~\ref{assum:group_noise_tail_uv}--\ref{assum:group_factor_tail_uv}
alone give the matching upper bound
\begin{equation}
\label{eq:primitive_loading_covariance_scale}
(\Omega_{A,1}^*)^{1/2}\Sigma_{1,i,T}(\Omega_{A,1}^*)^{1/2}
\preceq\frac{C\,g_1g_2}{p_1p_2}I_{r_1},
\qquad
(\Omega_{A,2}^*)^{1/2}\Sigma_{2,j,T}(\Omega_{A,2}^*)^{1/2}
\preceq\frac{C\,g_1g_2}{p_1p_2}I_{r_2} .
\end{equation}
Hence
\eqref{eq:CLT_nondegeneracy_conditions} only requires that no direction of the
standardized score sum have variance of smaller order than the group-noise
level; it is a variance-regularity condition, not a sample-size restriction.

\begin{remark}[Primitive sufficient conditions]
\label{rem:primitive_nondegeneracy_loading_CLT}
Suppose the factors are serially independent and centered. Then
$\Cov\{\psi_{1,s,T}(i),\psi_{1,t,T}(i)\}=0$ for $s\ne t$ whatever the serial
dependence of the noise, and with $\Gamma_{1,i}:=\Cov\{\eta_{1,t}(i)\}$,
\begin{equation}
\label{eq:sandwich_identity_whitened}
(\Omega_{A,1}^*)^{1/2}\Sigma_{1,i,T}(\Omega_{A,1}^*)^{1/2}
=\E\big\{(\Omega_{A,1}^*)^{-1/2}F_t^\sharp\,\Gamma_{1,i}\,
F_t^{\sharp,\top}(\Omega_{A,1}^*)^{-1/2}\big\}
\succeq\lambda_{\min}(\Gamma_{1,i})\,I_{r_1},
\end{equation}
because
$\E\{(\Omega_{A,1}^*)^{-1/2}F_t^\sharp F_t^{\sharp,\top}(\Omega_{A,1}^*)^{-1/2}\}
=I_{r_1}$. The factor drops out, and
\eqref{eq:CLT_nondegeneracy_conditions} holds as soon as
$\lambda_{\min}(\Gamma_{1,i})\ge c\,g_1g_2/(p_1p_2)$. Under
Assumption~\ref{assum:group_membership}, this is implied by (i) a lower
bound mirroring Assumption~\ref{assum:group_noise_tail_uv},
$\E(u^\top E_tv)^2\ge c_e\|u\|_2^2\|v\|_2^2$ for all $u\in\R^{p_1}$,
$v\in\R^{p_2}$, which holds for independent entries with variances bounded
below and for Kronecker noise $E_t=\Psi_1^{1/2}Z_t\Psi_2^{1/2}$ with
$\lambda_{\min}(\Psi_1)\lambda_{\min}(\Psi_2)\ge c_e$ as in
Section~\ref{section:simulation}; and (ii) $\|P_1^\perp e_i\|_2\ge c_q$.
Indeed, for a unit vector $z\in\mathbb R^{r_2}$,
$z^\top\eta_{1,t}(i)=(G_1D_1^{-1}P_1^\perp e_i)^\top E_t\,(G_2D_2^{-1}U_{A,2}z)$,

so (i) bounds $z^\top\Gamma_{1,i}z$ from below by
$c_e\|G_1D_1^{-1}P_1^\perp e_i\|_2^2
\|G_2D_2^{-1}U_{A,2}z\|_2^2$, which is at least $c_ec_q^2/(n_{1,\max}n_{2,\max})$.
Condition (ii) is mild: $\|P_1^\perp e_i\|_2^2=1-\|U_{A,1}^\top e_i\|_2^2$ with
$\sum_{i=1}^{g_1}\|U_{A,1}^\top e_i\|_2^2=r_1$, and it fails only when
$e_i$ lies in the column space of $A_1$, in which case $\psi_{1,t,T}(i)\equiv0$ and the error
of row $i$ is of second order. Under serially dependent factors,
\eqref{eq:CLT_nondegeneracy_conditions} is imposed on the long-run covariance
\eqref{eq:long_run_cov_main} and also rules out cancellation across lags.
\end{remark}

\begin{remark}[Sample-size requirement]
\label{rem:canonical_sample_size_loading_CLT}
Consider $p_1\asymp p_2$, strong factors ($\delta_0=0$), sub-Gaussian tails ($\vartheta_{0f}=\vartheta_{0e}=2$),
and temporally independent factors and noise, so that
$\vartheta_f=\vartheta_e=\vartheta_{fe}=1$; the group numbers $g_1,g_2$ may
grow. The eigenvalues of $\Omega_{A,m}^*$ are of order $g_1g_2$ here. By
\eqref{eq:CLT_nondegeneracy_conditions} and
\eqref{eq:primitive_loading_covariance_scale}, those of $\Sigma_{m,k,T}$ are of
order $p_1^{-2}$ whatever the group numbers, so the normalization
$\sqrt T\,\Sigma_{m,k,T}^{-1/2}$ in
Theorem~\ref{thm:asymp_normality_group_A1A2} is of order $\sqrt T\,p_1$. The sample-size conditions
of
Theorems~\ref{thm:membership_recovery_exact}--\ref{thm:asymp_normality_group_A1A2}
reduce to
\begin{equation}
\label{eq:loading_CLT_dependent_sample_size_window}
\log p_1\ll T\ll p_1^{2},
\qquad
(g_1+g_2)^2\log\{T(g_1+g_2)\}\ll p_1^{2},
\qquad
\sqrt{g_j}\,\varepsilon_T^{\rm iter}\ll\Delta_j,\quad j=1,2 .
\end{equation}
The first condition does not involve the group numbers. Its lower end is the
condition of
Theorems~\ref{thm:initialization_error}--\ref{thm:membership_recovery_exact},
and its upper end comes from the term $T/(p_1p_2)^{1-\delta_0}$ in
\eqref{eq:loading_CLT_sample_signal_gap2}: the projected noise covariance
$T^{-1}\sum_t\widetilde E_tU_{A,2}U_{A,2}^\top\widetilde E_t^\top$ induces a deterministic bias
of order $(p_1p_2)^{-(1-\delta_0)}$ in the loading rows, which must be of
smaller order than their standard error
$\{T(p_1p_2)^{1-\delta_0}\}^{-1/2}$. The group numbers enter through the
second condition, the remaining term of
\eqref{eq:loading_CLT_sample_signal_gap2}, and through the exact-recovery
condition of Theorem~\ref{thm:membership_recovery_exact}; for the largest
separation $\Delta_j\asymp p_1^{-1/2}g_j^{-1/r_j}$ compatible with
$\sum_{k}n_{j,k}\|b_{j,k}\|_2^2=r_j$, and since
$\varepsilon_T^{\rm iter}\asymp p_1^{-1/2}\{\log(p_1T)/T\}^{1/2}+p_1^{-2}$ here, the
last condition reads $g_j^{1+2/r_j}\{\log(p_1T)/T+p_1^{-3}\}\ll 1$. Geometric
mixing ($\vartheta_{1f}=\vartheta_{1e}=1$) only changes the lower end of the
first condition to $(\log p_1)^3\lesssim T$.
\end{remark}

\begin{assumption}[Fixed-time cross-sectional CLT for aggregated noise]
\label{assum:fixed_t_CLT_tildeE}
Let $\widetilde E_t$ be the aggregated noise in \eqref{eq:group_level_model_main}.
For a fixed $t$, the limit
$\Xi_t:=\lim p_1p_2/(g_1g_2)\Cov\{\vec(U_{A,1}^\top\widetilde E_tU_{A,2})\}$ exists and
\(
\sqrt{p_1p_2/(g_1g_2)}\,\vec(U_{A,1}^\top\widetilde E_tU_{A,2})
\overset{d}{\rightarrow}\mathcal N(0,\Xi_t).
\)
\end{assumption}

Assumption~\ref{assum:fixed_t_CLT_tildeE} is the group-aggregated analogue of the fixed-time cross-sectional CLT
in \citet[Assumption F3]{bai2003inferential} and
\citet[Assumption B]{bai2023}: each entry of $\widetilde E_t$ averages
$n_{1,k}n_{2,\ell}$ noise entries, hence the rate $\sqrt{p_1p_2/(g_1g_2)}$.
It is needed because the leading term of the fixed-$t$ factor error below,
$U_{A,1}^\top\widetilde E_tU_{A,2}$, is a sum over the $p_1p_2$ noise entries
at a single time point, about which the temporal mixing in
Assumption~\ref{assum:group_noise_tail_uv} says nothing. The leading term for the loadings in Theorem~\ref{thm:asymp_normality_group_A1A2} is instead a sum over time.

Let $R_1,R_2$ be the polar rotations in \eqref{eq:rotation_alignment_main},
so that $\hat U_{A,k}\approx U_{A,k}R_k$ and $R_1\hat F_tR_2^\top\approx
F_t^\sharp$ for the factor estimator $\hat F_t$ of
Theorem~\ref{thm:group_reestimation_rate}. In the exact-recovery event of
Theorem~\ref{thm:membership_recovery_exact}, $\hat F_t=\hat U_{A,1}^\top
Y_t^*\hat U_{A,2}$, and \eqref{eq:group_level_model_main} gives, for every
$t$,
\begin{equation}
\label{eq:Ft_def}
\begin{aligned}
R_1\hat F_tR_2^\top-F_t^\sharp
={}&U_{A,1}^\top\widetilde E_tU_{A,2}
+\big\{(R_1\hat U_{A,1}^\top U_{A,1})F_t^\sharp(U_{A,2}^\top\hat U_{A,2}R_2^\top)
-F_t^\sharp\big\}\\
&+\big\{R_1\hat U_{A,1}^\top\widetilde E_t\hat U_{A,2}R_2^\top
-U_{A,1}^\top\widetilde E_tU_{A,2}\big\}.
\end{aligned}
\end{equation}
The first term is the aggregated noise projected onto the two loading
spaces; it does not involve the estimation error and is the object of
Assumption~\ref{assum:fixed_t_CLT_tildeE}. The two remainders are of order
$(\varepsilon_T^{\rm gp})^2\|F_t^\sharp\|_2$ and
$\varepsilon_T^{\rm gp}\|\widetilde E_t\|_2$, respectively, because the
polar rotations make $R_k\hat U_{A,k}^\top U_{A,k}-I_{r_k}$ of second order
in the loading matrix error.

\begin{theorem}[Single-time inference for the factors]
\label{thm:single_time_factor_CLT}
Suppose Assumptions~\ref{assum:group_noise_tail_uv},
\ref{assum:group_factor_tail_uv}, \ref{assum:group_loading_strength},
\ref{assum:group_membership}, and \ref{assum:group_separation} hold, and
Assumption~\ref{assum:fixed_t_CLT_tildeE} holds for a fixed time index $t$.
Assume also the conditions of Theorem~\ref{thm:membership_recovery_exact}
hold, and that
\begin{equation}
\label{eq:rate_condition_for_factor_inference}
(p_1p_2)^{(1-\delta_0)/2}\,(\varepsilon_T^{\rm gp})^2\to0,
\qquad
(g_1+g_2)^{1/\vartheta_{0e}}\,\varepsilon_T^{\rm gp}\to0 .
\end{equation}
Then
\begin{equation}
\label{eq:factor_CLT_main}
\sqrt{\frac{p_1p_2}{g_1g_2}}\;
\vec\big(R_1\hat F_tR_2^\top-F_t^\sharp\big)
\overset{d}{\rightarrow}
\mathcal N(0,\Xi_t).
\end{equation}
\end{theorem}
In particular, if $\Xi_t$ is positive definite, then
$\sqrt{p_1p_2/(g_1g_2)}\,\Xi_t^{-1/2}\vec(R_1\hat F_tR_2^\top-F_t^\sharp)
\overset{d}{\rightarrow}\mathcal N(0,I_{r_1r_2})$, and for $a\in[r_1]$ and
$b\in[r_2]$ the $a$th row and the $b$th column of
$R_1\hat F_tR_2^\top-F_t^\sharp$ satisfy
\begin{align*}
\sqrt{\frac{p_1p_2}{g_1g_2}}\,(R_1\hat F_tR_2^\top-F_t^\sharp)^\top e_a
&\overset{d}{\rightarrow}
\mathcal N\big(0,\,(I_{r_2}\otimes e_a^\top)\,\Xi_t\,(I_{r_2}\otimes e_a)\big),\\
\sqrt{\frac{p_1p_2}{g_1g_2}}\,(R_1\hat F_tR_2^\top-F_t^\sharp)e_b
&\overset{d}{\rightarrow}
\mathcal N\big(0,\,(e_b^\top\otimes I_{r_1})\,\Xi_t\,(e_b\otimes I_{r_1})\big).
\end{align*}

\begin{remark}
\label{rem:canonical_sample_size_factor_CLT}
In the regime of Remark~\ref{rem:canonical_sample_size_loading_CLT},
\(
\varepsilon_T^{\rm gp}\asymp
\frac1{p_1}\sqrt{\frac{(g_1+g_2)\log\{T(g_1+g_2)\}}{T} }+\frac1{p_1^2},
\)
and \eqref{eq:rate_condition_for_factor_inference} reduces to
$(g_1+g_2)^2\log\{T(g_1+g_2)\}\ll p_1^2T$, which is implied by the second
condition in \eqref{eq:loading_CLT_dependent_sample_size_window}. Unlike
Theorem~\ref{thm:asymp_normality_group_A1A2}, Theorem~\ref{thm:single_time_factor_CLT}
imposes no upper bound on $T$: the leading term in \eqref{eq:Ft_def} is the
contemporaneous aggregated noise, and the loading matrix error, which decreases
in $T$, enters only through the remainders. The rate $\sqrt{p_1p_2/(g_1g_2)}$
is the square root of the number of entries averaged in each block. With $G_2=I_{p_2}$ it equals $\sqrt{p_1/g_1}$, the ungrouped dimension contributing no averaging.
\end{remark}

\section{Simulation Studies}\label{section:simulation}
We compare loading matrix
and common-component estimation before and after group aggregation,
assess membership recovery under different signal magnitudes and
error dependence structures, and examine the normal approximations of
Section~\ref{sec:theory}. The simulations allow  grouping in one or
both dimensions. Each design uses 500 replications.

\subsection{Two-sided Group Structure with Strong Factors}\label{subsection:two-sided simulation}

We generate data from \eqref{eq:model}
with $(r_1,r_2)=(3,3)$ and $(g_1,g_2)=(5,6)$.
Row units are assigned cyclically to the $g_1$ groups:
$\theta_{1i}=1+\{(i-1)\bmod g_1\}$.
Column units are assigned to consecutive groups. Writing
$q_2=\lfloor p_2/g_2\rfloor$, group $k<g_2$ contains units
$(k-1)q_2+1,\ldots,kq_2$, and the final group contains the remaining
units. The membership matrices are defined by
$(G_j)_{ik}=\mathbf1\{\theta_{ji}=k\}$.
We draw the entries of the two group-level loading matrices
independently from $N(0,1)$ and normalize their columns so that
\(
g_j^{-1}A_j^\top A_j=I_{r_j},\ j=1,2.
\)
This gives individual-level loading
strength of order $p_j^{1/2}$.

The factor process follows $\operatorname{vec}(F_t) =0.1\operatorname{vec}(F_{t-1})+\epsilon_t$,
with $\mathbb E\epsilon_t=0,\ \operatorname{Var}(\epsilon_t)=0.99I_{r_1r_2}$.
Its stationary covariance is $I_{r_1r_2}$ when the innovations are
serially independent. The factor and error processes are generated
independently. We consider three error specifications, referred to as Settings 1--3:
\begin{enumerate}
\item \textit{Independent errors.} The entries of $E_t$ are i.i.d.\ $N(0,1)$ across units and time.
\item \textit{Cross-sectional dependence.} Set
\(
E_t=\Psi_1^{1/2}Z_t\Psi_2^{1/2},\ (\Psi_j)_{ab}=0.5^{|a-b|},\ a,b\in[p_j],
\)
where the entries of $Z_t\in\mathbb R^{p_1\times p_2}$ are i.i.d.\ $N(0,1)$. The symmetric square
roots are used.
\item \textit{Cross-sectional and serial dependence.} Use the same
matrices $\Psi_1,\Psi_2$ as in specification 2, but with \(Z_{ab,t}=0.1Z_{ab,t-1}+U_{ab,t},\ U_{ab,t}\overset{\mathrm{i.i.d.}}{\sim}N(0,1).\)
\end{enumerate}
The third specification has stationary marginal error variance
$1/(1-0.1^2)$, slightly above the unit variance in the first two
specifications.

We compare Algorithm~\ref{alg:group_matrix_factor}
with its first stage, which ignores the group structure. Let
$S_t=LF_tR^\top$ denote the common component. The first-stage estimate is
\(
\widetilde S_t=\hat U_1\hat U_1^\top X_t\hat U_2\hat U_2^\top.
\)
The full procedure estimates the individual-level loading matrices by $\hat G_1\hat U_{A,1}$ and $\hat G_2\hat U_{A,2}$, and estimates the common component by $\hat S_t$ in \eqref{eq:method_factor_common_component}.

For any matrix $M$, let
$\mathcal P(M)=M(M^\top M)^\dagger M^\top$, where $\dagger$ denotes
the Moore--Penrose inverse. We measure loading matrix error by
\(
d(\widehat M,M)=\|\mathcal P(\widehat M)-\mathcal P(M)\|_2.
\)
We report this distance for the first-stage loadings $\hat U_1,\hat U_2$
and the final estimates $\hat G_1\hat U_{A,1},\hat G_2\hat U_{A,2}$,
relative to $L$ and $R$, respectively. For either common-component
estimate $\check S_t\in\{\widetilde S_t,\hat S_t\}$, the reported measure is
$S_F(\check S)=\frac{1}{T}\sum_{t=1}^T\|\check{S}_t-S_t\|_{\mathrm F}.$
Membership accuracy is the
percentage of correctly classified units after matching estimated and
true group labels. The tables report Monte Carlo means and standard
deviations.
In the tables, $\hat L$ and $\hat R$ denote the first-stage bases, $\widehat{G_1A_1},\widehat{G_2A_2}$ the final estimates, $\widehat S_F$ and
$\widetilde S_F$ the errors of $\hat S_t$ and $\widetilde S_t$, and
$\hat G_1,\hat G_2$ the membership accuracy.

Table~\ref{Table: two-sided,strong factor,esetting=1} reports the
results under independent errors. Group aggregation substantially
reduces the loading matrix errors in both dimensions.
For example, when $(p_1,p_2,T)=(200,200,20)$, the reported row-space
error decreases from $10.732$ to $1.442$ and the column-space error
from $10.790$ to $1.661$ (both multiplied by $1{,}000$), and $S_F$ decreases by about $62\%$, from $8.098$ to $3.056$. For fixed $p_1$ and $p_2$, the loading-space errors decrease as $T$ grows.
Grouping yields the largest relative reduction in common-component error
when $T$ is small. At fixed $T$, doubling $p_1=p_2$ reduces the
loading-space errors to about $2^{-1/2}$ of their original values before
grouping and about one half after grouping, which is consistent with
Theorems~\ref{thm:iterative_projection_recursion_rate}
and~\ref{thm:group_reestimation_rate}.

Tables~\ref{Table: two-sided,strong factor,esetting=2}
and~\ref{Table: two-sided,strong factor,esetting=3} in
Appendix~\ref{Appendix for simulation} show that the reductions in
loading matrix errors persist under cross-sectional and serial
dependence. The reported clustering rates are $100\%$ for both
dimensions in these strong factor models. These results illustrate
the gains from pooling observations when the estimated memberships
are highly accurate.
Appendices~\ref{subsection:one-sided simulation}
and~\ref{subsection:two-sided simulation with weak factor} report the
corresponding results for one-sided grouping and for weak factors. Grouping
still reduces the loading matrix errors in the grouped dimensions, although
membership recovery is no longer perfect under weak factors.

\begin{table}[!htbp]
\centering
\caption{Estimation Accuracy for Setting 1 and Strong Factors}
\label{Table: two-sided,strong factor,esetting=1}
\tablesize
\renewcommand{\arraystretch}{1.15}
\begin{threeparttable}
\begin{tabular}{cr*{6}{r@{\hspace{2pt}}l}cc}
\toprule
\(p_1=p_2\) & \(T\) & \multicolumn{2}{c}{\(\widehat{G_1A_1}\)} & \multicolumn{2}{c}{\(\hat{L}\)} & \multicolumn{2}{c}{\(\widehat{G_2A_2}\)} & \multicolumn{2}{c}{\(\hat{R}\)} & \multicolumn{2}{c}{\(\widehat{S}_F\)} & \multicolumn{2}{c}{\(\widetilde{S}_F\)} & \(\hat G_1\) (\%) & \(\hat G_2\) (\%) \\
\midrule
50  & 20   &  5.727 & (1.692) & 21.801 & (2.346) &  6.748 & (1.911) & 21.750 & (2.436) &  3.051 & (0.162) &  4.748 & (0.167) & 100 & 100 \\
    & 50   &  3.513 & (1.081) & 13.231 & (1.216) &  4.142 & (1.038) & 13.244 & (1.165) &  2.981 & (0.104) &  3.776 & (0.105) & 100 & 100 \\
    & 100  &  2.483 & (0.731) &  9.167 & (0.729) &  2.924 & (0.726) &  9.237 & (0.698) &  2.952 & (0.068) &  3.383 & (0.070) & 100 & 100 \\
    & 200  &  1.788 & (0.522) &  6.453 & (0.486) &  2.071 & (0.513) &  6.469 & (0.528) &  2.936 & (0.052) &  3.160 & (0.052) & 100 & 100 \\
    & 500  &  1.089 & (0.333) &  4.048 & (0.309) &  1.286 & (0.347) &  4.100 & (0.320) &  2.928 & (0.031) &  3.019 & (0.031) & 100 & 100 \\
    & 1000 &  0.779 & (0.232) &  2.845 & (0.215) &  0.926 & (0.231) &  2.875 & (0.217) &  2.928 & (0.023) &  2.971 & (0.022) & 100 & 100 \\
\midrule
100 & 20   &  2.847 & (0.853) & 15.334 & (1.532) &  3.364 & (0.870) & 15.344 & (1.499) &  3.048 & (0.156) &  6.071 & (0.157) & 100 & 100 \\
    & 50   &  1.751 & (0.542) &  9.227 & (0.667) &  2.055 & (0.549) &  9.224 & (0.651) &  2.975 & (0.095) &  4.480 & (0.096) & 100 & 100 \\
    & 100  &  1.226 & (0.385) &  6.378 & (0.394) &  1.480 & (0.368) &  6.435 & (0.417) &  2.953 & (0.067) &  3.797 & (0.068) & 100 & 100 \\
    & 200  &  0.864 & (0.267) &  4.453 & (0.240) &  1.029 & (0.267) &  4.506 & (0.253) &  2.936 & (0.048) &  3.393 & (0.050) & 100 & 100 \\
    & 500  &  0.554 & (0.163) &  2.821 & (0.163) &  0.653 & (0.168) &  2.823 & (0.153) &  2.928 & (0.031) &  3.120 & (0.031) & 100 & 100 \\
    & 1000 &  0.387 & (0.113) &  1.972 & (0.108) &  0.455 & (0.115) &  1.996 & (0.103) &  2.925 & (0.022) &  3.021 & (0.022) & 100 & 100 \\
\midrule
200 & 20   &  1.442 & (0.463) & 10.732 & (0.933) &  1.661 & (0.416) & 10.790 & (0.971) &  3.056 & (0.153) &  8.098 & (0.158) & 100 & 100 \\
    & 50   &  0.886 & (0.281) &  6.434 & (0.384) &  1.025 & (0.274) &  6.449 & (0.404) &  2.973 & (0.097) &  5.624 & (0.095) & 100 & 100 \\
    & 100  &  0.638 & (0.195) &  4.462 & (0.242) &  0.735 & (0.190) &  4.451 & (0.242) &  2.943 & (0.069) &  4.500 & (0.070) & 100 & 100 \\
\bottomrule
\end{tabular}
\begin{tablenotes}[flushleft]
\item Note: Entries are means with standard deviations in parentheses, multiplied by $1{,}000$ except for the last four columns.
\end{tablenotes}
\end{threeparttable}
\end{table}

\subsection{Asymptotic Normality}\label{subsection:asymptotic normality simulation}
Figure~\ref{Figure: inference e1 (50,50,500)} shows normal Q--Q plots for
four representative standardized statistics for each of $U_{A,1}$,
$U_{A,2}$ and $F_t^\sharp$ in the design of
Section~\ref{subsection:two-sided simulation}, under Setting~1 with
$(p_1,p_2,T)=(50,50,500)$ and $t=T/2$. The estimates are aligned with
the targets of Theorems~\ref{thm:asymp_normality_group_A1A2}
and~\ref{thm:single_time_factor_CLT} by group-label matching and the
rotations in \eqref{eq:rotation_alignment_main}.

For the loadings, long-run covariance matrices are estimated
using a heteroskedasticity and autocorrelation consistent estimator;
see \citet{Hansen1992Covariance}. The fixed-time factor limit instead
depends on the covariance of the contemporaneous projected error,
as specified in Assumption~\ref{assum:fixed_t_CLT_tildeE}.
The empirical quantiles are close to the standard normal reference
line, with some departures in the tails. Appendix~\ref{Appendix for simulation} gives the complete sets of plots
and results for dependent errors, $T=100$ and weak factors.

\begin{figure}[!htbp]
  \centering
  \begin{subfigure}[t]{0.32\textwidth}
    \centering
    \includegraphics[width=\linewidth]{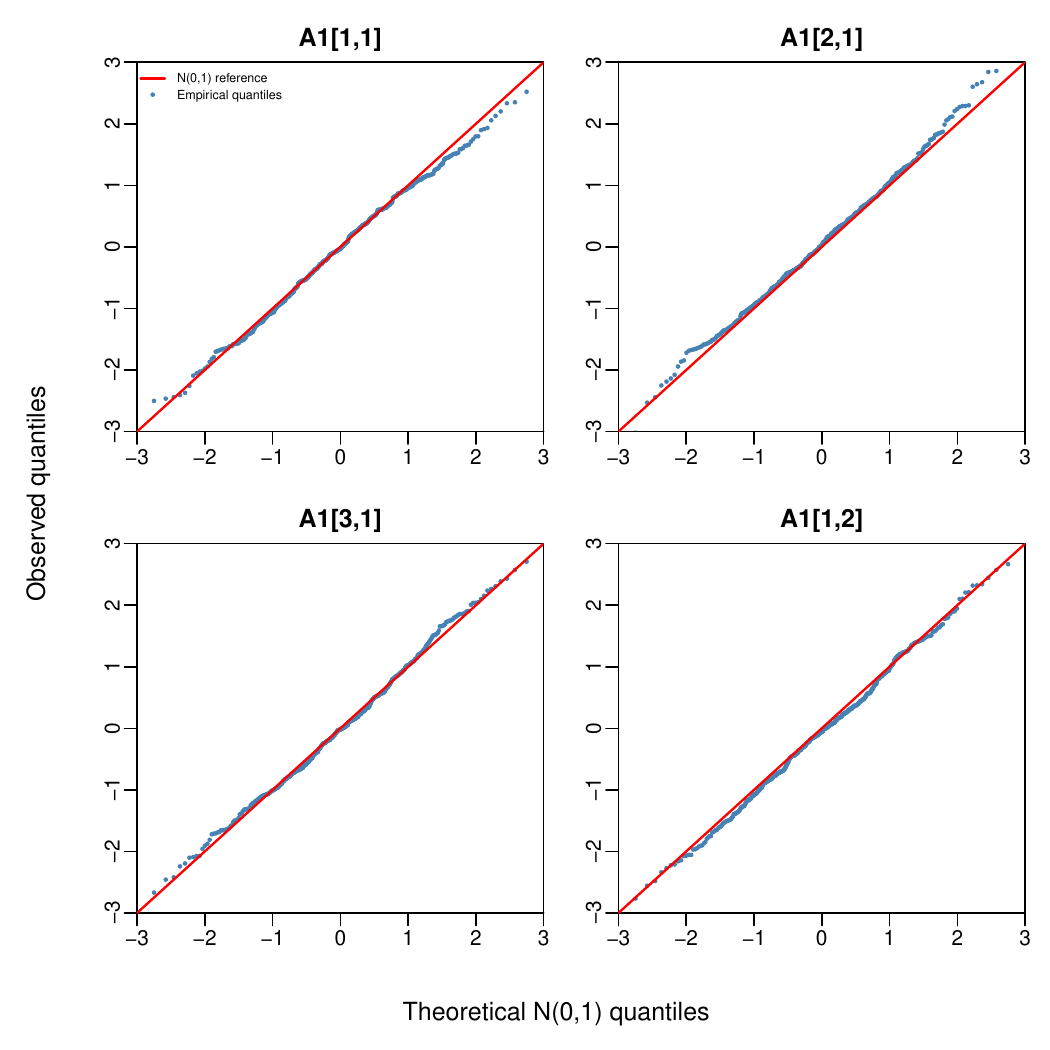}
    \caption{Inference for $U_{A,1}$}
    \label{Figure: inference e1 (50,50,500) asymp1_4}
  \end{subfigure}\hfill
  \begin{subfigure}[t]{0.32\textwidth}
    \centering
    \includegraphics[width=\linewidth]{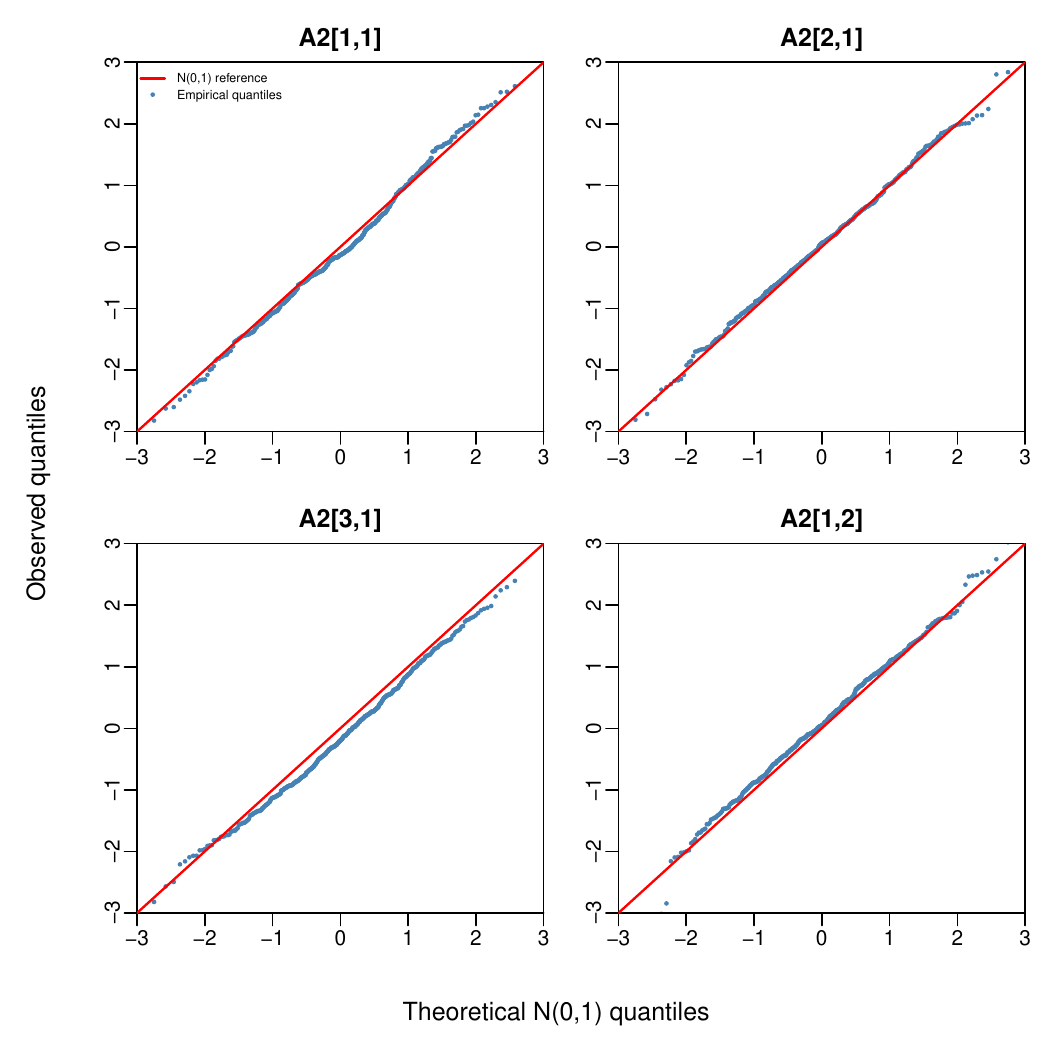}
    \caption{Inference for $U_{A,2}$}
    \label{Figure: inference e1 (50,50,500) asymp2_4}
  \end{subfigure}\hfill
  \begin{subfigure}[t]{0.32\textwidth}
    \centering
    \includegraphics[width=\linewidth]{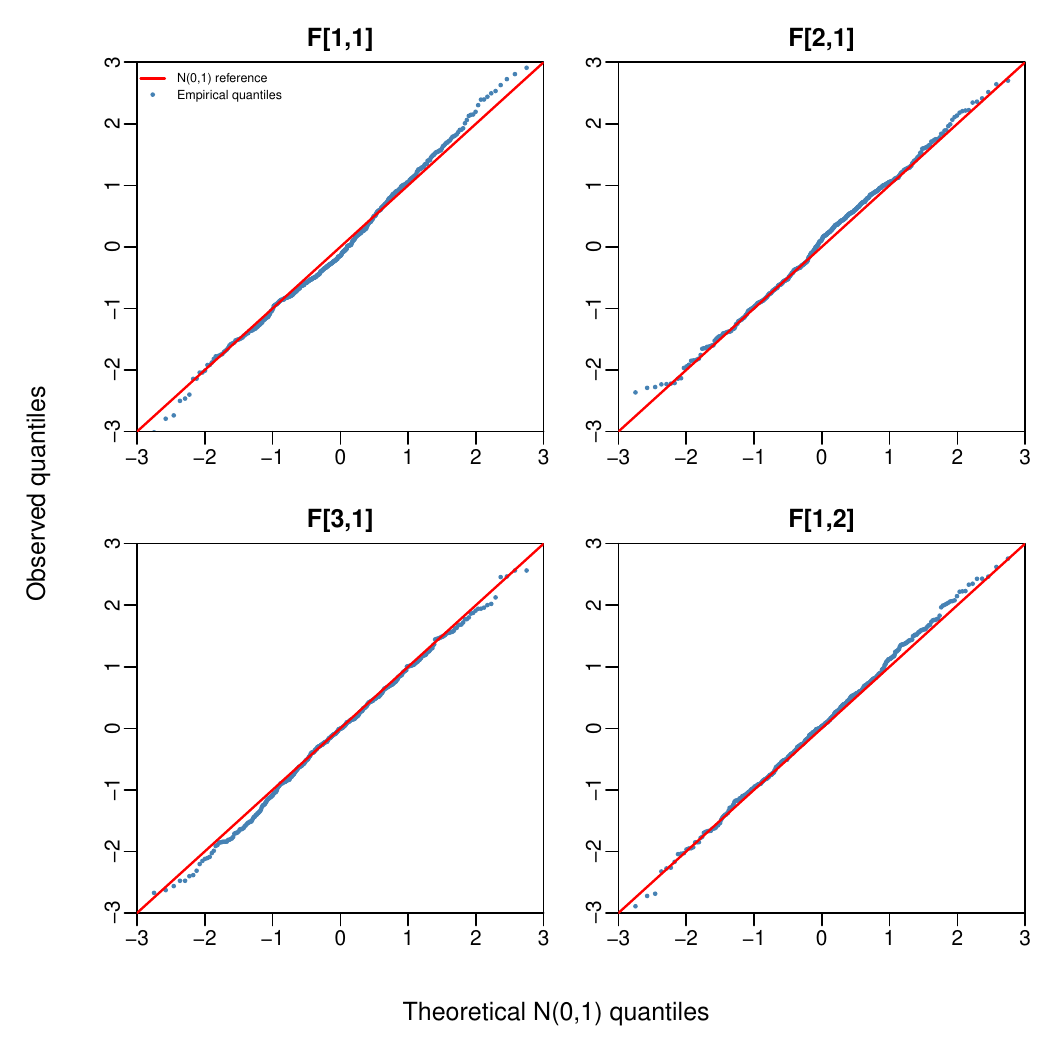}
    \caption{Inference for $F_t^\sharp$}
    \label{Figure: inference e1 (50,50,500) asympF_4}
  \end{subfigure}
  \caption{Inference for $U_{A,1}$, $U_{A,2}$ and $F_t^\sharp$ for (50,50,500) with Setting 1}
  \label{Figure: inference e1 (50,50,500)}
\end{figure}

\subsection{Unknown Ranks and Groups}\label{subsection:unknown ranks and groups simulation}
We next examine performance when the factor dimensions and
numbers of groups are unknown. We first estimate the factor
dimensions using the eigenvalue-ratio procedure \citep{han2022rank} and then select
the numbers of groups using the BIC in
\eqref{eq:method_group_selection}.
Table~\ref{Table: two-sided,strong factor,esetting=1,unknown}
reports the results with independent
idiosyncratic errors. The eigenvalue-ratio procedure selects
the true factor dimensions, $(r_1,r_2)=(3,3)$, in every
replication across all configurations, so we omit the
rank-selection results from the table.

The estimated group numbers remain close to their true values,
$(g_1,g_2)=(5,6)$. A small upward bias appears in some
configurations with a short time span. The largest mean
estimates are 5.096 and 6.022 for the row and column groups,
respectively, when $(p_1,p_2,T)=(200,200,20)$.
Clustering accuracy exceeds 99\% in both dimensions
throughout. For $(p_1,p_2)=(200,200)$, increasing $T$ from
20 to 100 raises row clustering accuracy from
99.15\% to 99.94\% and column clustering accuracy
from 99.83\% to 100\%.

Table~\ref{Table: two-sided,strong factor,esetting=1,unknown,full} in
Appendix~\ref{supp:subsec unknown ranks and groups} shows that the final estimators also yield smaller loading matrix
and common-component errors than the first-stage estimators
across all configurations. Thus, the estimation gains from
grouping remain evident when the factor dimensions and
group numbers are selected from the data.
\begin{table}[!htbp]
\centering
\caption{Clustering Accuracy and Estimated Numbers of Groups for Setting 1 and Strong Factors}
\label{Table: two-sided,strong factor,esetting=1,unknown}
\tablesize
\renewcommand{\arraystretch}{1.2}
\begin{threeparttable}
\begin{tabular}{l*{15}{c}}
\toprule
 & \multicolumn{6}{c}{\(p_1=p_2=50\)} & \multicolumn{6}{c}{\(p_1=p_2=100\)} & \multicolumn{3}{c}{\(p_1=p_2=200\)} \\
\cmidrule(lr){2-7} \cmidrule(lr){8-13} \cmidrule(lr){14-16}
\(T\) & 20 & 50 & 100 & 200 & 500 & 1000 & 20 & 50 & 100 & 200 & 500 & 1000 & 20 & 50 & 100 \\
\midrule
\(\hat G_1\) (\%)       & 100 & 100 & 100 & 100 & 100 & 100 & 99.98 (0.45) & 100 & 100 & 100 & 100 & 100 & 99.15 (2.62) & 99.78 (1.43) & 99.94 (0.72) \\
\(\hat G_2\) (\%)    & 100 & 100 & 100 & 100 & 100 & 100 & 100 & 100 & 100 & 100 & 100 & 100 & 99.83 (1.11) & 99.97 (0.49) & 100 \\
\midrule
\(\hat g_1\)            & 5 & 5 & 5 & 5 & 5 & 5 & 5.002 (0.045) & 5 & 5 & 5 & 5 & 5 & 5.096 (0.295) & 5.024 (0.153) & 5.006 (0.077) \\
\(\hat g_2\)        & 6 & 6 & 6 & 6 & 6 & 6 & 6 & 6 & 6 & 6 & 6 & 6 & 6.022 (0.147) & 6.004 (0.063) & 6 \\
\bottomrule
\end{tabular}
\begin{tablenotes}[flushleft]
\item Note: Entries are means with standard deviations in parentheses; standard deviations are omitted when they are zero. \(\hat G_1\) and \(\hat G_2\) report the percentage of correctly classified units, and \(\hat g_1\) and \(\hat g_2\) report the estimated numbers of groups.
\end{tablenotes}
\end{threeparttable}
\end{table}

\section{Empirical Application} \label{sec:empirical}
We use two applications to examine whether the proposed method yields
a parsimonious and economically interpretable description of common
variation. In U.S.\ export data, we group commodities and leave country loadings unrestricted. In a multinational macroeconomic dataset, we group both indicators and countries.

\subsection{U.S. Exports}\label{subsec:us export}
We use monthly U.S.\ export values from UN Comtrade for 140 commodities
classified at the four-digit Harmonized System (HS4) level and 14 destination
countries. The sample runs from January 2010 to November 2018, giving
$(p_1,p_2,T)=(140,14,107)$.\footnote{Data are from
\url{https://comtradeplus.un.org/TradeFlow}. Each selected commodity
accounts for more than $0.15\%$ of total export value. Destinations are 14 of the top 15 U.S.\ export markets in the U.S.\ Census
ranking (\url{https://www.census.gov/foreign-trade/statistics/highlights/topcm.html}); one market is excluded because the required observations were unavailable.%
}
Each commodity--country series is standardized to mean zero and unit variance.

\begin{figure}[ht]

    \centering

    \begin{subfigure}{0.38\textwidth}
        \centering
        \includegraphics[width=\linewidth]{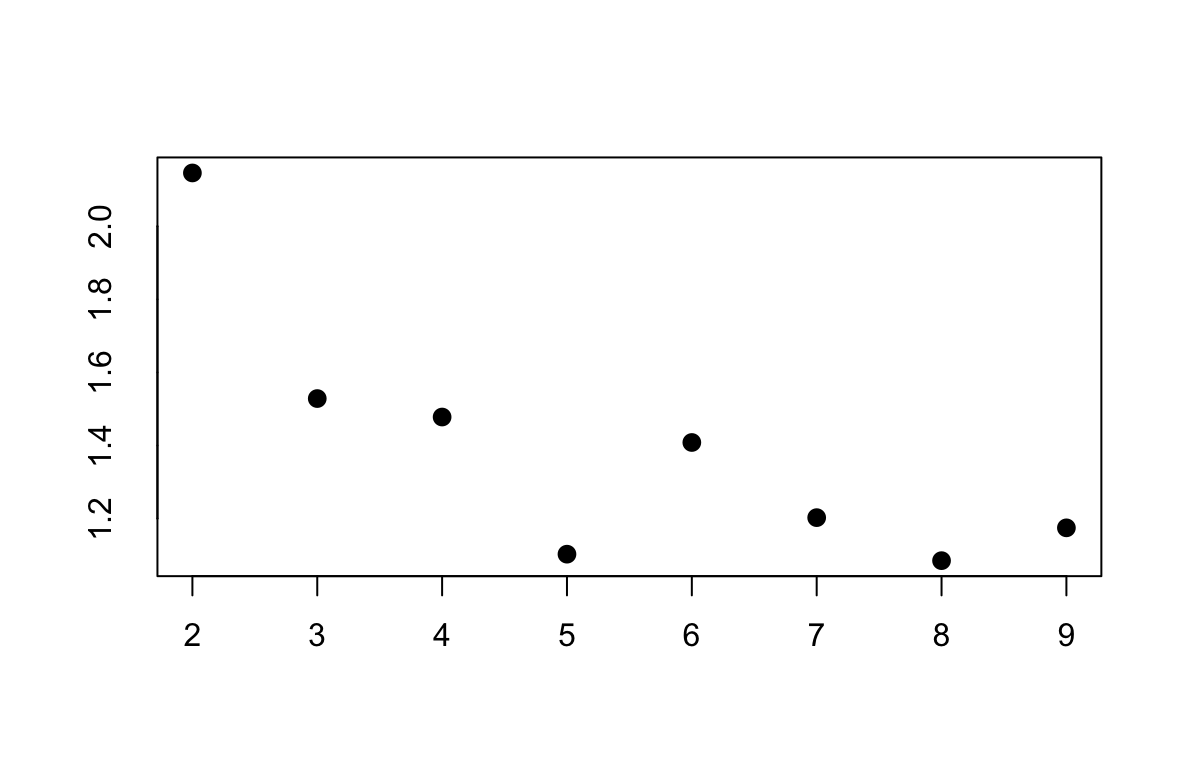}
        \caption{Row Loadings}
    \end{subfigure}
    \hspace{0.04\textwidth}
    \begin{subfigure}{0.38\textwidth}
        \centering
        \includegraphics[width=\linewidth]{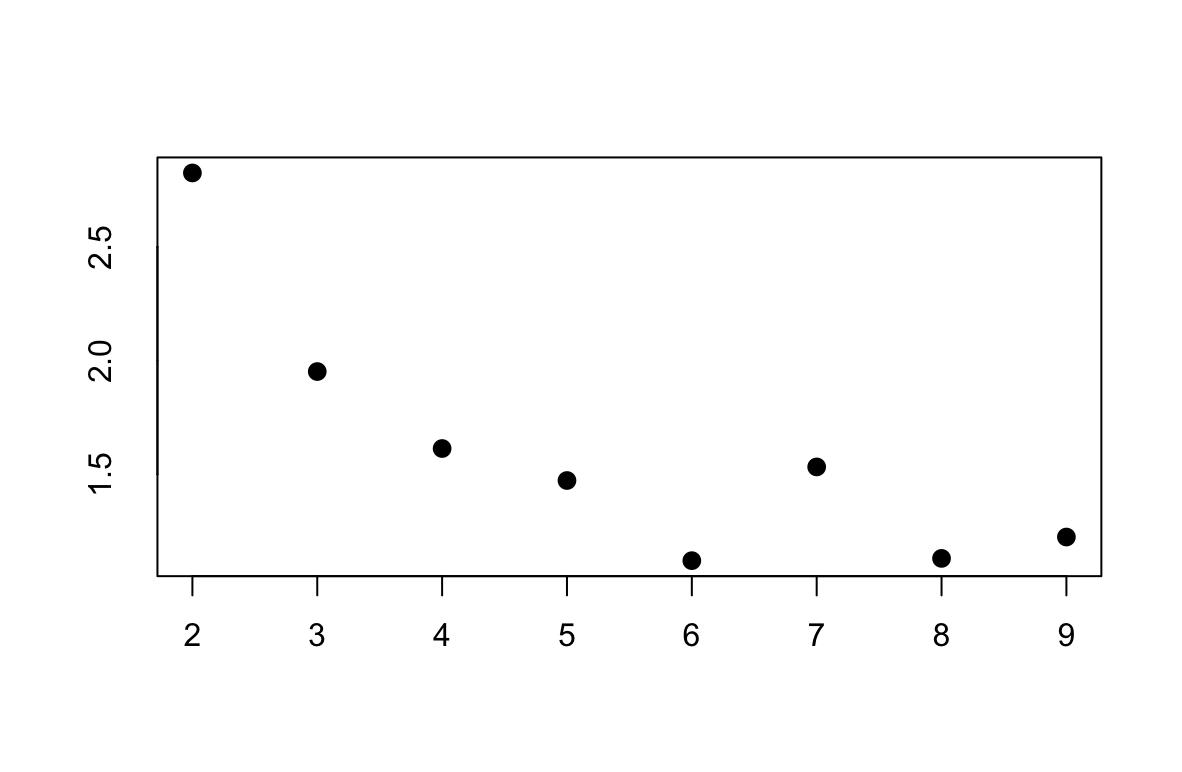}
        \caption{Column Loadings}
    \end{subfigure}
    \caption{Eigenvalue Ratios for Row and Column Loadings}
    \label{figure: empirical eigval}
\end{figure}

The eigenvalue-ratio procedure described in Section~\ref{sec:method}
selects $(\hat r_1,\hat r_2)=(2,2)$. The corresponding ratios are plotted
in Figure~\ref{figure: empirical eigval}.
We impose grouping only on commodities, setting $G_2=I_{p_2}$.
The one-sided BIC in \eqref{eq:method_row_group_selection} selects $\hat g_1=25$ commodity groups.

We first compare the fit of the grouped model with that of the unrestricted
model and a model that groups commodities using their observed
two-digit HS (HS2) classifications. The 140 commodities span 42 HS2
categories. Relative to the unrestricted model, the estimated 25-group model,
with 25 distinct commodity loading vectors in place of 140,
retains $98\%$ of the $R^2$, whereas the HS2-based model retains $64\%$.
Thus, the estimated groups preserve nearly all the explanatory power of
the unrestricted model and provide a better fit than the more numerous
observed categories. This comparison illustrates that similarities in
common factor exposures need not coincide with product classifications.

To interpret the estimated factors, we compare them
with measures of world trade and U.S.\ manufacturing activity.
The absolute correlation of the $(1,1)$ factor entry with the world trade volume
index is $0.874$ in the unrestricted model and $0.891$ in the grouped model, and that of the
$(2,2)$ entry with the IMF U.S.\ manufacturing production index is $0.657$
and $0.674$.\footnote{The world trade volume index is obtained from the CPB
World Trade Monitor and the U.S.\ manufacturing index from the IMF
Production Index database.}
We therefore associate these entries with global demand and U.S.\ production
conditions, as descriptions of comovement, not as identified structural shocks.

\begin{figure}[!htbp]

    \centering

    \begin{subfigure}{0.38\textwidth}
        \centering
        \includegraphics[width=\linewidth]{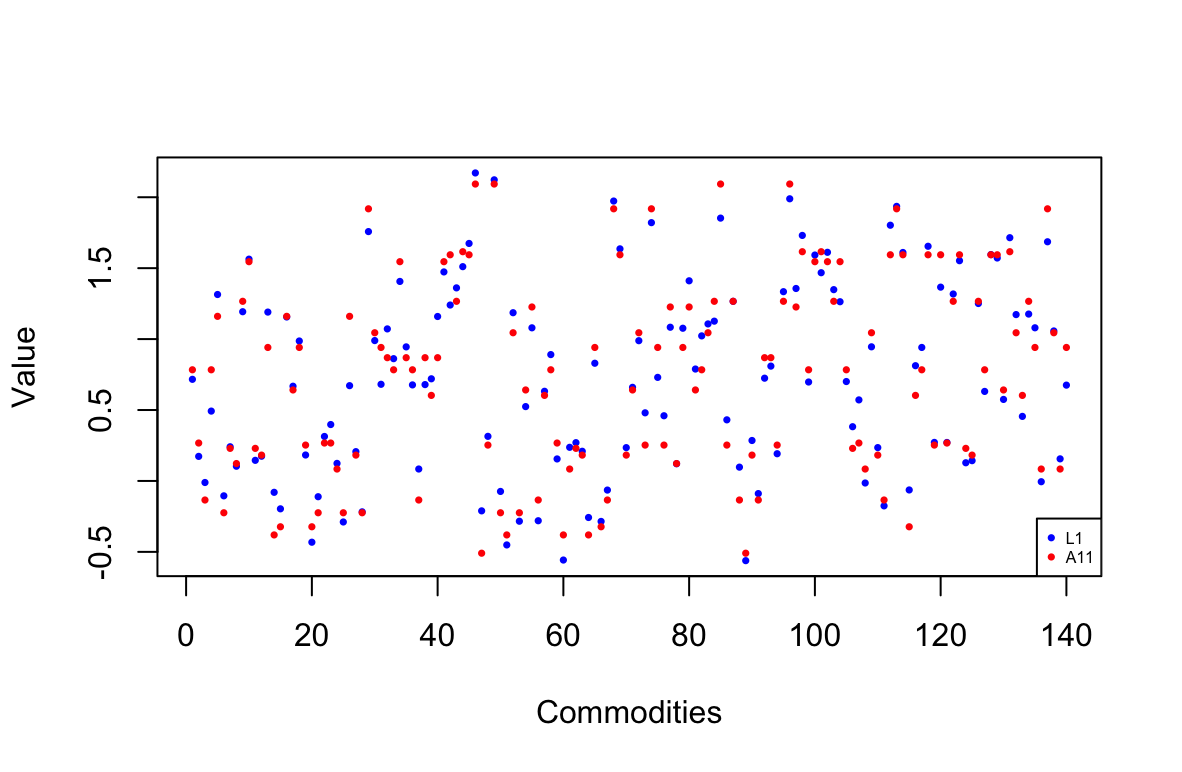}
        \caption{First Row Loadings}
    \end{subfigure}
    \hspace{0.04\textwidth}
    \begin{subfigure}{0.38\textwidth}
        \centering
        \includegraphics[width=\linewidth]{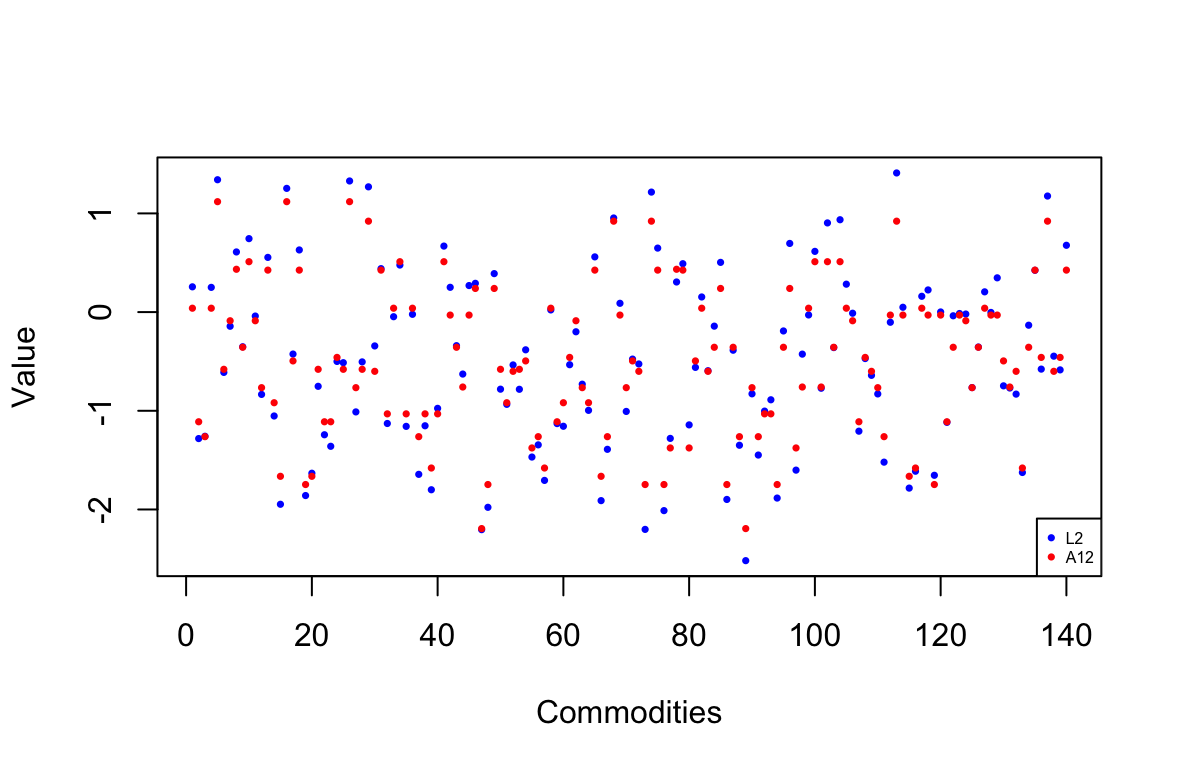}
        \caption{Second Row Loadings}
    \end{subfigure}
    \caption{Estimated Unconstrained and Constrained First and Second Row Loadings}
    \label{figure: empirical unconstrained and constrained row loadings}
\end{figure}

\begin{figure}[!htbp]

    \centering

    \begin{subfigure}{0.48\textwidth}
        \centering
        \includegraphics[width=0.9\linewidth]{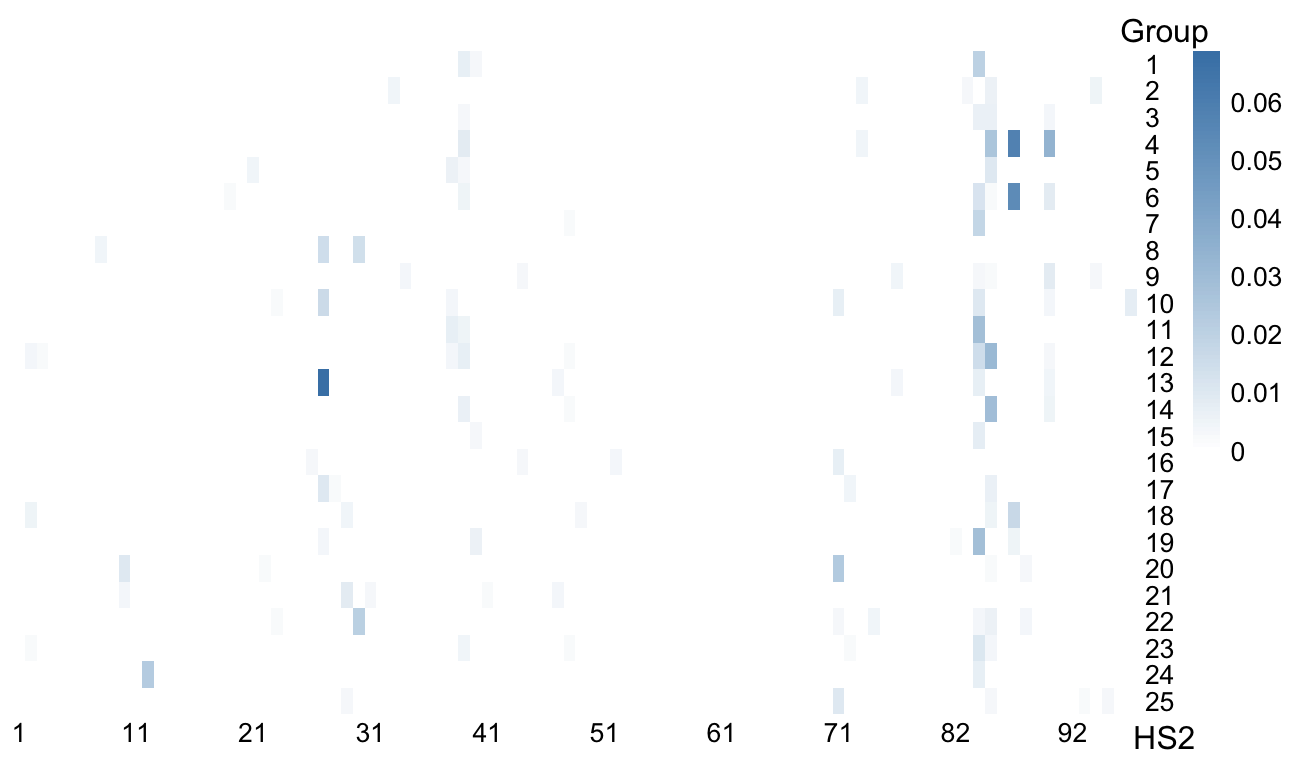}
        \caption{Ranked by First Row Loading}
        \label{Group1}
    \end{subfigure}
    \hfill
    \begin{subfigure}{0.48\textwidth}
        \centering
        \includegraphics[width=0.9\linewidth]{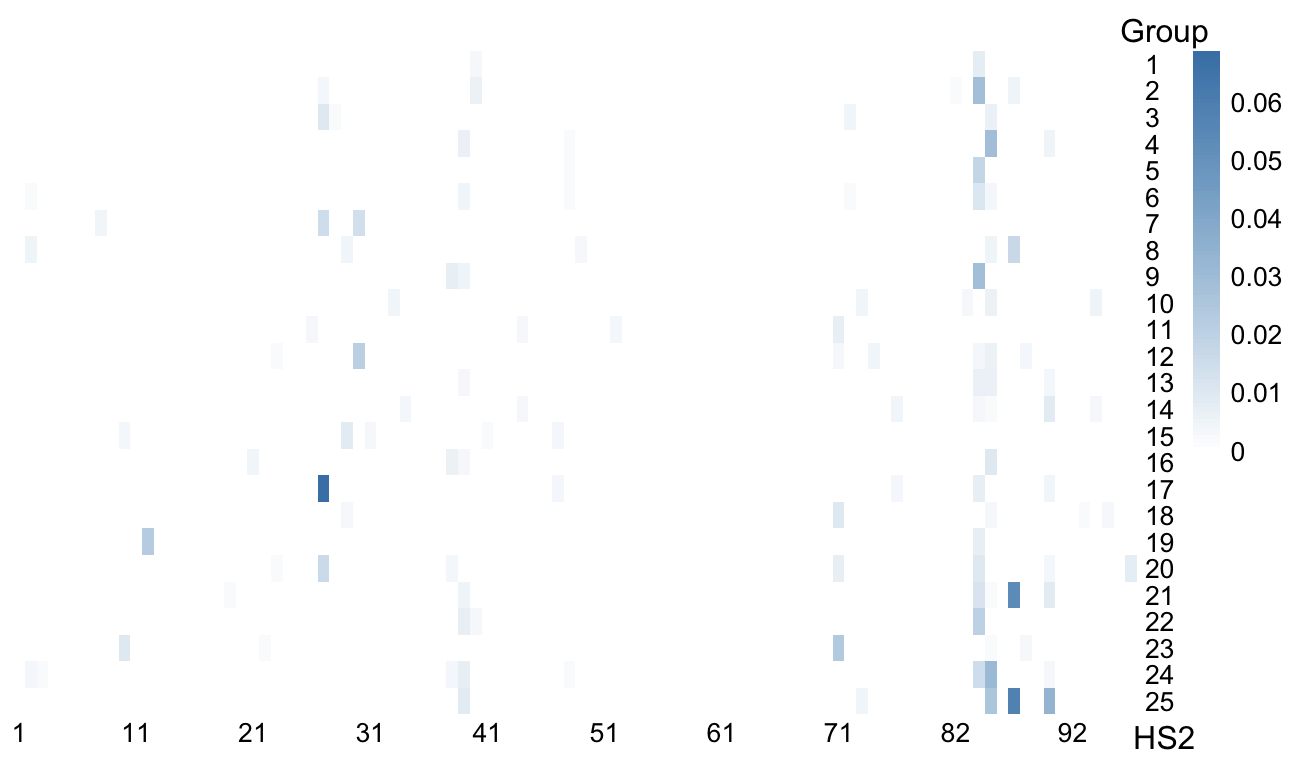}
        \caption{Ranked by Second Row Loading}
        \label{Group2}
    \end{subfigure}
    \caption{Estimated Group Membership}
    \label{figure: empirical group membership}
    \caption*{\footnotesize Note: The graphs show the estimated group membership ranked by the absolute value of the first (a) and second (b) row loading after grouping ($A_1(:,1)$ and $A_1(:,2)$).}
\end{figure}

Figure~\ref{figure: empirical unconstrained and constrained row loadings}
shows the commodity
loadings without and with grouping. Figure~\ref{figure: empirical group membership} summarizes the estimated partition, ordering the groups by the absolute
values of their first and second loading coordinates, respectively. Each
cell sums the export shares of HS4 commodities belonging to the indicated
estimated group and HS2 category.

The three groups with the largest absolute first-coordinate loadings
include plastics, rubber, metal products, machinery, electrical equipment,
instruments, and consumer goods. The corresponding groups ranked by the
second coordinate include fuels, chemicals, metals, machinery, and vehicles.
These compositions are consistent with differences in exposure to global
activity and domestic production conditions. The two coordinates summarize each commodity's exposure to common
variation across countries. Identifying responses to individual shocks
would require additional restrictions on the factors and loadings.

The estimated loadings also reveal heterogeneity within HS2 categories.
For example, motor vehicles for the transport of goods (HS~8704) have an
absolute second-coordinate loading of $1.111$, whereas vehicle parts and
accessories (HS~8708) have absolute first- and second-coordinate loadings
of $1.266$ and $0.356$. Similarly, telecommunications equipment
(HS~8517) and electronic integrated circuits (HS~8542) have first-coordinate
loadings of $0.784$ and $0.604$, but substantially different absolute
second-coordinate loadings of $0.039$ and $1.580$. These differences help
explain why grouping by estimated common exposures can preserve more of
the variation in exports than grouping by HS2 classifications.

\subsection{Multinational Macroeconomic Indices}\label{subsec:macroeconomic}

We next revisit the OECD application of \citet{chen2020constrained}.
The data contain 10 quarterly macroeconomic indicators for 14 countries.
We use the period 2001Q1--2007Q3, with $T=25$ observations remaining after
transformation. The indicators, transformations, countries, and ISO codes
are listed in Section~\ref{Appendix for empirical} of the Supplementary Material.

We choose factor dimensions $(\hat r_1,\hat r_2)=(3,4)$ via the eigenvalue-ratio procedure. Conditional on these dimensions, the BIC in
\eqref{eq:method_group_selection} initially selects five indicator groups
and five country groups. For interpretation, we merge the two groups of
continental European countries. The resulting model retains $98.4\%$ of
the $R^2$ of the BIC selection.

Table~\ref{table: example2 member} reports the memberships. The
indicator groups comprise consumer prices, long-term interest rates,
short-term interest rates, real activity, and international trade. The
country groups comprise Australia and New Zealand; Austria, Germany,
Denmark, Finland, France, the Netherlands, Norway, and Sweden; Canada
and the United States; and the United Kingdom and Ireland.

\begin{figure}[!htbp]

    \centering

    \begin{subfigure}{0.38\textwidth}
        \centering
        \includegraphics[width=\linewidth]{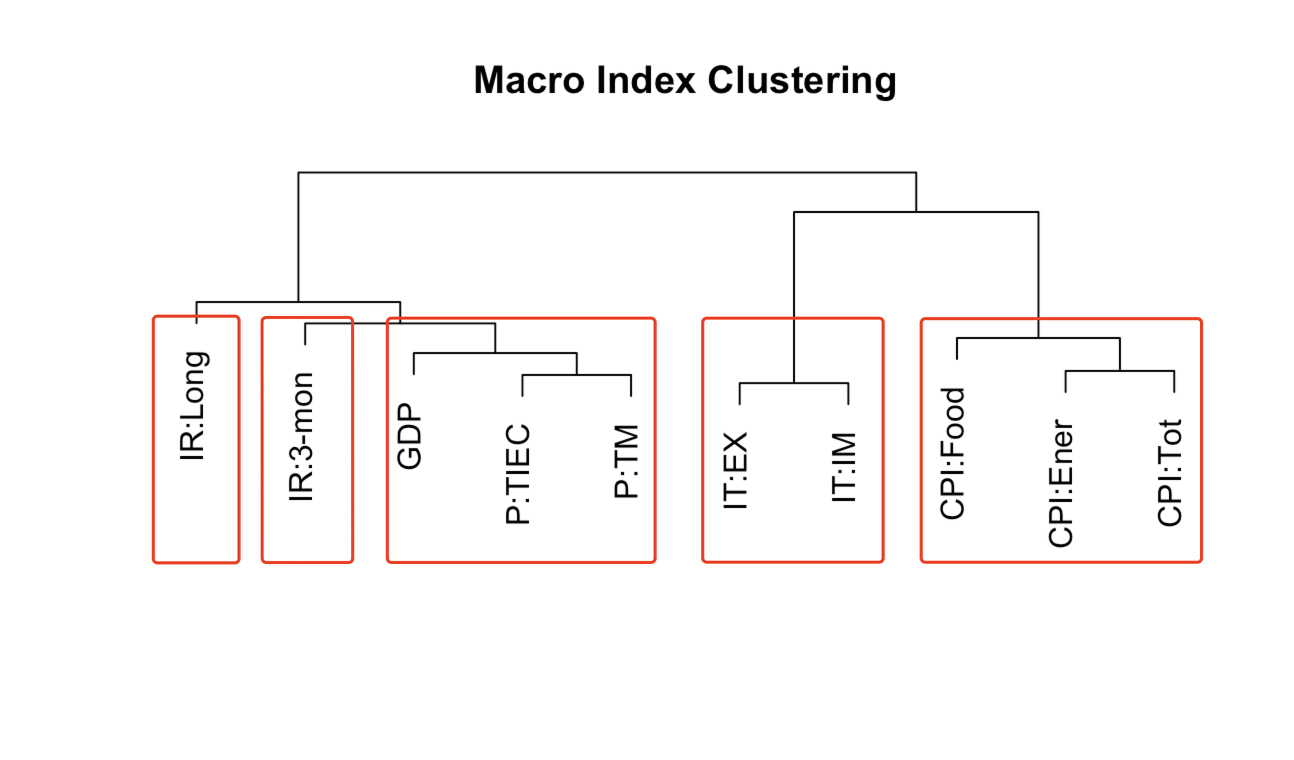}
        \caption{Macroeconomic Index Clustering}
    \end{subfigure}
    \hspace{0.04\textwidth}
    \begin{subfigure}{0.38\textwidth}
        \centering
        \includegraphics[width=\linewidth]{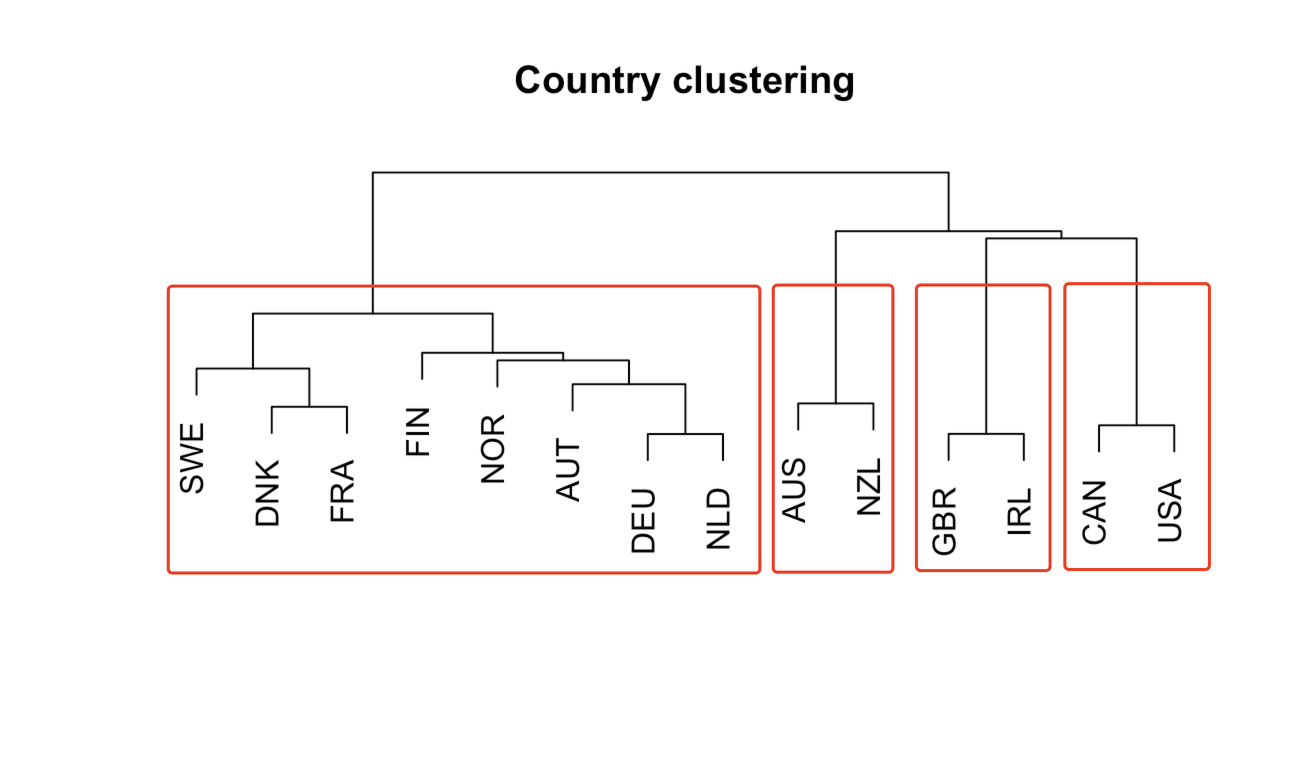}
        \caption{Country Clustering}
    \end{subfigure}
    \caption{Hierarchical Clustering of the Loading Vectors}
    \label{figure: example2 clust}
\end{figure}

\begin{table}[!htb]
\centering
\caption{Row and Column Group Memberships}
\label{table: example2 member}\label{table: example2 row member}\label{table: example2 column member}
\smalltablesize
\begin{tabular}{ll@{\hspace{3em}}ll}
\hline
\multicolumn{2}{l}{Row groups} & \multicolumn{2}{@{}l}{Column groups} \\
Group & Members                     & Group & Members                               \\ \hline
1     & CPI:Food; CPI:Ener; CPI:Tot & 1     & AUS; NZL                              \\
2     & IR:Long                     & 2     & AUT; DEU; DNK; FIN; FRA; NLD; NOR; SWE \\
3     & IR:3-mon                    & 3     & CAN; USA                              \\
4     & P:TIEC; P:TM; GDP           & 4     & GBR; IRL                              \\
5     & IT:EX; IT:IM                &       &                                       \\ \hline
\end{tabular}
\end{table}
For comparison, Figure~\ref{figure: example2 clust} presents hierarchical
clustering (\citealp{RuiXu2005Soca,MurtaghFionn2014WHAC}) of the row and column loading vectors using Euclidean distances
and the \texttt{ward.D} option. The rectangles
mark the reported groups. The agreement between hierarchical clustering and the BIC selection provides further statistical support for the estimated groups.

For interpretation, we apply varimax rotations to the estimated group-level
loading matrices and rescale them so that
$(\hat A_j^{\mathrm v})^\top\hat A_j^{\mathrm v}=g_jI_{r_j}$.
Specifically, for orthogonal rotation matrices $Q_1$ and $Q_2$, write
\(
\hat A_j^{\mathrm v}=\sqrt{g_j}\,\hat U_{A,j}Q_j,\ \hat F_t^{\mathrm v}
=(1/\sqrt{g_1g_2})Q_1^\top\hat F_tQ_2.
\)
This change of coordinates preserves the fitted common component. In the
group order of Table~\ref{table: example2 member}, the rotated loadings are
{\footnotesize
\begin{align*}
    \hat A_1^{\mathrm v}=\begin{bmatrix}
        1.122&0.503&-1.150\\
        -0.111&2.115&0.052\\
        -1.898&0.255&-0.385\\
        -0.005&0.125&-1.005\\
        -0.354&-0.437&-1.586
    \end{bmatrix},\qquad \hat A_2^{\mathrm v}=\begin{bmatrix}
        0&0&2&0\\
        0&0&0&2\\
        0&2&0&0\\
        -2&0&0&0
    \end{bmatrix}.
\end{align*}
}

Here $g_2=r_2=4$, so the group-level column loading space is all of
$\mathbb R^4$. The displayed column rotation assigns one coordinate to
each country group. Its sparse form reflects this choice of coordinates.
The substantive grouping restriction is that countries in the same group
share loadings. The three row coordinates then describe macroeconomic
variation within each country group.

Using Germany to interpret the continental European component, the first
row factor has a correlation of $-0.866$ with changes in the three-month
interest rate. The second has a correlation of $0.966$ with changes in
the long-term interest rate. The third has correlations of $-0.465$ and
$-0.450$ with changes in total industrial and manufacturing production,
respectively. These correlations associate the three factors with short-term rates,
long-term rates, and real activity, respectively.

The rotated row loadings support these interpretations. The first
coordinate has a large negative loading on short-term interest rates
and a positive loading on the transformed price indicators. The second
loads primarily on long-term interest rates. The third has negative
loadings on real activity, trade, and the transformed price
indicators. Even in this
short panel, the estimated groups reveal common movements across
indicators and countries. Attributing these movements to monetary
policy or other structural shocks would require additional identifying
restrictions.

\section{Conclusion}\label{sec:conclusion}

We have developed estimation and inference for matrix factor
models with unknown loading groups in either or both dimensions.
Two properties of this group structure drive our approach. The loading
matrices determine the memberships, and block averages follow a smaller
factor model with the same factors. Our procedure therefore
recovers memberships from estimated loading matrices and
re-estimates the model after within-group aggregation. Under
separation conditions, the memberships are recovered exactly and the
estimator coincides with its oracle counterpart. Its rates have the
numbers of groups in place of the matrix dimensions,
which quantifies the gain from pooling. In simulations, grouping improves estimation of the loading spaces and
common components. In the U.S.\ export and multinational macroeconomic
data, a small number of groups captures the main patterns of factor
exposure.

A natural extension is a matrix regression with grouped latent factors,
in which observed covariates and unobserved common shocks jointly explain
matrix-valued outcomes.
Inference on the regression coefficients would need to account for uncertainty in the estimated memberships and factors, especially when the covariates are correlated with the
common component. We leave this extension for future research.

{\spacingset{1.1}
\bibliographystyle{apalike}
\bibliography{main_arxiv}
}

\appendix
\clearpage

\spacingset{1.25}

\setcounter{page}{1}
\begin{center}
\large
\textbf{Supplementary Material for ``Estimation and Inference for Matrix Factor Models with Unknown Loading Groups''}
\end{center}

This supplement has four sections. Section~\ref{supp:simulation} reports additional simulation results,
and Section~\ref{Appendix for empirical} describes the data and additional empirical results. Section~\ref{supp:proofs} proves
Theorems~\ref{thm:initialization_error}--\ref{thm:single_time_factor_CLT}
and Corollary~\ref{cor:group_reestimation_Ft_rate}. Each of them is a special
case of a more general result stated there, which does not impose
\eqref{eq:log_dimension_condition} and allows unbalanced group sizes.
Section~\ref{supp:proofs} also bounds the proportion of misclassified units
under a weaker separation condition
(Theorem~\ref{thm:membership_recovery_poly}).
Section~\ref{supp:lemmas} collects the technical lemmas: concentration
bounds for the projected factor, noise and factor--noise terms, their uniform
versions over low-rank matrices, a deterministic bound on $k$-means
misclassification, and a covering bound.

We use the notation of the main text. In
addition, for a matrix $M$, $\operatorname{rank}(M)$ and
$\operatorname{tr}(M)$ denote its rank and trace. For symmetric $M$,
$\lambda_j(M)$ denotes its $j$th largest eigenvalue.
The notation $\|\cdot\|_{\psi_\theta}$ denotes the sub-Weibull
Orlicz norm.

Throughout this supplement, we relax Assumption~\ref{assum:group_membership} to accommodate potentially unbalanced group sizes, allowing groups to differ in order while remaining nondegenerate.
Assume that there exist positive quantities \(n_{1,\min}, n_{1,\max}, n_{2,\min}, n_{2,\max}\), such that
\begin{equation}
n_{1,\min}\le n_{1,k}\le n_{1,\max},
\quad
n_{2,\min}\le n_{2,\ell}\le n_{2,\max}, \quad \forall k\in[g_1], \ell \in [g_2].
\end{equation}
Together with Assumption~\ref{assum:group_loading_strength}, this implies
\begin{equation}\label{eq:A_scale_from_LR}
\begin{aligned}
&\frac{p_1^{1-\delta_0}}{n_{1,\max}}
\lesssim
\lambda_{\min}(A_1^\top A_1)
\le
\lambda_{\max}(A_1^\top A_1)
\lesssim
\frac{p_1^{1-\delta_0}}{n_{1,\min}},    \\
&\frac{p_2^{1-\delta_0}}{n_{2,\max}}
\lesssim
\lambda_{\min}(A_2^\top A_2)
\le
\lambda_{\max}(A_2^\top A_2)
\lesssim
\frac{p_2^{1-\delta_0}}{n_{2,\min}}.
\end{aligned}
\end{equation}
Thus, in the general unbalanced case, the scale of the group-level loading matrices depends on
both the individual-level factor strength and the smallest and largest group sizes.

\section{Additional Simulation Studies}\label{supp:simulation}

\subsection{One-sided Group Structure with Strong Factors}\label{subsection:one-sided simulation}
We consider row-only grouping:
\(
X_t=G_1A_1F_tR^\top+E_t,\ t=1,\ldots,T.
\)
The row memberships, group-level loadings, factor process, and error
specifications are as in Section~\ref{subsection:two-sided simulation}.
The entries of $R$ are drawn independently from $N(0,1)$ and its
columns are normalized so that $p_2^{-1}R^\top R=I_{r_2}$.
Estimation uses $G_2=I_{p_2}$ and clusters only the rows.

Table~\ref{Table: one-sided,strong factor,esetting=1} reports the
results under independent errors. Aggregation substantially improves
estimation of the row loading matrix, while the column loading matrix
errors remain close to those of the first-stage estimator. At
$(p_1,p_2,T)=(200,200,20)$, the reported row-space error decreases
from $10.783$ to $1.422$, whereas the column-space errors both round
to $10.735$. The $S_F$ measure decreases from $8.101$ to $6.127$,
an improvement of approximately $24\%$. The smaller gain in common-component estimation than under two-sided grouping is consistent
with pooling observations in only one dimension. Results under the
other error specifications are reported in Appendix~\ref{Appendix for simulation}.

\begin{table}[!htbp]
\centering
\caption{Estimation Accuracy for Setting 1, One-Sided Group Structure and Strong Factors}
\label{Table: one-sided,strong factor,esetting=1}
\tablesize
\renewcommand{\arraystretch}{1.15}
\begin{threeparttable}
\begin{tabular}{cr*{6}{r@{\hspace{2pt}}l}c}
\toprule
\(p_1=p_2\) & \(T\) & \multicolumn{2}{c}{\(\widehat{G_1A_1}\)} & \multicolumn{2}{c}{\(\hat{L}\)} & \multicolumn{2}{c}{\(\widehat{G_2A_2}\)} & \multicolumn{2}{c}{\(\hat{R}\)} & \multicolumn{2}{c}{\(\widehat{S}_F\)} & \multicolumn{2}{c}{\(\widetilde{S}_F\)} & \(\hat G_1\) (\%) \\
\midrule
50  & 20   &  5.712 & (1.826) & 21.704 & (2.368) & 21.811 & (2.540) & 21.815 & (2.538) &  3.985 & (0.156) &  4.743 & (0.158) & 100 \\
    & 50   &  3.489 & (1.079) & 13.145 & (1.153) & 13.195 & (1.190) & 13.198 & (1.190) &  3.398 & (0.100) &  3.773 & (0.101) & 100 \\
    & 100  &  2.418 & (0.763) &  9.137 & (0.756) &  9.180 & (0.720) &  9.181 & (0.720) &  3.167 & (0.072) &  3.376 & (0.074) & 100 \\
    & 200  &  1.732 & (0.516) &  6.442 & (0.504) &  6.418 & (0.497) &  6.419 & (0.497) &  3.045 & (0.052) &  3.158 & (0.051) & 100 \\
    & 500  &  1.109 & (0.354) &  4.072 & (0.312) &  4.034 & (0.296) &  4.034 & (0.296) &  2.968 & (0.031) &  3.016 & (0.032) & 100 \\
    & 1000 &  0.766 & (0.227) &  2.867 & (0.211) &  2.861 & (0.208) &  2.861 & (0.208) &  2.945 & (0.022) &  2.969 & (0.022) & 100 \\
\midrule
100 & 20   &  2.847 & (0.905) & 15.395 & (1.448) & 15.350 & (1.527) & 15.350 & (1.525) &  4.813 & (0.167) &  6.083 & (0.174) & 100 \\
    & 50   &  1.782 & (0.559) &  9.214 & (0.675) &  9.221 & (0.648) &  9.221 & (0.647) &  3.817 & (0.097) &  4.482 & (0.097) & 100 \\
    & 100  &  1.238 & (0.386) &  6.393 & (0.418) &  6.376 & (0.394) &  6.376 & (0.394) &  3.398 & (0.069) &  3.793 & (0.072) & 100 \\
    & 200  &  0.878 & (0.252) &  4.456 & (0.263) &  4.462 & (0.261) &  4.462 & (0.261) &  3.173 & (0.052) &  3.393 & (0.051) & 100 \\
    & 500  &  0.559 & (0.167) &  2.812 & (0.153) &  2.808 & (0.146) &  2.808 & (0.146) &  3.024 & (0.031) &  3.121 & (0.031) & 100 \\
    & 1000 &  0.388 & (0.122) &  1.978 & (0.106) &  1.986 & (0.115) &  1.986 & (0.115) &  2.969 & (0.022) &  3.019 & (0.022) & 100 \\
\midrule
200 & 20   &  1.422 & (0.476) & 10.783 & (0.942) & 10.735 & (0.930) & 10.735 & (0.930) &  6.127 & (0.162) &  8.101 & (0.177) & 100 \\
    & 50   &  0.905 & (0.274) &  6.418 & (0.404) &  6.460 & (0.400) &  6.460 & (0.400) &  4.515 & (0.095) &  5.625 & (0.100) & 100 \\
    & 100  &  0.611 & (0.190) &  4.469 & (0.225) &  4.449 & (0.213) &  4.449 & (0.213) &  3.815 & (0.072) &  4.501 & (0.073) & 100 \\
\bottomrule
\end{tabular}
\begin{tablenotes}[flushleft]
\item Note: Entries are means with standard deviations in parentheses, multiplied by $1{,}000$ except for the last three columns.
\end{tablenotes}
\end{threeparttable}
\end{table}

\subsection{Group Structure with Weak Factors}\label{subsection:two-sided simulation with weak factor}
We reduce the signal magnitude in the two-sided design by replacing
the loading normalization with
\(
A_1^\top A_1=I_{r_1},\ A_2^\top A_2=I_{r_2}.
\)
In the one-sided design, we impose $A_1^\top A_1=I_{r_1}$ and retain
$p_2^{-1}R^\top R=I_{r_2}$. All data generating processes (DGPs) in this subsection use
independent errors. We consider $(g_1,g_2)=(5,6)$ and $(10,8)$ for
two-sided grouping, and $g_1=5$ and $10$ for one-sided grouping.

Tables~\ref{Table: two-sided,weak factor,esetting=1,group_56}
and~\ref{Table: one-sided,weak factor,esetting=1,group_5} report the
results for $(g_1,g_2)=(5,6)$ and $g_1=5$, respectively.
Grouping continues to reduce the loading matrix errors and the
$S_F$ measure. Membership recovery is less accurate in some small
samples: under two-sided grouping with $(p_1,p_2,T)=(50,50,20)$,
the row and column clustering rates are $99.872\%$ and
$99.756\%$. At $(50,50,1000)$, both reported rates reach $100\%$.

The results with more groups, reported in Appendix~\ref{Appendix for simulation}, provide a more demanding clustering problem. With $(g_1,g_2)=(10,8)$ and $(p_1,p_2,T)=(50,50,20)$, the row and column clustering rates are $97.056\%$ and $98.232\%$, increasing to $99.792\%$ and $99.800\%$ at $T=100$. The grouped estimator still has smaller loading matrix errors in these configurations. The results show that aggregation can improve estimation even when membership recovery is imperfect.

\begin{table}[!htbp]
\centering
\caption{Estimation Accuracy for Setting 1, \((g_1,g_2)=(5,6)\) and Weak Factors}
\label{Table: two-sided,weak factor,esetting=1,group_56}
\tablesize
\setlength{\tabcolsep}{2.8pt}%
\renewcommand{\arraystretch}{1.15}
\begin{threeparttable}
\begin{tabular}{cr*{8}{r@{\hspace{2pt}}l}}
\toprule
\(p_1=p_2\) & \(T\) & \multicolumn{2}{c}{\(\widehat{G_1A_1}\)} & \multicolumn{2}{c}{\(\hat{L}\)} & \multicolumn{2}{c}{\(\widehat{G_2A_2}\)} & \multicolumn{2}{c}{\(\hat{R}\)} & \multicolumn{2}{c}{\(\widehat{S}_F\)} & \multicolumn{2}{c}{\(\widetilde{S}_F\)} & \multicolumn{2}{c}{\(\hat G_1\) (\%)} & \multicolumn{2}{c}{\(\hat G_2\) (\%)} \\
\midrule
50  & 20   &  3.295 & (1.160) & 12.006 & (1.309) &  3.896 & (1.353) & 11.992 & (1.335) &  3.072 & (0.177) &  4.818 & (0.171) & 99.872 & (0.830) & 99.756 & (1.767) \\
    & 50   &  1.953 & (0.635) &  7.285 & (0.669) &  2.301 & (0.613) &  7.299 & (0.648) &  2.984 & (0.104) &  3.804 & (0.107) & 99.964 & (0.389) & 99.952 & (0.737) \\
    & 100  &  1.370 & (0.415) &  5.053 & (0.402) &  1.623 & (0.416) &  5.086 & (0.385) &  2.953 & (0.068) &  3.398 & (0.071) & 99.976 & (0.537) & 99.968 & (0.551) \\
    & 200  &  0.991 & (0.297) &  3.558 & (0.266) &  1.145 & (0.281) &  3.568 & (0.293) &  2.937 & (0.052) &  3.168 & (0.052) & 99.992 & (0.179) & 99.996 & (0.089) \\
    & 500  &  0.600 & (0.185) &  2.228 & (0.170) &  0.714 & (0.194) &  2.258 & (0.177) &  2.929 & (0.031) &  3.022 & (0.032) & 100 &  & 99.996 & (0.089) \\
    & 1000 &  0.431 & (0.128) &  1.567 & (0.117) &  0.517 & (0.130) &  1.585 & (0.119) &  2.928 & (0.023) &  2.973 & (0.023) & 100 &  & 100 &  \\
\midrule
100 & 20   &  1.607 & (0.578) &  8.417 & (0.841) &  1.904 & (0.606) &  8.418 & (0.817) &  3.060 & (0.164) &  6.107 & (0.158) & 99.950 & (0.502) & 99.914 & (0.856) \\
    & 50   &  0.969 & (0.321) &  5.060 & (0.367) &  1.133 & (0.313) &  5.059 & (0.358) &  2.976 & (0.095) &  4.495 & (0.097) & 99.984 & (0.316) & 99.982 & (0.360) \\
    & 100  &  0.672 & (0.212) &  3.498 & (0.216) &  0.813 & (0.214) &  3.529 & (0.230) &  2.953 & (0.068) &  3.804 & (0.069) & 100 &  & 99.986 & (0.313) \\
    & 200  &  0.474 & (0.147) &  2.443 & (0.133) &  0.566 & (0.151) &  2.471 & (0.139) &  2.937 & (0.048) &  3.397 & (0.050) & 100 &  & 99.990 & (0.224) \\
    & 500  &  0.304 & (0.090) &  1.548 & (0.089) &  0.359 & (0.093) &  1.548 & (0.084) &  2.928 & (0.031) &  3.121 & (0.031) & 100 &  & 100 &  \\
    & 1000 &  0.213 & (0.062) &  1.082 & (0.059) &  0.252 & (0.063) &  1.095 & (0.057) &  2.925 & (0.022) &  3.022 & (0.022) & 100 &  & 100 &  \\
\midrule
200 & 20   &  0.805 & (0.310) &  5.876 & (0.510) &  0.923 & (0.281) &  5.910 & (0.532) &  3.063 & (0.166) &  8.118 & (0.159) & 99.978 & (0.370) & 99.964 & (0.618) \\
    & 50   &  0.487 & (0.158) &  3.525 & (0.211) &  0.566 & (0.163) &  3.533 & (0.222) &  2.974 & (0.098) &  5.631 & (0.095) & 99.998 & (0.045) & 99.991 & (0.180) \\
    & 100  &  0.349 & (0.107) &  2.445 & (0.133) &  0.405 & (0.110) &  2.439 & (0.133) &  2.943 & (0.069) &  4.504 & (0.070) & 100 &  & 99.995 & (0.112) \\
\bottomrule
\end{tabular}
\begin{tablenotes}[flushleft]
\item Note: Entries are means with standard deviations in parentheses, multiplied by $100$ except for the last four columns.
\end{tablenotes}
\end{threeparttable}
\end{table}

\begin{table}[!htbp]
\centering
\caption{Estimation Accuracy for Setting 1, \(g_1=5\), and Weak Factors}
\label{Table: one-sided,weak factor,esetting=1,group_5}
\tablesize
\renewcommand{\arraystretch}{1.15}
\begin{threeparttable}
\begin{tabular}{cr*{7}{r@{\hspace{2pt}}l}}
\toprule
\(p_1=p_2\) & \(T\) & \multicolumn{2}{c}{\(\widehat{G_1A_1}\)} & \multicolumn{2}{c}{\(\hat{L}\)} & \multicolumn{2}{c}{\(\widehat{G_2A_2}\)} & \multicolumn{2}{c}{\(\hat{R}\)} & \multicolumn{2}{c}{\(\widehat{S}_F\)} & \multicolumn{2}{c}{\(\widetilde{S}_F\)} & \multicolumn{2}{c}{\(\hat G_1\) (\%)} \\
\midrule
50  & 20   &  1.283 & (0.410) &  4.857 & (0.531) &  4.878 & (0.567) &  4.882 & (0.567) &  3.990 & (0.156) &  4.753 & (0.159) & 99.992 & (0.179) \\
    & 50   &  0.782 & (0.241) &  2.942 & (0.258) &  2.952 & (0.266) &  2.954 & (0.267) &  3.400 & (0.100) &  3.777 & (0.101) & 100 &  \\
    & 100  &  0.541 & (0.170) &  2.045 & (0.169) &  2.054 & (0.161) &  2.054 & (0.161) &  3.168 & (0.072) &  3.378 & (0.074) & 100 &  \\
    & 200  &  0.388 & (0.116) &  1.441 & (0.113) &  1.437 & (0.112) &  1.437 & (0.111) &  3.046 & (0.052) &  3.159 & (0.052) & 100 &  \\
    & 500  &  0.248 & (0.079) &  0.911 & (0.070) &  0.903 & (0.066) &  0.903 & (0.066) &  2.969 & (0.031) &  3.016 & (0.032) & 100 &  \\
    & 1000 &  0.171 & (0.051) &  0.642 & (0.047) &  0.640 & (0.047) &  0.640 & (0.047) &  2.945 & (0.022) &  2.970 & (0.022) & 100 &  \\
\midrule
100 & 20   &  0.638 & (0.204) &  3.444 & (0.324) &  3.432 & (0.342) &  3.433 & (0.341) &  4.815 & (0.167) &  6.088 & (0.174) & 99.998 & (0.045) \\
    & 50   &  0.399 & (0.125) &  2.061 & (0.151) &  2.062 & (0.145) &  2.063 & (0.145) &  3.818 & (0.097) &  4.484 & (0.097) & 100 &  \\
    & 100  &  0.277 & (0.086) &  1.430 & (0.094) &  1.426 & (0.088) &  1.426 & (0.088) &  3.398 & (0.069) &  3.794 & (0.072) & 100 &  \\
    & 200  &  0.196 & (0.056) &  0.997 & (0.059) &  0.998 & (0.058) &  0.998 & (0.058) &  3.173 & (0.052) &  3.393 & (0.051) & 100 &  \\
    & 500  &  0.125 & (0.037) &  0.629 & (0.034) &  0.628 & (0.033) &  0.628 & (0.033) &  3.024 & (0.031) &  3.121 & (0.031) & 100 &  \\
    & 1000 &  0.087 & (0.027) &  0.442 & (0.024) &  0.444 & (0.026) &  0.444 & (0.026) &  2.969 & (0.022) &  3.019 & (0.022) & 100 &  \\
\midrule
200 & 20   &  0.318 & (0.106) &  2.411 & (0.210) &  2.400 & (0.208) &  2.401 & (0.208) &  6.127 & (0.162) &  8.104 & (0.178) & 100 &  \\
    & 50   &  0.202 & (0.061) &  1.435 & (0.090) &  1.444 & (0.089) &  1.445 & (0.089) &  4.515 & (0.095) &  5.627 & (0.100) & 100 &  \\
    & 100  &  0.137 & (0.043) &  0.999 & (0.050) &  0.995 & (0.048) &  0.995 & (0.048) &  3.815 & (0.072) &  4.502 & (0.074) & 100 &  \\
\bottomrule
\end{tabular}
\begin{tablenotes}[flushleft]
\item Note: Entries are means with standard deviations in parentheses, multiplied by $100$ except for the last three columns.
\end{tablenotes}
\end{threeparttable}
\end{table}

\subsection{Unknown Ranks and Groups}\label{supp:subsec unknown ranks and groups}
Table~\ref{Table: two-sided,strong factor,esetting=1,unknown,full} reports the estimation accuracy of loadings and signals when the factor dimensions and numbers of groups are estimated from the data, as discussed in Section~\ref{subsection:unknown ranks and groups simulation}.
\begin{table}[!htbp]
\centering
\caption{Estimation Accuracy for Setting 1 and Strong Factors with Unknown Number of Groups and Ranks}
\label{Table: two-sided,strong factor,esetting=1,unknown,full}
\tablesize
\renewcommand{\arraystretch}{1.15}
\begin{threeparttable}
\begin{tabular}{cr*{6}{r@{\hspace{2pt}}l}}
\toprule
\(p_1=p_2\) & \(T\) & \multicolumn{2}{c}{\(\widehat{G_1A_1}\)} & \multicolumn{2}{c}{\(\hat{L}\)} & \multicolumn{2}{c}{\(\widehat{G_2A_2}\)} & \multicolumn{2}{c}{\(\hat{R}\)} & \multicolumn{2}{c}{\(\widehat{S}_F\)} & \multicolumn{2}{c}{\(\widetilde{S}_F\)} \\
\midrule
50  & 20   & 5.727 & (1.692) & 21.801 & (2.346) & 6.748 & (1.911) & 21.750 & (2.436) & 3.051 & (0.162) & 4.748 & (0.167) \\
    & 50   & 3.513 & (1.081) & 13.231 & (1.216) & 4.142 & (1.038) & 13.244 & (1.165) & 2.981 & (0.104) & 3.776 & (0.105) \\
    & 100  & 2.483 & (0.731) & 9.167 & (0.729) & 2.924 & (0.726) & 9.237 & (0.698) & 2.952 & (0.068) & 3.383 & (0.070) \\
    & 200  & 1.788 & (0.522) & 6.453 & (0.486) & 2.071 & (0.513) & 6.469 & (0.528) & 2.936 & (0.052) & 3.160 & (0.052) \\
    & 500  & 1.089 & (0.333) & 4.048 & (0.309) & 1.286 & (0.347) & 4.100 & (0.320) & 2.928 & (0.031) & 3.019 & (0.031) \\
    & 1000 & 0.779 & (0.232) & 2.845 & (0.215) & 0.926 & (0.231) & 2.875 & (0.217) & 2.928 & (0.023) & 2.971 & (0.022) \\
\midrule
100 & 20   & 2.860 & (0.893) & 15.334 & (1.532) & 3.366 & (0.873) & 15.344 & (1.499) & 3.049 & (0.157) & 6.071 & (0.157) \\
    & 50   & 1.751 & (0.542) & 9.227 & (0.667) & 2.055 & (0.549) & 9.224 & (0.651) & 2.975 & (0.095) & 4.480 & (0.096) \\
    & 100  & 1.226 & (0.385) & 6.378 & (0.394) & 1.480 & (0.368) & 6.435 & (0.417) & 2.953 & (0.067) & 3.797 & (0.068) \\
    & 200  & 0.864 & (0.267) & 4.453 & (0.240) & 1.029 & (0.267) & 4.506 & (0.253) & 2.936 & (0.048) & 3.393 & (0.050) \\
    & 500  & 0.554 & (0.163) & 2.821 & (0.163) & 0.653 & (0.168) & 2.823 & (0.153) & 2.928 & (0.031) & 3.120 & (0.031) \\
    & 1000 & 0.387 & (0.113) & 1.972 & (0.108) & 0.455 & (0.115) & 1.996 & (0.103) & 2.925 & (0.022) & 3.021 & (0.022) \\
\midrule
200 & 20   & 1.794 & (1.114) & 10.732 & (0.933) & 1.750 & (0.684) & 10.790 & (0.971) & 3.105 & (0.204) & 8.098 & (0.158) \\
    & 50   & 0.939 & (0.445) & 6.434 & (0.384) & 1.037 & (0.312) & 6.449 & (0.404) & 2.980 & (0.104) & 5.624 & (0.095) \\
    & 100  & 0.647 & (0.231) & 4.462 & (0.242) & 0.735 & (0.190) & 4.451 & (0.242) & 2.944 & (0.069) & 4.500 & (0.070) \\
\bottomrule
\end{tabular}
\begin{tablenotes}[flushleft]
\item Note: Entries are means with standard deviations in parentheses, multiplied by $1{,}000$ except for the last two columns.
\end{tablenotes}
\end{threeparttable}
\end{table}

\subsection{Robustness Check}\label{Appendix for simulation}
We present additional simulation results to check robustness. Tables~\ref{Table: two-sided,strong factor,esetting=2}--\ref{Table: one-sided,strong factor,esetting=3} report the robustness checks under alternative specifications of \(E_t\) in the strong factor setting.
Setting 2 has cross-sectional dependence and Setting 3 adds serial
dependence, as defined in Section~\ref{subsection:two-sided simulation}.
Under both two-sided and one-sided grouping, the clustering rates are
$100\%$ in all configurations, and the final estimator has smaller row
loading errors than the first-stage estimator throughout.
\begin{table}[H]
\centering
\caption{Estimation Accuracy for Setting 2 and Strong Factors}
\label{Table: two-sided,strong factor,esetting=2}
\tablesize
\renewcommand{\arraystretch}{1.15}
\begin{threeparttable}
\begin{tabular}{cr*{6}{r@{\hspace{2pt}}l}cc}
\toprule
\(p_1=p_2\) & \(T\) & \multicolumn{2}{c}{\(\widehat{G_1A_1}\)} & \multicolumn{2}{c}{\(\hat{L}\)} & \multicolumn{2}{c}{\(\widehat{G_2A_2}\)} & \multicolumn{2}{c}{\(\hat{R}\)} & \multicolumn{2}{c}{\(\widehat{S}_F\)} & \multicolumn{2}{c}{\(\widetilde{S}_F\)} & \(\hat G_1\) (\%) & \(\hat G_2\) (\%) \\
\midrule
50  & 20   &  9.173 & (3.425) & 35.239 & (4.504) & 11.113 & (3.343) & 21.979 & (3.757) &  4.936 & (0.565) &  6.868 & (0.537) & 100 & 100 \\
    & 50   &  5.729 & (2.185) & 21.359 & (2.408) &  6.857 & (1.958) & 13.394 & (2.084) &  4.826 & (0.523) &  5.704 & (0.497) & 100 & 100 \\
    & 100  &  4.118 & (1.552) & 14.996 & (1.463) &  4.805 & (1.365) &  9.266 & (1.375) &  4.774 & (0.484) &  5.244 & (0.470) & 100 & 100 \\
    & 200  &  3.034 & (1.195) & 10.503 & (1.025) &  3.414 & (0.932) &  6.564 & (0.955) &  4.751 & (0.483) &  4.994 & (0.474) & 100 & 100 \\
    & 500  &  1.978 & (0.761) &  6.645 & (0.665) &  2.104 & (0.587) &  4.110 & (0.579) &  4.734 & (0.476) &  4.831 & (0.472) & 100 & 100 \\
    & 1000 &  1.534 & (0.557) &  4.703 & (0.458) &  1.522 & (0.407) &  2.920 & (0.396) &  4.733 & (0.475) &  4.779 & (0.472) & 100 & 100 \\
\midrule
100 & 20   &  4.748 & (1.737) & 25.856 & (2.891) &  5.772 & (1.648) & 15.795 & (2.435) &  5.184 & (0.604) &  8.879 & (0.570) & 100 & 100 \\
    & 50   &  3.020 & (1.229) & 15.612 & (1.415) &  3.528 & (1.031) &  9.417 & (1.284) &  5.050 & (0.530) &  6.842 & (0.490) & 100 & 100 \\
    & 100  &  2.088 & (0.807) & 10.828 & (0.843) &  2.537 & (0.655) &  6.613 & (0.874) &  5.003 & (0.515) &  5.988 & (0.490) & 100 & 100 \\
    & 200  &  1.493 & (0.571) &  7.572 & (0.546) &  1.765 & (0.480) &  4.602 & (0.571) &  4.976 & (0.504) &  5.501 & (0.484) & 100 & 100 \\
    & 500  &  0.967 & (0.357) &  4.810 & (0.361) &  1.137 & (0.316) &  2.904 & (0.370) &  4.960 & (0.503) &  5.178 & (0.491) & 100 & 100 \\
    & 1000 &  0.704 & (0.266) &  3.354 & (0.232) &  0.784 & (0.224) &  2.049 & (0.262) &  4.954 & (0.498) &  5.060 & (0.493) & 100 & 100 \\
\midrule
200 & 20   &  2.510 & (1.002) & 18.339 & (1.685) &  2.890 & (0.847) & 11.207 & (1.684) &  5.297 & (0.586) & 11.768 & (0.586) & 100 & 100 \\
    & 50   &  1.558 & (0.649) & 11.039 & (0.738) &  1.799 & (0.525) &  6.713 & (0.887) &  5.151 & (0.537) &  8.456 & (0.521) & 100 & 100 \\
    & 100  &  1.101 & (0.415) &  7.678 & (0.491) &  1.278 & (0.363) &  4.626 & (0.594) &  5.092 & (0.524) &  7.001 & (0.494) & 100 & 100 \\
\bottomrule
\end{tabular}
\begin{tablenotes}[flushleft]
\item Note: Entries are means with standard deviations in parentheses, multiplied by $1{,}000$ except for the last four columns.
\end{tablenotes}
\end{threeparttable}
\end{table}

\begin{table}[H]
\centering
\caption{Estimation Accuracy for Setting 3 and Strong Factors}
\label{Table: two-sided,strong factor,esetting=3}
\tablesize
\renewcommand{\arraystretch}{1.15}
\begin{threeparttable}
\begin{tabular}{cr*{6}{r@{\hspace{2pt}}l}cc}
\toprule
\(p_1=p_2\) & \(T\) & \multicolumn{2}{c}{\(\widehat{G_1A_1}\)} & \multicolumn{2}{c}{\(\hat{L}\)} & \multicolumn{2}{c}{\(\widehat{G_2A_2}\)} & \multicolumn{2}{c}{\(\hat{R}\)} & \multicolumn{2}{c}{\(\widehat{S}_F\)} & \multicolumn{2}{c}{\(\widetilde{S}_F\)} & \(\hat G_1\) (\%) & \(\hat G_2\) (\%) \\
\midrule
50  & 20   &  9.260 & (3.566) & 35.581 & (4.706) & 11.122 & (3.195) & 22.428 & (3.864) &  4.964 & (0.570) &  6.929 & (0.555) & 100 & 100 \\
    & 50   &  5.878 & (2.214) & 21.783 & (2.274) &  6.832 & (2.022) & 13.418 & (1.986) &  4.852 & (0.530) &  5.756 & (0.500) & 100 & 100 \\
    & 100  &  4.188 & (1.563) & 15.180 & (1.608) &  4.951 & (1.436) &  9.508 & (1.445) &  4.800 & (0.487) &  5.283 & (0.474) & 100 & 100 \\
    & 200  &  3.072 & (1.135) & 10.747 & (1.110) &  3.451 & (0.946) &  6.650 & (0.982) &  4.776 & (0.487) &  5.026 & (0.478) & 100 & 100 \\
    & 500  &  2.041 & (0.798) &  6.748 & (0.669) &  2.165 & (0.593) &  4.173 & (0.570) &  4.758 & (0.479) &  4.858 & (0.474) & 100 & 100 \\
    & 1000 &  1.520 & (0.589) &  4.823 & (0.486) &  1.505 & (0.419) &  2.940 & (0.427) &  4.756 & (0.478) &  4.804 & (0.475) & 100 & 100 \\
\midrule
100 & 20   &  4.985 & (1.934) & 26.076 & (2.724) &  5.796 & (1.592) & 15.926 & (2.484) &  5.223 & (0.605) &  8.993 & (0.564) & 100 & 100 \\
    & 50   &  3.124 & (1.173) & 15.836 & (1.324) &  3.651 & (1.006) &  9.569 & (1.305) &  5.079 & (0.535) &  6.910 & (0.503) & 100 & 100 \\
    & 100  &  2.213 & (0.862) & 10.958 & (0.829) &  2.538 & (0.701) &  6.681 & (0.876) &  5.031 & (0.519) &  6.035 & (0.494) & 100 & 100 \\
    & 200  &  1.551 & (0.603) &  7.709 & (0.602) &  1.770 & (0.472) &  4.671 & (0.611) &  5.001 & (0.506) &  5.538 & (0.488) & 100 & 100 \\
    & 500  &  0.963 & (0.378) &  4.823 & (0.334) &  1.121 & (0.294) &  2.943 & (0.368) &  4.984 & (0.505) &  5.204 & (0.496) & 100 & 100 \\
    & 1000 &  0.728 & (0.274) &  3.450 & (0.238) &  0.808 & (0.214) &  2.081 & (0.267) &  4.979 & (0.501) &  5.090 & (0.495) & 100 & 100 \\
\midrule
200 & 20   &  2.500 & (0.981) & 18.669 & (1.761) &  3.033 & (0.914) & 11.429 & (1.757) &  5.332 & (0.601) & 11.939 & (0.610) & 100 & 100 \\
    & 50   &  1.571 & (0.663) & 11.223 & (0.726) &  1.852 & (0.537) &  6.800 & (0.898) &  5.178 & (0.541) &  8.554 & (0.495) & 100 & 100 \\
    & 100  &  1.093 & (0.413) &  7.767 & (0.452) &  1.282 & (0.342) &  4.687 & (0.595) &  5.117 & (0.527) &  7.059 & (0.496) & 100 & 100 \\
\bottomrule
\end{tabular}
\begin{tablenotes}[flushleft]
\item Note: Entries are means with standard deviations in parentheses, multiplied by $1{,}000$ except for the last four columns.
\end{tablenotes}
\end{threeparttable}
\end{table}

\begin{table}[H]
\centering
\caption{Estimation Accuracy for Setting 2, One-Sided Group Structure and Strong Factors}
\label{Table: one-sided,strong factor,esetting=2}
\tablesize
\renewcommand{\arraystretch}{1.15}
\begin{threeparttable}
\begin{tabular}{cr*{6}{r@{\hspace{2pt}}l}c}
\toprule
\(p_1=p_2\) & \(T\) & \multicolumn{2}{c}{\(\widehat{G_1A_1}\)} & \multicolumn{2}{c}{\(\hat{L}\)} & \multicolumn{2}{c}{\(\widehat{G_2A_2}\)} & \multicolumn{2}{c}{\(\hat{R}\)} & \multicolumn{2}{c}{\(\widehat{S}_F\)} & \multicolumn{2}{c}{\(\widetilde{S}_F\)} & \(\hat G_1\) (\%) \\
\midrule
50  & 20   &  5.789 & (2.335) & 22.080 & (3.087) & 23.187 & (3.975) & 23.204 & (3.976) &  4.090 & (0.464) &  4.830 & (0.423) & 100 \\
    & 50   &  3.606 & (1.382) & 13.521 & (1.605) & 13.919 & (2.106) & 13.929 & (2.108) &  3.469 & (0.380) &  3.844 & (0.361) & 100 \\
    & 100  &  2.484 & (0.969) &  9.419 & (1.089) &  9.784 & (1.415) &  9.788 & (1.414) &  3.229 & (0.357) &  3.438 & (0.344) & 100 \\
    & 200  &  1.836 & (0.706) &  6.637 & (0.741) &  6.824 & (0.981) &  6.826 & (0.982) &  3.101 & (0.337) &  3.214 & (0.330) & 100 \\
    & 500  &  1.195 & (0.528) &  4.196 & (0.463) &  4.291 & (0.624) &  4.293 & (0.624) &  3.019 & (0.328) &  3.067 & (0.325) & 100 \\
    & 1000 &  0.880 & (0.336) &  2.950 & (0.324) &  3.070 & (0.428) &  3.071 & (0.428) &  2.995 & (0.323) &  3.019 & (0.322) & 100 \\
\midrule
100 & 20   &  2.850 & (1.116) & 15.639 & (1.698) & 16.170 & (2.631) & 16.174 & (2.631) &  4.929 & (0.546) &  6.185 & (0.475) & 100 \\
    & 50   &  1.820 & (0.692) &  9.357 & (0.835) &  9.723 & (1.285) &  9.725 & (1.285) &  3.911 & (0.408) &  4.570 & (0.365) & 100 \\
    & 100  &  1.260 & (0.504) &  6.517 & (0.546) &  6.762 & (0.900) &  6.763 & (0.901) &  3.482 & (0.369) &  3.874 & (0.343) & 100 \\
    & 200  &  0.897 & (0.348) &  4.558 & (0.379) &  4.728 & (0.629) &  4.728 & (0.629) &  3.246 & (0.349) &  3.465 & (0.333) & 100 \\
    & 500  &  0.579 & (0.230) &  2.879 & (0.215) &  2.970 & (0.366) &  2.970 & (0.366) &  3.090 & (0.330) &  3.187 & (0.321) & 100 \\
    & 1000 &  0.407 & (0.164) &  2.022 & (0.167) &  2.102 & (0.274) &  2.102 & (0.274) &  3.032 & (0.323) &  3.081 & (0.319) & 100 \\
\midrule
200 & 20   &  1.454 & (0.556) & 10.875 & (1.074) & 11.316 & (1.665) & 11.318 & (1.664) &  6.311 & (0.688) &  8.251 & (0.553) & 100 \\
    & 50   &  0.927 & (0.365) &  6.485 & (0.475) &  6.807 & (0.932) &  6.808 & (0.932) &  4.647 & (0.504) &  5.740 & (0.420) & 100 \\
    & 100  &  0.617 & (0.237) &  4.528 & (0.287) &  4.689 & (0.576) &  4.689 & (0.576) &  3.919 & (0.418) &  4.597 & (0.365) & 100 \\
\bottomrule
\end{tabular}
\begin{tablenotes}[flushleft]
\item Note: Entries are means with standard deviations in parentheses, multiplied by $1{,}000$ except for the last three columns.
\end{tablenotes}
\end{threeparttable}
\end{table}

\begin{table}[H]
\centering
\caption{Estimation Accuracy for Setting 3, One-Sided Group Structure and Strong Factors}
\label{Table: one-sided,strong factor,esetting=3}
\tablesize
\renewcommand{\arraystretch}{1.15}
\begin{threeparttable}
\begin{tabular}{cr*{6}{r@{\hspace{2pt}}l}c}
\toprule
\(p_1=p_2\) & \(T\) & \multicolumn{2}{c}{\(\widehat{G_1A_1}\)} & \multicolumn{2}{c}{\(\hat{L}\)} & \multicolumn{2}{c}{\(\widehat{G_2A_2}\)} & \multicolumn{2}{c}{\(\hat{R}\)} & \multicolumn{2}{c}{\(\widehat{S}_F\)} & \multicolumn{2}{c}{\(\widetilde{S}_F\)} & \(\hat G_1\) (\%) \\
\midrule
50  & 20   &  5.876 & (2.359) & 22.441 & (2.896) & 23.465 & (3.948) & 23.483 & (3.953) &  4.133 & (0.473) &  4.889 & (0.427) & 100 \\
    & 50   &  3.615 & (1.430) & 13.673 & (1.597) & 14.111 & (2.112) & 14.119 & (2.114) &  3.498 & (0.382) &  3.878 & (0.367) & 100 \\
    & 100  &  2.645 & (1.005) &  9.590 & (1.024) &  9.908 & (1.554) &  9.912 & (1.556) &  3.250 & (0.364) &  3.464 & (0.350) & 100 \\
    & 200  &  1.835 & (0.696) &  6.692 & (0.708) &  6.964 & (1.042) &  6.966 & (1.042) &  3.119 & (0.340) &  3.233 & (0.332) & 100 \\
    & 500  &  1.189 & (0.474) &  4.199 & (0.464) &  4.409 & (0.614) &  4.410 & (0.614) &  3.036 & (0.331) &  3.085 & (0.327) & 100 \\
    & 1000 &  0.891 & (0.345) &  2.976 & (0.325) &  3.136 & (0.457) &  3.136 & (0.457) &  3.010 & (0.325) &  3.035 & (0.324) & 100 \\
\midrule
100 & 20   &  2.958 & (1.155) & 15.672 & (1.670) & 16.343 & (2.556) & 16.348 & (2.558) &  4.985 & (0.548) &  6.245 & (0.469) & 100 \\
    & 50   &  1.793 & (0.671) &  9.430 & (0.845) &  9.786 & (1.323) &  9.787 & (1.324) &  3.936 & (0.422) &  4.605 & (0.374) & 100 \\
    & 100  &  1.329 & (0.500) &  6.645 & (0.572) &  6.829 & (0.892) &  6.830 & (0.892) &  3.509 & (0.372) &  3.909 & (0.345) & 100 \\
    & 200  &  0.933 & (0.346) &  4.623 & (0.388) &  4.837 & (0.628) &  4.837 & (0.628) &  3.269 & (0.352) &  3.493 & (0.335) & 100 \\
    & 500  &  0.579 & (0.225) &  2.915 & (0.231) &  3.023 & (0.392) &  3.023 & (0.392) &  3.108 & (0.333) &  3.206 & (0.325) & 100 \\
    & 1000 &  0.415 & (0.168) &  2.055 & (0.162) &  2.127 & (0.280) &  2.127 & (0.280) &  3.048 & (0.325) &  3.099 & (0.321) & 100 \\
\midrule
200 & 20   &  1.532 & (0.644) & 10.997 & (1.050) & 11.518 & (1.750) & 11.519 & (1.750) &  6.403 & (0.709) &  8.365 & (0.570) & 100 \\
    & 50   &  0.909 & (0.346) &  6.579 & (0.479) &  6.877 & (0.927) &  6.877 & (0.928) &  4.686 & (0.511) &  5.794 & (0.431) & 100 \\
    & 100  &  0.635 & (0.263) &  4.581 & (0.288) &  4.772 & (0.607) &  4.772 & (0.607) &  3.956 & (0.424) &  4.648 & (0.369) & 100 \\
\bottomrule
\end{tabular}
\begin{tablenotes}[flushleft]
\item Note: Entries are means with standard deviations in parentheses, multiplied by $1{,}000$ except for the last three columns.
\end{tablenotes}
\end{threeparttable}
\end{table}
Tables~\ref{Table: two-sided,weak factor,esetting=1,group_108} and \ref{Table: one-sided,weak factor,esetting=1,group_10} examine the robustness of the estimation results when the number of groups is varied in the weak factor setting.
With $(g_1,g_2)=(10,8)$, the clustering rates range from
$97.1\%$ to $100\%$. With $g_1=10$ under one-sided grouping, they are at
least $99.6\%$. The final estimator still has smaller row loading errors
in all configurations.

\begin{table}[H]
\centering
\caption{Estimation Accuracy for Setting 1, \((g_1,g_2)=(10,8)\) and Weak Factors}
\label{Table: two-sided,weak factor,esetting=1,group_108}
\tablesize
\setlength{\tabcolsep}{2.8pt}%
\renewcommand{\arraystretch}{1.15}
\begin{threeparttable}
\begin{tabular}{cr*{8}{r@{\hspace{2pt}}l}}
\toprule
\(p_1=p_2\) & \(T\) & \multicolumn{2}{c}{\(\widehat{G_1A_1}\)} & \multicolumn{2}{c}{\(\hat{L}\)} & \multicolumn{2}{c}{\(\widehat{G_2A_2}\)} & \multicolumn{2}{c}{\(\hat{R}\)} & \multicolumn{2}{c}{\(\widehat{S}_F\)} & \multicolumn{2}{c}{\(\widetilde{S}_F\)} & \multicolumn{2}{c}{\(\hat G_1\) (\%)} & \multicolumn{2}{c}{\(\hat G_2\) (\%)} \\
\midrule
50  & 20   & 10.999 & (3.104) & 19.830 & (2.075) &  9.210 & (3.205) & 19.865 & (2.049) &  3.457 & (0.270) &  4.944 & (0.168) & 97.056 & (4.532) & 98.232 & (3.755) \\
    & 50   &  5.701 & (1.314) & 12.000 & (1.055) &  5.022 & (1.346) & 12.107 & (1.078) &  3.093 & (0.116) &  3.854 & (0.098) & 99.332 & (2.094) & 99.480 & (2.034) \\
    & 100  &  3.765 & (0.759) &  8.316 & (0.701) &  3.328 & (0.829) &  8.378 & (0.672) &  3.004 & (0.071) &  3.422 & (0.069) & 99.792 & (1.262) & 99.800 & (1.396) \\
    & 200  &  2.690 & (0.498) &  5.841 & (0.456) &  2.348 & (0.490) &  5.822 & (0.442) &  2.961 & (0.053) &  3.178 & (0.050) & 99.896 & (0.975) & 99.952 & (0.504) \\
    & 500  &  1.679 & (0.298) &  3.703 & (0.282) &  1.481 & (0.299) &  3.711 & (0.283) &  2.940 & (0.032) &  3.027 & (0.030) & 99.976 & (0.379) & 100 &  \\
    & 1000 &  1.172 & (0.206) &  2.600 & (0.196) &  1.048 & (0.223) &  2.609 & (0.185) &  2.934 & (0.023) &  2.974 & (0.023) & 99.996 & (0.089) & 100 &  \\
\midrule
100 & 20   &  4.934 & (1.459) & 13.645 & (1.307) &  4.321 & (1.535) & 13.794 & (1.315) &  3.342 & (0.204) &  6.184 & (0.160) & 99.278 & (1.828) & 99.452 & (1.696) \\
    & 50   &  2.723 & (0.634) &  8.233 & (0.552) &  2.344 & (0.575) &  8.315 & (0.632) &  3.072 & (0.098) &  4.525 & (0.096) & 99.812 & (0.937) & 99.858 & (0.807) \\
    & 100  &  1.918 & (0.984) &  5.725 & (0.374) &  1.633 & (0.383) &  5.753 & (0.362) &  3.002 & (0.116) &  3.818 & (0.074) & 99.868 & (1.197) & 99.932 & (0.559) \\
    & 200  &  1.337 & (0.476) &  4.049 & (0.239) &  1.140 & (0.228) &  4.027 & (0.226) &  2.961 & (0.060) &  3.404 & (0.050) & 99.954 & (0.617) & 99.994 & (0.100) \\
    & 500  &  0.843 & (0.607) &  2.526 & (0.146) &  0.711 & (0.138) &  2.550 & (0.143) &  2.941 & (0.057) &  3.124 & (0.030) & 99.958 & (0.664) & 99.998 & (0.045) \\
    & 1000 &  0.685 & (1.131) &  1.778 & (0.098) &  0.509 & (0.098) &  1.794 & (0.094) &  2.941 & (0.100) &  3.023 & (0.022) & 99.890 & (1.209) & 100 &  \\
\midrule
200 & 20   &  2.395 & (0.988) &  9.579 & (0.846) &  2.040 & (0.744) &  9.624 & (0.878) &  3.294 & (0.275) &  8.143 & (0.156) & 99.738 & (1.088) & 99.808 & (0.835) \\
    & 50   &  1.392 & (0.689) &  5.773 & (0.345) &  1.166 & (0.295) &  5.767 & (0.325) &  3.056 & (0.187) &  5.641 & (0.099) & 99.884 & (0.979) & 99.968 & (0.235) \\
    & 100  &  0.960 & (0.814) &  3.986 & (0.207) &  0.809 & (0.178) &  3.986 & (0.201) &  2.993 & (0.202) &  4.506 & (0.071) & 99.925 & (0.967) & 99.991 & (0.086) \\
\bottomrule
\end{tabular}
\begin{tablenotes}[flushleft]
\item Note: Entries are means with standard deviations in parentheses, multiplied by $100$ except for the last four columns.
\end{tablenotes}
\end{threeparttable}
\end{table}

\begin{table}[H]
\centering
\caption{Estimation Accuracy for Setting 1, \(g_1=10\), and Weak Factors}
\label{Table: one-sided,weak factor,esetting=1,group_10}
\tablesize
\renewcommand{\arraystretch}{1.15}
\begin{threeparttable}
\begin{tabular}{cr*{7}{r@{\hspace{2pt}}l}}
\toprule
\(p_1=p_2\) & \(T\) & \multicolumn{2}{c}{\(\widehat{G_1A_1}\)} & \multicolumn{2}{c}{\(\hat{L}\)} & \multicolumn{2}{c}{\(\widehat{G_2A_2}\)} & \multicolumn{2}{c}{\(\hat{R}\)} & \multicolumn{2}{c}{\(\widehat{S}_F\)} & \multicolumn{2}{c}{\(\widetilde{S}_F\)} & \multicolumn{2}{c}{\(\hat G_1\) (\%)} \\
\midrule
50  & 20   &  3.091 & (0.877) &  6.902 & (0.816) &  6.891 & (0.764) &  6.899 & (0.763) &  4.108 & (0.185) &  4.770 & (0.160) & 99.832 & (1.341) \\
    & 50   &  1.893 & (0.789) &  4.172 & (0.380) &  4.179 & (0.366) &  4.179 & (0.366) &  3.453 & (0.147) &  3.780 & (0.103) & 99.920 & (0.918) \\
    & 100  &  1.299 & (0.230) &  2.915 & (0.245) &  2.905 & (0.234) &  2.906 & (0.233) &  3.193 & (0.068) &  3.381 & (0.070) & 99.992 & (0.179) \\
    & 200  &  0.967 & (0.972) &  2.035 & (0.157) &  2.037 & (0.153) &  2.037 & (0.153) &  3.073 & (0.146) &  3.165 & (0.048) & 99.940 & (0.889) \\
    & 500  &  0.575 & (0.100) &  1.284 & (0.098) &  1.286 & (0.102) &  1.286 & (0.102) &  2.977 & (0.031) &  3.019 & (0.031) & 100 &  \\
    & 1000 &  0.443 & (0.754) &  0.907 & (0.069) &  0.910 & (0.067) &  0.910 & (0.067) &  2.953 & (0.118) &  2.969 & (0.022) & 99.976 & (0.537) \\
\midrule
100 & 20   &  1.526 & (0.313) &  4.862 & (0.474) &  4.849 & (0.460) &  4.853 & (0.459) &  4.906 & (0.154) &  6.095 & (0.162) & 99.962 & (0.375) \\
    & 50   &  1.000 & (1.369) &  2.917 & (0.202) &  2.917 & (0.217) &  2.917 & (0.218) &  3.890 & (0.604) &  4.489 & (0.099) & 99.936 & (0.868) \\
    & 100  &  0.751 & (1.177) &  2.030 & (0.130) &  2.020 & (0.124) &  2.020 & (0.124) &  3.463 & (0.429) &  3.802 & (0.074) & 99.890 & (1.205) \\
    & 200  &  0.608 & (1.608) &  1.420 & (0.081) &  1.416 & (0.086) &  1.414 & (0.082) &  3.245 & (0.631) &  3.397 & (0.049) & 99.870 & (1.302) \\
    & 500  &  0.360 & (0.965) &  0.885 & (0.048) &  0.890 & (0.048) &  0.889 & (0.048) &  3.056 & (0.336) &  3.121 & (0.032) & 99.918 & (1.057) \\
    & 1000 &  0.365 & (1.644) &  0.629 & (0.033) &  0.629 & (0.035) &  0.629 & (0.034) &  3.033 & (0.623) &  3.021 & (0.021) & 99.862 & (1.378) \\
\midrule
200 & 20   &  0.833 & (0.935) &  3.419 & (0.296) &  3.417 & (0.308) &  3.416 & (0.304) &  6.249 & (0.670) &  8.112 & (0.167) & 99.874 & (1.242) \\
    & 50   &  0.729 & (2.094) &  2.042 & (0.131) &  2.038 & (0.131) &  2.036 & (0.130) &  4.757 & (1.736) &  5.625 & (0.099) & 99.743 & (1.880) \\
    & 100  &  0.697 & (2.595) &  1.412 & (0.072) &  1.411 & (0.073) &  1.408 & (0.071) &  4.146 & (2.231) &  4.497 & (0.066) & 99.664 & (2.146) \\
\bottomrule
\end{tabular}
\begin{tablenotes}[flushleft]
\item Note: Entries are means with standard deviations in parentheses, multiplied by $100$ except for the last three columns.
\end{tablenotes}
\end{threeparttable}
\end{table}

Figures~\ref{Figure: inference e1 (50,50,500) asymp1}--\ref{Figure: inference e1 (50,50,500) asympF} give the full set of Q--Q plots for the loading and factor estimators.
Figures~\ref{Figure: inference e1 (50,50,500) asymp1_4}--\ref{Figure: inference e1 (50,50,500) asympF_4}
show the first four plots for each estimator in the main text. Figures~\ref{Figure: inference e1 (50,50,500) asymp1 1000}--\ref{Figure: inference e1 (50,50,500) asympF 1000} show the corresponding plots based on 1,000 replications. Figures~\ref{Figure: inference e1 (50,50,100) asymp1}--\ref{Figure: inference e3 (50,50,500) asympF} report results across error settings for $p_1=p_2=50$ and $T\in\{100,500\}$. Figures~\ref{Figure: inference e1 (50,50,100) asymp1 weak}--\ref{Figure: inference e1 (50,50,500) asympF weak} consider weak factors under independent errors (Setting~1). The empirical quantiles remain close to the reference line, with
somewhat larger departures in the tails for the loadings under
dependent errors.

\begin{figure}[!htbp]
  \centering
  \makebox[\textwidth][c]{%
    \includegraphics[height=0.42\textheight]{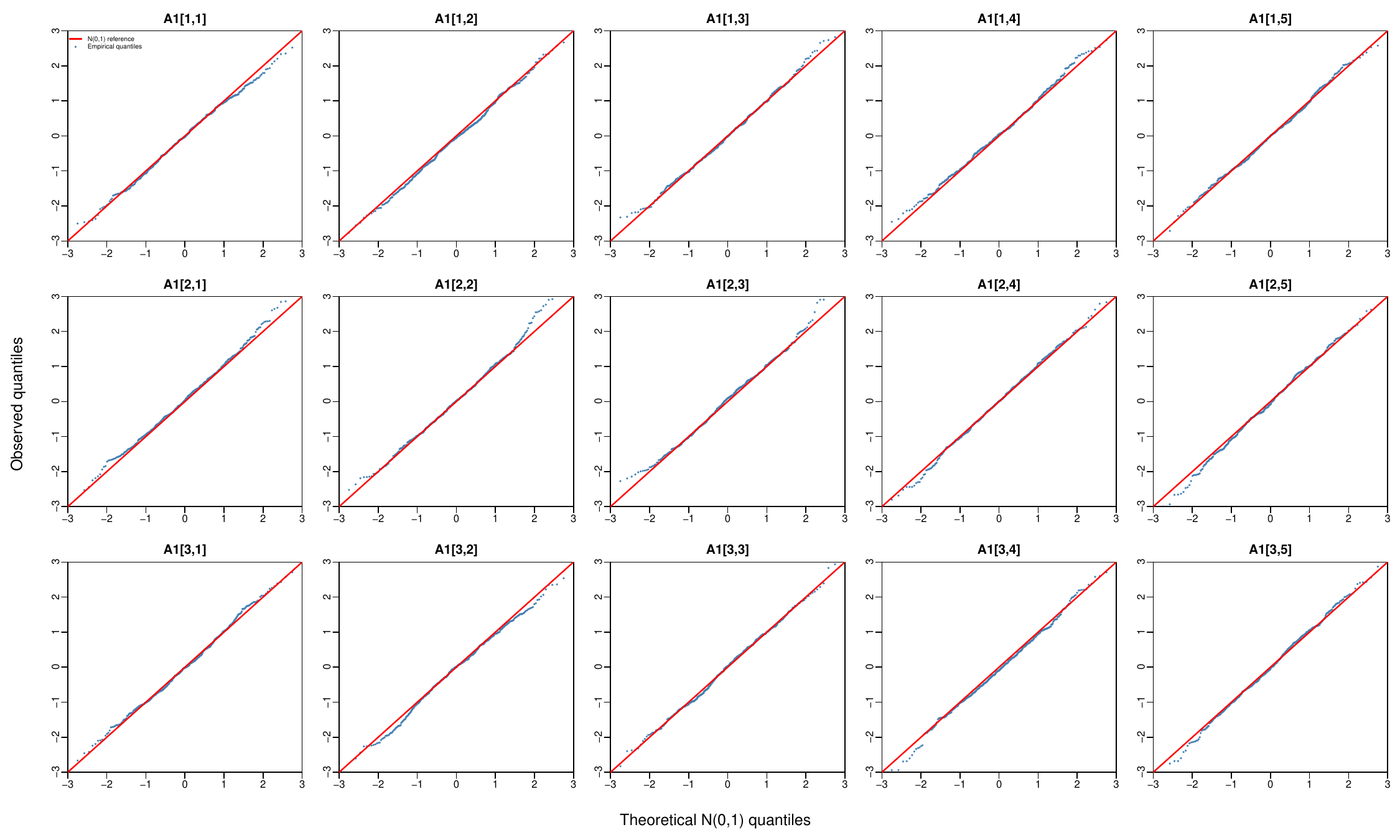}%
  }
  \caption{Inference for $U_{A,1}$ for (50,50,500) with Setting 1}\label{Figure: inference e1 (50,50,500) asymp1}
\end{figure}

\begin{figure}[!htbp]
  \centering
  \makebox[\textwidth][c]{%
    \includegraphics[height=0.42\textheight]{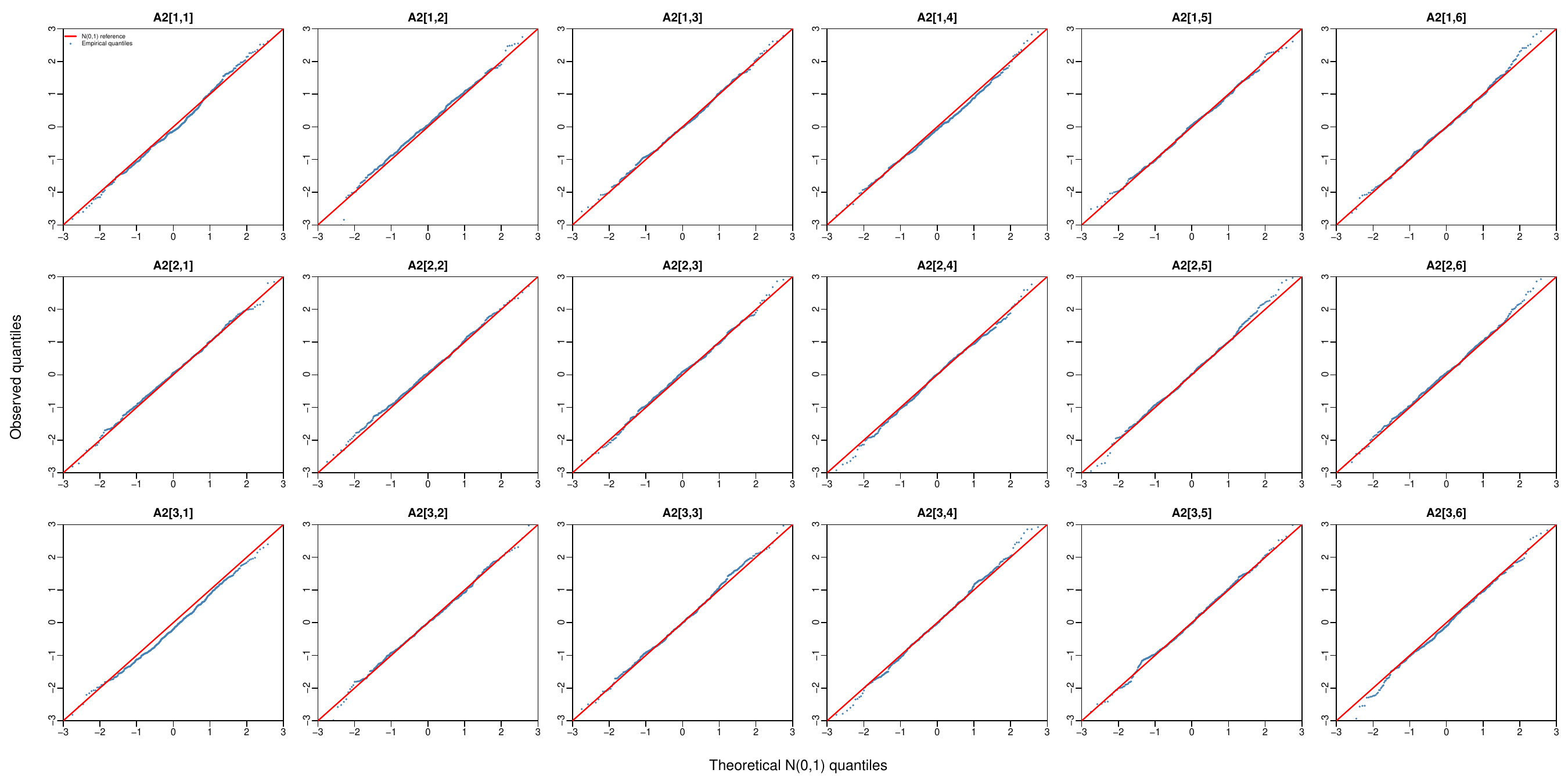}%
  }
  \caption{Inference for $U_{A,2}$ for (50,50,500) with Setting 1}\label{Figure: inference e1 (50,50,500) asymp2}
\end{figure}

\begin{figure}[!htbp]
  \centering
  \makebox[\textwidth][c]{%
    \includegraphics[height=0.42\textheight]{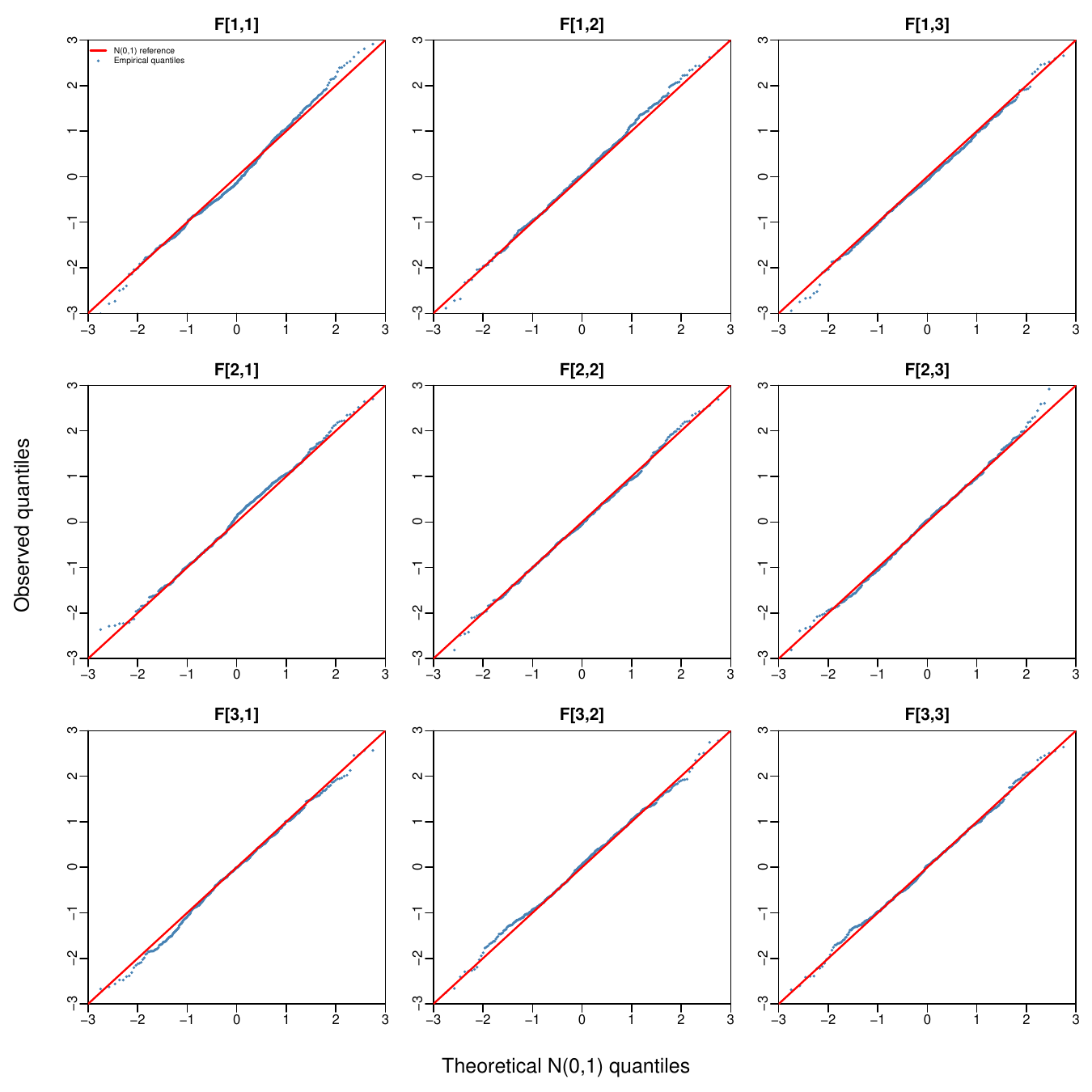}%
  }
  \caption{Inference for $F_t^\sharp$ for (50,50,500) with Setting 1}\label{Figure: inference e1 (50,50,500) asympF}
\end{figure}

\begin{figure}[!htbp]
  \centering
  \makebox[\textwidth][c]{%
    \includegraphics[height=0.42\textheight]{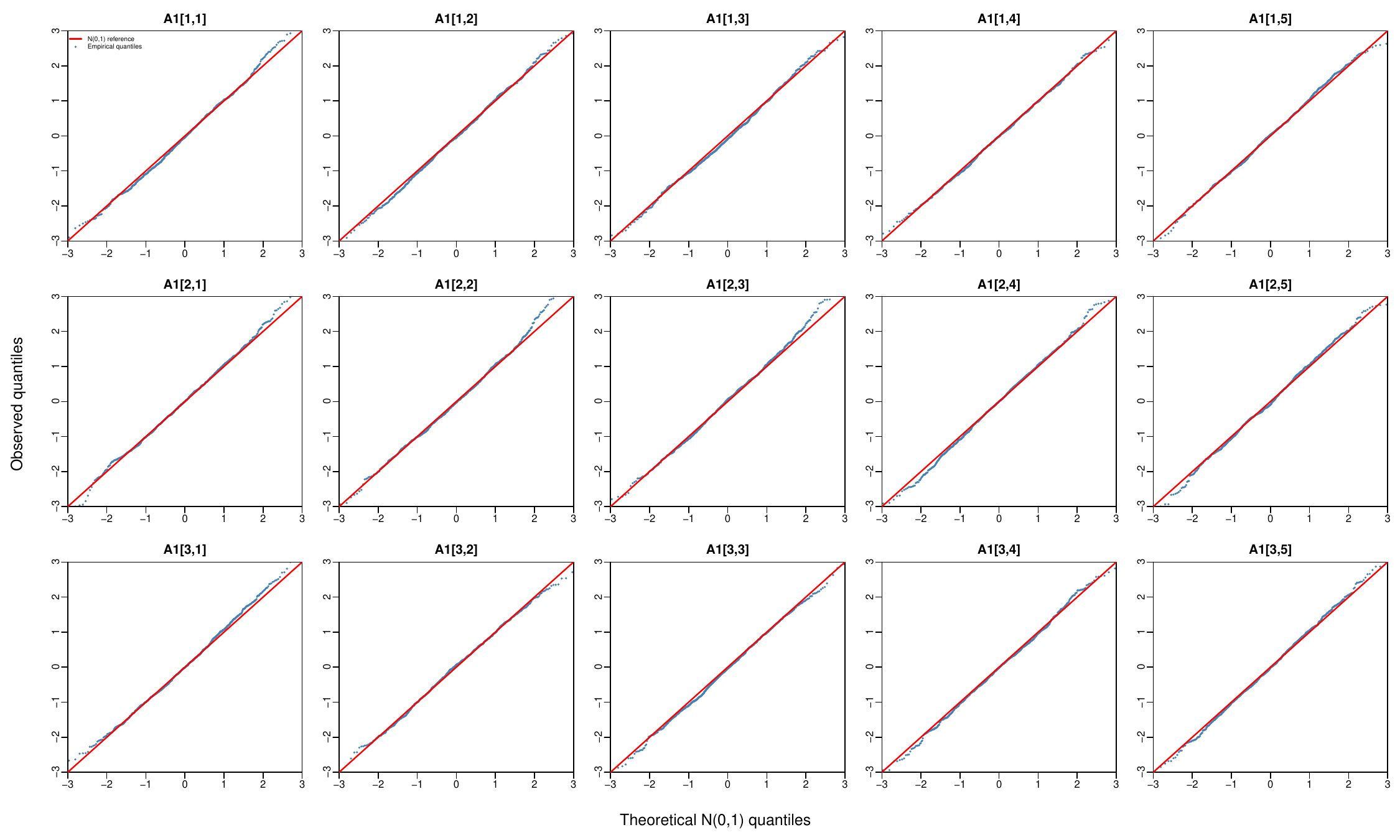}%
  }
  \caption{Inference for $U_{A,1}$ for (50,50,500) with Setting 1 and 1000 Replications}\label{Figure: inference e1 (50,50,500) asymp1 1000}
\end{figure}

\begin{figure}[!htbp]
  \centering
  \makebox[\textwidth][c]{%
    \includegraphics[height=0.42\textheight]{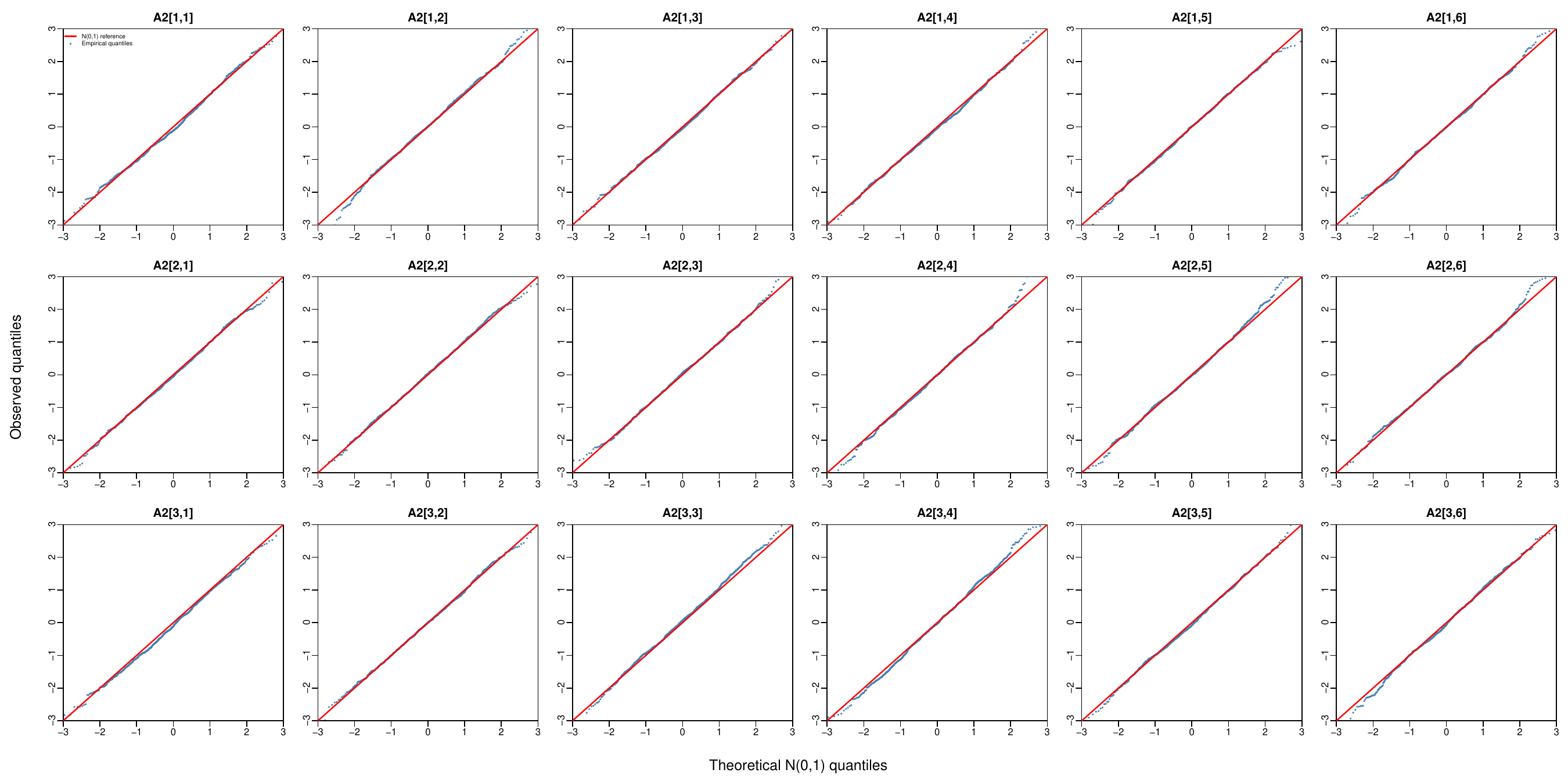}%
  }
  \caption{Inference for $U_{A,2}$ for (50,50,500) with Setting 1 and 1000 Replications}\label{Figure: inference e1 (50,50,500) asymp2 1000}
\end{figure}

\begin{figure}[!htbp]
  \centering
  \makebox[\textwidth][c]{%
    \includegraphics[height=0.42\textheight]{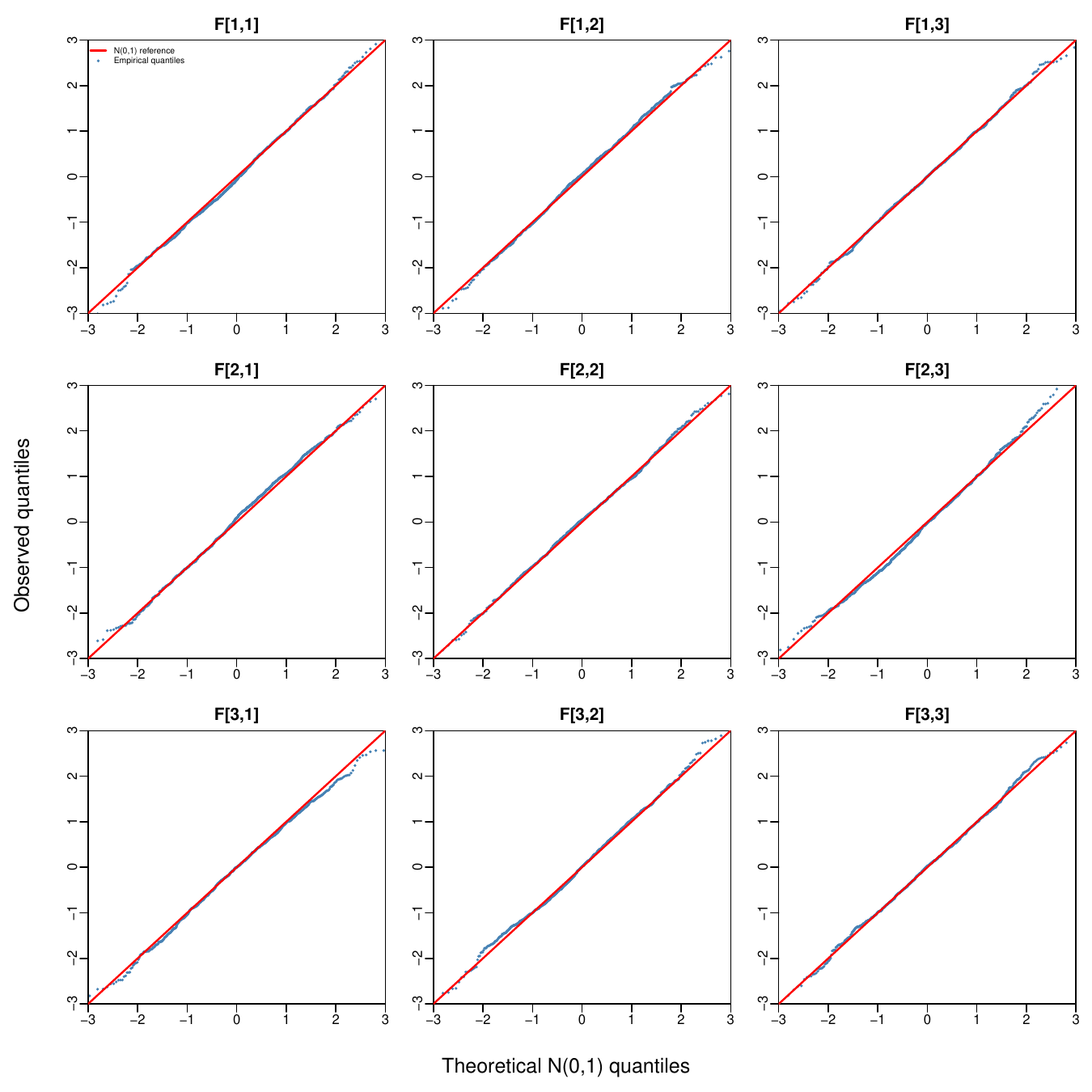}%
  }
  \caption{Inference for $F_t^\sharp$ for (50,50,500) with Setting 1 and 1000 Replications}\label{Figure: inference e1 (50,50,500) asympF 1000}
\end{figure}

\begin{figure}[!htbp]
  \centering
  \makebox[\textwidth][c]{%
    \includegraphics[height=0.42\textheight]{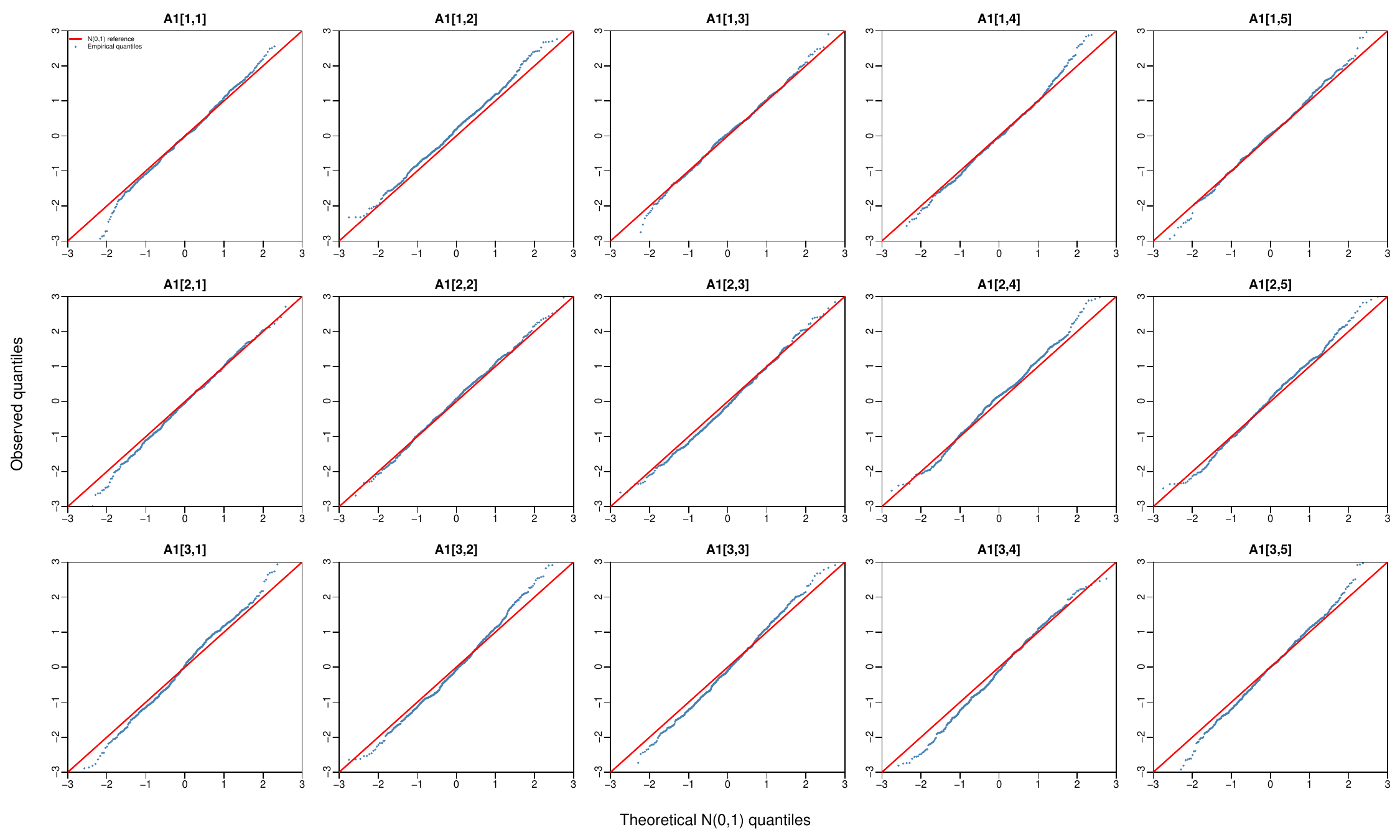}%
  }
  \caption{Inference for $U_{A,1}$ for (50,50,100) with Setting 1}\label{Figure: inference e1 (50,50,100) asymp1}
\end{figure}

\begin{figure}[!htbp]
  \centering
  \makebox[\textwidth][c]{%
    \includegraphics[height=0.42\textheight]{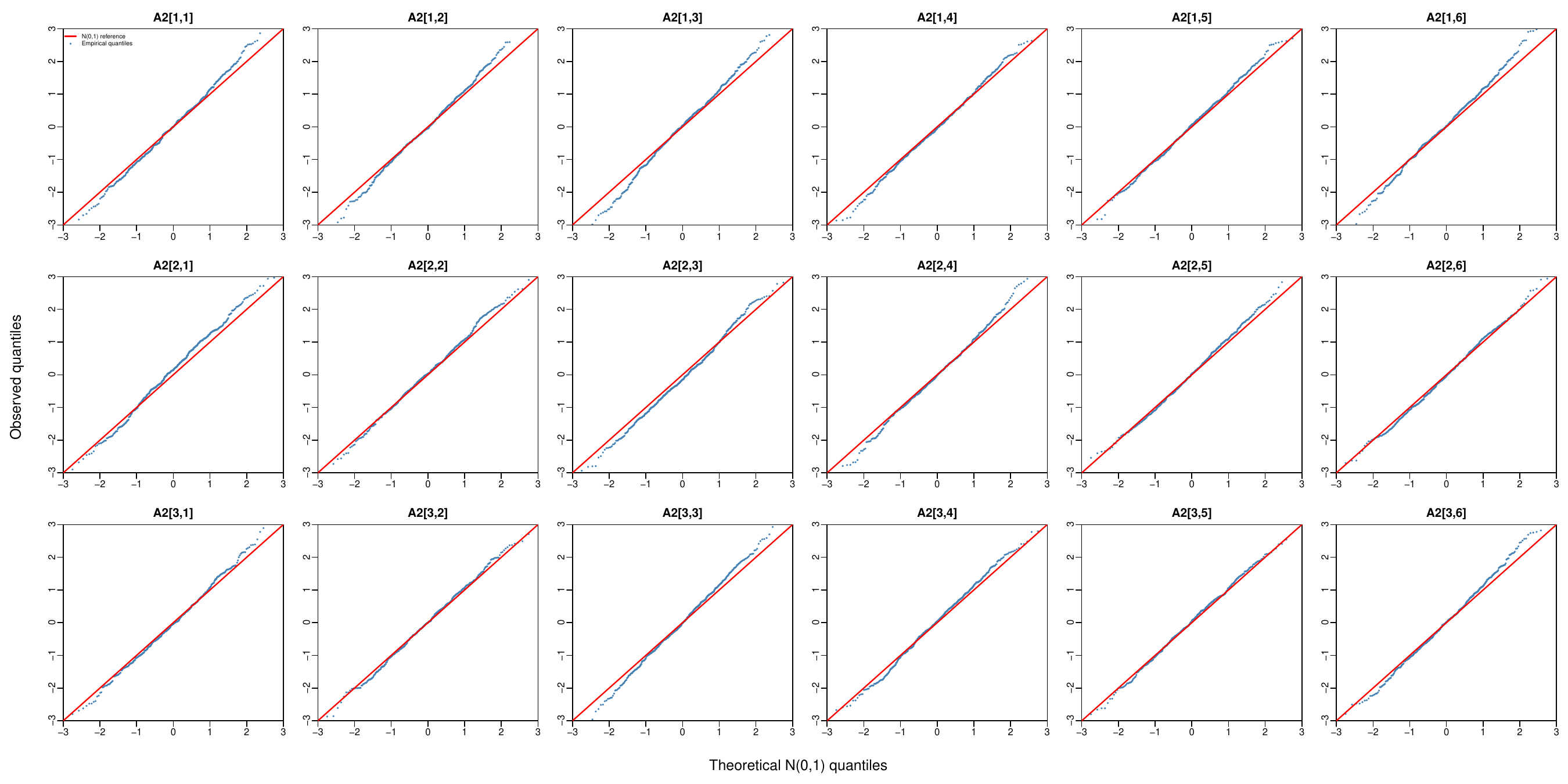}%
  }
  \caption{Inference for $U_{A,2}$ for (50,50,100) with Setting 1}\label{Figure: inference e1 (50,50,100) asymp2}
\end{figure}

\begin{figure}[!htbp]
  \centering
  \makebox[\textwidth][c]{%
    \includegraphics[height=0.42\textheight]{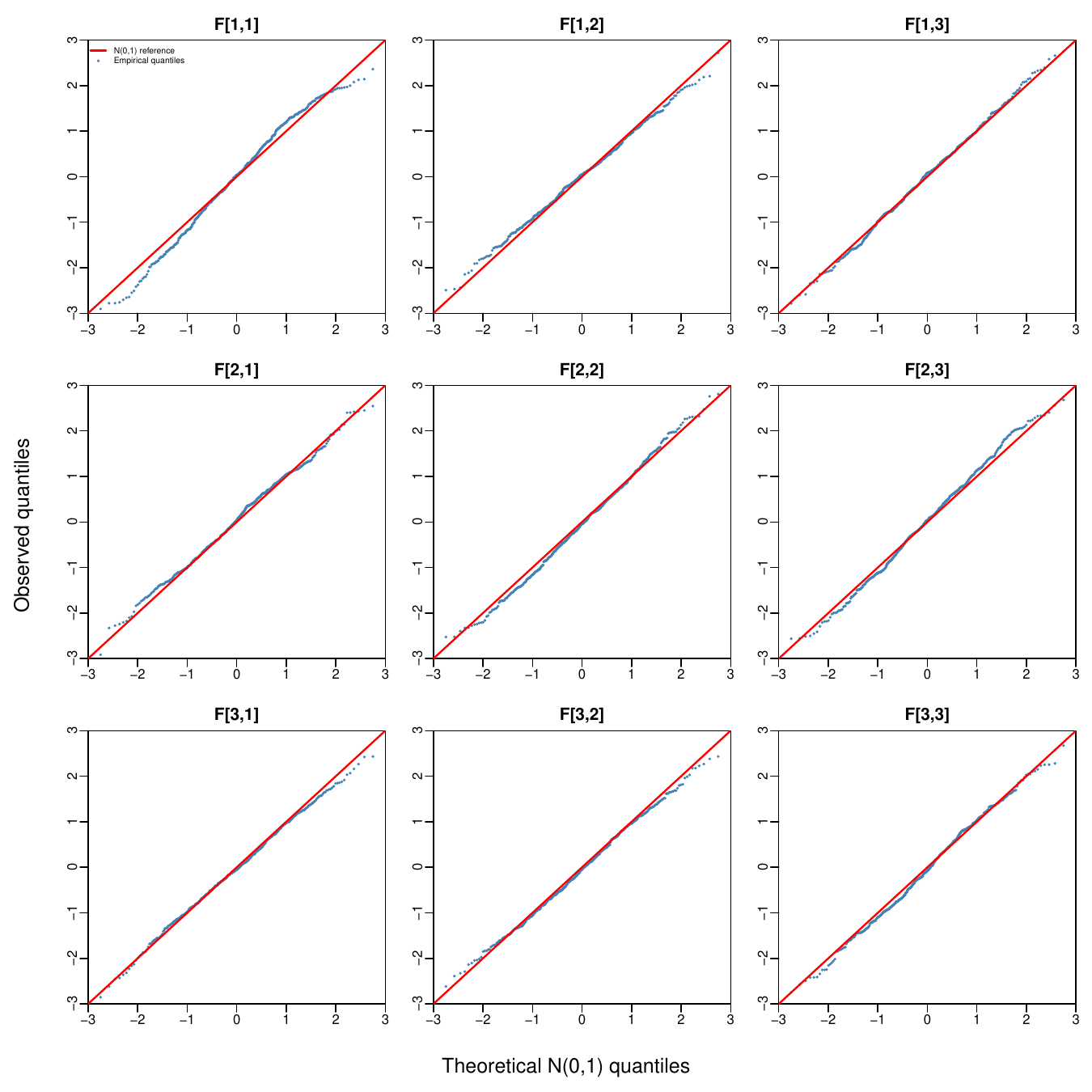}%
  }
  \caption{Inference for $F_t^\sharp$ for (50,50,100) with Setting 1}\label{Figure: inference e1 (50,50,100) asympF}
\end{figure}

\begin{figure}[!htbp]
  \centering
  \makebox[\textwidth][c]{%
    \includegraphics[height=0.42\textheight]{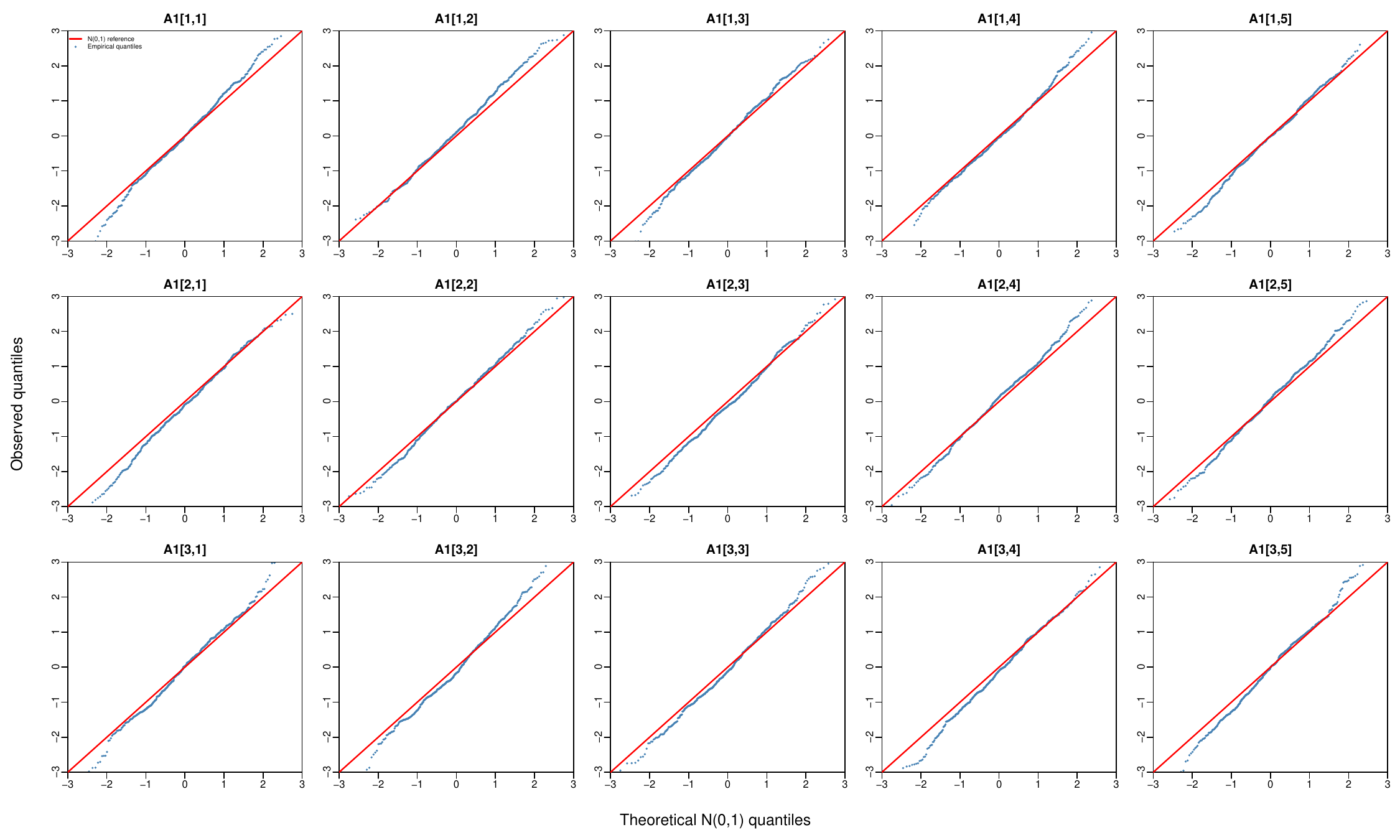}%
  }
  \caption{Inference for $U_{A,1}$ for (50,50,100) with Setting 2}\label{Figure: inference e2 (50,50,100) asymp1}
\end{figure}

\begin{figure}[!htbp]
  \centering
  \makebox[\textwidth][c]{%
    \includegraphics[height=0.42\textheight]{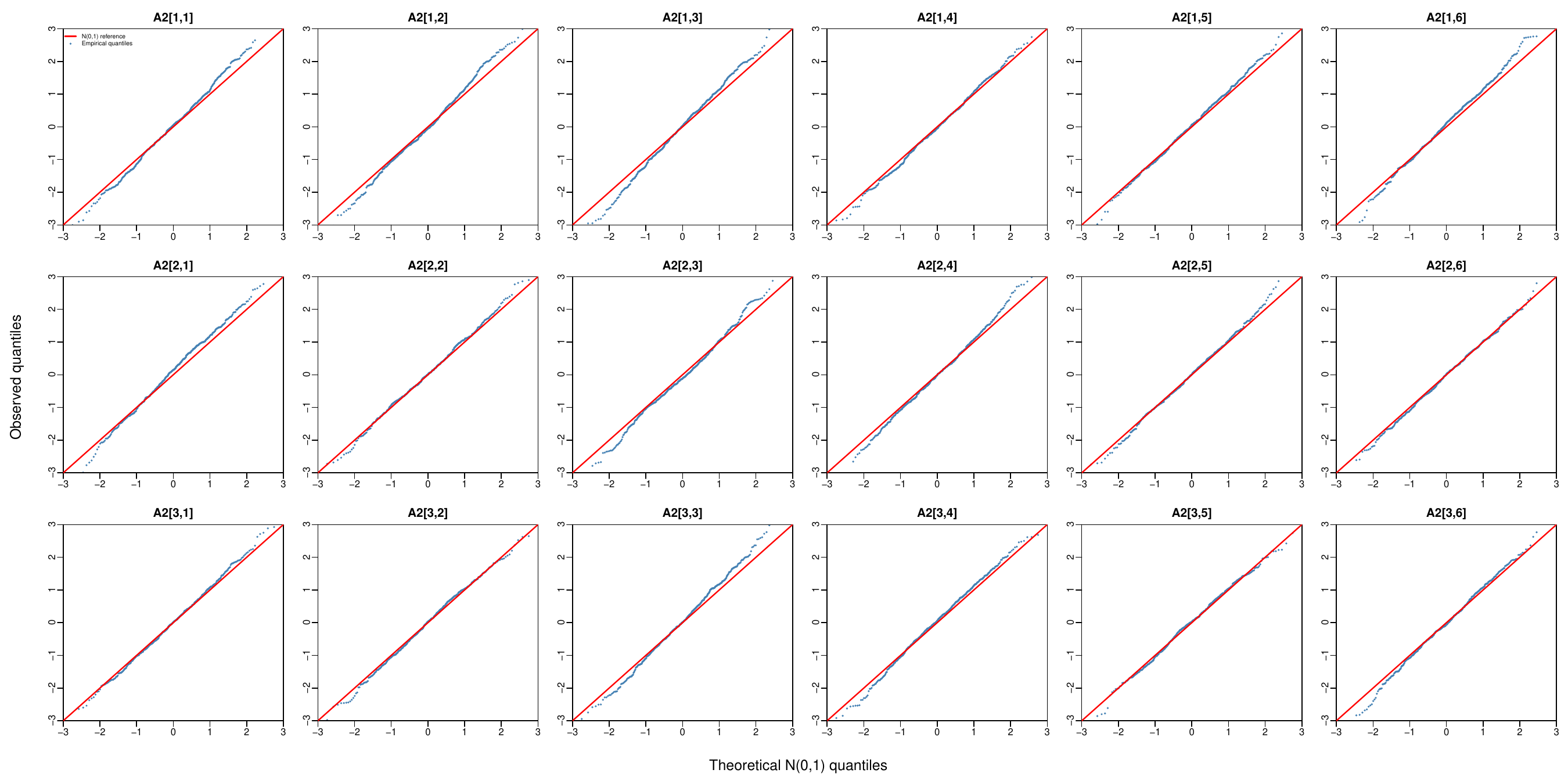}%
  }
  \caption{Inference for $U_{A,2}$ for (50,50,100) with Setting 2}\label{Figure: inference e2 (50,50,100) asymp2}
\end{figure}

\begin{figure}[!htbp]
  \centering
  \makebox[\textwidth][c]{%
    \includegraphics[height=0.42\textheight]{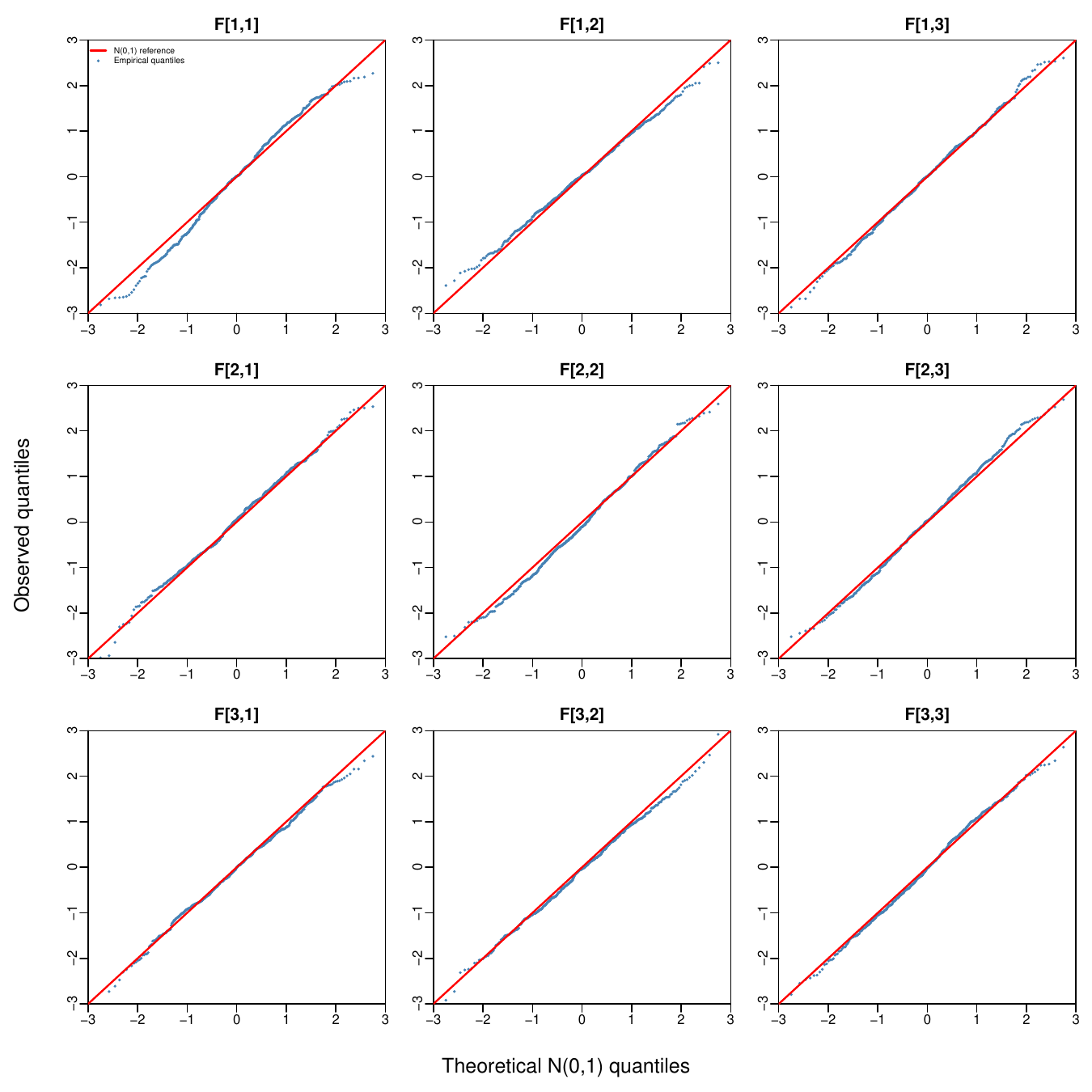}%
  }
  \caption{Inference for $F_t^\sharp$ for (50,50,100) with Setting 2}\label{Figure: inference e2 (50,50,100) asympF}
\end{figure}

\begin{figure}[!htbp]
  \centering
  \makebox[\textwidth][c]{%
    \includegraphics[height=0.42\textheight]{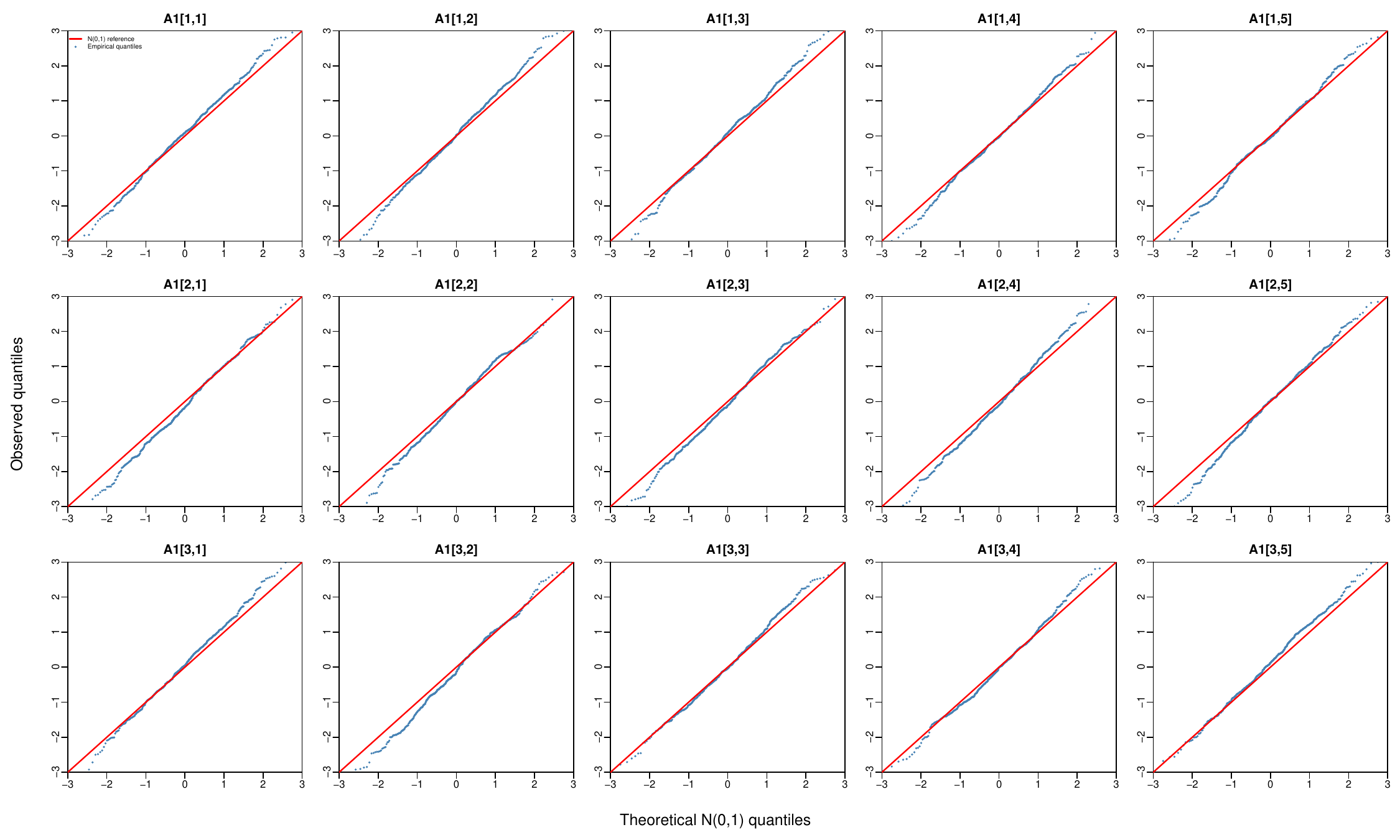}%
  }
  \caption{Inference for $U_{A,1}$ for (50,50,100) with Setting 3}\label{Figure: inference e3 (50,50,100) asymp1}
\end{figure}

\begin{figure}[!htbp]
  \centering
  \makebox[\textwidth][c]{%
    \includegraphics[height=0.42\textheight]{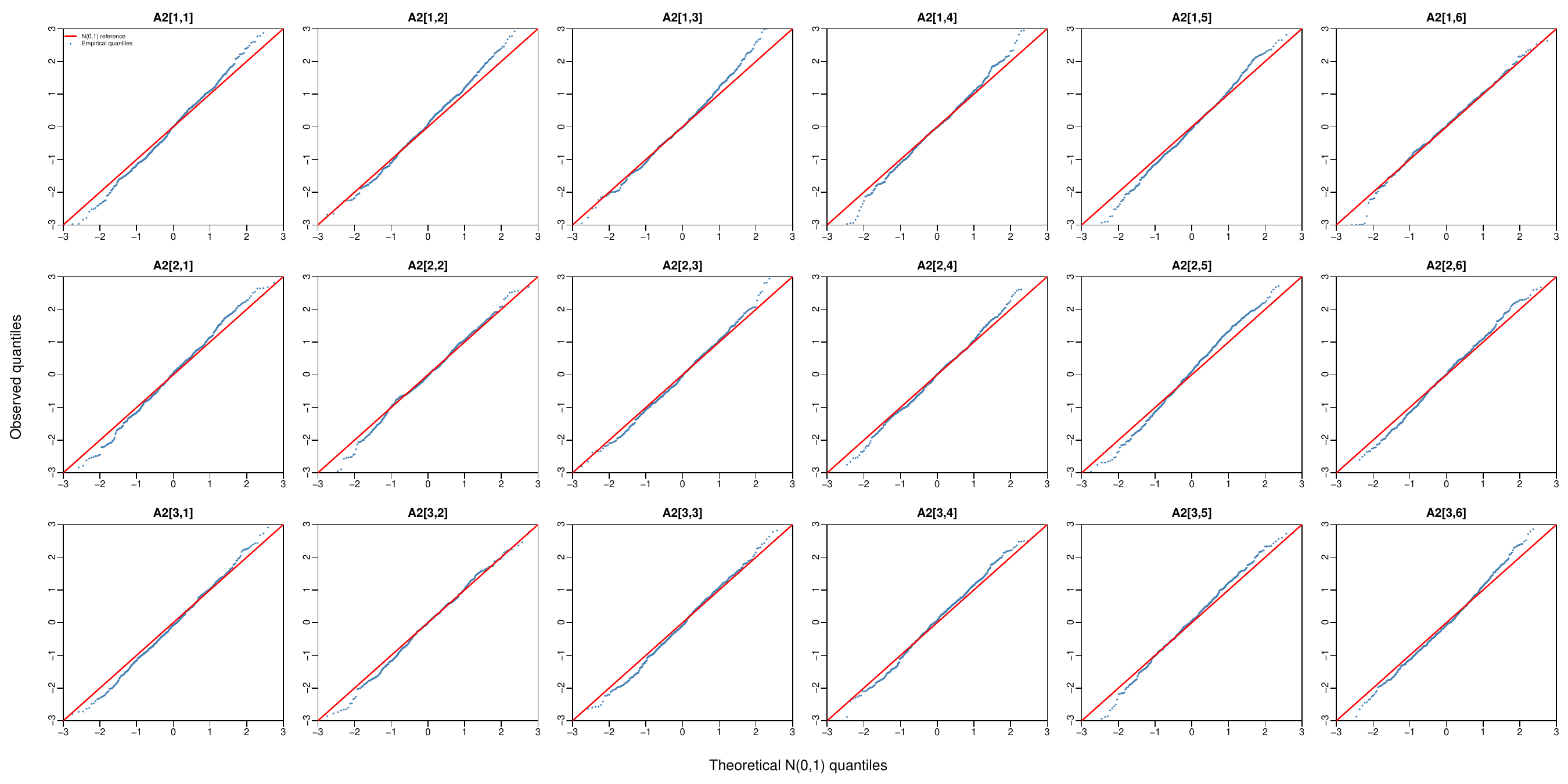}%
  }
  \caption{Inference for $U_{A,2}$ for (50,50,100) with Setting 3}\label{Figure: inference e3 (50,50,100) asymp2}
\end{figure}

\begin{figure}[!htbp]
  \centering
  \makebox[\textwidth][c]{%
    \includegraphics[height=0.42\textheight]{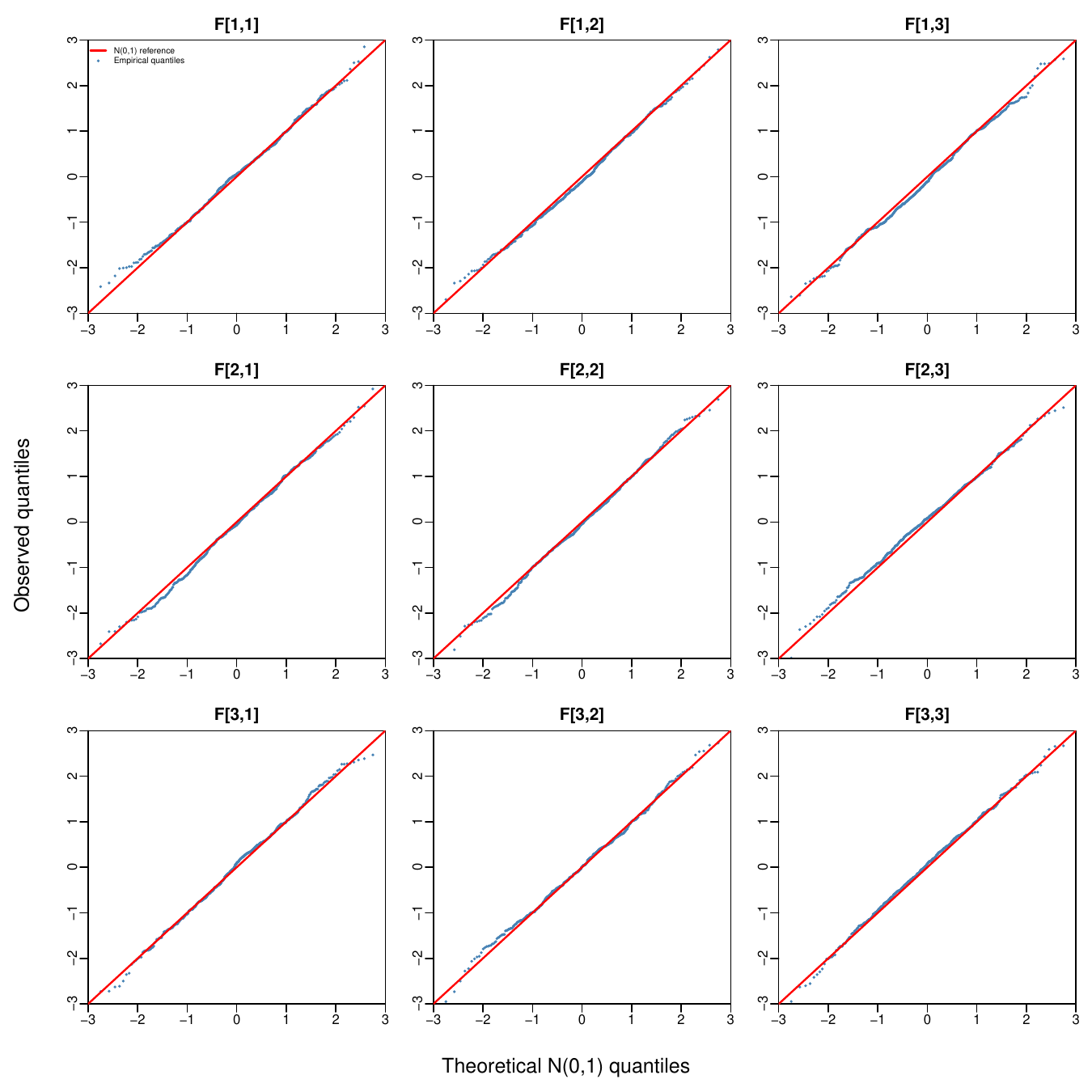}%
  }
  \caption{Inference for $F_t^\sharp$ for (50,50,100) with Setting 3}\label{Figure: inference e3 (50,50,100) asympF}
\end{figure}

\begin{figure}[!htbp]
  \centering
  \makebox[\textwidth][c]{%
    \includegraphics[height=0.42\textheight]{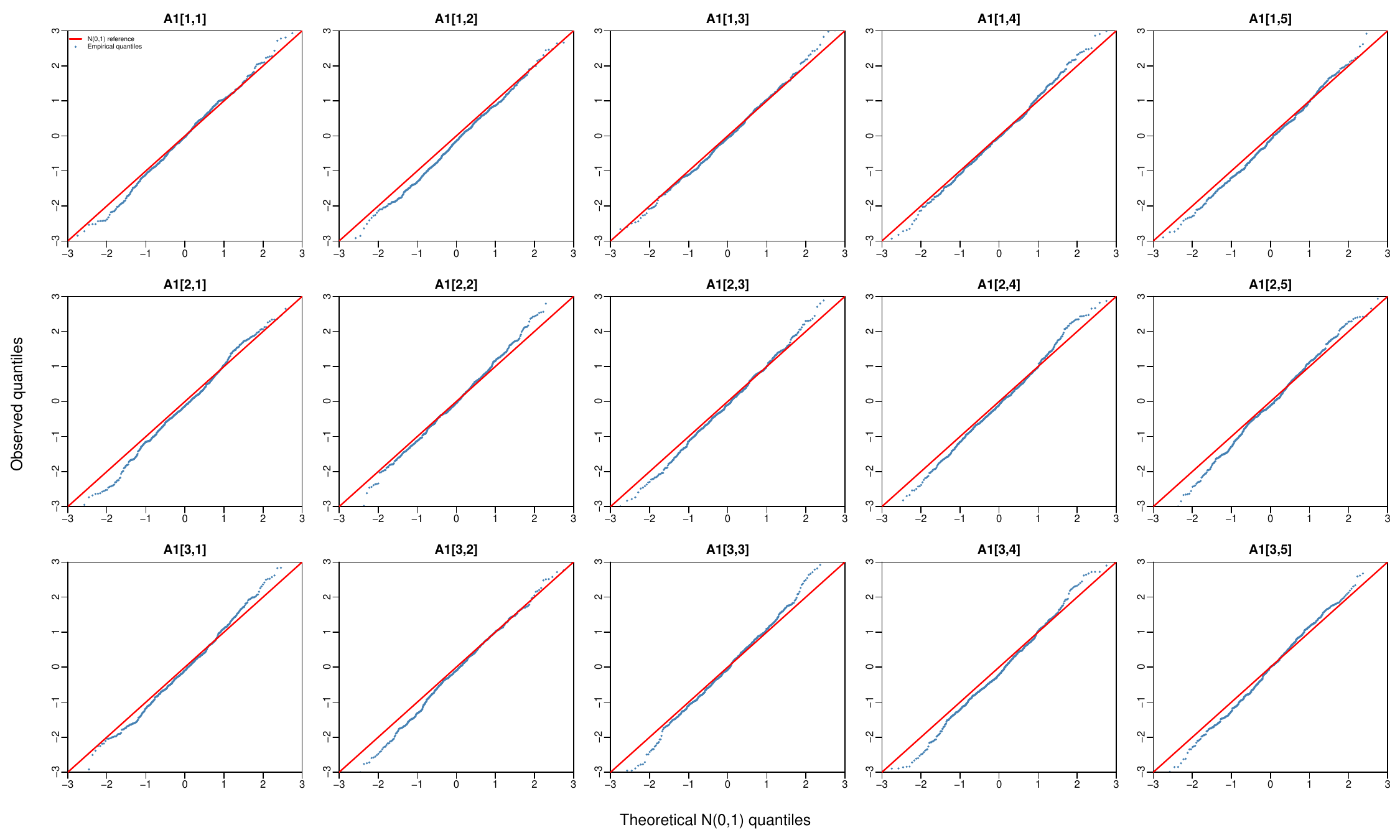}%
  }
  \caption{Inference for $U_{A,1}$ for (50,50,500) with Setting 2}\label{Figure: inference e2 (50,50,500) asymp1}
\end{figure}

\begin{figure}[!htbp]
  \centering
  \makebox[\textwidth][c]{%
    \includegraphics[height=0.42\textheight]{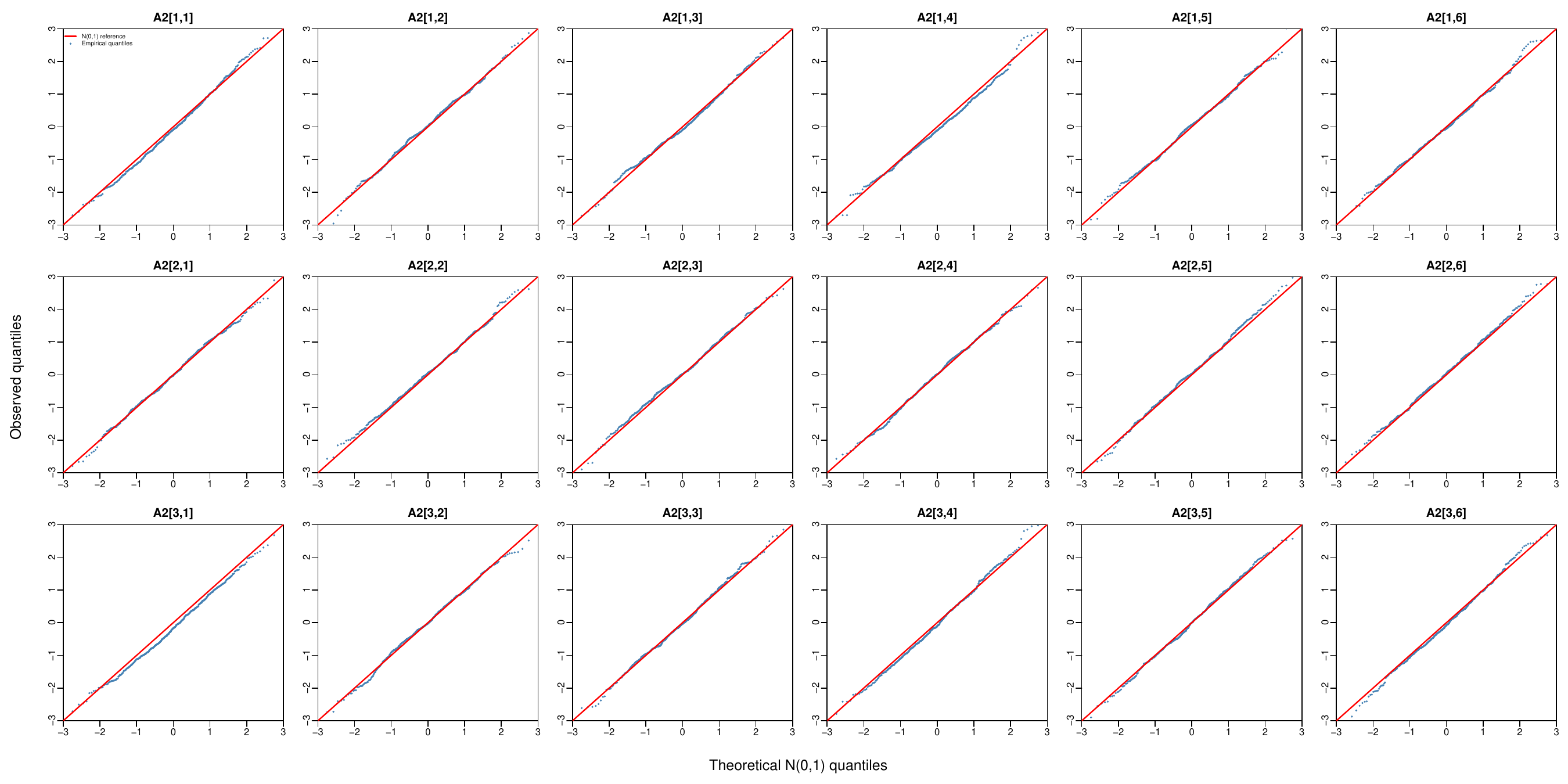}%
  }
  \caption{Inference for $U_{A,2}$ for (50,50,500) with Setting 2}\label{Figure: inference e2 (50,50,500) asymp2}
\end{figure}

\begin{figure}[!htbp]
  \centering
  \makebox[\textwidth][c]{%
    \includegraphics[height=0.42\textheight]{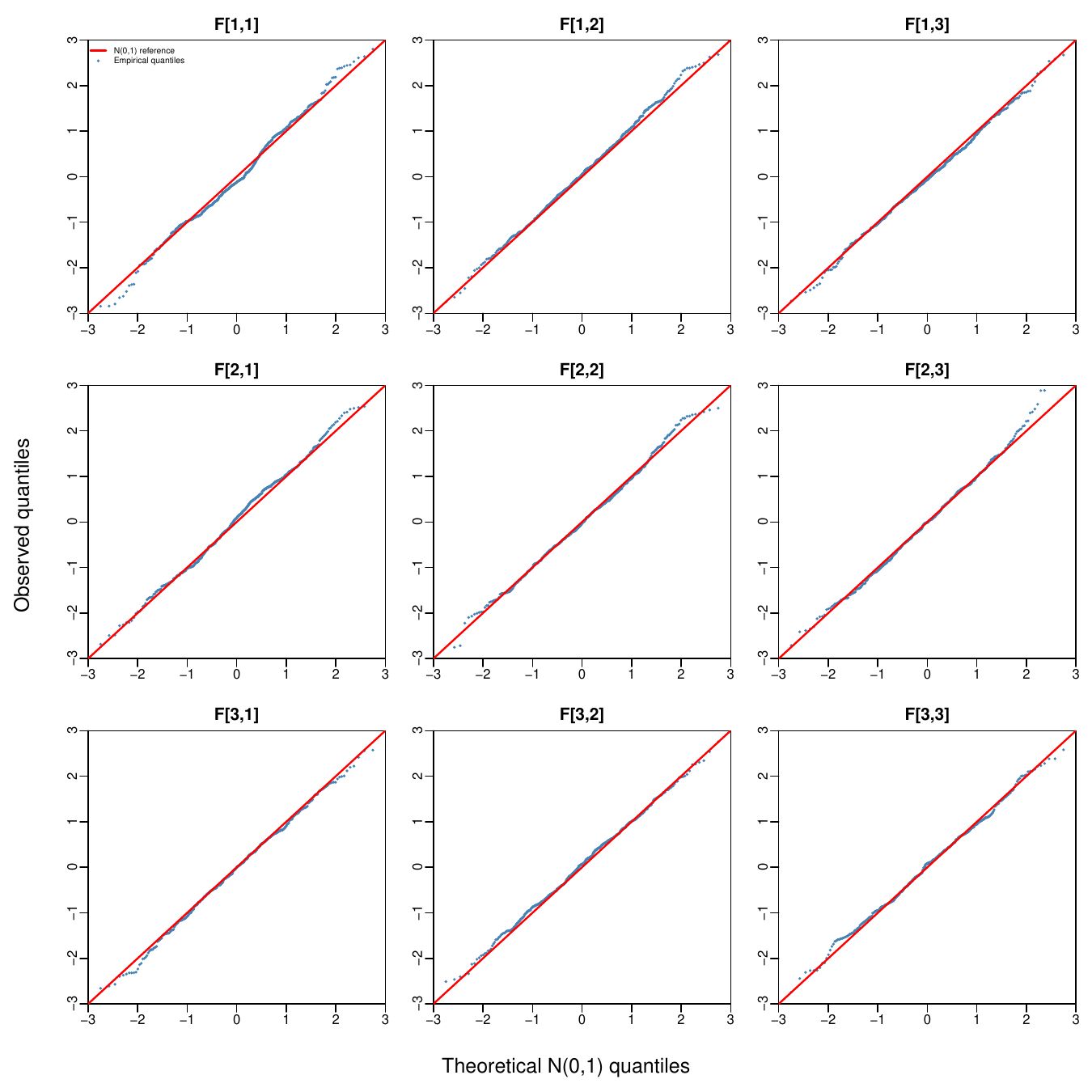}%
  }
  \caption{Inference for $F_t^\sharp$ for (50,50,500) with Setting 2}\label{Figure: inference e2 (50,50,500) asympF}
\end{figure}

\begin{figure}[!htbp]
  \centering
  \makebox[\textwidth][c]{%
    \includegraphics[height=0.42\textheight]{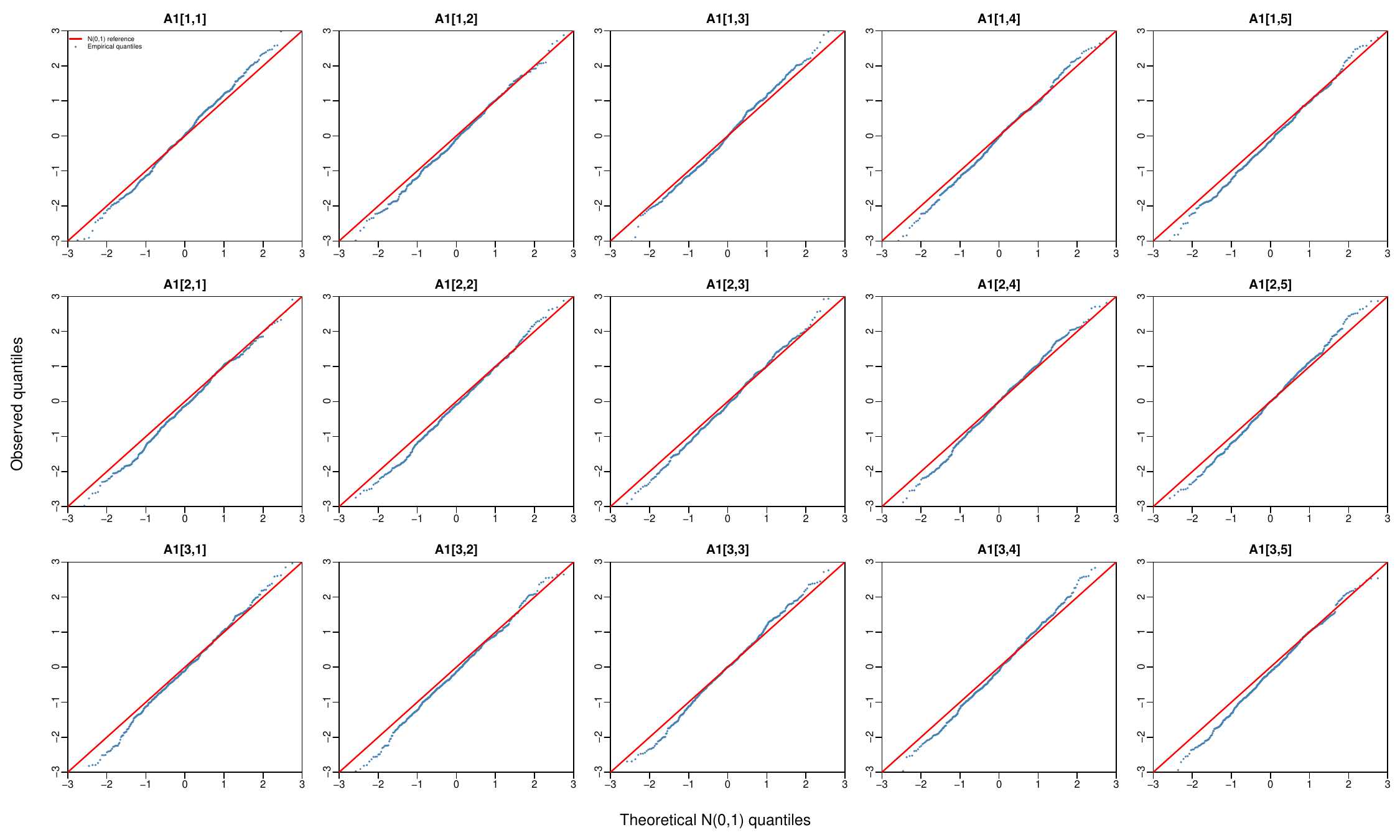}%
  }
  \caption{Inference for $U_{A,1}$ for (50,50,500) with Setting 3}\label{Figure: inference e3 (50,50,500) asymp1}
\end{figure}

\begin{figure}[!htbp]
  \centering
  \makebox[\textwidth][c]{%
    \includegraphics[height=0.42\textheight]{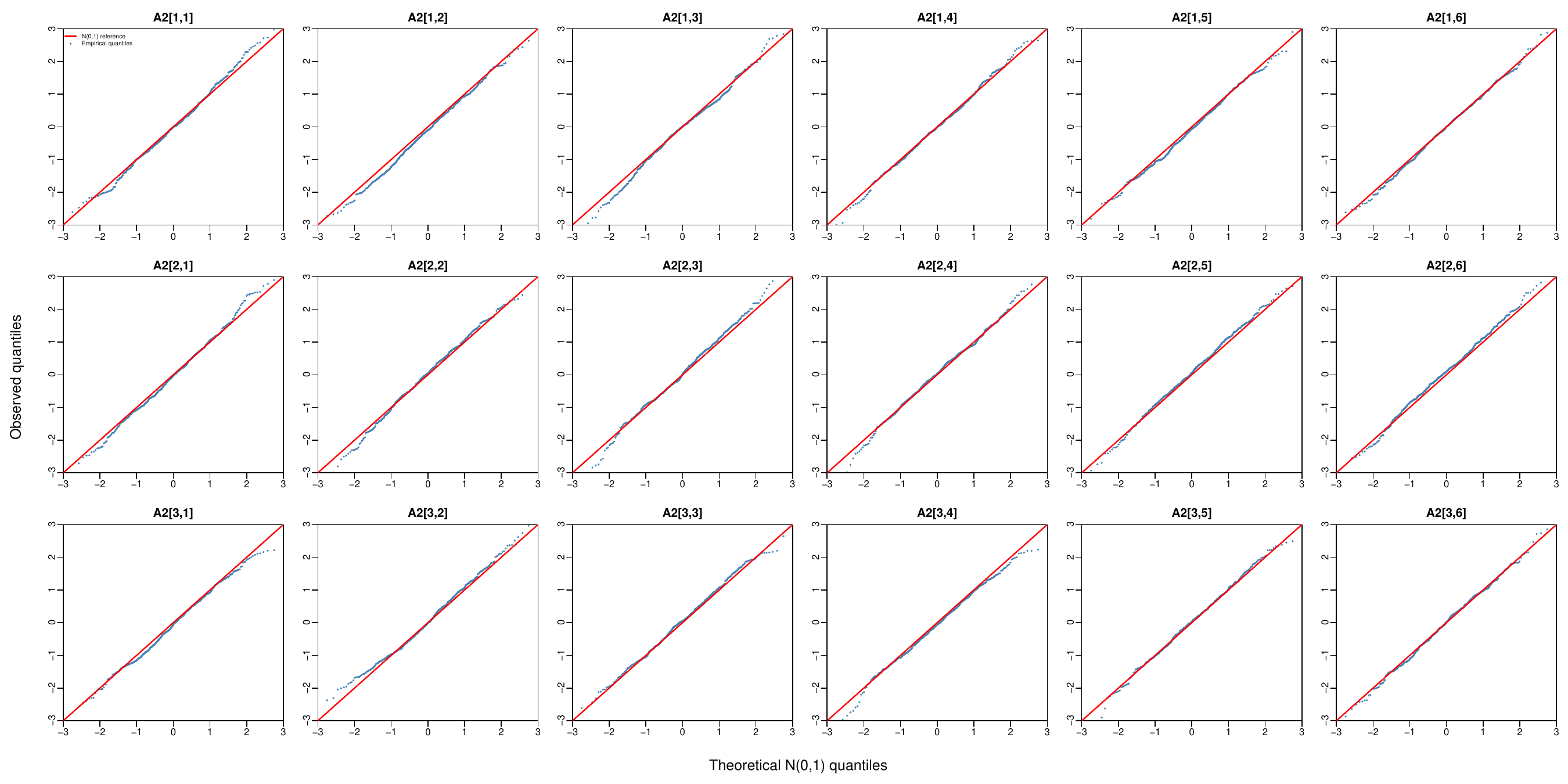}%
  }
  \caption{Inference for $U_{A,2}$ for (50,50,500) with Setting 3}\label{Figure: inference e3 (50,50,500) asymp2}
\end{figure}

\begin{figure}[!htbp]
  \centering
  \makebox[\textwidth][c]{%
    \includegraphics[height=0.42\textheight]{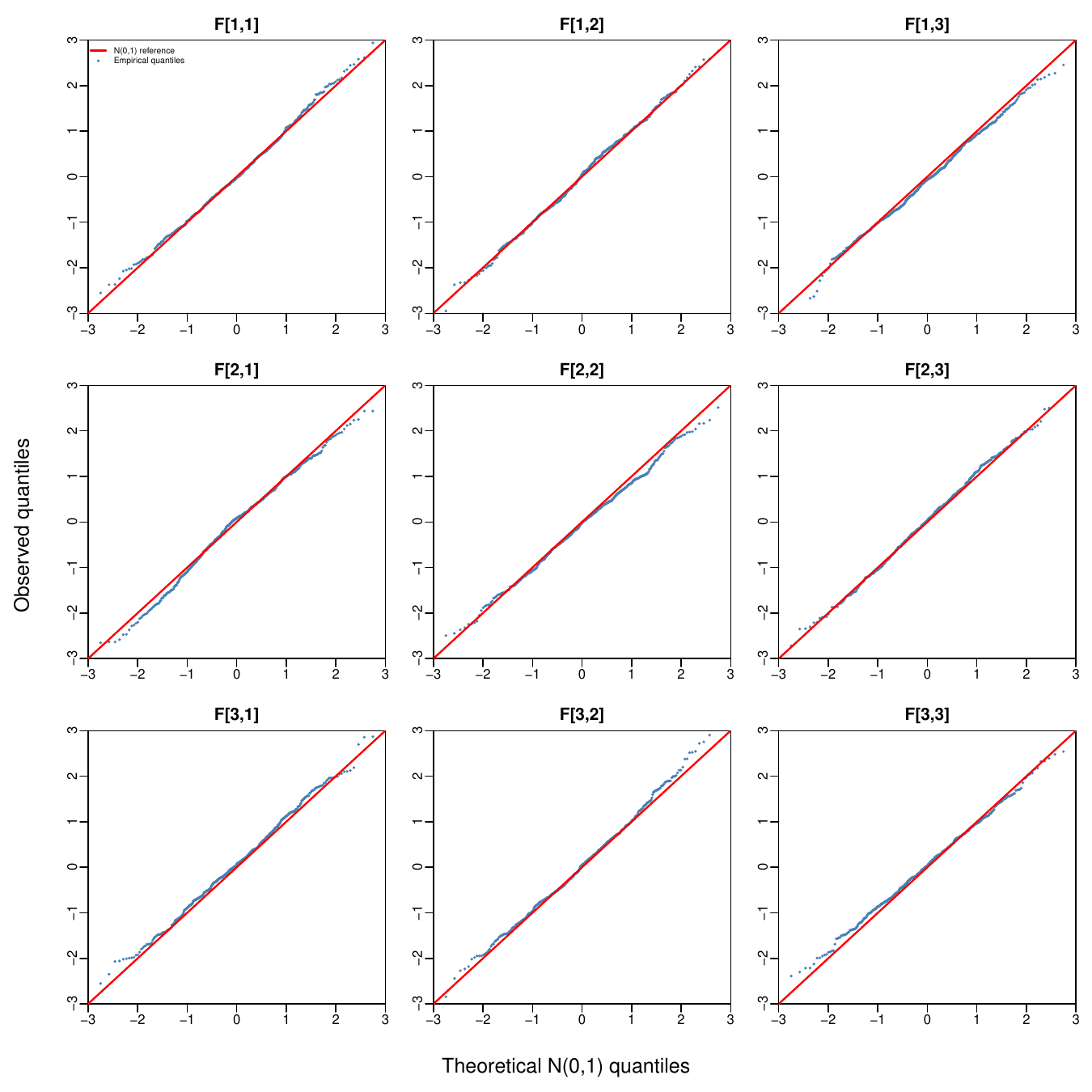}%
  }
  \caption{Inference for $F_t^\sharp$ for (50,50,500) with Setting 3}\label{Figure: inference e3 (50,50,500) asympF}
\end{figure}

\begin{figure}[!htbp]
  \centering
  \makebox[\textwidth][c]{%
    \includegraphics[height=0.42\textheight]{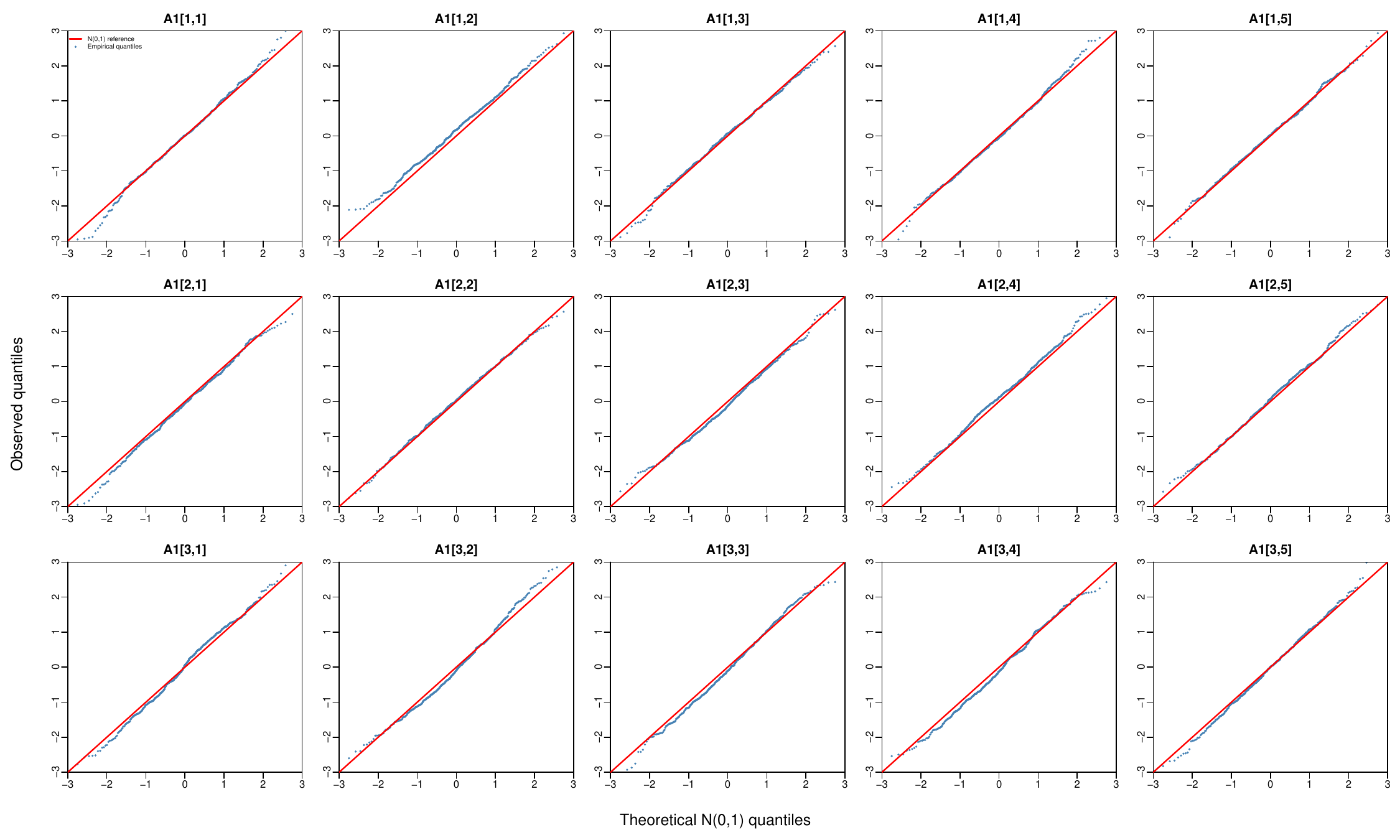}%
  }
  \caption{Inference for $U_{A,1}$ for (50,50,100) with Setting 1 and Weak Factors}\label{Figure: inference e1 (50,50,100) asymp1 weak}
\end{figure}

\begin{figure}[!htbp]
  \centering
  \makebox[\textwidth][c]{%
    \includegraphics[height=0.42\textheight]{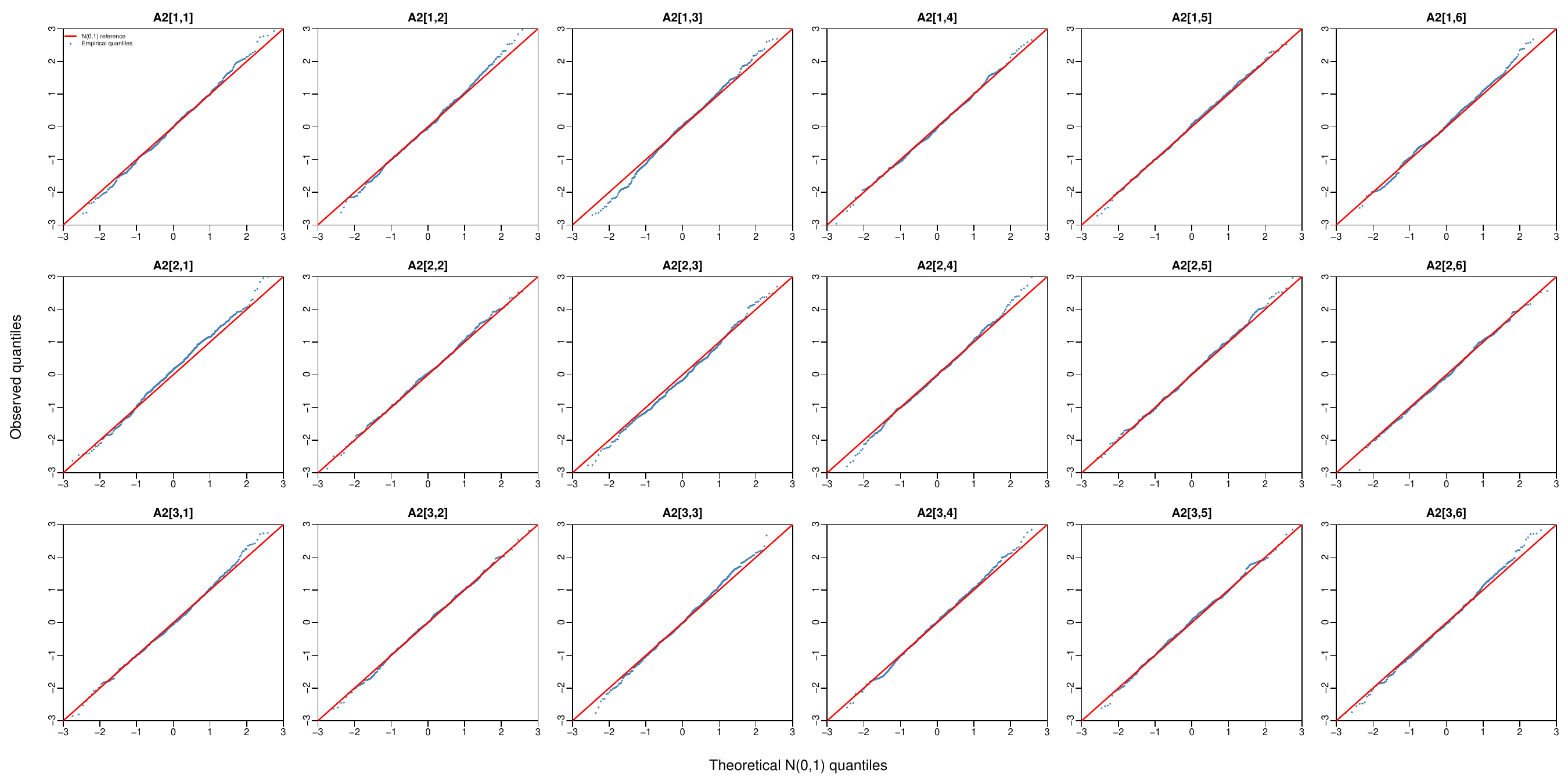}%
  }
  \caption{Inference for $U_{A,2}$ for (50,50,100) with Setting 1 and Weak Factors}\label{Figure: inference e1 (50,50,100) asymp2 weak}
\end{figure}

\begin{figure}[!htbp]
  \centering
  \makebox[\textwidth][c]{%
    \includegraphics[height=0.42\textheight]{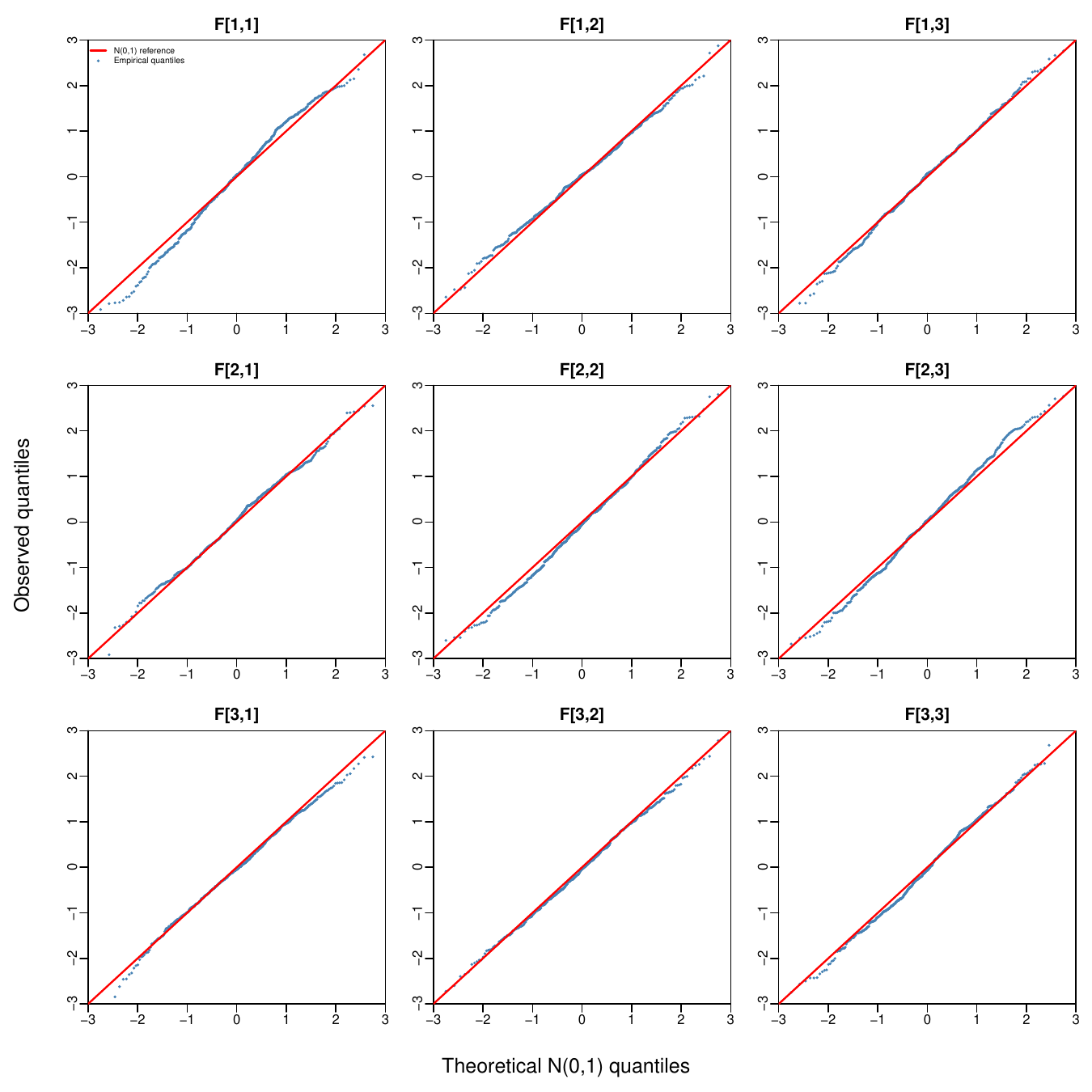}%
  }
  \caption{Inference for $F_t^\sharp$ for (50,50,100) with Setting 1 and Weak Factors}\label{Figure: inference e1 (50,50,100) asympF weak}
\end{figure}

\begin{figure}[!htbp]
  \centering
  \makebox[\textwidth][c]{%
    \includegraphics[height=0.42\textheight]{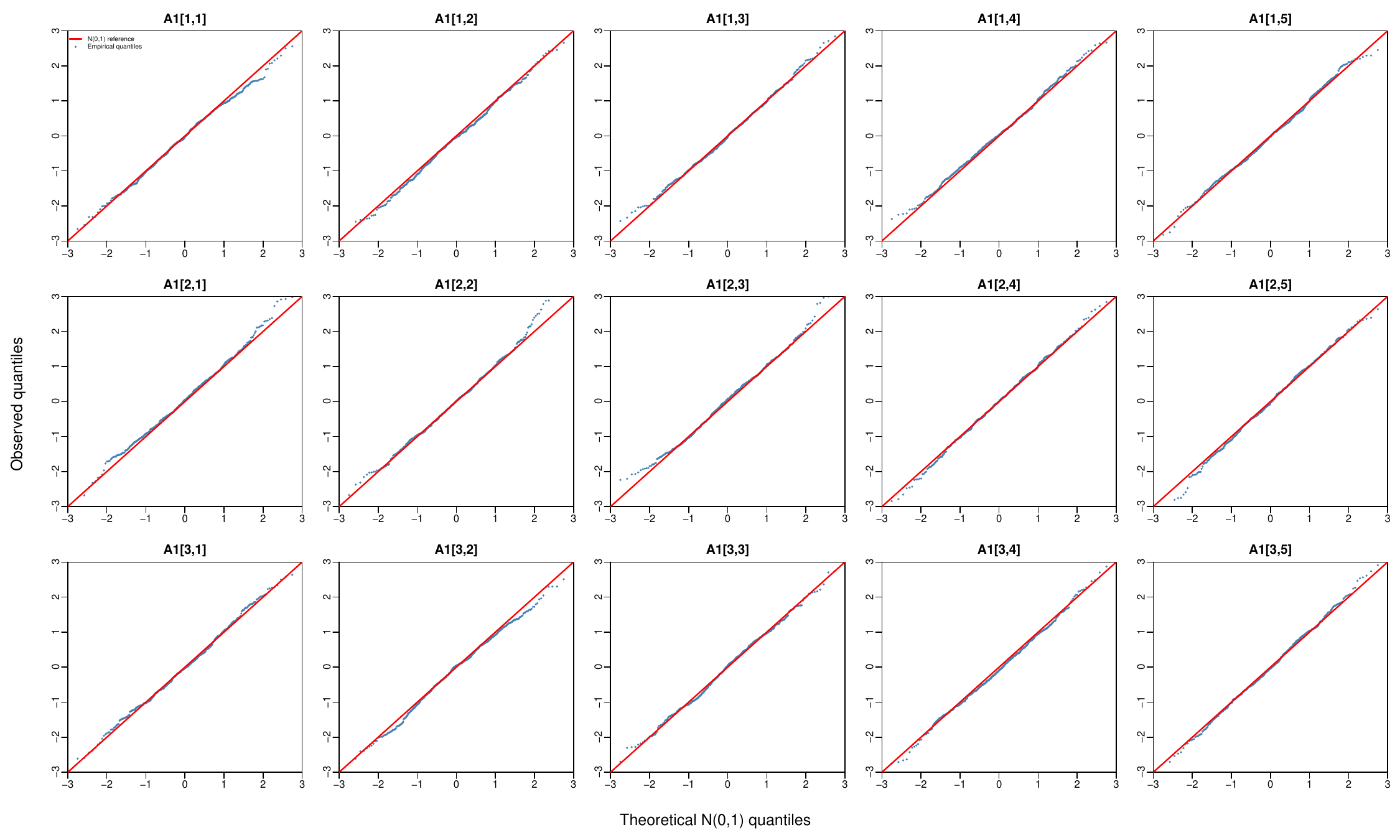}%
  }
  \caption{Inference for $U_{A,1}$ for (50,50,500) with Setting 1 and Weak Factors}\label{Figure: inference e1 (50,50,500) asymp1 weak}
\end{figure}

\begin{figure}[!htbp]
  \centering
  \makebox[\textwidth][c]{%
    \includegraphics[height=0.42\textheight]{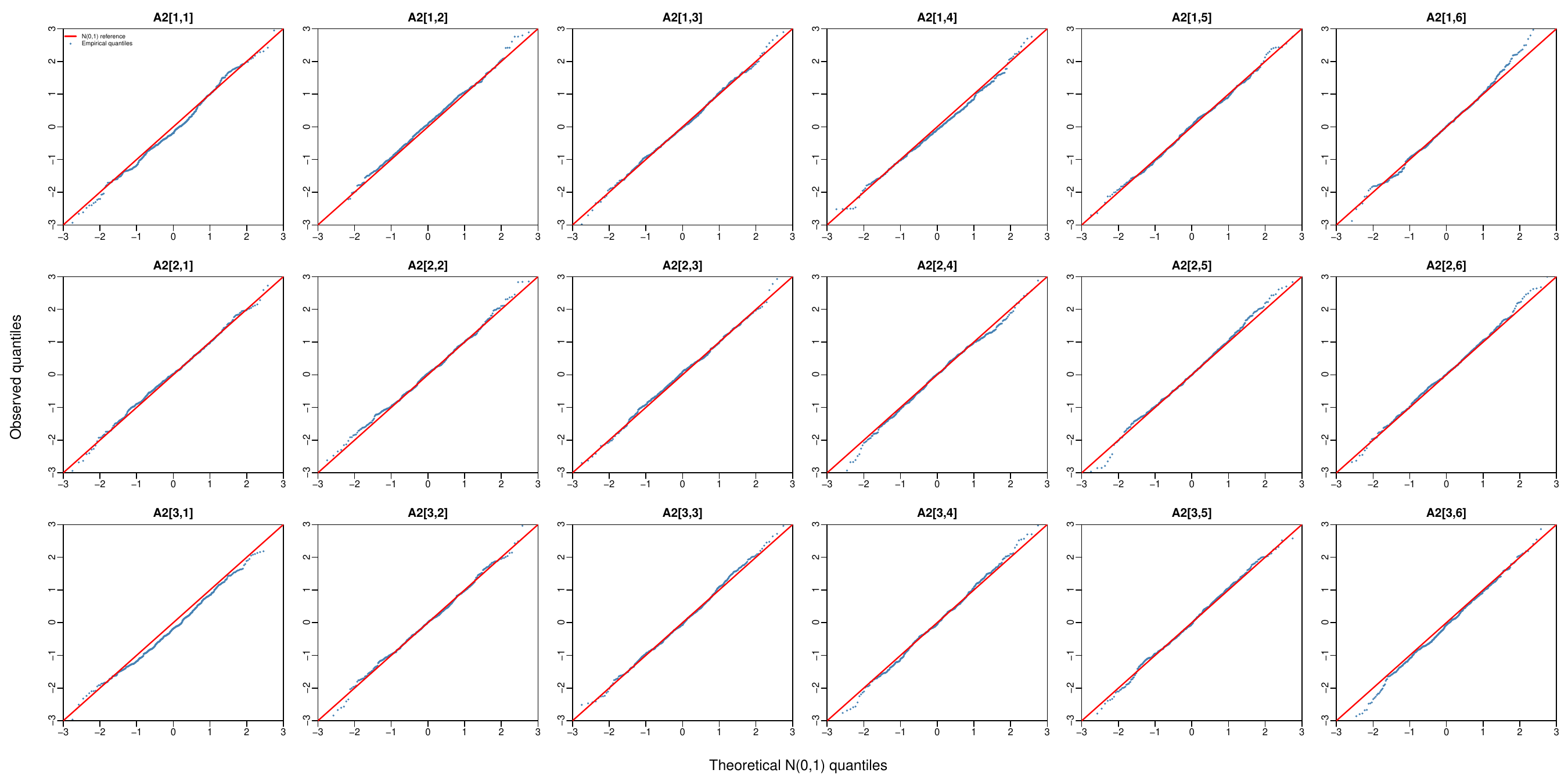}%
  }
  \caption{Inference for $U_{A,2}$ for (50,50,500) with Setting 1 and Weak Factors}\label{Figure: inference e1 (50,50,500) asymp2 weak}
\end{figure}

\begin{figure}[!htbp]
  \centering
  \makebox[\textwidth][c]{%
    \includegraphics[height=0.42\textheight]{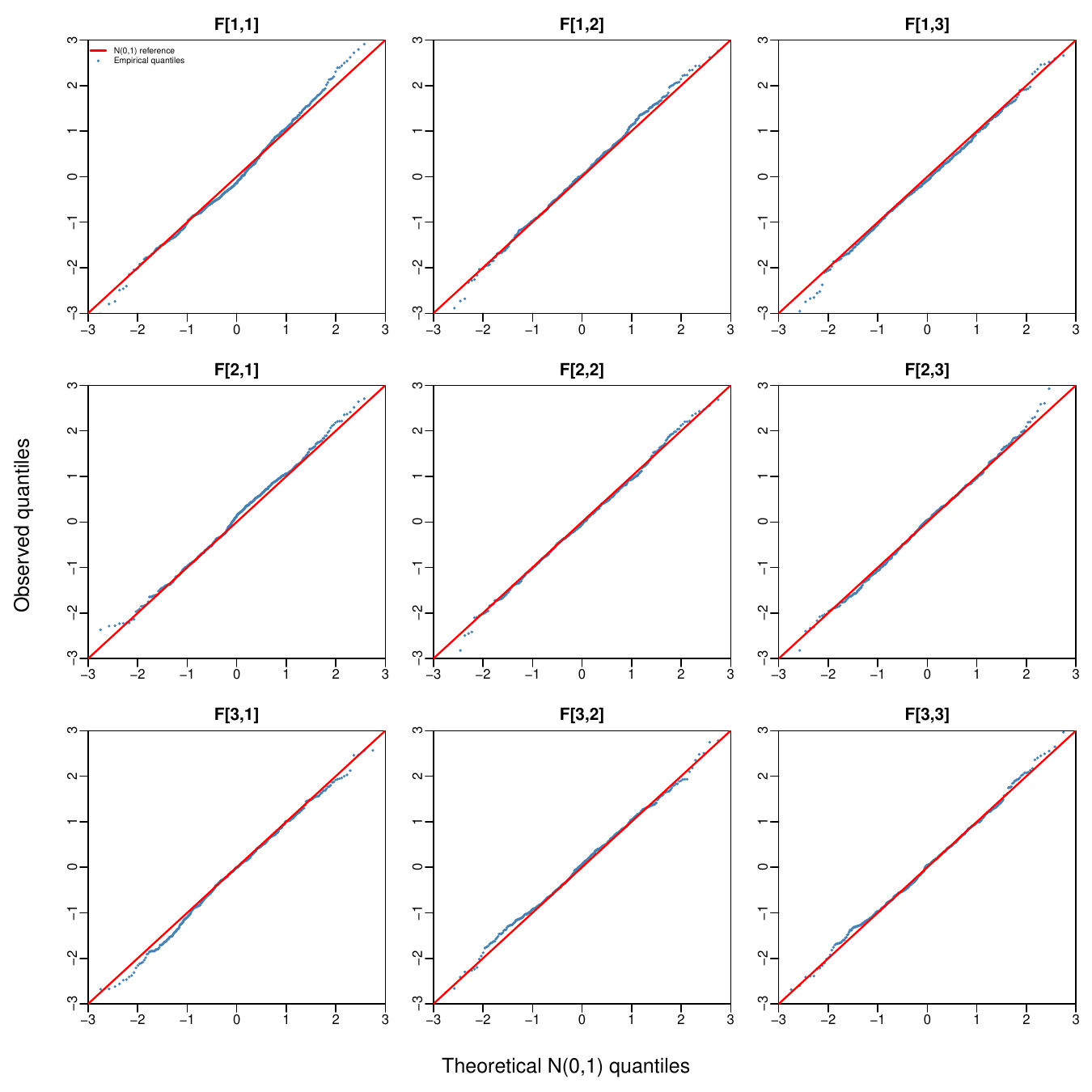}%
  }
  \caption{Inference for $F_t^\sharp$ for (50,50,500) with Setting 1 and Weak Factors}\label{Figure: inference e1 (50,50,500) asympF weak}
\end{figure}
\clearpage

\section{Appendix for Applications}\label{Appendix for empirical}

Table~\ref{Empirical_estimated_factor_stationary} reports unit-root
diagnostics for the four estimated factor entries in each model in Section~\ref{subsec:us export}. The
reported $p$-values are below $0.05$ for all entries of the grouped model
and for three entries of the unrestricted model; the remaining $p$-value
is $0.052$. These diagnostics provide evidence against unit roots in the
estimated factors, which is consistent with the stationarity in
Assumption~\ref{assum:group_factor_tail_uv}.

\begin{table}[H]
\centering
\caption{Phillips--Perron Unit-Root Test}
\label{Empirical_estimated_factor_stationary}
\smalltablesize
\begin{tabular}{l*{4}{r@{\hspace{3pt}}l}}
\hline
                   & \multicolumn{2}{c}{{[}1,1{]}} & \multicolumn{2}{c}{{[}1,2{]}} & \multicolumn{2}{c}{{[}2,1{]}} & \multicolumn{2}{c}{{[}2,2{]}} \\ \hline
\(\hat{F}_t^{ng}\) & \(-\)7.103 & (0.01) & \(-\)3.436 & (0.052) & \(-\)4.417 & (0.01) & \(-\)3.999 & (0.012) \\
\(\hat{F}_t^g\)    & \(-\)7.255 & (0.01) & \(-\)3.606 & (0.036) & \(-\)4.498 & (0.01) & \(-\)4.312 & (0.01)  \\ \hline
\end{tabular}

\vspace{3pt}
\noindent\parbox{0.75\linewidth}{\raggedright\scriptsize
Note: We report the Phillips--Perron statistics and the corresponding \(p\)-values in parentheses for our constrained model (g) and unconstrained model (ng).
}
\end{table}

Table~\ref{table: macro description and trans} lists the ten
macroeconomic indicators used in Section~\ref{subsec:macroeconomic}, with their MEI
codes and transformations. Table~\ref{table: countries and ISO codes} lists
the 14 countries and their ISO codes.

\begin{table}[H]
\centering
\caption{Macroeconomic Indices Description and Transformation}
\label{table: macro description and trans}
\tablesize
\begin{threeparttable}
\begin{tabular}{llll}
\hline
Short name & MEI code & Tran                    & Description                                                                            \\ \hline
CPI:Food   & COICOP01 & \(\Delta GP\) & Consumer Price Index: Food and non-alcoholic beverages. Total. Index 2015=100.         \\
CPI:Ener   & CPGREN01 & \(\Delta GP\) & Consumer Price Index: Fuel, electricity \& gasoline. Total. Index 2015=100.            \\
CPI:Tot    & CPALTT01 & \(\Delta GP\) & Consumer Price Index: All items. Total. Index 2015=100.                                 \\
IR:Long    & IRLTLT01 & \(\Delta\)   & Long-term government bond 10 years. Level, rate or national currency.                  \\
IR:3-mon   & IR3TIB01 & \(\Delta \)   & 3-month or 90-day rates and yields. Interbank rates. Level, rate or national currency. \\
P:TIEC     & PRINTO01 & \(GP\)                      & Total industry excluding construction. Index 2015=100. Seasonally adjusted.             \\
P:TM       & PRMNTO01 & \(GP\)                      & Total manufacturing. Index 2015=100. Seasonally adjusted.                               \\
GDP        & NAEXCP01 & \(GP\)                      & GDP by expenditure. Current price. Level, rate or national currency.                    \\
IT:EX      & XTEMVA01 & \(GP\)                      & Exports value (goods). Total. U.S. dollars. Seasonally adjusted.                        \\
IT:IM      & XTIMVA01 & \(GP\)                      & Imports value (goods). Total.  U.S. dollars. Seasonally adjusted.                       \\ \hline
\end{tabular}
\begin{tablenotes}[flushleft]
\item Note:
We report the detailed description and transformation of macroeconomic indices.
\(\Delta\) denotes the first difference, \(GP\) denotes the growth rate over the previous period.
\end{tablenotes}
\end{threeparttable}
\end{table}

\begin{table}[H]
\centering
\caption{Countries and ISO ALPHA-3 Code}
\label{table: countries and ISO codes}
\smalltablesize
\begin{tabular}{ll|ll}
\hline
Country    & ISO ALPHA-3 Code & Country                  & ISO ALPHA-3 Code \\ \hline
Australia & AUS              & United Kingdom            & GBR              \\
Austria    & AUT              & Ireland                  & IRL              \\
Canada     & CAN              & Netherlands               & NLD              \\
Germany    & DEU              & Norway                   & NOR              \\
Denmark    & DNK              & New Zealand              & NZL              \\
Finland    & FIN              & Sweden                   & SWE              \\
France     & FRA              & United States of America & USA              \\ \hline
\end{tabular}
\end{table}

\clearpage

\section{Proofs of Theorems}\label{supp:proofs}

\subsection{Proof of initialization error rate (Theorem~\ref{thm:initialization_error})}

Theorem~\ref{thm:initialization_error} is a special case of the following theorem.

\begin{theorem}
\label{thm:initialization_error_appendix}
Suppose Assumptions~\ref{assum:group_noise_tail_uv}, \ref{assum:group_factor_tail_uv}, \ref{assum:group_loading_strength} hold.
Then, in an event with probability at least \(1- T^{-c}\), we have
\[
\big\|\widehat U_1^{(0)}\widehat U_1^{(0)\top}-U_1U_1^\top\big\|_{2}
\le C\varepsilon_{1,T}^{(0),\mathrm{app}},
\]
and
\[
\big\|\widehat U_2^{(0)}\widehat U_2^{(0)\top}-U_2U_2^\top\big\|_{2}
\le C\varepsilon_{2,T}^{(0),\mathrm{app}},
\]
where
\begin{align*}
\varepsilon_{1,T}^{(0),\mathrm{app}}
:={}&
(p_1p_2)^{\delta_0/2}
\left\{
\sqrt{\frac{\log\{T(p_1+p_2)\}}{T}}
+
\frac{\{\log\{T(p_1+p_2)\}\}^{1/\vartheta_{fe}}}{T}
\right\}\\
&+
(p_1p_2)^{\delta_0}
\left\{
\sqrt{\frac{\log\{T(p_1+p_2)\}}{T}}
+
\frac{\{\log\{T(p_1+p_2)\}\}^{1/\vartheta_e}}{T}
\right\}
+
\frac{p_2}{(p_1p_2)^{1-\delta_0}},
\\
\varepsilon_{2,T}^{(0),\mathrm{app}}
:={}&
(p_1p_2)^{\delta_0/2}
\left\{
\sqrt{\frac{\log\{T(p_1+p_2)\}}{T}}
+
\frac{\{\log\{T(p_1+p_2)\}\}^{1/\vartheta_{fe}}}{T}
\right\}\\
&+
(p_1p_2)^{\delta_0}
\left\{
\sqrt{\frac{\log\{T(p_1+p_2)\}}{T}}
+
\frac{\{\log\{T(p_1+p_2)\}\}^{1/\vartheta_e}}{T}
\right\}
+
\frac{p_1}{(p_1p_2)^{1-\delta_0}}.
\end{align*}
\end{theorem}

\begin{proof}[Proof of Theorem~\ref{thm:initialization_error_appendix}]
We only prove the upper bound for $\|\widehat U_1^{(0)}\widehat U_1^{(0)\top}-U_1U_1^\top \|_{2}$ and construct the corresponding
mode-1 initialization event. The upper bound for $\|\widehat U_2^{(0)}\widehat U_2^{(0)\top}-U_2U_2^\top\|_{2}$ can be derived in a similar way.

Recall that $X_t=LF_tR^\top+E_t$. Define $M_1:=\frac1{T}\sum_{t=1}^{T} X_tX_t^\top$. Then
\begin{align*}
M_1 &= \frac1T \sum_{t=1}^T LF_tR^\top RF_t^\top L^\top + \frac1T \sum_{t=1}^T LF_tR^\top E_t^\top
+ \frac1T \sum_{t=1}^T E_tRF_t^\top L^\top + \frac1T \sum_{t=1}^T E_tE_t^\top \\
&= L \Omega_1 L^\top + I_{FE}+\Sigma_{E,1} + I_E,
\end{align*}
where
\begin{align*}
\Omega_1 &:=
\frac1{T}\sum_{t=1}^{T}
F_tR^\top RF_t^\top \in\R^{r_1\times r_1},\\
I_{FE}
&:=
\frac1{T}\sum_{t=1}^{T}
\Big(
LF_tR^\top E_t^\top+E_tRF_t^\top L^\top
\Big),\\
I_E
&:=
\frac1{T}\sum_{t=1}^{T}
\Big(
E_tE_t^\top-\E(E_tE_t^\top)
\Big), \\
\Sigma_{E,1}&:=\E(E_tE_t^\top)\in\R^{p_1\times p_1}.
\end{align*}
The target is $U_1={\rm LSVD}_{r_1}(L)$, equivalently the column space of the signal matrix $S_1:=L\Omega_1L^\top$ while $I_{FE},\Sigma_{E,1}, I_E$ can be viewed as perturbation terms.

\medskip
\noindent
\emph{Bounds for \(\Omega_1\).}
Since $\sigma_{r_2}^2(R)I_{r_2}\preceq R^\top R\preceq \|R\|_2^2I_{r_2}$ and \(B\mapsto\E(F_tBF_t^\top)\) is a positive linear map,
\[
\sigma_{r_2}^2(R)\E(F_tF_t^\top)
\preceq
\E\Omega_1
\preceq
\|R\|_2^2\E(F_tF_t^\top).
\]
Combining these inequalities with
\eqref{eq:factor_mode1_second_moment} gives
\begin{equation}
\label{eq:Omega1_bounds}
r_2\underline\sigma_F^2\sigma_{r_2}^2(R)
\le
\lambda_{\min}(\E \Omega_1)
\le
\lambda_{\max}(\E \Omega_1)
\le
r_2\overline\sigma_F^2\|R\|_2^2.
\end{equation}
Write $I_F = \frac1{T} L\Big(\sum_{t=1}^{T}(F_tW_RF_t^\top-\E[F_tW_RF_t^\top])\Big)L^\top$
with \(W_R:=R^\top R\in\R^{r_2\times r_2}\). Then
\begin{equation}
\label{eq:TF_reduce}
\|I_F\|_{2}
\le \|L\|_{2}^2\cdot
\frac{1}{T}
\left\|
\sum_{t=1}^{T}\big(F_tW_RF_t^\top-\E(F_tW_RF_t^\top)\big)
\right\|_{2}.
\end{equation}
Applying Lemma~\ref{lem:conc_UA_FR} with \(U_A=I_{r_1}\) and \(W_R=R^\top R\) with $\|W_R\|_{2}=\|R\|_{2}^2$, for all \(x\ge 0\),
\[
\begin{aligned}
&\mathbb P\!\left(
\left\|
\sum_{t=1}^{T}\big(F_tW_RF_t^\top-\E(F_tW_RF_t^\top)\big)
\right\|_{2} \ge
C
\|R\|_{2}^2r_2^{2/\vartheta_{0f}}x
\right)\\
&\quad\le
7^{r_1}\Big(
T\exp(-cx^{\vartheta_f})
+
\exp(-cx^2/T)
\Big).
\end{aligned}
\]
Set $x\asymp (r_1+\log T)^{1/\vartheta_f}+\sqrt{T(r_1+\log T)}$. Then, in an event $\cE_{F,1}$ with probability at least $1-T^{-c}$,
\[
\left\|
\sum_{t=1}^{T}\big(F_tW_RF_t^\top-\E(F_tW_RF_t^\top)\big)
\right\|_{2}
\le
C \|R\|_{2}^2r_2^{2/\vartheta_{0f}}
\Big( (r_1+\log T)^{1/\vartheta_f}+\sqrt{T(r_1+\log T)}  \Big).
\]
Substituting into \eqref{eq:TF_reduce} yields
\begin{equation}
\label{eq:TF_bound}
\|I_F\|_{2}
\le
C \|L\|_{2}^2 \|R\|_{2}^2r_2^{2/\vartheta_{0f}}
\left(
\sqrt{\frac{r_1+\log T }{T}}
+
\frac{(r_1+\log T )^{1/\vartheta_f}}{T}
\right),
\end{equation}
with probability at least \(1-T^{-c}\).
By Assumption~\ref{assum:group_loading_strength},
\(
\|L\|_{2}^2\|R\|_{2}^2\lesssim (p_1p_2)^{1-\delta_0},
\)
so \eqref{eq:TF_bound} leads to
\begin{equation}
\label{eq:IF_bound_init_scaled}
\|I_F\|_{2}
\le C (p_1p_2)^{1-\delta_0}r_2^{2/\vartheta_{0f}}
\left(
\sqrt{\frac{r_1+\log T}{T}}
+
\frac{(r_1+\log T )^{1/\vartheta_f}}{T}
\right).
\end{equation}
By \eqref{eq:Omega1_bounds} and
Assumption~\ref{assum:group_loading_strength},
\begin{align*}
\lambda_{r_1}\!\left(L(\E\Omega_1)L^\top\right)
&\ge
\sigma_{r_1}^2(L)\lambda_{\min}(\E\Omega_1)
\ge
\underline\sigma_F^2r_2
\sigma_{r_1}^2(L)\sigma_{r_2}^2(R)
\ge
c r_2(p_1p_2)^{1-\delta_0}
\end{align*}
for some constant \(c>0\).

On the event $\cE_{F,1}$ on which \eqref{eq:IF_bound_init_scaled} holds,
\[
\|I_F\|_2
\le
\frac{c}{2} r_2(p_1p_2)^{1-\delta_0}.
\]
Since $L\Omega_1L^\top=L(\E\Omega_1)L^\top+I_F$,
Weyl's inequality gives
\begin{align*}
\lambda_{r_1}(L\Omega_1L^\top)
&\ge
\lambda_{r_1}\!\left(L(\E\Omega_1)L^\top\right)-\|I_F\|_2
\ge
\frac{c}{2} r_2(p_1p_2)^{1-\delta_0}.
\end{align*}

\medskip
\noindent
\emph{Bounds for \(\Sigma_{E,1}\).}
Fix \(u\in\mathbb S^{p_1-1}\). Then
\(
u^\top\Sigma_{E,1}u
=
\E\|E_t^\top u\|_2^2
=
\sum_{j=1}^{p_2}\E(u^\top E_te_j)^2.
\)
By Assumption~\ref{assum:group_noise_tail_uv},
\(
\E(u^\top E_te_j)^2\le \overline\sigma_E^2
\)
for all
\(
u\in\mathbb S^{p_1-1},\ j\in[p_2].
\)
Therefore
\(
u^\top\Sigma_{E,1}u\le p_2\overline\sigma_E^2,
\)
and hence
\begin{equation}
\|\Sigma_{E,1}\|_{2}\le p_2\overline\sigma_E^2.
\end{equation}

\medskip
\noindent
\emph{Bounds for \(I_{FE}\).}
By Assumption~\ref{assum:group_noise_tail_uv}, \(\E(E_t)=0\) and \(E_t\) is independent of \(F_t\),
\[
\E\!\big[LF_tR^\top E_t^\top\big]
=
L\,\E\!\big[F_tR^\top \E(E_t^\top\mid F_t)\big]
=
0,
\]
and similarly \(\E(E_tRF_t^\top L^\top)=0\).
Set $S_T:=\sum_{t=1}^{T}(LF_tR^\top E_t^\top+E_tRF_t^\top L^\top)$, so $I_{FE}=S_T/T$. Apply Lemma~\ref{lem:cross_LFRtEt_entrywise_uniform} with
\(U_A=I_{p_1}\), \(W=I_{p_2}\), and \(x\asymp \log T\). As
\(\|L\|_{2}\|R\|_{2}\lesssim (p_1p_2)^{(1-\delta_0)/2}\), which follows from Assumption~\ref{assum:group_loading_strength}, we obtain, in an event $\cE_{FE,1}$ with probability at least $1-T^{-c}$,
\begin{equation}
\label{eq:IFE_bound_init_rank_explicit}
\|I_{FE}\|_{2}
\le
C r_2\sqrt{r_1}\,
(p_1p_2)^{1-\delta_0/2}
\left(
\sqrt{\frac{\log\{T(p_1+p_2)\}}{T}}
+
\frac{\{\log\{T(p_1+p_2)\}\}^{1/\vartheta_{fe}}}{T}
\right).
\end{equation}

\medskip
\noindent
\emph{Bounds for \(I_E\).}
Apply Lemma~\ref{lem:conc_noise_cov_entrywise_identity_lowrank} with
\(W=I_{p_2}\) and \(x\asymp \log T\). Then, in an event $\cE_{E,1}$ with probability at least $1-T^{-c}$,
\begin{equation}
\label{eq:IE_bound_init_rank_explicit}
\|I_E\|_{2}
\le
C p_1p_2
\left(
\sqrt{\frac{\log\{T(p_1+p_2)\}}{T}}
+
\frac{\{\log\{T(p_1+p_2)\}\}^{1/\vartheta_e}}{T}
\right).
\end{equation}

\medskip
Thus, on the event $\cE_{F,1}\cap\cE_{FE,1}\cap\cE_{E,1}$ with probability at least $1-T^{-c}$, the Davis--Kahan \(\sin\Theta\) theorem \citep{davis1970rotation,yu2015useful} gives
\begin{align}
&\big\|\widehat U_1^{(0)}\widehat U_1^{(0)\top}-U_1U_1^\top\big\|_{2}\notag\\
&\le C\frac{\|I_{FE}+I_{E}+\Sigma_{E,1}\|_2 }{\lambda_{r_1}(L\Omega_1L^\top)}\notag\\
&\le
C\Bigg[
\sqrt r\,(p_1p_2)^{\delta_0/2}
\left(
\sqrt{\frac{\log\{T(p_1+p_2)\}}{T}}
+\frac{\{\log\{T(p_1+p_2)\}\}^{1/\vartheta_{fe}}}{T}
\right) \notag\\
&\quad+
\frac{1}{r_2}
(p_1p_2)^{\delta_0}
\left(
\sqrt{\frac{\log\{T(p_1+p_2)\}}{T}}
+\frac{\{\log\{T(p_1+p_2)\}\}^{1/\vartheta_e}}{T}
\right)
+
\frac{1}{r_2}
\frac{p_2}{(p_1p_2)^{1-\delta_0}}
\Bigg].
\end{align}
This proves the \(U_1\) bound in
Theorem~\ref{thm:initialization_error_appendix}.

\end{proof}

\subsection{Proof of iterative projection error rate (Theorem~\ref{thm:iterative_projection_recursion_rate})}

Define
\begin{align*}
\tilde\varepsilon_{1,T}^{\mathrm{app}}
:={}&
(p_1p_2)^{\delta_0/2}
\left\{\sqrt{\frac{\log\{T(p_1+p_2)\}}{T}}
+\frac{\{\log\{T(p_1+p_2)\}\}^{1/\vartheta_{fe}}}{T}\right\}\\
&+
(p_1p_2)^{\delta_0}
\left\{\sqrt{\frac{\log\{T(p_1+p_2)\}}{T}}
+\frac{\{\log\{T(p_1+p_2)\}\}^{1/\vartheta_e}}{T}\right\}
+
\frac{1}{(p_1p_2)^{1-\delta_0}},
\\
\tilde\varepsilon_{2,T}^{\mathrm{app}}
:={}&
(p_1p_2)^{\delta_0/2}
\left\{\sqrt{\frac{\log\{T(p_1+p_2)\}}{T}}
+\frac{\{\log\{T(p_1+p_2)\}\}^{1/\vartheta_{fe}}}{T}\right\}\\
&+
(p_1p_2)^{\delta_0}
\left\{\sqrt{\frac{\log\{T(p_1+p_2)\}}{T}}
+\frac{\{\log\{T(p_1+p_2)\}\}^{1/\vartheta_e}}{T}\right\}
+
\frac{1}{(p_1p_2)^{1-\delta_0}},
\\
\varepsilon_{1,T}^{\mathrm{app}}
:={}&
\frac{p_1^{1/2}}{(p_1p_2)^{(1-\delta_0)/2}}
\left\{\sqrt{\frac{\log\{T(p_1+p_2)\}}{T}}
+\frac{\{\log\{T(p_1+p_2)\}\}^{1/\vartheta_{fe}}}{T}\right\}\\
&+
\frac{p_1}{(p_1p_2)^{1-\delta_0}}
\left\{\sqrt{\frac{\log\{T(p_1+p_2)\}}{T}}
+\frac{\{\log\{T(p_1+p_2)\}\}^{1/\vartheta_e}}{T}\right\}
+
\frac{1}{(p_1p_2)^{1-\delta_0}},
\\
\varepsilon_{2,T}^{\mathrm{app}}
:={}&
\frac{p_2^{1/2}}{(p_1p_2)^{(1-\delta_0)/2}}
\left\{\sqrt{\frac{\log\{T(p_1+p_2)\}}{T}}
+\frac{\{\log\{T(p_1+p_2)\}\}^{1/\vartheta_{fe}}}{T}\right\}\\
&+
\frac{p_2}{(p_1p_2)^{1-\delta_0}}
\left\{\sqrt{\frac{\log\{T(p_1+p_2)\}}{T}}
+\frac{\{\log\{T(p_1+p_2)\}\}^{1/\vartheta_e}}{T}\right\}
+
\frac{1}{(p_1p_2)^{1-\delta_0}}.
\end{align*}
Let
\[
\tilde\varepsilon_T^{\mathrm{app}}
:=\max\{\tilde\varepsilon_{1,T}^{\mathrm{app}},\tilde\varepsilon_{2,T}^{\mathrm{app}}\},
\quad
\varepsilon_T^{\mathrm{app}}
:=\max\{\varepsilon_{1,T}^{\mathrm{app}},\varepsilon_{2,T}^{\mathrm{app}}\}.
\]
Theorem~\ref{thm:iterative_projection_recursion_rate} is a special case of the following theorem.

\begin{theorem}
\label{thm:iterative_projection_recursion_rate_appendix}
Suppose Assumptions~\ref{assum:group_noise_tail_uv}, \ref{assum:group_factor_tail_uv}, \ref{assum:group_loading_strength} hold. Let \(\widehat U_1,\widehat U_2\) be the estimators in Algorithm~\ref{alg:group_matrix_factor}.
The following statement holds for certain numerical constants \(C_0, C_1>0\) and $0<\rho<1$: If
$\big\| \widehat U_i^{(0)}\widehat U_i^{(0)\top}-U_iU_i^\top \big\|_2 \leq C_1\varepsilon_{i,T}^{(0),\mathrm{app}}$, $i=1,2$,
and $C_0\tilde\varepsilon_T^{\mathrm{app}}\le \rho$,
then, with probability at least
\(1-T^{-c}\), after
\(M\geq
\max\left\{
0,\,
\left\lceil
\log (\max_{i=1,2}\varepsilon_{i,T}^{(0),\mathrm{app}}/
\varepsilon_T^{\mathrm{app}} )
/
\log(1/\rho)
\right\rceil
\right\}\) iterations, we have
\[
\max_{1\le i\le 2}
\|\widehat U_i\widehat U_i^{\top}-U_iU_i^\top\|_2
\le
C\varepsilon_T^{\mathrm{app}}.
\]
\end{theorem}

\begin{proof}[Proof of Theorem~\ref{thm:iterative_projection_recursion_rate_appendix}]

For the mode-1 update, let \(P\in\R^{p_2\times p_2}\) be any
rank-\(r_2\) orthogonal projector, and define
\begin{align*}
M_1(P) &= \frac1T \sum_{t=1}^T LF_tR^\top P RF_t^\top L^\top + \frac1T \sum_{t=1}^T LF_tR^\top P E_t^\top
+ \frac1T \sum_{t=1}^T E_t P RF_t^\top L^\top + \frac1T \sum_{t=1}^T E_t P E_t^\top \\
&= L \Omega_1(P) L^\top + I_{FE}(P) +\Sigma_{E,1}(P) + I_E(P),
\end{align*}
where
\begin{align*}
\Omega_1(P) &:=\frac{1}{T}\sum_{t=1}^{T} F_tR^\top PRF_t^\top ,\\
I_{FE}(P) &:= \frac1{T}\sum_{t=1}^{T}  \Big( LF_t R^\top P E_t^\top+E_t P RF_t^\top L^\top \Big),\\
I_E(P) &:= \frac1{T}\sum_{t=1}^{T} \Big( E_tPE_t^\top-\E(E_tPE_t^\top) \Big), \\
\Sigma_{E,1}(P) &:=\E(E_tPE_t^\top).
\end{align*}
Also define
\begin{align*}
I_F(P) &= \frac1{T}\,L  \Bigg[ \sum_{t=1}^{T} \Big( F_t R^\top PR F_t^\top-\E(F_t R^\top PR F_t^\top)  \Big)
\Bigg] L^\top.
\end{align*}

We first bound the projected noise covariances $\Sigma_{E,1}$.
Let \(P\) be any rank-\(r_2\) orthogonal projector, and let \(v\in\mathbb S^{p_1-1}\).
Write the spectral decomposition $P=\sum_{j=1}^{r_2} a_ja_j^\top$ with orthonormal \(\{a_j\}_{j=1}^{r_2}\).
Then
\[
v^\top \Sigma_{E,1}(P)v
=
\E(v^\top E_tPE_t^\top v)
=
\sum_{j=1}^{r_2}\E(v^\top E_ta_j)^2
\le
r_2\overline\sigma_E^2
\]
by Assumption~\ref{assum:group_noise_tail_uv}. Taking the supremum over \(v\) gives
\begin{equation}
\|\Sigma_{E,1}(P)\|_{2}\le r_2\overline\sigma_E^2.
\end{equation}

We next show that $P\mapsto \Sigma_{E,1}(P)$ and $P\mapsto \Omega_{1}(P)$ are Lipschitz in
operator norm.
Fix a rank-\(r_2\) projector \(P\), set \(A:=P-P_2\), and let \(v\in\mathbb S^{p_1-1}\).
Write the spectral decomposition
\[
A=\sum_{j=1}^m \lambda_j a_ja_j^\top,
\quad
m\le \rank(A)\le 2r_2,
\quad
|\lambda_j|\le \|A\|_{2}.
\]
Then
\[
v^\top\big(\Sigma_{E,1}(P)-\Sigma_{E,1}(P_2)\big)v
=
\E(v^\top E_tAE_t^\top v)
=
\sum_{j=1}^m \lambda_j\,\E(v^\top E_ta_j)^2.
\]
By Assumption~\ref{assum:group_noise_tail_uv}, $\E(v^\top E_ta_j)^2\le \overline\sigma_E^2$ for all $j$. Hence
\[
\Big|v^\top\big(\Sigma_{E,1}(P)-\Sigma_{E,1}(P_2)\big)v\Big|
\le
\overline\sigma_E^2\sum_{j=1}^m |\lambda_j|
=
\overline\sigma_E^2\|A\|_\ast.
\]
Since \(\rank(A)\le 2r_2\),
\[
\|A\|_\ast\le \rank(A)\|A\|_{2}\le 2r_2\|P-P_2\|_{2}.
\]
Taking the supremum over \(v\in\mathbb S^{p_1-1}\) yields
\begin{equation}
\label{eq:noise_Lip_iterproj_1}
\|\Sigma_{E,1}(P)-\Sigma_{E,1}(P_2)\|_{2}
\le
2\overline\sigma_E^2 r_2\|P-P_2\|_{2}.
\end{equation}
Since $-\|A\|_2R^\top R\preceq R^\top A R \preceq \|A\|_2R^\top R$,
the map \(B\mapsto\E(F_tBF_t^\top)\) is positive and linear. Hence
\eqref{eq:factor_mode1_second_moment} yields
\begin{align}
\label{eq:omega_Lip_iterproj_1}
&\left\|
L\left\{
\E\Omega_1(P)-\E\Omega_1(P_2)
\right\}L^\top
\right\|_2
\leq
r_2\overline\sigma_F^2
\|L\|_2^2\|R\|_2^2
\|P-P_2\|_2 .
\end{align}

For \(i=1,2\), define
\[
\mathcal T_{p_i,2r_i}
:=
\left\{
W\in\mathbb R^{p_i\times p_i}:
W=W^\top,\ \rank(W)\le 2r_i,\ \|W\|_{2}\le 1
\right\}.
\]
For \(W\in\mathcal T_{p_2,2r_2}\), \(I_F(W),I_{FE}(W),I_E(W)\) and
\(\Sigma_{E,1}(W)\) are defined by the same linear formulas as above with \(P\)
replaced by \(W\). The same argument as in \eqref{eq:noise_Lip_iterproj_1} gives
\[
\sup_{W\in\mathcal T_{p_2,2r_2}}\|\Sigma_{E,1}(W)\|_2
\le
2r_2\overline\sigma_E^2.
\]
To prove upper bounds for these terms uniformly over \(W\), we adopt arguments similar to those used
in the proof of the upper bounds for $I_ F,I_{FE},I_E$ in Theorem~\ref{thm:initialization_error}.
For every \(W\in\mathcal T_{p_2,2r_2}\),
\[
\frac{R^\top W R}{\|R\|_2^2}\in\mathcal T_{r_2,r_2},
\qquad
\left\|\frac{R^\top W R}{\|R\|_2^2}\right\|_2\le1,
\qquad
\rank(R^\top W R)\le r_2.
\]
Similarly, for every \(V\in\mathcal T_{p_1,2r_1}\),
\[
\frac{L^\top VL}{\|L\|_2^2}\in\mathcal T_{r_1,r_1},
\qquad
\left\|\frac{L^\top VL}{\|L\|_2^2}\right\|_2\leq1,
\qquad
\rank(L^\top VL)\leq r_1.
\]
We apply Lemmas~\ref{lem:conc_UA_FR_uniform} and
\ref{lem:conc_UB_FL_uniform} with \(U_A=I_{r_1}\) and
\(U_B=I_{r_2}\), respectively. For a sufficiently large
constant \(a_1>0\), set
\[
\begin{aligned}
x_{F,1}
&:=
a_1\left\{(r_1+\log T)^{1/\vartheta_f}
+\sqrt{T(r_1+\log T)}\right\} \\
x_{F,2}
&:=
a_1\left\{(r_2+\log T)^{1/\vartheta_f}
+\sqrt{T(r_2+\log T)}\right\}.
\end{aligned}
\]
Take \(x=x_{F,1}\) in Lemma~\ref{lem:conc_UA_FR_uniform} and \(x=x_{F,2}\) in Lemma~\ref{lem:conc_UB_FL_uniform}.
A union bound
gives an event
\(\mathcal E_0\) with probability at least \(1- T^{-c_1}\) on which
\begin{align}
&\sup_{W\in\mathcal T_{p_2,2r_2}}\|I_F(W)\|_2
\le
C (p_1p_2)^{1-\delta_0}r_2^{2/\vartheta_{0f}}
\left\{
\sqrt{\frac{r_1+\log T}{T}}
+
\frac{(r_1+\log T)^{1/\vartheta_f}}{T}
\right\} \label{eq:iterproj_factor_mode1_uniform}\\
&\sup_{V\in\mathcal T_{p_1,2r_1}}
\left\|
\frac1T R
\left[
\sum_{t=1}^T
\left\{
F_t^\top L^\top VLF_t
-\E(F_t^\top L^\top VLF_t)
\right\}
\right]
R^\top
\right\|_2 \notag\\
&\le
C
(p_1p_2)^{1-\delta_0}r_1^{2/\vartheta_{0f}}
\left\{
\sqrt{\frac{r_2+\log T}{T}}
+
\frac{(r_2+\log T)^{1/\vartheta_f}}{T}
\right\} .
\label{eq:iterproj_factor_mode2_uniform}
\end{align}
For \(V\in\mathcal T_{p_1,2r_1}\), let
\[
I_{FE}^{(2)}(V)
:=
\frac1T\sum_{t=1}^T
\left(
RF_t^\top L^\top VE_t
+
E_t^\top VLF_tR^\top
\right).
\]
Applying Lemma~\ref{lem:cross_LFRtEt_entrywise_uniform} with \(x=a_0\log T\), and applying Lemma~\ref{lem:fixed_projector_factor_noise_concentration}, a union bound gives an event
\(\cE_1\) with probability at least \(1-T^{-c_1}\) on which
\begin{align}
&\sup_{W\in\mathcal T_{p_2,2r_2}}\|I_{FE}(W)\|_{2}
\le
C r_2\sqrt{r_1}\,(p_1p_2)^{1-\delta_0/2}
\left\{
\sqrt{\frac{\log\{T(p_1+p_2)\}}{T}}
+
\frac{\{\log\{T(p_1+p_2)\}\}^{1/\vartheta_{fe}}}{T}
\right\},
\label{eq:IFE_ubound}\\
&\|I_{FE}(U_2 U_2^\top)\|_{2}
\le
C r_2\sqrt{r_1p_1}\,\|L\|_2\|R\|_2
\left\{
\sqrt{\frac{\log\{T(p_1+p_2)\}}{T}}
+
\frac{\{\log\{T(p_1+p_2)\}\}^{1/\vartheta_{fe}}}{T}
\right\}
\label{eq:IFE_ubound2} \\
&\sup_{V\in\mathcal T_{p_1,2r_1}}\|I_{FE}^{(2)}(V)\|_2
\le
C r_1\sqrt{r_2}\,(p_1p_2)^{1-\delta_0/2}
\left\{
\sqrt{\frac{\log\{T(p_1+p_2)\}}{T}}
+
\frac{\{\log\{T(p_1+p_2)\}\}^{1/\vartheta_{fe}}}{T}
\right\},
\label{eq:IFE_ubound_mode2}\\
&\|I_{FE}^{(2)}(U_1U_1^\top)\|_2
\le
C r_1\sqrt{r_2p_2}\,\|L\|_2\|R\|_2
\left\{
\sqrt{\frac{\log\{T(p_1+p_2)\}}{T}}
+
\frac{\{\log\{T(p_1+p_2)\}\}^{1/\vartheta_{fe}}}{T}
\right\}.
\label{eq:IFE_ubound_mode2_true}
\end{align}
For \(V\in\mathcal T_{p_1,2r_1}\), let
\[
I_E^{(2)}(V)
:=
\frac1T\sum_{t=1}^T
\left\{
E_t^\top VE_t-\E(E_t^\top VE_t)
\right\}.
\]
Applying Lemma~\ref{lem:conc_noise_cov_entrywise_identity_lowrank} with \(x=a_0\log T\), and applying
Lemma~\ref{lem:fixed_projector_noise_quadratic_concentration}, a union bound gives an event
\(\cE_2\) with probability at least \(1-T^{-c_1}\) on which
\begin{align}
\sup_{W\in\mathcal T_{p_2,2r_2}}\|I_E(W)\|_{2}
&\le
C p_1p_2\sqrt{r_2}
\left\{
\sqrt{\frac{\log\{T(p_1+p_2)\}}{T}}
+
\frac{\{\log\{T(p_1+p_2)\}\}^{1/\vartheta_e}}{T}
\right\},
\label{eq:IE_ubound}\\
\|I_E(U_2U_2^\top)\|_{2}
&\le
C r_2p_1
\left\{
\sqrt{\frac{\log\{T(p_1+p_2)\}}{T}}
+
\frac{\{\log\{T(p_1+p_2)\}\}^{1/\vartheta_e}}{T}
\right\}
\label{eq:IE_ubound2} \\
\sup_{V\in\mathcal T_{p_1,2r_1}}\|I_E^{(2)}(V)\|_2
&\le
C p_1p_2\sqrt{r_1}
\left\{
\sqrt{\frac{\log\{T(p_1+p_2)\}}{T}}
+
\frac{\{\log\{T(p_1+p_2)\}\}^{1/\vartheta_e}}{T}
\right\},
\label{eq:IE_ubound_mode2}\\
\|I_E^{(2)}(U_1U_1^\top)\|_2
&\le
C r_1p_2
\left\{
\sqrt{\frac{\log\{T(p_1+p_2)\}}{T}}
+
\frac{\{\log\{T(p_1+p_2)\}\}^{1/\vartheta_e}}{T}
\right\}.
\label{eq:IE_ubound_mode2_true}
\end{align}
In the event \(\cE_0\cap\cE_1\cap\cE_2\) with probability at least $1-T^{-c}$,
\eqref{eq:iterproj_factor_mode1_uniform}--\eqref{eq:iterproj_factor_mode2_uniform},
\eqref{eq:IFE_ubound}--\eqref{eq:IFE_ubound_mode2_true}, and
\eqref{eq:IE_ubound}--\eqref{eq:IE_ubound_mode2_true}
hold simultaneously.

\medskip\noindent
\emph{One-step recursion.}
For \(s\geq0\), define
\(\widehat P_2^{(s)}=\widehat U_2^{(s)}\widehat U_2^{(s)\top}\),
\(P_2=U_2 U_2^\top\), and
\begin{align*}
\varphi_{s,j}=\|\widehat U_j^{(s)}\widehat U_j^{(s)\top}-U_j U_j^\top \|_{2},\quad j=1,2,\quad \varphi_s=\max_{j}\varphi_{s,j}.
\end{align*}
By the Davis--Kahan \(\sin\Theta\) theorem \citep{davis1970rotation}, at iteration $s+1$, we have
\begin{align}\label{eq:DK_mod1_iterproj}
&\|\widehat U_1^{(s+1)}\widehat U_1^{(s+1)\top}-U_1 U_1^\top \|_{2}  \notag\\
\le& \frac{2\|I_{FE}(\widehat P_2^{(s)})+I_{E}(\widehat P_2^{(s)})+\Sigma_{E,1}(\widehat P_2^{(s)})\|_2 }{\lambda_{r_1}(L\Omega_1(\widehat P_2^{(s)}) L^\top)} \notag\\
\le& \frac{
2\|I_{FE}(P_2)+I_{E}(P_2)+\Sigma_{E,1}(P_2)\|_2
}{
\lambda_{r_1}(L\Omega_1(\widehat P_2^{(s)}) L^\top)
} \notag\\
&+
\frac{
2\|I_{FE}(\widehat P_2^{(s)}-P_2)
+I_{E}(\widehat P_2^{(s)}-P_2)
+\Sigma_{E,1}(\widehat P_2^{(s)}-P_2)\|_2
}{
\lambda_{r_1}(L\Omega_1(\widehat P_2^{(s)}) L^\top)
}  \notag\\
\le& \frac{2\|I_{FE}(P_2)+I_{E}(P_2)+\Sigma_{E,1}(P_2)\|_2 }{\lambda_{r_1}(L\Omega_1(\widehat P_2^{(s)}) L^\top)}  \notag\\
&+
\frac{
2\sup_{W\in\mathcal T_{p_2,2r_2}}
\{\|I_{FE}(W)\|_2+\|I_{E}(W)\|_2+\|\Sigma_{E,1}(W)\|_2\}
}{
\lambda_{r_1}(L\Omega_1(\widehat P_2^{(s)}) L^\top)
}
\cdot\| \widehat P_2^{(s)}-P_2 \|_2 .
\end{align}
Since \(P_2R=R\), Assumption~\ref{assum:group_factor_tail_uv} gives
\[
\E\Omega_1(P_2)
=
\E(F_tR^\top RF_t^\top)
\succeq
r_2\underline\sigma_F^2\sigma_{r_2}^2(R)I_{r_1}.
\]
Consequently, Assumption~\ref{assum:group_loading_strength} yields
\begin{align}
\lambda_{r_1}\!\left\{L\E\Omega_1(P_2)L^\top\right\}
&\ge
\underline\sigma_F^2r_2\sigma_{r_2}(R)^2\sigma_{r_1}(L)^2
\ge
c_\star r_2(p_1p_2)^{1-\delta_0}
\label{eq:iterproj_population_gap_mode1}
\end{align}
for some constant \(c_\star>0\).
Let \(D_s:=\widehat P_2^{(s)}-P_2\). By linearity,
\(D_s/\|D_s\|_2\in\mathcal T_{p_2,2r_2}\) whenever \(D_s\ne0\).
Weyl's inequality, \eqref{eq:iterproj_population_gap_mode1},
\eqref{eq:omega_Lip_iterproj_1}, and
\eqref{eq:iterproj_factor_mode1_uniform} give
\begin{align}
\lambda_{r_1}\!\left\{
L\Omega_1(\widehat P_2^{(s)})L^\top
\right\}
&\ge
\lambda_{r_1}\!\left\{
L\E\Omega_1(P_2)L^\top
\right\}
-\|I_F(P_2)\|_2
-r_2\overline\sigma_F^2\|L\|_2^2\|R\|_2^2\|D_s\|_2 \notag\\
&\qquad\quad
-\sup_{W\in\mathcal T_{p_2,2r_2}}
\|I_F(W)\|_2\|D_s\|_2 \notag\\
&\quad\ge
c_{\mathrm{gap}} r_2(p_1p_2)^{1-\delta_0}.
\label{eq:omega1_iterproj_1}
\end{align}

Substituting \eqref{eq:noise_Lip_iterproj_1},
\eqref{eq:iterproj_factor_mode1_uniform},
\eqref{eq:IFE_ubound}, \eqref{eq:IFE_ubound2},
\eqref{eq:IE_ubound}, \eqref{eq:IE_ubound2}, and
\eqref{eq:omega1_iterproj_1} into \eqref{eq:DK_mod1_iterproj}, we have
\begin{align}
\varphi_{s+1,1}
&\le
C_{0}\tilde\varepsilon_{1,T}^{\mathrm{app}}\varphi_{s,2}
+C_{1}\varepsilon_{1,T}^{\mathrm{app}} \notag\\
&\le
\rho\varphi_{s,2}+C_{1}\varepsilon_{1,T}^{\mathrm{app}}.
\label{eq:iterproj_mode1_recursion}
\end{align}
The quantities \(\tilde\varepsilon_{1,T}^{\mathrm{app}}\) and \(\varepsilon_{1,T}^{\mathrm{app}}\) are the mode-1 quantities in
Theorem~\ref{thm:iterative_projection_recursion_rate_appendix}.
Similarly, in the event \(\cE_0\cap\cE_1\cap\cE_2\),
\begin{align}
\varphi_{s+1,2}
&\leq
C_{0}\tilde\varepsilon_{2,T}^{\mathrm{app}}
\varphi_{s+1,1}
+C_{1}\varepsilon_{2,T}^{\mathrm{app}} \notag\\
&\leq
\rho\varphi_{s+1,1}
+C_{1}\varepsilon_{2,T}^{\mathrm{app}}.
\label{eq:iterproj_mode2_recursion}
\end{align}
Combining \eqref{eq:iterproj_mode1_recursion} and \eqref{eq:iterproj_mode2_recursion}, we obtain
\begin{align*}
\varphi_{s+1} \le \rho \varphi_{s} +  \varepsilon_{T}^{\mathrm{app}} .
\end{align*}
Summing the geometric series proves the theorem.

\end{proof}

\subsection{Proof of exact membership recovery (Theorem~\ref{thm:membership_recovery_exact})}

Let $n_{1,\min}, n_{1,\max}, n_{2,\min}, n_{2,\max}$ be positive bounds, satisfying
\begin{equation*}
n_{1,\min}\le n_{1,k}\le n_{1,\max}\quad (k\in[g_1]),
\qquad
n_{2,\min}\le n_{2,\ell}\le n_{2,\max}\quad (\ell\in[g_2]).
\end{equation*}
Theorems~\ref{thm:membership_recovery_poly} and \ref{thm:membership_recovery_exact_appendix} below allow general group sizes, whereas Theorem~\ref{thm:membership_recovery_exact} treats the special case $n_{1,k}\asymp p_1/g_1$ and $n_{2,\ell}\asymp p_2/g_2$ for all $k\in[g_1]$ and $\ell\in[g_2]$.

\begin{theorem}[Misclassification bound]
\label{thm:membership_recovery_poly}
Suppose Assumptions~\ref{assum:group_membership} and
\ref{assum:group_separation} hold and that, in an event
\(\mathcal E_U\),
\[
\widehat U_j^\top\widehat U_j=I_{r_j},
\qquad
\|\widehat U_j\widehat U_j^\top-U_jU_j^\top\|_2
\le
C_U\varepsilon_T,
\qquad j=1,2.
\]
Assume further that, for \(j=1,2\),
\begin{equation}
\varepsilon_T^2
\le
c\,\frac{n_{j,\min}\Delta_j^2}{g_j},
\end{equation}
for a sufficiently small constant \(c>0\).
Let \(\hat\theta_j\) be any global minimizer of the \(k\)-means criterion applied to the
rows of \(\widehat U_j\). Then, in the event \(\mathcal E_U\), there exist permutations
\(\pi_j:[g_j]\to[g_j]\), \(j=1,2\), such that
\[
\mathcal M_j
:=
\{i\in[p_j]:\hat\theta_{j,i}\ne \pi_j(\theta_{j,i})\}
\]
satisfies
\begin{equation}
\label{eq:membership_poly_hp_unnormalized}
\frac{|\mathcal M_j|}{p_j}
\le
C
\frac{g_j \varepsilon_T^2}{p_j\Delta_j^2},
\quad j=1,2.
\end{equation}
\end{theorem}

\begin{proof}[Proof of Theorem~\ref{thm:membership_recovery_poly}]
We prove the row statement; the column statement is identical. Work on the event
\(\mathcal E_U\). Let
\[
U_{1,0}:=G_1B_1.
\]
Since \(U_{1,0}^\top U_{1,0}=I_{r_1}\) and \(\operatorname{col}(U_{1,0})=\operatorname{col}(L)\), there exists
\(Q_1\in\mathbb O^{r_1}\) such that
\[
U_1=U_{1,0}Q_1=G_1B_1Q_1.
\]
For orthonormal \(U,\widehat U\in\mathbb R^{p\times r}\),
\begin{equation}
\label{eq:projector_to_procrustes_exact}
\min_{O\in\mathbb O^r}\|\widehat U-UO\|_{\mathrm F}
\le
\|\widehat U\widehat U^\top-UU^\top\|_{\mathrm F}
\le
\sqrt{2r}\,
\|\widehat U\widehat U^\top-UU^\top\|_2.
\end{equation}
Thus, for some \(O_1\in\mathbb O^{r_1}\),
\[
\|\widehat U_1-U_1O_1\|_{\mathrm F}
\le C_U\sqrt{2r_1}\,\varepsilon_T.
\]
Therefore,
\[
\mathcal R_1
:=
\sum_{i=1}^{p_1}
\left\|
\widehat U_1(i,:)-b_{1,\theta_{1i}}Q_1O_1
\right\|_2^2
\le
C r_1\varepsilon_T^2.
\]
The rotated population centers $\{b_{1,k}Q_1O_1:k\in[g_1]\}$ have the same separation \(\Delta_1\), because \(Q_1O_1\) is orthogonal. Applying Proposition~\ref{prop:deterministic_kmeans_poly} gives
\[
|\mathcal M_1|
\le
C\frac{g_1\mathcal R_1}{\Delta_1^2}
\le
C\frac{g_1r_1\varepsilon_T^2}{\Delta_1^2}.
\]
Dividing by \(p_1\) proves \eqref{eq:membership_poly_hp_unnormalized} for \(j=1\).
The proof for \(j=2\) is identical, with
\((G_1,B_1,U_1,\allowbreak g_1,p_1,r_1,\Delta_1)\) replaced by
\((G_2,B_2,U_2,\allowbreak g_2,p_2,r_2,\Delta_2)\).
\end{proof}

\begin{theorem}[Exact group recovery]
\label{thm:membership_recovery_exact_appendix}
Suppose Assumptions~\ref{assum:group_noise_tail_uv}, \ref{assum:group_factor_tail_uv}, \ref{assum:group_loading_strength}, \ref{assum:group_membership}, \ref{assum:group_separation} hold. Assume the conditions of
Theorems~\ref{thm:initialization_error_appendix} and \ref{thm:iterative_projection_recursion_rate_appendix} also hold.
Let \(\hat\theta_j\) be any global minimizer of the \(k\)-means criterion applied
to the rows of \(\widehat U_j\), \(j=1,2\).
Suppose that, for \(j=1,2\), $C\sqrt{g_j}\,\varepsilon_T^{\mathrm{app}}\le \Delta_j $.
Then, in an event with probability at least \(1- T^{-c}\), there exist permutations
\(\phi_j:[g_j]\to[g_j]\) such that
\[
\hat\theta_{ji}=\phi_j(\theta_{ji}),
\quad i=1,\ldots,p_j,\quad j=1,2.
\]
\end{theorem}

\begin{proof}[Proof of Theorem~\ref{thm:membership_recovery_exact_appendix}]
By Theorem~\ref{thm:iterative_projection_recursion_rate_appendix},
\[
\|\widehat U_j\widehat U_j^{\top}-U_jU_j^\top\|_2
\le
C\varepsilon_T^{\mathrm{app}},
\qquad j=1,2,
\]
with probability at least \(1-T^{-c}\).
By \(C\sqrt{g_j}\,\varepsilon_T^{\mathrm{app}}\le\Delta_j\) and
\(n_{j,\min}\ge1\), choosing \(C\) sufficiently large gives
\[
(\varepsilon_T^{\mathrm{app}})^2
\le
c\,\frac{n_{j,\min}\Delta_j^2}{g_j},
\qquad
C\frac{g_j (\varepsilon_T^{\mathrm{app}})^2}{\Delta_j^2}<1,
\quad j=1,2.
\]
Theorem~\ref{thm:membership_recovery_poly}, with
\(\varepsilon_T\) replaced by \(\varepsilon_T^{\mathrm{app}}\), therefore
gives permutations \(\phi_j:[g_j]\to[g_j]\) such that
\[
\left|
\left\{
i\in[p_j]:
\hat\theta_{ji}\ne\phi_j(\theta_{ji})
\right\}
\right|
\le
C\frac{g_j (\varepsilon_T^{\mathrm{app}})^2}{\Delta_j^2}
<1,
\quad j=1,2.
\]
Thus
\[
\hat\theta_{ji}=\phi_j(\theta_{ji}),
\quad
i=1,\ldots,p_j,\quad j=1,2.
\]

\end{proof}

\subsection{Proof of group-level re-estimation error rate after exact clustering (Theorem~\ref{thm:group_reestimation_rate})}

Define
\begin{align*}
\varepsilon_{1,T}^{\mathrm{g,app}}
&:={}
\frac{g_1^{1/2} n_{1,\max}n_{2,\max}} { n_{1,\min}n_{2,\min}(p_1p_2)^{(1-\delta_0)/2}}
\left\{\sqrt{\frac{\log\{T(g_1+g_2)\}}{T}}
+\frac{\{\log\{T(g_1+g_2)\}\}^{1/\vartheta_{fe}}}{T}\right\}\\
&+
\frac{ g_1 n_{1,\max}n_{2,\max}} { n_{1,\min}n_{2,\min}(p_1p_2)^{1-\delta_0}}
\left\{\sqrt{\frac{\log\{T(g_1+g_2)\}}{T}}
+\frac{\{\log\{T(g_1+g_2)\}\}^{1/\vartheta_e}}{T}\right\}\\
&+
\frac{ n_{1,\max}n_{2,\max}} {n_{1,\min}n_{2,\min}(p_1p_2)^{1-\delta_0}},
\\
\varepsilon_{2,T}^{\mathrm{g,app}}
&:={}
\frac{g_2^{1/2} n_{1,\max}n_{2,\max}} { n_{1,\min}n_{2,\min}(p_1p_2)^{(1-\delta_0)/2}}
\left\{\sqrt{\frac{\log\{T(g_1+g_2)\}}{T}}
+\frac{\{\log\{T(g_1+g_2)\}\}^{1/\vartheta_{fe}}}{T}\right\}\\
&+
\frac{ g_2 n_{1,\max}n_{2,\max}} { n_{1,\min}n_{2,\min}(p_1p_2)^{1-\delta_0}}
\left\{\sqrt{\frac{\log\{T(g_1+g_2)\}}{T}}
+\frac{\{\log\{T(g_1+g_2)\}\}^{1/\vartheta_e}}{T}\right\}\\
&+
\frac{ n_{1,\max}n_{2,\max}} { n_{1,\min}n_{2,\min}(p_1p_2)^{1-\delta_0}}.
\end{align*}
Let
\[
\varepsilon_T^{\mathrm{g,app}}
:=\max\{\varepsilon_{1,T}^{\mathrm{g,app}},\varepsilon_{2,T}^{\mathrm{g,app}}\}.
\]
Theorem~\ref{thm:group_reestimation_rate} is a special case of the following theorem with $n_{1,\max}\asymp n_{1,\min}, n_{2,\max}\asymp n_{2,\min}$.

\begin{theorem}[Group-level re-estimation]
\label{thm:group_reestimation_rate_appendix}
Suppose Assumptions~\ref{assum:group_noise_tail_uv}, \ref{assum:group_factor_tail_uv}, \ref{assum:group_loading_strength},
\ref{assum:group_membership}, and \ref{assum:group_separation} hold. Assume also the conditions of Theorem~\ref{thm:membership_recovery_exact_appendix} hold.
Then in an event with probability at least $1- T^{-c}$,
\begin{align}
\label{eq:group_reest_A1_rate_appendix}
\max_{1\le i\le2}\big\|\hat U_{A,i}\hat U_{A,i}^\top-U_{A,i}U_{A,i}^\top\big\|_{2}
&\le
C \varepsilon_T^{\mathrm{g,app}} .
\end{align}
Moreover, in the same event, with $R_1,R_2$ the polar rotations in
\eqref{eq:rotation_alignment_main} and
$$\hat F_t=\hat U_{A,1}^\top (\hat G_1^\top \hat G_1)^{-1}\hat G_1^\top X_t \hat G_2 (\hat G_2^\top \hat G_2)^{-1} \hat U_{A,2}, \quad t\in[T],$$
we have, for all $t\in[T]$,
\begin{equation}
\label{eq:group_reest_Ft_rate_appendix}
\big\|R_1\hat F_tR_2^\top-F_t^\sharp\big\|_{2}
\le
C\varepsilon_T^{\mathrm{g,app}}\big(\|F_t^\sharp\|_2+\|\widetilde E_t\|_2\big)
+\|U_{A,1}^\top\widetilde E_tU_{A,2}\|_2 .
\end{equation}
\end{theorem}

\begin{proof}[Proof of Theorem~\ref{thm:group_reestimation_rate_appendix}]

Let \((\hat G_1,\hat G_2)\) be the estimated group matrices, and let \(\mathcal C\) be the corresponding exact-recovery event with probability at least $1-T^{-c}$. In the event
\(\mathcal C\), there exist permutation matrices
\(
\Pi_1\in\R^{g_1\times g_1}
\),
\(
\Pi_2\in\R^{g_2\times g_2},
\)
such that
\(
\hat G_1=G_1\Pi_1,
\)
\(
\hat G_2=G_2\Pi_2.
\)
Therefore
\[
D_{\hat G_1}
=
\hat G_1^\top\hat G_1
=
\Pi_1^\top G_1^\top G_1\Pi_1
=
\Pi_1^\top D_1\Pi_1,
\quad
D_{\hat G_2}
=
\Pi_2^\top D_2\Pi_2.
\]
Since permutation matrices are orthogonal, $D_{\hat G_1}^{-1}= \Pi_1^\top D_1^{-1}\Pi_1$, $D_{\hat G_2}^{-1} = \Pi_2^\top D_2^{-1}\Pi_2$.
Hence
\[
Y_t
=
D_{\hat G_1}^{-1}\hat G_1^\top X_t \hat G_2 D_{\hat G_2}^{-1}
=
\Pi_1^\top D_1^{-1}G_1^\top X_t G_2 D_2^{-1}\Pi_2
=
\Pi_1^\top Y_t^* \Pi_2.
\]
It therefore suffices to work with
\[
Y_t^*=D_1^{-1}G_1^\top X_t G_2 D_2^{-1} = A_1 F_t A_2^\top + D_1^{-1}G_1^\top E_t G_2 D_2^{-1}.
\]

Using
\(
X_t=G_1A_1F_tA_2^\top G_2^\top+E_t,
\)
together with
\(
D_1^{-1}G_1^\top G_1=I_{g_1},
\)
\(
G_2^\top G_2 D_2^{-1}=I_{g_2},
\)
we obtain
\[
Y_t^*
=
U_{A,1}F_t^\sharp U_{A,2}^\top+\widetilde E_t,
\quad
\widetilde E_t:=D_1^{-1}G_1^\top E_t G_2 D_2^{-1}.
\]

We next verify the conditions required for applying the lemmas to the aggregated noise. For
\(u\in\R^{g_1}\) and \(v\in\R^{g_2}\),
\[
u^\top \widetilde E_t v
=
(G_1D_1^{-1}u)^\top E_t (G_2D_2^{-1}v).
\]
Since \(D_1=G_1^\top G_1=\diag(n_{1,1},\dots,n_{1,g_1})\), we have
\[
D_1^{-1}u=\left(\frac{u_1}{n_{1,1}},\dots,\frac{u_{g_1}}{n_{1,g_1}}\right)^\top.
\]
Because \(G_1\) is one-hot, for each group \(k\), the vector \(G_1D_1^{-1}u\) has exactly \(n_{1,k}\) entries equal to \(u_k/n_{1,k}\). Hence
\[
\|G_1D_1^{-1}u\|_2^2
=
\sum_{k=1}^{g_1} n_{1,k}\left(\frac{u_k}{n_{1,k}}\right)^2
=
\sum_{k=1}^{g_1}\frac{u_k^2}{n_{1,k}}
\le
\frac{\|u\|_2^2}{n_{1,\min}},
\]
Similarly,
\[
\|G_2D_2^{-1}v\|_2^2
\le
\frac{\|v\|_2^2}{n_{2,\min}}.
\]
It follows from Assumption~\ref{assum:group_noise_tail_uv} that
\begin{equation}
\label{eq:aggregated_noise_second_moment_bound}
\E(u^\top\widetilde E_tv)^2
\le
\frac{\overline\sigma_E^2}
{n_{1,\min}n_{2,\min}}\|u\|_2^2\|v\|_2^2 .
\end{equation}
For \(u\in\mathbb S^{g_1-1}\) and \(v\in\mathbb S^{g_2-1}\), applying the
bilinear tail bound in Assumption~\ref{assum:group_noise_tail_uv} to the
normalized nonzero vectors proportional to \(G_1D_1^{-1}u\) and
\(G_2D_2^{-1}v\) gives
\begin{equation}
\label{eq:aggregated_noise_tail_bound}
\mathbb{P}\!\left(
|u^\top \widetilde E_t v|
\ge
\frac{\overline\sigma_E}{\sqrt{n_{1,\min}n_{2,\min}}}\,x
\right)
\le
C_E e^{-c_E x^{\vartheta_{0e}}},
\quad x\ge 0.
\end{equation}
Thus the effective upper noise scale is
\[
\widetilde\sigma_E:=\frac{\overline\sigma_E}{\sqrt{n_{1,\min}n_{2,\min}}}.
\]
Since \(\widetilde E_t\) is a deterministic transform of \(E_t\),
\(\{\widetilde E_t\}\) is mean zero and stationary, and its mixing
coefficients satisfy \(\alpha_{\widetilde E}(h)\le\alpha_E(h)\).
Moreover, the independence of \(\{E_t\}\) and \(\{F_t\}\) implies the
independence of \(\{\widetilde E_t\}\) and \(\{F_t\}\). Hence
\eqref{eq:aggregated_noise_second_moment_bound}--\eqref{eq:aggregated_noise_tail_bound},
together with the inherited mixing and independence properties, verify the
noise conditions used in Lemmas~\ref{lem:conc_noise_cov},
\ref{lem:cross_LFRtEt}, and \ref{lem:cross_RFLE}.

Define
\[
M_{1,0}:=U_{A,1}\Omega_{A,1}^* U_{A,1}^\top,
\quad
M_{2,0}:=U_{A,2}\Omega_{A,2}^* U_{A,2}^\top,
\]
where
\[
\Omega_{A,1}^*:=\E\!\left(F_t^\sharp F_t^{\sharp,\top}\right),
\quad
\Omega_{A,2}^*:=\E\!\left(F_t^{\sharp,\top}F_t^\sharp\right).
\]
Since \(F_t^\sharp\) absorbs the loading scales, the signal eigengaps depend on both
the factor second moments and the scales of \(A_1^\top A_1\) and \(A_2^\top A_2\).

By \eqref{eq:factor_mode1_second_moment},
\begin{align*}
\Omega_{A,1}^*
&=
(A_1^\top A_1)^{1/2}
\E\{F_t(A_2^\top A_2)F_t^\top\}
(A_1^\top A_1)^{1/2}\\
&\succeq
\lambda_{\min}(A_2^\top A_2)
(A_1^\top A_1)^{1/2}
\E(F_tF_t^\top)
(A_1^\top A_1)^{1/2}\\
&\succeq
r_2\underline\sigma_F^2
\lambda_{\min}(A_2^\top A_2)A_1^\top A_1.
\end{align*}
Applying \eqref{eq:factor_mode1_second_moment} to \(\Omega_{A,2}^*\) gives the second.
Therefore,
\begin{align*}
\lambda_{r_1}(M_{1,0})
&\ge c_1r_2 \lambda_{\min}(A_1^\top A_1)\lambda_{\min}(A_2^\top A_2)
\ge c_1' r_2 \frac{(p_1p_2)^{1-\delta_0}}{n_{1,\max}n_{2,\max}},
\quad
\lambda_{r_1+1}(M_{1,0})=0, \\
\lambda_{r_2}(M_{2,0})
&\ge c_2 r_1 \lambda_{\min}(A_1^\top A_1)\lambda_{\min}(A_2^\top A_2)
\ge c_2' r_1 \frac{(p_1p_2)^{1-\delta_0}}{n_{1,\max}n_{2,\max}},
\quad
\lambda_{r_2+1}(M_{2,0})=0.
\end{align*}

Next, applying the same argument as in the proofs of Theorems~\ref{thm:initialization_error_appendix} and \ref{thm:iterative_projection_recursion_rate_appendix}, in an event $\mathcal E$ with probability at least $1-T^{-c}$, we have the desired bounds in \eqref{eq:group_reest_A1_rate_appendix}, using the effective upper noise scale $\widetilde\sigma_E$ and the lower bounds of the signal strength $\lambda_{r_1}(M_{1,0}), \lambda_{r_2}(M_{2,0})$.

\textit{Error bound for the factor estimator.}
In the event $\mathcal E$, let $R_1,R_2$ be the polar rotations in
\eqref{eq:rotation_alignment_main} and $\bar U_{A,k}:=\hat U_{A,k}R_k^\top$,
$k=1,2$. The Procrustes bound gives
\[
\|\bar U_{A,k}-U_{A,k}\|_2=\|\hat U_{A,k}-U_{A,k}R_k\|_2
\le C\|\hat U_{A,k}\hat U_{A,k}^\top-U_{A,k}U_{A,k}^\top\|_2
\le C\varepsilon_T^{\mathrm{g,app}},\qquad k=1,2 .
\]
In the event $\mathcal E$, $R_1\hat F_tR_2^\top=\bar U_{A,1}^\top Y_t^*\bar U_{A,2}$ with
$Y_t^*=U_{A,1}F_t^\sharp U_{A,2}^\top+\widetilde E_t$, so that
\[
\begin{aligned}
R_1\hat F_tR_2^\top-F_t^\sharp
={}&\big\{(\bar U_{A,1}^\top U_{A,1})F_t^\sharp(U_{A,2}^\top\bar U_{A,2})-F_t^\sharp\big\}
+U_{A,1}^\top\widetilde E_tU_{A,2}\\
&+(\bar U_{A,1}-U_{A,1})^\top\widetilde E_t\bar U_{A,2}
+U_{A,1}^\top\widetilde E_t(\bar U_{A,2}-U_{A,2}).
\end{aligned}
\]
Since $\|\bar U_{A,k}^\top U_{A,k}-I_{r_k}\|_2\le\|\bar U_{A,k}-U_{A,k}\|_2$ and
$\|\bar U_{A,k}\|_2=\|U_{A,k}\|_2=1$, the first term is bounded by
$C\varepsilon_T^{\mathrm{g,app}}\|F_t^\sharp\|_2$ and the last two by
$C\varepsilon_T^{\mathrm{g,app}}\|\widetilde E_t\|_2$, which proves
\eqref{eq:group_reest_Ft_rate_appendix}. The last two terms involve the
data-dependent directions $\bar U_{A,k}-U_{A,k}$ and are therefore controlled
through the operator norm of $\widetilde E_t$; the bilinear tail bound
\eqref{eq:aggregated_noise_tail_bound} applies to fixed vectors only and is
used for the term $U_{A,1}^\top\widetilde E_tU_{A,2}$ in
Corollary~\ref{cor:group_reestimation_Ft_rate_appendix}.

\end{proof}

Corollary~\ref{cor:group_reestimation_Ft_rate} is a special case of the following Corollary~\ref{cor:group_reestimation_Ft_rate_appendix} with $n_{1,\max}\asymp n_{1,\min}\asymp p_1/g_1$ and $ n_{2,\max}\asymp n_{2,\min}\asymp p_2/g_2$.
\begin{corollary}[Uniform rate for factor re-estimator]
\label{cor:group_reestimation_Ft_rate_appendix}
Suppose the conditions of Theorem~\ref{thm:group_reestimation_rate_appendix} hold. Then in an event with probability at least $1- T^{-c}$,
\begin{align*}
&\max_{t\in[T]}\big\|R_1\hat F_tR_2^\top-F_t^\sharp\big\|_2\\
&\quad\le
C\varepsilon_T^{\mathrm{g,app}}(n_{1,\min}n_{2,\min})^{-1/2}\{ (p_1p_2)^{(1-\delta_0)/2}(\log T)^{1/\vartheta_{0f}} + (g_1+g_2+\log T)^{1/\vartheta_{0e}} \}\\
&\qquad+C \frac{(\log T)^{1/\vartheta_{0e}} } {\sqrt{n_{1,\min}n_{2,\min}}} .
\end{align*}
\end{corollary}

\begin{proof}[Proof of Corollary~\ref{cor:group_reestimation_Ft_rate_appendix}]
We divide the proof into four steps.

\paragraph{Step 1: Bound for \(\max_{t\in[T]}\|F_t\|_{2}\) and \(\max_{t\in[T]}\|F_t^\sharp\|_{2}\).}
Fix \(t\in[T]\). Let \(\mathcal N_{r_1}\) and \(\mathcal N_{r_2}\) be \(1/3\)-nets of
\(\mathbb S^{r_1-1}\) and \(\mathbb S^{r_2-1}\) (Corollary~4.2.13 of \cite{vershynin2018high}), respectively, such that
\(
|\mathcal N_{r_1}|\le 7^{r_1},
\)
\(
|\mathcal N_{r_2}|\le 7^{r_2}.
\)
For any matrix \(M\in\R^{r_1\times r_2}\), the standard two-sided \(1/3\)-net argument gives
\[
\|M\|_{2}
=
\sup_{u\in\mathbb S^{r_1-1},\,v\in\mathbb S^{r_2-1}} |u^\top Mv|
\le
\frac92
\sup_{u\in\mathcal N_{r_1},\,v\in\mathcal N_{r_2}} |u^\top Mv|.
\]
Applying this with \(M=F_t\), we obtain
\[
\mathbb{P}\!\left(
\|F_t\|_{2}\ge \frac92\,\overline\sigma_F\,\tau
\right)
\le
\sum_{u\in\mathcal N_{r_1}}\sum_{v\in\mathcal N_{r_2}}
\mathbb{P}\!\left(
|u^\top F_t v|\ge \overline\sigma_F\tau
\right).
\]
By Assumption~\ref{assum:group_factor_tail_uv}, for every deterministic
\(u\in\mathbb S^{r_1-1}\) and \(v\in\mathbb S^{r_2-1}\),
\[
\mathbb{P}\!\left(
|u^\top F_t v|\ge \overline\sigma_F\tau
\right)
\le
C_F e^{-c_F \tau^{\vartheta_{0f}}}.
\]
Hence
\[
\mathbb{P}\!\left(
\|F_t\|_{2}\ge \frac92\,\overline\sigma_F\,\tau
\right)
\le
C\,7^{r_1+r_2}e^{-c\tau^{\vartheta_{0f}}}.
\]
Taking a union bound over \(t\in[T]\) yields
\[
\mathbb{P}\!\left(
\max_{t\in[T]}\|F_t\|_{2}\ge \frac92\,\overline\sigma_F\,\tau
\right)
\le
CT\,7^{r_1+r_2}e^{-c\tau^{\vartheta_{0f}}}.
\]
Choose
\(
\tau:=K\,\Lambda_{T,r}^{1/\vartheta_{0f}},
\)
\(
\Lambda_{T,r}=r_1+r_2+\log T,
\)
with \(K>0\) sufficiently large. Then in an event $\mathcal E_1$ with probability at least $1-T^{-c}$,
\begin{equation*}
\max_{t\in[T]}\|F_t\|_{2}
\le
C \Lambda_{T,r}^{1/\vartheta_{0f}} \le C (r_1+r_2+\log T)^{1/\vartheta_{0f}}.
\end{equation*}
It follows that, in the same event,
\begin{equation}
\label{eq:supFt_op_bound}
\max_{t\in[T]}\|F_t^\sharp\|_2
\le
C \sqrt{g_1g_2}(p_1p_2)^{-\delta_0/2}(r_1+r_2+\log T)^{1/\vartheta_{0f}}.
\end{equation}

\paragraph{Step 2: Bound for \(\max_{t\in[T]}\|  U_{A,1}^\top \widetilde E_t  U_{A,2} \|_{2}\).}
Recall that $\widetilde E_t:=D_1^{-1}G_1^\top E_t G_2 D_2^{-1}$.
Fix \(t\in[T]\), and let \(u\in\mathbb S^{r_1-1}\), \(v\in\mathbb S^{r_2-1}\). Then $u^\top U_{A,1}^\top \widetilde E_t  U_{A,2} v
=(G_1D_1^{-1} U_{A,1} u)^\top E_t (G_2D_2^{-1} U_{A,2} v)$.
As shown in the proof of
Theorem~\ref{thm:group_reestimation_rate_appendix},
\[
\|G_1D_1^{-1} U_{A,1} u\|_2\le \frac1{\sqrt{n_{1,\min}}},
\quad
\|G_2D_2^{-1} U_{A,2} v\|_2\le \frac1{\sqrt{n_{2,\min}}}.
\]
Therefore Assumption~\ref{assum:group_noise_tail_uv} yields
\[
\mathbb{P}\!\left(
|u^\top  U_{A,1}^\top \widetilde E_t  U_{A,2}  v|
\ge
\frac{\overline\sigma_E}{\sqrt{n_{1,\min}n_{2,\min}}}\,x
\right)
\le
C_E e^{-c_E x^{\vartheta_{0e}}},
\quad x\ge 0.
\]

Let \(\mathcal N_{r_1}\) and \(\mathcal N_{r_2}\) be \(1/3\)-nets of
\(\mathbb S^{r_1-1}\) and \(\mathbb S^{r_2-1}\) (Corollary~4.2.13 of \cite{vershynin2018high}), respectively, with
$|\mathcal N_{r_1}|\le 7^{r_1}, |\mathcal N_{r_2}|\le 7^{r_2}$.
Using again the standard two-sided \(1/3\)-net inequality \eqref{eq:1/3net-9/2-uv},
\[
\|U_{A,1}^\top \widetilde E_t  U_{A,2}\|_{2}
\le
\frac92
\sup_{u\in\mathcal N_{r_1},\,v\in\mathcal N_{r_2}} |u^\top U_{A,1}^\top \widetilde E_t  U_{A,2} v|.
\]
Hence
\[
\mathbb{P}\!\left(
\|U_{A,1}^\top \widetilde E_t  U_{A,2}\|_{2}\ge \frac92\frac{\overline\sigma_E}{\sqrt{n_{1,\min}n_{2,\min}}}\tau
\right)
\le
\sum_{u\in\mathcal N_{r_1}}\sum_{v\in\mathcal N_{r_2}}
\mathbb{P}\!\left(
|u^\top U_{A,1}^\top \widetilde E_t  U_{A,2} v|
\ge
\frac{\overline\sigma_E}{\sqrt{n_{1,\min}n_{2,\min}}}\tau
\right),
\]
and therefore
\[
\mathbb{P}\!\left(
\|U_{A,1}^\top \widetilde E_t  U_{A,2}\|_{2}\ge \frac92\frac{\overline\sigma_E}{\sqrt{n_{1,\min}n_{2,\min}}}\tau
\right)
\le
C\,7^{r_1+r_2}e^{-c\tau^{\vartheta_{0e}}}.
\]
Taking a union bound over \(t\in[T]\), we obtain
\[
\mathbb{P}\!\left(
\max_{t\in[T]}\|U_{A,1}^\top \widetilde E_t  U_{A,2}\|_{2}
\ge
\frac92\frac{\overline\sigma_E}{\sqrt{n_{1,\min}n_{2,\min}}}\tau
\right)
\le
CT\,7^{r_1+r_2}e^{-c\tau^{\vartheta_{0e}}}.
\]
Choose $\tau:=K\,(r_1+r_2+\log T)^{1/\vartheta_{0e}}$,
with \(K>0\) sufficiently large. Then in an event $\mathcal E_2$ with probability at least $1-(r_1+r_2+T)^{-c}$,
\begin{equation}
\label{eq:supEt_op_bound}
\max_{t\in[T]}\|U_{A,1}^\top \widetilde E_t  U_{A,2}\|_{2}
\le
\frac{C }{\sqrt{n_{1,\min}n_{2,\min}}}\,
(r_1+r_2+\log T)^{1/\vartheta_{0e}}.
\end{equation}

\paragraph{Step 3: Bound for $\max_{t\in[T]}\|\widetilde E_t\|_2$.}
Similar to Step 2, in an event $\mathcal E_3$ with probability at least $1-T^{-c}$,
\begin{equation}
\label{eq:supEt_full_op_bound}
\max_{t\in[T]}\|\widetilde E_t\|_2
\le\frac{C}{\sqrt{n_{1,\min}n_{2,\min}}}\,(g_1+g_2+\log T)^{1/\vartheta_{0e}}.
\end{equation}

\paragraph{Step 4: Factor re-estimation.}
Taking the maximum over $t\in[T]$ in \eqref{eq:group_reest_Ft_rate_appendix}
and applying \eqref{eq:supFt_op_bound}, \eqref{eq:supEt_op_bound} and
\eqref{eq:supEt_full_op_bound}, in the event
$\mathcal E\cap\mathcal E_1\cap\mathcal E_2\cap\mathcal E_3$ with probability
at least $1-T^{-c}$,
\begin{align*}
\max_{t\in[T]}\big\|R_1\hat F_tR_2^\top-F_t^\sharp\big\|_2
\le{}&
C\varepsilon_T^{\mathrm{g,app}}
\Big\{\max_{t\in[T]}\|F_t^\sharp\|_2+\max_{t\in[T]}\|\widetilde E_t\|_2\Big\}
+\max_{t\in[T]}\|U_{A,1}^\top\widetilde E_tU_{A,2}\|_2\\
\le{}&
C\varepsilon_T^{\mathrm{g,app}}(n_{1,\min}n_{2,\min})^{-1/2}(p_1p_2)^{(1-\delta_0)/2}(\log T)^{1/\vartheta_{0f}}\\
&+C\,\frac{(\log T)^{1/\vartheta_{0e}}
+(g_1+g_2+\log T)^{1/\vartheta_{0e}}\varepsilon_T^{\mathrm{g,app}}}
{\sqrt{n_{1,\min}n_{2,\min}}} .
\end{align*}

\end{proof}

\subsection{Proof of row-wise asymptotic normality for group-level loading re-estimation (Theorem~\ref{thm:asymp_normality_group_A1A2})}

Throughout the CLT proofs in this section, the Procrustes rotations are chosen
as the orthogonal polar factors. Specifically, for \(j=1,2\), let
\(
U_{A,j}^\top\hat U_{A,j}=\tilde U_j\tilde \Lambda_j\tilde V_j^\top
\)
be a singular value decomposition, and set
\(
R_j:=\tilde U_j\tilde V_j^\top .
\)
On the high-probability localization event on which
\(\|\hat U_{A,j}\hat U_{A,j}^\top-U_{A,j}U_{A,j}^\top\|_2<1\), the matrix \(U_{A,j}^\top\hat U_{A,j}\) is nonsingular, this polar rotation is unique, and it belongs to the Procrustes solution set in
\eqref{eq:rotation_alignment_main}. Moreover, with
\(\bar U_{A,j}:=\hat U_{A,j}R_j^\top\),
we have
\[
U_{A,j}^\top \bar U_{A,j}
=
U_{A,j}^\top\hat U_{A,j}R_j^\top
=
\tilde U_j\tilde \Lambda_j\tilde U_j^\top
\succeq 0 .
\]
Finally, if \(P_j:=U_{A,j}U_{A,j}^\top\) and
\(\hat P_j:=\hat U_{A,j}\hat U_{A,j}^\top\), then
\[
\|U_{A,j}^\top\hat U_{A,j}-R_j\|_2
\le
C\|\hat P_j-P_j\|_2^2,
\quad j=1,2,
\]
on the same event.
Theorem~\ref{thm:asymp_normality_group_A1A2} is a special case of the following theorem with $n_{1,\max}\asymp n_{1,\min}, n_{2,\max}\asymp n_{2,\min}$. In that case \eqref{eq:loading_CLT_sample_signal_gap2_appendix} reduces to \eqref{eq:loading_CLT_sample_signal_gap2}, its last term being absorbed by the condition $(\log(p_1+p_2))^{\max\{2/\vartheta_{fe},2/\vartheta_e\}-1}\le C_0T$ of Theorem~\ref{thm:initialization_error}, and \eqref{eq:loading_CLT_sample_signal_gap3_appendix} is implied by \eqref{eq:loading_CLT_sample_signal_gap2}.

\begin{theorem}[Row-wise asymptotic normality for loading]
\label{thm:asymp_normality_group_A1A2_appendix}
Suppose the conditions of Theorem~\ref{thm:group_reestimation_rate_appendix} hold. Suppose there exists
\(c>0\) such that
\begin{equation}
\label{eq:CLT_nondegeneracy_conditions_appendix}
\begin{aligned}
\lambda_{\min}\!\left\{
(\Omega_{A,1}^*)^{1/2}\Sigma_{1,i,T}(\Omega_{A,1}^*)^{1/2}
\right\}
&\ge
\frac{c}{n_{1,\min}n_{2,\min}},\\
\lambda_{\min}\!\left\{
(\Omega_{A,2}^*)^{1/2}\Sigma_{2,j,T}(\Omega_{A,2}^*)^{1/2}
\right\}
&\ge
\frac{c}{n_{1,\min}n_{2,\min}} .
\end{aligned}
\end{equation}
Assume further that
\begin{align}\label{eq:loading_CLT_sample_signal_gap_appendix}
\left(\frac{n_{1,\max}}{n_{1,\min}}+\frac{n_{2,\max}}{n_{2,\min}}\right)^{1/2}
\frac{n_{1,\max}n_{2,\max}}{n_{1,\min}n_{2,\min}}\left( \varepsilon_T^{\mathrm{g,app}} +
\frac{ (\log(T))^{1/\vartheta_{fe}} }{T^{1/2} }
+
\frac{\{\log(T)\}^{1/\vartheta_f}}{T}
 \right)     \longrightarrow0 ,
\end{align}
and
\begin{align}
&\frac{n_{1,\max}n_{2,\max}}{n_{1,\min}n_{2,\min}}
\sqrt{\frac{T}{(p_1p_2)^{1-\delta_0}}}
\bigg\{1 + (g_1+g_2)\sqrt{\frac{\log\{T(g_1+g_2)\}}{T}} \nonumber\\
&\qquad\qquad +(g_1+g_2)\frac{(\log\{T(g_1+g_2)\})^{1/\vartheta_e}}{T}\bigg\} \longrightarrow0,
\label{eq:loading_CLT_sample_signal_gap2_appendix}\\
&\sqrt{T(p_1p_2)^{1-\delta_0}}\,\big(\varepsilon_T^{\mathrm{g,app}}\big)^{2}
\longrightarrow0 .
\label{eq:loading_CLT_sample_signal_gap3_appendix}
\end{align}
Then, for indices $1\le i\le g_1,1\le j\le g_2$,
\begin{align*}
\sqrt{T}\,\Sigma_{1,i,T}^{-1/2}R_1
\big(\hat U_{A,1}^\top-R_1^\top U_{A,1}^\top\big)e_i
&\overset{d}{\rightarrow}
\mathcal N(0,I_{r_1}) ,\\
\sqrt{T}\,\Sigma_{2,j,T}^{-1/2}R_2
\big(\hat U_{A,2}^\top-R_2^\top U_{A,2}^\top\big)e_j
&\overset{d}{\rightarrow}
\mathcal N(0,I_{r_2}).
\end{align*}
\end{theorem}

\begin{proof}[Proof of Theorem~\ref{thm:asymp_normality_group_A1A2_appendix}]
We prove the claim for \(\hat U_{A,1}\); the proof for
\(\hat U_{A,2}\) is symmetric. By Theorems~\ref{thm:membership_recovery_exact_appendix} and \ref{thm:group_reestimation_rate_appendix}, in an event $\mathcal E$ with probability at least $1-T^{-c}$, $\hat G_1=G_1,\hat G_2= G_2$ and $\max_{1\le i\le2}\big\|\hat U_{A,i}\hat U_{A,i}^\top-U_{A,i}U_{A,i}^\top\big\|_{2} \le C \varepsilon_T^{\mathrm{g,app}}.$ In the following, we work with the event $\mathcal E$ and consider
\begin{equation*}
Y_t^*
=
U_{A,1}F_t^\sharp U_{A,2}^\top+\widetilde E_t.
\end{equation*}
Let $P_i:=U_{A,i}U_{A,i}^\top$, $P_i^{\perp}:=I_{g_i}-P_i$, and $\hat P_i:=\hat U_{A,i}\hat U_{A,i}^\top$, for $i=1,2$. Let \(R_1\) be the Procrustes rotation between \(\hat U_{A,1}\) and \(U_{A,1}\).
Define
\begin{align*}
&\widehat\Omega_{A,1,T}(\hat P_2):=\frac1T\sum_{t=1}^T F_t^\sharp U_{A,2}^\top\ \hat P_2\ U_{A,2} F_t^{\sharp,\top},
\quad \Omega_{A,1}^*:=\E F_t^\sharp F_t^{\sharp,\top},\\
& M_{1,F}(\hat P_2):=U_{A,1}\widehat\Omega_{A,1,T}(\hat P_2) U_{A,1}^\top,
\quad \bar M_1^*(\hat P_2)=\frac1T\sum_{t=1}^T Y_t^* \hat P_2 Y_t^{*,\top}.
\end{align*}
Then, as in the proof of Theorem~\ref{thm:iterative_projection_recursion_rate_appendix} or Theorem~\ref{thm:group_reestimation_rate_appendix}, in the event $\mathcal E$,
\[
\lambda_{\min}(\widehat\Omega_{A,1,T}(\hat P_2)) =\lambda_{r_1}(M_{1,F}(\hat P_2)) \ge c r_2 \frac{(p_1p_2)^{1-\delta_0}}{n_{1,\max}n_{2,\max}}.
\]
For simplicity, write $\widehat\Omega_{A,1,T}=\widehat\Omega_{A,1,T}(\hat P_2)$. Define
\[
\mathscr D_{1,E}:=\bar M_1^*(\hat P_2) - M_{1,F}(\hat P_2).
\]
Then, by Theorem~\ref{thm:group_reestimation_rate_appendix},
\[
\|\mathscr D_{1,E}\|_2 \le
C r_2
\frac{(p_1p_2)^{1-\delta_0}}{n_{1,\max}n_{2,\max}} \varepsilon_T^{\mathrm{g,app}}.
\]

\paragraph{Step 1: First-order expansion of the aligned eigenspace.}

Since $\bar M_1^*(\hat P_2) = M_{1,F}(\hat P_2) +\mathscr D_{1,E}$, the spectral expansion of \citet[Theorem~1]{xia2021normal} gives
\begin{equation}
\label{eq:projector_taylor_A1}
\hat P_1-P_1
=
P_1^{\perp}\mathscr D_{1,E} U_{A,1}\widehat\Omega_{A,1,T}^{-1}U_{A,1}^\top
+
U_{A,1}\widehat\Omega_{A,1,T}^{-1}U_{A,1}^\top \mathscr D_{1,E}P_1^{\perp}
+
\mathcal R_{P,1},
\end{equation}
where the higher-order remainder satisfies $\|\mathcal R_{P,1}\|_2\le C (\varepsilon_T^{\mathrm{g,app}})^2$.
Multiplying \eqref{eq:projector_taylor_A1} on the left by \(U_{A,1}^\top\) and on the right by
\(P_1^{\perp}e_i\), we obtain
\begin{equation*}
U_{A,1}^\top(\hat P_1-P_1)P_1^{\perp}e_i
=
\widehat\Omega_{A,1,T}^{-1}U_{A,1}^\top\mathscr D_{1,E}P_1^{\perp}e_i
+
U_{A,1}^\top \mathcal R_{P,1} P_1^{\perp}e_i .
\end{equation*}
Polar decomposition of \(U_{A,1}^\top\hat U_{A,1}\) and \eqref{eq:group_reest_A1_rate_appendix} in Theorem~\ref{thm:group_reestimation_rate_appendix} imply
\[
\|U_{A,1}^{\perp\top}\hat U_{A,1}\|_2
\le
C \varepsilon_T^{\mathrm{g,app}},
\quad
\|U_{A,1}^\top\hat U_{A,1}-R_1\|_2
\le
C(\varepsilon_T^{\mathrm{g,app}})^2.
\]
Since $\hat U_{A,1}=U_{A,1} U_{A,1}^\top\hat U_{A,1} + U_{A,1}^\perp U_{A,1}^{\perp\top}\hat U_{A,1}$, it follows that
\begin{equation}
\label{eq:row_taylor_A1}
R_1(\hat U_{A,1}^\top-R_1^\top U_{A,1}^\top)e_i
= R_1\hat U_{A,1}^\top (\hat P_1 -P_1) P_1^{\perp}e_i
=
\widehat\Omega_{A,1,T}^{-1}U_{A,1}^\top\mathscr D_{1,E}P_1^{\perp}e_i
+
\cR_{1,i}^{(1)},
\end{equation}
where $\|\cR_{1,i}^{(1)}\|_2\le C (\varepsilon_T^{\mathrm{g,app}})^2$.
Note that
\[
U_{A,1}^\top\big(\bar M_1^*(\hat P_2)-M_{1,F}(\hat P_2) \big)P_1^{\perp}e_i
=
\frac1T\sum_{t=1}^T
F_t^\sharp U_{A,2}^\top \hat P_2 \widetilde E_t^\top P_1^{\perp}e_i
+
U_{A,1}^\top
\left(
\frac1T\sum_{t=1}^T\widetilde E_t\hat P_2 \widetilde E_t^\top
\right)
P_1^{\perp}e_i .
\]
Therefore, the expansion in \eqref{eq:row_taylor_A1} gives
\begin{equation}
\label{eq:row_expansion_A1_final_sample}
R_1(\hat U_{A,1}^\top-R_1^\top U_{A,1}^\top)e_i
=
\frac1T\sum_{t=1}^T\widehat\psi_{1,t,T}(i)
+ \cR_{1,i}^{(1)} + \cR_{1,i}^{(2)} + \cR_{1,i}^{(E)},
\end{equation}
where
\begin{align*}
\widehat\psi_{1,t,T}(i)
&:=
\widehat\Omega_{A,1,T}^{-1}
F_t^\sharp U_{A,2}^\top \widetilde E_t^\top P_1^{\perp}e_i
\in\mathbb R^{r_1}, \\
\cR_{1,i}^{(2)} &:= \frac1T\sum_{t=1}^T \widehat\Omega_{A,1,T}^{-1}
F_t^\sharp U_{A,2}^\top (\hat P_2 -P_2)\widetilde E_t^\top P_1^{\perp}e_i ,\\
\cR_{1,i}^{(E)}
&:=
\widehat\Omega_{A,1,T}^{-1}U_{A,1}^\top
\left(
\frac1T\sum_{t=1}^T\widetilde E_t\hat P_2 \widetilde E_t^\top
\right)
P_1^{\perp}e_i .
\end{align*}
As in the proof of Theorem~\ref{thm:iterative_projection_recursion_rate_appendix} or Theorem~\ref{thm:group_reestimation_rate_appendix}, in the event $\mathcal E$, $\|\cR_{1,i}^{(2)}\|_2\le C (\varepsilon_T^{\mathrm{g,app}})^2$. Moreover, in the event $\mathcal E$, with $\widetilde\sigma_E=\overline\sigma_E/\sqrt{n_{1,\min}n_{2,\min}}$ being the effective upper noise scale of $\widetilde E_t$,
\begin{align*}
&\cR_{1,i}^{(E)}
=
\widehat\Omega_{A,1,T}^{-1}U_{A,1}^\top
\left(
\frac1T\sum_{t=1}^T\widetilde E_t P_2 \widetilde E_t^\top
\right)
P_1^{\perp}e_i \\
&\qquad+ \widehat\Omega_{A,1,T}^{-1}U_{A,1}^\top
\left(
\frac1T\sum_{t=1}^T\widetilde E_t (\hat P_2 -P_2) \widetilde E_t^\top
\right)
P_1^{\perp}e_i ,\\
&\|\cR_{1,i}^{(E)}\|_2\le    \frac{C r_2 \widetilde\sigma_E^2}{\lambda_{\min}(\widehat\Omega_{A,1,T})}\\
&\qquad+\frac{ C g_2 n_{1,\max}n_{2,\max}} { n_{1,\min}n_{2,\min}(p_1p_2)^{1-\delta_0}}
\left\{\sqrt{\frac{\log\{T(g_1+g_2)\}}{T}} +\frac{\{\log\{T(g_1+g_2)\}\}^{1/\vartheta_e}}{T}\right\}
+  C(\varepsilon_T^{\mathrm{g,app}})^2 \\
&\le C \frac{ n_{1,\max}n_{2,\max}} { n_{1,\min}n_{2,\min}(p_1p_2)^{1-\delta_0}}
\left\{1+ g_2 \sqrt{\frac{\log\{T(g_1+g_2)\}}{T}} + g_2 \frac{\{\log\{T(g_1+g_2)\}\}^{1/\vartheta_e}}{T}\right\}\\
&\qquad+  C(\varepsilon_T^{\mathrm{g,app}})^2 .
\end{align*}

\paragraph{Step 2: CLT for the leading term.}
Let \(Z_t:=(F_t,E_t)\). By the independence of the factor and noise
processes and their strong mixing properties,
\[
\alpha_Z(h)
\le
\alpha_F(h)+\alpha_E(h)
\le
C\exp\{-c h^\kappa\},
\qquad
\kappa:=\min\{\vartheta_{1f},\vartheta_{1e}\},
\quad h\ge1.
\]
For every deterministic \(a\in\mathbb R^{r_1}\),
Assumption~\ref{assum:group_factor_tail_uv} gives
\begin{align*}
&\E\left\|
F_t^{\sharp,\top}(\Omega_{A,1}^*)^{-1}a
\right\|_2^4
\le
C \left\{\operatorname{tr}(A_2^\top A_2)\right\}^2
\left\|
(A_1^\top A_1)^{1/2}
(\Omega_{A,1}^*)^{-1}a
\right\|_2^4 .
\end{align*}
Since $\Omega_{A,1}^* \succeq r_2\underline\sigma_F^2 \lambda_{\min}(A_2^\top A_2)A_1^\top A_1$,
\[
\left\|
(A_1^\top A_1)^{1/2}
(\Omega_{A,1}^*)^{-1}a
\right\|_2^2
\le
\frac{
\|(\Omega_{A,1}^*)^{-1/2}a\|_2^2
}{
r_2\underline\sigma_F^2
\lambda_{\min}(A_2^\top A_2)
}.
\]
Since
\(
\operatorname{tr}(A_2^\top A_2)
\le r_2\lambda_{\max}(A_2^\top A_2)
\),
\eqref{eq:A_scale_from_LR} yields
\begin{equation}
\label{eq:loading_clt_factor_fourth_mode1}
\E\left\|
F_t^{\sharp,\top}(\Omega_{A,1}^*)^{-1}a
\right\|_2^4
\le
C \left(\frac{n_{2,\max}}{n_{2,\min}}\right)^2
\|(\Omega_{A,1}^*)^{-1/2}a\|_2^4.
\end{equation}
For \(v\in\mathbb S^{r_1-1}\),
the conditional fourth-moment bound implied by
Assumption~\ref{assum:group_noise_tail_uv}, the independence of
\(F_t\) and \(E_t\), and
\eqref{eq:loading_clt_factor_fourth_mode1} give
\begin{equation}
\label{eq:loading_clt_influence_fourth_mode1}
\left[
\E\left|
v^\top(\Omega_{A,1}^*)^{1/2}\psi_{1,t,T}(i)
\right|^4
\right]^{1/2}
\le
\frac{C\|P_1^\perp e_i\|_2^2}{n_{1,\min}n_{2,\min}}
\frac{n_{2,\max}}{n_{2,\min}}
\le
\frac{C}{n_{1,\min}n_{2,\min}}
\frac{n_{2,\max}}{n_{2,\min}}.
\end{equation}
For \(a,b\in\mathbb S^{r_1-1}\) and \(1\le s,t\le T\), Davydov's
covariance inequality and \eqref{eq:loading_clt_influence_fourth_mode1}
give
\[
\begin{aligned}
&\left|
\Cov\!\left(
a^\top(\Omega_{A,1}^*)^{1/2}\psi_{1,s,T}(i),
b^\top(\Omega_{A,1}^*)^{1/2}\psi_{1,t,T}(i)
\right)
\right|\\
&\qquad\le
\frac{C}{n_{1,\min}n_{2,\min}}
\frac{n_{2,\max}}{n_{2,\min}}
\left[
\mathbf 1_{\{s=t\}}
+
\alpha_Z(|t-s|)^{1/2}\mathbf 1_{\{s\ne t\}}
\right].
\end{aligned}
\]
It follows from \eqref{eq:long_run_cov_main} that
\[
\begin{aligned}
&\left|
a^\top(\Omega_{A,1}^*)^{1/2}
\Sigma_{1,i,T}
(\Omega_{A,1}^*)^{1/2}b
\right|
\le
\frac{C}{n_{1,\min}n_{2,\min}}
\frac{n_{2,\max}}{n_{2,\min}}
\left\{1+2\sum_{h=1}^{\infty}\alpha_Z(h)^{1/2}\right\}\\
&\qquad\le
\frac{C}{n_{1,\min}n_{2,\min}}
\frac{n_{2,\max}}{n_{2,\min}}.
\end{aligned}
\]
Together with \eqref{eq:CLT_nondegeneracy_conditions_appendix}, this gives
\begin{equation}
\label{eq:loading_clt_covariance_scale_mode1}
\frac{c}{n_{1,\min}n_{2,\min}}I_{r_1}
\preceq
(\Omega_{A,1}^*)^{1/2}
\Sigma_{1,i,T}
(\Omega_{A,1}^*)^{1/2}
\preceq
\frac{C}{n_{1,\min}n_{2,\min}}
\frac{n_{2,\max}}{n_{2,\min}}I_{r_1}.
\end{equation}

Next, we prove
\begin{equation*}
\frac1{\sqrt T}\sum_{t=1}^T \Sigma_{1,i,T}^{-1/2}\psi_{1,t,T}(i)
\overset{d}{\rightarrow}
\mathcal N(0,I_{r_1}).
\end{equation*}
Fix \(u\in\mathbb R^{r_1}\) with \(\|u\|_2=1\), and define
\(
\xi_{t,T}:=u^\top \Sigma_{1,i,T}^{-1/2}\psi_{1,t,T}(i).
\)
Since \(\E(\widetilde E_t\mid F_t)=0\) and \(\widetilde E_t\) is independent of \(F_t\),
\(
\E\xi_{t,T}=0.
\)
The collection
\(\{\xi_{t,T}:1\le t\le T,\ T\ge1\}\) is a centered triangular
array. For each \(T\), \(\xi_{t,T}\) is a measurable function of \(Z_t\).
For \(1\le h\le T-1\), define
\[
\alpha_{\xi,T}(h)
:=
\sup_{1\le q\le T-h}
\alpha\!\left(
\sigma(\xi_{s,T}:1\le s\le q),
\sigma(\xi_{s,T}:q+h\le s\le T)
\right).
\]
For every \(1\le q\le T-h\),
\[
\sigma(\xi_{s,T}:1\le s\le q)
\subseteq
\sigma(Z_s:s\le q),
\qquad
\sigma(\xi_{s,T}:q+h\le s\le T)
\subseteq
\sigma(Z_s:s\ge q+h).
\]
Hence
\[
\alpha_{\xi,T}(h)\le \alpha_Z(h)\le C\exp\{-c h^\kappa\},
\quad 1\le h\le T-1,
\]
uniformly in \(T\).

Note that
\[
\xi_{t,T}
=
(P_1^{\perp}e_i)^\top \widetilde E_tU_{A,2}F_t^{\sharp,\top}(\Omega_{A,1}^*)^{-1} \Sigma_{1,i,T}^{-1/2}u .
\]
For any deterministic \(a\in\mathbb R^{r_1}\), define $w_t(a):=U_{A,2}F_t^{\sharp,\top}(\Omega_{A,1}^*)^{-1}a $.
The tail condition for \(E_t\), together with the independence between
\(E_t\) and \(F_t\), gives
\[
\E\{|(P_1^{\perp}e_i)^\top \widetilde E_t w_t(a)|^4\mid F_t\}
\le
C
\frac{\|P_1^{\perp}e_i\|_2^4}{(n_{1,\min}n_{2,\min})^2}
\|w_t(a)\|_2^4 .
\]
By \eqref{eq:loading_clt_factor_fourth_mode1} and
\(\|U_{A,2}z\|_2=\|z\|_2\),
\[
\E|(P_1^{\perp}e_i)^\top \widetilde E_t w_t(a)|^4
\le
C \frac{1}{(n_{1,\min}n_{2,\min})^2 }
\left(\frac{n_{2,\max}}{n_{2,\min}}\right)^2
\|(\Omega_{A,1}^*)^{-1/2}a\|_2^4 .
\]
Applying this bound with \(a=\Sigma_{1,i,T}^{-1/2}u\), and using
\[
\|(\Omega_{A,1}^*)^{-1/2}a_T\|_2^2
\le
\|(\Omega_{A,1}^*)^{-1/2}\Sigma_{1,i,T}^{-1/2}\|_2^2
\le
C n_{1,\min}n_{2,\min},
\]
which follows from \eqref{eq:CLT_nondegeneracy_conditions_appendix},
yields
\begin{equation}
\label{eq:loading_clt_standardized_fourth_mode1}
\E|\xi_{t,T}|^4
\le
C
\left(\frac{n_{2,\max}}{n_{2,\min}}\right)^2.
\end{equation}
Similarly, we obtain
\begin{equation}
\label{eq:loading_clt_standardized_eighth_mode1}
\E|\xi_{t,T}|^8
\le
C \left(\frac{n_{2,\max}}{n_{2,\min}}\right)^4.
\end{equation}
Davydov's covariance inequality and
\eqref{eq:loading_clt_standardized_fourth_mode1} imply
\begin{equation}
\label{eq:loading_clt_standardized_covariance_mode1}
|\Cov(\xi_{s,T},\xi_{t,T})|
\le
C\frac{n_{2,\max}}{n_{2,\min}}
\left[
\mathbf 1_{\{s=t\}}
+
\exp\{-c|t-s|^\kappa\}\mathbf 1_{\{s\ne t\}}
\right],
\quad 1\le s,t\le T,
\end{equation}
where \(C,c>0\) are constants.
By \eqref{eq:long_run_cov_main},
\begin{equation}
\label{eq:loading_clt_full_sum_variance_mode1}
\Var\left(\frac1{\sqrt T}\sum_{t=1}^T\xi_{t,T}\right)
=
u^\top\Sigma_{1,i,T}^{-1/2}
\left[
\frac1T\Var\left\{\sum_{t=1}^T\psi_{1,t,T}(i)\right\}
\right]
\Sigma_{1,i,T}^{-1/2}u
=u^\top u=1.
\end{equation}
Recall $n_{2,\max}/(Tn_{2,\min})\to0.$
Fix \(A>0\) sufficiently large and set
\[
s_T=\left\lceil A(\log T)^{1/\kappa}\right\rceil,
\qquad
b_T=
\left\lfloor
\left\{
\frac{Ts_T}{n_{2,\max}/n_{2,\min}}
\right\}^{1/2}
\right\rfloor.
\]
Condition \eqref{eq:loading_CLT_sample_signal_gap_appendix} implies
\[
\frac{(n_{2,\max}/n_{2,\min})^3s_T}{T}
\lesssim
\frac{1}{T}
\left(
\frac{n_{1,\max}n_{2,\max}}
{n_{1,\min}n_{2,\min}}
\right)^2
\left\{
\frac{n_{1,\max}}{n_{1,\min}} +
\frac{n_{2,\max}}{n_{2,\min}}
\right\}
\{\log(T)\}^{1/\vartheta_{fe}}
=o(1),
\]
where we used $1/\vartheta_{fe}>1/\kappa$. Since
\[
b_T\asymp
\left\{
\frac{Ts_T}{n_{2,\max}/n_{2,\min}}
\right\}^{1/2},
\]
we have
\begin{equation}
\label{eq:loading_clt_block_rates_mode1}
\frac{(n_{2,\max}/n_{2,\min})s_T}{b_T}
\asymp
\frac{b_T(n_{2,\max}/n_{2,\min})^2}{T}
\asymp
\left\{
\frac{(n_{2,\max}/n_{2,\min})^3s_T}{T}
\right\}^{1/2}
=o(1).
\end{equation}
Set
\[
m_T:=\left\lfloor\frac{T}{b_T+s_T}\right\rfloor,
\]
and, for \(1\le\ell\le m_T\), define
\[
B_{\ell,T}
:=
\sum_{t=(\ell-1)(b_T+s_T)+1}^{
(\ell-1)(b_T+s_T)+b_T
}
\xi_{t,T},
\qquad
R_T
:=
\sum_{t=1}^T\xi_{t,T}
-
\sum_{\ell=1}^{m_T}B_{\ell,T}.
\]
The number of summands in \(R_T\) is at most
\(m_Ts_T+b_T+s_T\). Hence
\eqref{eq:loading_clt_standardized_covariance_mode1} and the first
relation in \eqref{eq:loading_clt_block_rates_mode1} give
\begin{equation}
\label{eq:loading_clt_small_blocks_mode1}
\frac1T\E R_T^2
\le
C\frac{n_{2,\max}}{n_{2,\min}}
\left(
\frac{s_T}{b_T}
+
\frac{b_T+s_T}{T}
\right)
\le
C\frac{(n_{2,\max}/n_{2,\min})s_T}{b_T}
=o(1).
\end{equation}
Equation~\eqref{eq:loading_clt_standardized_eighth_mode1} and
Hölder's inequality give, uniformly in the time indices,
\[
\begin{aligned}
\|\xi_{t_1,T}\|_8
&\le
C\left(\frac{n_{2,\max}}{n_{2,\min}}\right)^{1/2},\\
\|\xi_{t_1,T}\xi_{t_2,T}\|_4
&\le
C\frac{n_{2,\max}}{n_{2,\min}},\\
\|\xi_{t_1,T}\xi_{t_2,T}\xi_{t_3,T}\|_{8/3}
&\le
C\left(\frac{n_{2,\max}}{n_{2,\min}}\right)^{3/2}.
\end{aligned}
\]
Fix \(1\le\ell\le m_T\), and write
\(a=(\ell-1)(b_T+s_T)\) within this paragraph. For
\(a+1\le t_1\le t_2\le t_3\le t_4\le a+b_T\), suppose first that
the largest of \(t_2-t_1,t_3-t_2,t_4-t_3\) is one of the two outer
gaps. Centering and Davydov's inequality with exponents \(8\) and
\(8/3\) give
\[
\left|
\E\prod_{j=1}^4\xi_{t_j,T}
\right|
\le
C\left(\frac{n_{2,\max}}{n_{2,\min}}\right)^2
\exp\left[
-c\left\{
\max_{1\le j\le3}(t_{j+1}-t_j)
\right\}^{\kappa}
\right].
\]
If \(t_3-t_2\) is the largest gap, then
\begin{align*}
\E\prod_{j=1}^4\xi_{t_j,T}
={}&
\Cov\!\left(
\xi_{t_1,T}\xi_{t_2,T},
\xi_{t_3,T}\xi_{t_4,T}
\right)
+
\E(\xi_{t_1,T}\xi_{t_2,T})
\E(\xi_{t_3,T}\xi_{t_4,T}).
\end{align*}
Davydov's inequality with exponents \(4\) and \(4\), together with
\eqref{eq:loading_clt_standardized_covariance_mode1}, therefore gives,
for all \(a+1\le t_1\le t_2\le t_3\le t_4\le a+b_T\),
\begin{align*}
\left|
\E\prod_{j=1}^4\xi_{t_j,T}
\right|
\le{}&
C\left(\frac{n_{2,\max}}{n_{2,\min}}\right)^2
\Bigg[
\exp\left[
-c\left\{
\max_{1\le j\le3}(t_{j+1}-t_j)
\right\}^{\kappa}
\right]\\
&\qquad+
\exp\left[
-c\left\{
(t_2-t_1)^\kappa+(t_4-t_3)^\kappa
\right\}
\right]
\Bigg].
\end{align*}
Whenever a covariance factor has zero temporal gap, the corresponding
bound follows from Hölder's inequality. The exponential mixing rate
implies
\[
\begin{aligned}
&\sum_{a+1\le t_1\le t_2\le t_3\le t_4\le a+b_T}
\exp\left[
-c\left\{
\max_{1\le j\le3}(t_{j+1}-t_j)
\right\}^{\kappa}
\right]
\le Cb_T,\\
&\sum_{a+1\le t_1\le t_2\le t_3\le t_4\le a+b_T}
\exp\left[
-c\left\{
(t_2-t_1)^\kappa+(t_4-t_3)^\kappa
\right\}
\right]
\le Cb_T^2,
\end{aligned}
\]
where
\(\sum_{h=0}^{\infty}(h+1)^2e^{-ch^\kappa}<\infty\).
Consequently,
\begin{equation}
\label{eq:loading_clt_big_block_fourth_mode1}
\E|B_{\ell,T}|^4
\le
4!\sum_{a+1\le t_1\le t_2\le t_3\le t_4\le a+b_T}
\left|
\E\prod_{j=1}^4\xi_{t_j,T}
\right|
\le
Cb_T^2
\left(\frac{n_{2,\max}}{n_{2,\min}}\right)^2.
\end{equation}
Let \(B_{\ell,T}^*\), \(1\le\ell\le m_T\), be independent random
variables satisfying \(B_{\ell,T}^*\overset{d}=B_{\ell,T}\).
Since \(m_T\le T/b_T\), the second relation in
\eqref{eq:loading_clt_block_rates_mode1} and
\eqref{eq:loading_clt_big_block_fourth_mode1} give
\[
\frac1{T^2}\sum_{\ell=1}^{m_T}\E|B_{\ell,T}^*|^4
\le
C\frac{b_T(n_{2,\max}/n_{2,\min})^2}{T}
=o(1).
\]
Consequently, for every \(\varepsilon>0\),
\begin{align*}
&\frac1T\sum_{\ell=1}^{m_T}
\E\left[
(B_{\ell,T}^*)^2
\mathbf 1_{\{|B_{\ell,T}^*|>\varepsilon\sqrt T\}}
\right]
\le
\frac1{\varepsilon^2T^2}
\sum_{\ell=1}^{m_T}\E|B_{\ell,T}^*|^4
=o(1).
\end{align*}
Since
\[
\sum_{t=1}^T\xi_{t,T}
=
\sum_{\ell=1}^{m_T}B_{\ell,T}+R_T,
\]
\eqref{eq:loading_clt_full_sum_variance_mode1} and
\eqref{eq:loading_clt_small_blocks_mode1} imply
\begin{align*}
\left|
\frac1T
\Var\left(\sum_{\ell=1}^{m_T}B_{\ell,T}\right)-1
\right|
&\le
\left| \frac1T \Var\left(\sum_{t=1}^T\xi_{t,T}\right)-1 \right|
+
\frac1T\Var(R_T)\\
&\quad+
\frac2T
\left\{
\Var\left(\sum_{t=1}^T\xi_{t,T}\right)
\Var(R_T)
\right\}^{1/2}\\
&
=o(1).
\end{align*}
For \(k>\ell\), the distance between the \(\ell\)th and \(k\)th big
blocks is at least
\[
s_T+(k-\ell-1)(b_T+s_T).
\]
Davydov's inequality and
\eqref{eq:loading_clt_big_block_fourth_mode1} give
\begin{align*}
\sum_{1\le\ell<k\le m_T}
|\Cov(B_{\ell,T},B_{k,T})|
&\le
C m_Tb_T\frac{n_{2,\max}}{n_{2,\min}}
\sum_{q=1}^{m_T-1}
\exp\left[
-c\{s_T+(q-1)(b_T+s_T)\}^{\kappa}
\right]\\
&\le
CT\frac{n_{2,\max}}{n_{2,\min}}e^{-c's_T^\kappa}
=o(T).
\end{align*}
Since \(n_{2,\max}/(Tn_{2,\min})\to0\), for all sufficiently large
\(T\),
\[
\frac{n_{2,\max}}{n_{2,\min}}e^{-c's_T^\kappa}
\le
T^{1-c'A^\kappa}
=o(1)
\]
upon choosing \(A\) so that \(c'A^\kappa>1\). Hence
\begin{align*}
\frac1T\sum_{\ell=1}^{m_T}\Var(B_{\ell,T}^*)
&=
\frac1T\sum_{\ell=1}^{m_T}\Var(B_{\ell,T})
=
\frac1T
\Var\left(\sum_{\ell=1}^{m_T}B_{\ell,T}\right)
+o(1)
\to1.
\end{align*}
The Lindeberg--Feller central limit theorem therefore yields
\[
\frac1{\sqrt T}\sum_{\ell=1}^{m_T}B_{\ell,T}^*
\overset{d}{\longrightarrow}\mathcal N(0,1).
\]
For every \(z\in\mathbb R\), the strong-mixing covariance inequality
for bounded random variables gives
\[
\left|
\E\exp\left\{\frac{iz}{\sqrt T}
\sum_{\ell=1}^{m_T}B_{\ell,T}\right\}
-
\prod_{\ell=1}^{m_T}
\E\exp\left\{\frac{iz}{\sqrt T}B_{\ell,T}\right\}
\right|
\le
4m_T\alpha_Z(s_T)
=o(1),
\]
where the last relation follows by choosing \(A\) sufficiently large.
By the independence of \(\{B_{\ell,T}^*\}_{\ell=1}^{m_T}\),
\[
\prod_{\ell=1}^{m_T}
\E\exp\left\{\frac{iz}{\sqrt T}B_{\ell,T}\right\}
=
\E\exp\left\{
\frac{iz}{\sqrt T}\sum_{\ell=1}^{m_T}B_{\ell,T}^*
\right\}.
\]
Together with \eqref{eq:loading_clt_small_blocks_mode1}, this proves
\[
\frac1{\sqrt T}\sum_{t=1}^T\xi_{t,T}
\overset{d}{\longrightarrow}
\mathcal N(0,1).
\]
Since this holds for every unit vector \(u\in\mathbb R^{r_1}\), the Cramér--Wold device yields
\[
\frac1{\sqrt T}\sum_{t=1}^T \Sigma_{1,i,T}^{-1/2}\psi_{1,t,T}(i)
\overset{d}{\rightarrow}
\mathcal N(0,I_{r_1}).
\]

As
\begin{align*}
\widehat\Omega_{A,1,T}-\Omega_{A,1}^*  =  \frac1T\sum_{t=1}^T F_t^\sharp U_{A,2}^\top (\hat P_2-P_2) U_{A,2} F_t^{\sharp,\top} + \frac1T\sum_{t=1}^T F_t^\sharp F_t^{\sharp,\top} -\E F_t^\sharp F_t^{\sharp,\top},
\end{align*}
we have
\[
\begin{aligned}
&\left(\frac{n_{2,\max}}{n_{2,\min}}\right)^{1/2}
\left\|
(\Omega_{A,1}^*)^{-1/2}
(\widehat\Omega_{A,1,T}-\Omega_{A,1}^*)
(\Omega_{A,1}^*)^{-1/2}
\right\|_2\\
&\quad\le
\left(\frac{n_{2,\max}}{n_{2,\min}}\right)^{1/2}
\frac{\|\widehat\Omega_{A,1,T}-\Omega_{A,1}^*\|_2}
{\lambda_{\min}(\Omega_{A,1}^*)}\\
&\quad\le
C
\left(\frac{n_{2,\max}}{n_{2,\min}}\right)^{1/2}
\frac{n_{1,\max}n_{2,\max}}{n_{1,\min}n_{2,\min}}\left( \varepsilon_T^{\mathrm{g,app}} +
r_2^{2/\vartheta_{0f}-1} \left\{
\sqrt{\frac{r_1+\log(T)}{T}}
+
\frac{\{r_1+\log(T)\}^{1/\vartheta_f}}{T}
\right\} \right)\\
&\quad=o(1),
\end{aligned}
\]
where the last relation follows from \eqref{eq:loading_CLT_sample_signal_gap_appendix}. As
\begin{align*}
&(\Omega_{A,1}^*)^{1/2}
\widehat\Omega_{A,1,T}^{-1}
(\Omega_{A,1}^*)^{1/2} =
\left[
I_{r_1}
+
(\Omega_{A,1}^*)^{-1/2}
(\widehat\Omega_{A,1,T}-\Omega_{A,1}^*)
(\Omega_{A,1}^*)^{-1/2}
\right]^{-1},
\end{align*}
we have
\begin{equation}
\label{eq:loading_clt_relative_inverse_mode1}
\left(\frac{n_{2,\max}}{n_{2,\min}}\right)^{1/2}
\left\|
(\Omega_{A,1}^*)^{1/2}
\left\{
\widehat\Omega_{A,1,T}^{-1}-(\Omega_{A,1}^*)^{-1}
\right\}
(\Omega_{A,1}^*)^{1/2}
\right\|_2
=o_{\mathbb P}(1).
\end{equation}
By \eqref{eq:loading_clt_covariance_scale_mode1},
\[
\|\Sigma_{1,i,T}^{-1/2}(\Omega_{A,1}^*)^{-1/2}\|_2
\|(\Omega_{A,1}^*)^{1/2}\Sigma_{1,i,T}^{1/2}\|_2
\le
C\left(\frac{n_{2,\max}}{n_{2,\min}}\right)^{1/2}.
\]
It follows from \eqref{eq:loading_clt_relative_inverse_mode1} that
\begin{align*}
&\left\|
\Sigma_{1,i,T}^{-1/2}
\{\widehat\Omega_{A,1,T}^{-1}-(\Omega_{A,1}^*)^{-1} \}\Omega_{A,1}^*
\Sigma_{1,i,T}^{1/2}
\right\|_2\\
&\le
\|\Sigma_{1,i,T}^{-1/2}(\Omega_{A,1}^*)^{-1/2}\|_2
\|(\Omega_{A,1}^*)^{1/2}\{\widehat\Omega_{A,1,T}^{-1}-(\Omega_{A,1}^*)^{-1} \}(\Omega_{A,1}^*)^{1/2}\|_2
\|(\Omega_{A,1}^*)^{1/2}\Sigma_{1,i,T}^{1/2}\|_2
=o_{\mathbb P}(1).
\end{align*}
Since
\[
\widehat\psi_{1,t,T}(i)-\psi_{1,t,T}(i)
=
\{\widehat\Omega_{A,1,T}^{-1}-(\Omega_{A,1}^*)^{-1} \}\Omega_{A,1}^*\psi_{1,t,T}(i),
\]
the leading-term CLT gives
\begin{align}
\label{eq:sample_inverse_replacement_A1}
&\frac1{\sqrt T}\sum_{t=1}^T
\Sigma_{1,i,T}^{-1/2}
\{\widehat\psi_{1,t,T}(i)-\psi_{1,t,T}(i)\} \notag\\
&=
\Sigma_{1,i,T}^{-1/2}
\{\widehat\Omega_{A,1,T}^{-1}-(\Omega_{A,1}^*)^{-1} \} \Omega_{A,1}^*
\Sigma_{1,i,T}^{1/2}
\left\{
\frac1{\sqrt T}\sum_{t=1}^T
\Sigma_{1,i,T}^{-1/2}\psi_{1,t,T}(i)
\right\}
=o_{\mathbb P}(1).
\end{align}

It remains to show that the remainders in
\eqref{eq:row_expansion_A1_final_sample} are negligible after
standardization. By \eqref{eq:CLT_nondegeneracy_conditions_appendix},
$\Sigma_{1,i,T}\succeq c\,(n_{1,\min}n_{2,\min})^{-1}(\Omega_{A,1}^*)^{-1}$,
and by \eqref{eq:factor_mode1_second_moment} and \eqref{eq:A_scale_from_LR},
\[
\lambda_{\max}(\Omega_{A,1}^*)
\le r_2\overline\sigma_F^2\,
\lambda_{\max}(A_1^\top A_1)\lambda_{\max}(A_2^\top A_2)
\le C\frac{(p_1p_2)^{1-\delta_0}}{n_{1,\min}n_{2,\min}},
\]
so that
\begin{equation}
\label{eq:loading_clt_sigma_inverse_scale_mode1}
\|\Sigma_{1,i,T}^{-1/2}\|_2^2
=\frac{1}{\lambda_{\min}(\Sigma_{1,i,T})}
\le\frac{n_{1,\min}n_{2,\min}\,\lambda_{\max}(\Omega_{A,1}^*)}{c}
\le C(p_1p_2)^{1-\delta_0}.
\end{equation}
Together with the bounds on $\|\cR_{1,i}^{(1)}\|_2$, $\|\cR_{1,i}^{(2)}\|_2$
and $\|\cR_{1,i}^{(E)}\|_2$, this gives, in the event $\mathcal E$,
\[
\begin{aligned}
&\sqrt T\,\|\Sigma_{1,i,T}^{-1/2}\|_2
\big(\|\cR_{1,i}^{(1)}\|_2+\|\cR_{1,i}^{(2)}\|_2+\|\cR_{1,i}^{(E)}\|_2\big)\\
&\le C\frac{n_{1,\max}n_{2,\max}}{n_{1,\min}n_{2,\min}}
\sqrt{\frac{T}{(p_1p_2)^{1-\delta_0}}}
\left\{1+g_2\sqrt{\frac{\log\{T(g_1+g_2)\}}{T}}+g_2\frac{(\log\{T(g_1+g_2)\})^{1/\vartheta_e}}{T}\right\}\\
&\quad + C\sqrt{T(p_1p_2)^{1-\delta_0}}\,(\varepsilon_T^{\mathrm{g,app}})^2\\
&=o(1),
\end{aligned}
\]
where the last relation follows from
\eqref{eq:loading_CLT_sample_signal_gap2_appendix} and
\eqref{eq:loading_CLT_sample_signal_gap3_appendix}. The leading constant
term $\sqrt{T/(p_1p_2)^{1-\delta_0}}$ is the standardized deterministic bias
$\widehat\Omega_{A,1,T}^{-1}U_{A,1}^\top\E(\widetilde E_tP_2\widetilde E_t^\top)P_1^\perp e_i$
of the projected noise covariance, which is why
\eqref{eq:loading_CLT_sample_signal_gap2_appendix} requires
$T=o\{(p_1p_2)^{1-\delta_0}\}$. Combining this with
\eqref{eq:row_expansion_A1_final_sample} and
\eqref{eq:sample_inverse_replacement_A1}, we obtain
\[
\sqrt T
\left\|
\Sigma_{1,i,T}^{-1/2}
\left[
R_1(\hat U_{A,1}^\top-R_1^\top U_{A,1}^\top)e_i
-\frac1T\sum_{t=1}^T\psi_{1,t,T}(i)
\right]
\right\|_2
=o_{\mathbb P}(1).
\]
Equivalently,
\[
\sqrt T\,\Sigma_{1,i,T}^{-1/2}
R_1(\hat U_{A,1}^\top-R_1^\top U_{A,1}^\top)e_i
-
\frac1{\sqrt T}\sum_{t=1}^T \Sigma_{1,i,T}^{-1/2} \psi_{1,t,T}(i)
=o_{\mathbb P}(1).
\]
Slutsky's theorem then gives
\[
\sqrt T\,\Sigma_{1,i,T}^{-1/2}
R_1(\hat U_{A,1}^\top-R_1^\top U_{A,1}^\top)e_i
\overset{d}{\rightarrow}
\mathcal N(0,I_{r_1}).
\]

\end{proof}

\subsection{Proof of single-time inference for the factors (Theorem~\ref{thm:single_time_factor_CLT})}

\begin{assumption}[Fixed-time cross-sectional CLT for aggregated noise]
\label{assum:fixed_t_CLT_tildeE_appendix}
Let $\widetilde E_t$ be the aggregated noise in \eqref{eq:group_level_model_main}, and $n_{1,\min}n_{2,\min}\to\infty $.
For a fixed time index $t$, the limit
$\Xi_t:=\lim n_{1,\min}n_{2,\min}\Cov\{\vec(U_{A,1}^\top\widetilde E_tU_{A,2})\}$ exists and
\[
\sqrt{n_{1,\min}n_{2,\min}}\,\vec(U_{A,1}^\top\widetilde E_tU_{A,2})
\overset{d}{\rightarrow}\mathcal N(0,\Xi_t).
\]
\end{assumption}

Theorem~\ref{thm:single_time_factor_CLT} is a special case of the following
theorem with $n_{1,\max}\asymp n_{1,\min}\asymp p_1/g_1$ and
$n_{2,\max}\asymp n_{2,\min}\asymp p_2/g_2$, in which case
$p_1p_2/(g_1g_2)\asymp n_{1,\min}n_{2,\min}$ and
\eqref{eq:rate_condition_for_factor_inference_appendix} reduces to
\eqref{eq:rate_condition_for_factor_inference}.

\begin{theorem}[Single-time inference for the factors]
\label{thm:single_time_factor_CLT_appendix}
Suppose Assumptions~\ref{assum:group_noise_tail_uv},
\ref{assum:group_factor_tail_uv}, \ref{assum:group_loading_strength},
\ref{assum:group_membership}, and \ref{assum:group_separation} hold, and
Assumption~\ref{assum:fixed_t_CLT_tildeE_appendix} holds for a fixed time index $t$.
Assume also the conditions of
Theorem~\ref{thm:membership_recovery_exact_appendix} hold, and that
\begin{equation}
\label{eq:rate_condition_for_factor_inference_appendix}
(p_1p_2)^{(1-\delta_0)/2} (\varepsilon_T^{\mathrm{g,app}})^2\to0,
\qquad
(g_1+g_2)^{1/\vartheta_{0e}} \varepsilon_T^{\mathrm{g,app}}\to0 .
\end{equation}
Let $R_1,R_2$ be the polar rotations in \eqref{eq:rotation_alignment_main}
and $\hat F_t$ the factor estimator in
Theorem~\ref{thm:group_reestimation_rate_appendix}. Then
\begin{equation}
\label{eq:factor_CLT_appendix}
\sqrt{n_{1,\min}n_{2,\min}}\;
\vec\big(R_1\hat F_tR_2^\top-F_t^\sharp\big)
\overset{d}{\rightarrow}
\mathcal N(0,\Xi_t).
\end{equation}
\end{theorem}

\begin{proof}[Proof of Theorem~\ref{thm:single_time_factor_CLT_appendix}]
By Theorems~\ref{thm:membership_recovery_exact_appendix} and
\ref{thm:group_reestimation_rate_appendix}, in an event $\mathcal E$ with
probability at least $1-T^{-c}$, $\hat G_1=G_1$ and $\hat G_2=G_2$ up to a
relabeling of the groups, which leaves $\hat F_t$, $F_t^\sharp$ and
$U_{A,1}^\top\widetilde E_tU_{A,2}$ unchanged, and
$\max_{1\le k\le2}\|\hat P_k-P_k\|_2\le C\varepsilon_T^{\mathrm{g,app}}$,
where $P_k:=U_{A,k}U_{A,k}^\top$ and $\hat P_k:=\hat U_{A,k}\hat U_{A,k}^\top$.
In the following, we work in the event $\mathcal E$, in which
\[
\hat F_t=\hat U_{A,1}^\top Y_t^*\hat U_{A,2},
\qquad
Y_t^*=U_{A,1}F_t^\sharp U_{A,2}^\top+\widetilde E_t .
\]
As in the proof of Theorem~\ref{thm:asymp_normality_group_A1A2_appendix}, let
$\bar U_{A,k}:=\hat U_{A,k}R_k^\top$, $k=1,2$, so that
$R_1\hat F_tR_2^\top=\bar U_{A,1}^\top Y_t^*\bar U_{A,2}$. Since the $R_k$
are the polar rotations, the facts collected before
Theorem~\ref{thm:asymp_normality_group_A1A2_appendix} give, in $\mathcal E$,
\begin{equation}
\label{eq:polar_alignment_bounds_factor}
\begin{aligned}
\|\bar U_{A,k}-U_{A,k}\|_2
&\le C\|\hat P_k-P_k\|_2\le C\varepsilon_T^{\mathrm{g,app}},\\
\|U_{A,k}^\top\bar U_{A,k}-I_{r_k}\|_2
&\le C\|\hat P_k-P_k\|_2^2\le C(\varepsilon_T^{\mathrm{g,app}})^2,
\end{aligned}
\qquad k=1,2 .
\end{equation}

\paragraph{Step 1: Expansion.}
Substituting $Y_t^*=U_{A,1}F_t^\sharp U_{A,2}^\top+\widetilde E_t$ into
$R_1\hat F_tR_2^\top=\bar U_{A,1}^\top Y_t^*\bar U_{A,2}$, we obtain
\begin{equation}
\label{eq:factor_expansion_appendix}
R_1\hat F_tR_2^\top-F_t^\sharp
=U_{A,1}^\top\widetilde E_tU_{A,2}+\cR_t^{(F)}+\cR_t^{(E)},
\end{equation}
where
\[
\cR_t^{(F)}
:=(\bar U_{A,1}^\top U_{A,1})F_t^\sharp(U_{A,2}^\top\bar U_{A,2})-F_t^\sharp,
\qquad
\cR_t^{(E)}
:=\bar U_{A,1}^\top\widetilde E_t\bar U_{A,2}
-U_{A,1}^\top\widetilde E_tU_{A,2}.
\]
Writing
$\cR_t^{(F)}=(\bar U_{A,1}^\top U_{A,1}-I_{r_1})F_t^\sharp(U_{A,2}^\top\bar U_{A,2})
+F_t^\sharp(U_{A,2}^\top\bar U_{A,2}-I_{r_2})$
and
$\cR_t^{(E)}=(\bar U_{A,1}-U_{A,1})^\top\widetilde E_t\bar U_{A,2}
+U_{A,1}^\top\widetilde E_t(\bar U_{A,2}-U_{A,2})$,
and using $\|\bar U_{A,k}\|_2=\|U_{A,k}\|_2=1$ and
\eqref{eq:polar_alignment_bounds_factor}, we have, in $\mathcal E$,
\begin{equation}
\label{eq:factor_remainder_bounds}
\|\cR_t^{(F)}\|_2\le C(\varepsilon_T^{\mathrm{g,app}})^2\|F_t^\sharp\|_2,
\qquad
\|\cR_t^{(E)}\|_2\le C\varepsilon_T^{\mathrm{g,app}}\|\widetilde E_t\|_2 .
\end{equation}

\paragraph{Step 2: Bounds for $\|F_t^\sharp\|_2$ and $\|\widetilde E_t\|_2$ at the fixed $t$.}
Let $\mathcal N_{r_1}$ and $\mathcal N_{r_2}$ be $1/3$-nets of
$\mathbb S^{r_1-1}$ and $\mathbb S^{r_2-1}$ with
$|\mathcal N_{r_1}|\le7^{r_1}$ and $|\mathcal N_{r_2}|\le7^{r_2}$
\citep[Corollary~4.2.13]{vershynin2018high}. By the $\epsilon$-net covering \eqref{eq:1/3net-9/2-uv} and the tail bound in
Assumption~\ref{assum:group_factor_tail_uv}, for all $x\ge0$,
\[
\P\Big(\|F_t\|_2\ge\frac92\,\overline\sigma_F\,x\Big)
\le\sum_{u\in\mathcal N_{r_1}}\sum_{v\in\mathcal N_{r_2}}
\P\big(|u^\top F_tv|\ge\overline\sigma_Fx\big)
\le C\,7^{r_1+r_2}e^{-cx^{\vartheta_{0f}}},
\]
so that $\|F_t\|_2=O_{\P}(1)$. Since
$F_t^\sharp=(A_1^\top A_1)^{1/2}F_t(A_2^\top A_2)^{1/2}$,
\eqref{eq:A_scale_from_LR} gives
\begin{equation}
\label{eq:Fsharp_fixed_t_bound}
\|F_t^\sharp\|_2
\le\lambda_{\max}^{1/2}(A_1^\top A_1)\lambda_{\max}^{1/2}(A_2^\top A_2)\|F_t\|_2
=O_{\P}\!\left(\frac{(p_1p_2)^{(1-\delta_0)/2}}{\sqrt{n_{1,\min}n_{2,\min}}}\right).
\end{equation}
Similarly, let $\mathcal N_{g_1}$ and $\mathcal N_{g_2}$ be $1/3$-nets of
$\mathbb S^{g_1-1}$ and $\mathbb S^{g_2-1}$ with
$|\mathcal N_{g_1}|\le7^{g_1}$ and $|\mathcal N_{g_2}|\le7^{g_2}$. By
\eqref{eq:1/3net-9/2-uv} and the aggregated noise tail bound
\eqref{eq:aggregated_noise_tail_bound}, for all $x\ge0$,
\[
\begin{aligned}
\P\Big(\|\widetilde E_t\|_2\ge\frac92\,
\frac{\overline\sigma_E}{\sqrt{n_{1,\min}n_{2,\min}}}\,x\Big)
&\le\sum_{u\in\mathcal N_{g_1}}\sum_{v\in\mathcal N_{g_2}}
\P\Big(|u^\top\widetilde E_tv|\ge
\frac{\overline\sigma_E}{\sqrt{n_{1,\min}n_{2,\min}}}\,x\Big)\\
&\le C\exp\{C(g_1+g_2)-cx^{\vartheta_{0e}}\}.
\end{aligned}
\]
Taking $x=K(g_1+g_2)^{1/\vartheta_{0e}}$ with $K>0$ large shows
\begin{equation}
\label{eq:tildeE_fixed_t_bound}
\|\widetilde E_t\|_2
=O_{\P}\!\left(\frac{(g_1+g_2)^{1/\vartheta_{0e}}}{\sqrt{n_{1,\min}n_{2,\min}}}\right).
\end{equation}

\paragraph{Step 3: Negligibility of the remainders.}
Combining \eqref{eq:factor_remainder_bounds},
\eqref{eq:Fsharp_fixed_t_bound} and \eqref{eq:tildeE_fixed_t_bound} with
\eqref{eq:rate_condition_for_factor_inference_appendix}, we have, in
$\mathcal E$,
\begin{align*}
&\sqrt{n_{1,\min}n_{2,\min}}\,
\big(\|\cR_t^{(F)}\|_2+\|\cR_t^{(E)}\|_2\big)\\
&\quad=O_{\P}\!\left( (p_1p_2)^{(1-\delta_0)/2}(\varepsilon_T^{\mathrm{g,app}})^2
+(g_1+g_2)^{1/\vartheta_{0e}}\varepsilon_T^{\mathrm{g,app}} \right)
=o_{\P}(1).
\end{align*}
Since $\P(\mathcal E^{\mathsf c})\le T^{-c}\to0$, the expansion
\eqref{eq:factor_expansion_appendix} holds with probability tending to one,
and therefore
\[
\sqrt{n_{1,\min}n_{2,\min}}\,
\Big\|\vec\big(R_1\hat F_tR_2^\top-F_t^\sharp\big)
-\vec\big(U_{A,1}^\top\widetilde E_tU_{A,2}\big)\Big\|_2
=o_{\P}(1).
\]

\paragraph{Step 4: Conclusion.}
By Assumption~\ref{assum:fixed_t_CLT_tildeE_appendix},
$\sqrt{n_{1,\min}n_{2,\min}}\,\vec(U_{A,1}^\top\widetilde E_tU_{A,2})
\overset{d}{\rightarrow}\mathcal N(0,\Xi_t)$, and Slutsky's theorem gives
\eqref{eq:factor_CLT_appendix}. The statements for rows and columns in
Theorem~\ref{thm:single_time_factor_CLT} follow from the continuous mapping
theorem, since for $M\in\R^{r_1\times r_2}$,
$M^\top e_a=(I_{r_2}\otimes e_a^\top)\vec(M)$ and
$Me_b=(e_b^\top\otimes I_{r_1})\vec(M)$.
\end{proof}

\section{Technical Lemmas}\label{supp:lemmas}

\subsection{Concentration Bounds}

\begin{lemma}[Concentration for projected factor quadratic forms]
\label{lem:conc_UA_FR}
Suppose Assumption~\ref{assum:group_factor_tail_uv} holds.
Let $U_A\in\mathbb R^{r_1\times s_1}$ be a fixed orthonormal matrix such that $U_A^\top U_A=I_{s_1}$ for some $1\le s_1\le r_1$.
Let $W_R\in\mathbb R^{r_2\times r_2}$ be a fixed positive semidefinite matrix, and define
\[
\mathcal S_T(U_A,W_R)
:=
\sum_{t=1}^{T}
\Big(
U_A^\top F_t W_R F_t^\top U_A
-
\mathbb E(U_A^\top F_t W_R F_t^\top U_A)
\Big).
\]
Then there exist constants $C,c_1,c_2>0$, depending only on the constants in Assumption~\ref{assum:group_factor_tail_uv}, such that for all $x\ge 0$,
\begin{equation}
\label{eq:conc_UA_FR}
\mathbb P\!\left(
\|\mathcal S_T(U_A,W_R)\|_{2}
>
C \|W_R\|_{2}\,r_2^{2/\vartheta_{0f}}\,x
\right)
\le
7^{s_1}
\left[
T\exp\{-c_1 x^{\vartheta_f}\}
+
\exp\{-c_2 x^2/T\}
\right],
\end{equation}
where
\[
\frac1{\vartheta_f}
=
\frac{2}{\vartheta_{0f}}+\frac1{\vartheta_{1f}}.
\]
\end{lemma}

\begin{proof}
The claim is trivial when $W_R=0$, so assume $W_R\neq 0$ throughout.
Write $W_R=\|W_R\|_{2}\,\bar W_R$, $\bar W_R:=W_R/\|W_R\|_{2}$.
Then \(0\preceq \bar W_R \preceq I_{r_2}\).

\medskip
\noindent
\textbf{Step 1: Reduction to a centered scalar process.}
Fix $u\in\mathbb S^{s_1-1}$ and define
\[
b_t(u)
:=
u^\top
\Big(
U_A^\top F_t\bar W_R F_t^\top U_A
-
\mathbb E(U_A^\top F_t\bar W_R F_t^\top U_A)
\Big)u,
\quad t\ge 1.
\]
Let $q:=U_Au\in\mathbb R^{r_1}$. Since $U_A^\top U_A=I_{s_1}$ and $\|u\|_2=1$, $\|q\|_2^2=u^\top U_A^\top U_Au=1.$
Hence
\[
b_t(u)
=
q^\top
\Big(
F_t\bar W_R F_t^\top-\mathbb E(F_t\bar W_R F_t^\top)
\Big)q.
\]
Because $b_t(u)$ is a measurable function of $F_t$, its strong mixing coefficients satisfy $\alpha_{b(u)}(h)\le \alpha_F(h), h\ge 1$.
By Assumption~\ref{assum:group_factor_tail_uv},
\begin{equation}
\label{eq:mix_bu}
\alpha_{b(u)}(h)\le \exp\{-c_{1}h^{\vartheta_{1f}}\},
\quad h\ge 1.
\end{equation}

\medskip
\noindent
\textbf{Step 2: Tail bound for the scalar quadratic form.}
Define
\[
\xi_t(q):=F_t^\top q\in\mathbb R^{r_2},
\quad
Z_t:=q^\top F_t\bar W_R F_t^\top q
      =\xi_t(q)^\top \bar W_R \xi_t(q).
\]
Since $0\preceq \bar W_R \preceq I_{r_2}$,
\begin{equation}
\label{eq:Z_le_xi}
0\le Z_t\le \|\xi_t(q)\|_2^2 .
\end{equation}

We first control $\|\xi_t(q)\|_2$.
Let $\mathcal N_{1/3}$ be a $1/3$-net of $\mathbb S^{r_2-1}$ with
cardinality $|\mathcal N_{1/3}|\le 7^{r_2}$; see Corollary~4.2.13 of
\citet{vershynin2018high}.
For $z\neq 0$, let $u_z:=z/\|z\|_2\in\mathbb S^{r_2-1}$, and choose
$\tilde u\in\mathcal N_{1/3}$ such that $\|u_z-\tilde u\|_2\le 1/3$.
Then
\[
\|z\|_2
=
u_z^\top z
=
\tilde u^\top z+(u_z-\tilde u)^\top z
\le
|\tilde u^\top z|+\frac13\|z\|_2,
\]
so that
\begin{equation}
\label{eq:norm_net}
\|z\|_2\le \frac32 \sup_{v\in\mathcal N_{1/3}} |v^\top z|.
\end{equation}
Applying \eqref{eq:norm_net} to $z=\xi_t(q)$ yields, for every $y\ge 0$,
\[
\mathbb P\!\left(\|\xi_t(q)\|_2\ge y\right)
\le
\sum_{v\in\mathcal N_{1/3}}
\mathbb P\!\left(
|v^\top \xi_t(q)|\ge \frac23 y
\right).
\]
Now
\(
v^\top \xi_t(q)=q^\top F_t v,
\quad \|q\|_2=\|v\|_2=1,
\)
so Assumption~\ref{assum:group_factor_tail_uv} implies
\[
\sup_{t\ge 1}
\mathbb P\!\left(
|v^\top \xi_t(q)|\ge \overline\sigma_F z
\right)
\le
C_{0,F}\exp\{-c_{0,F}z^{\vartheta_{0f}}\},
\quad z\ge 0.
\]
Therefore,
\[
\sup_{t\ge 1}
\mathbb P\!\left(\|\xi_t(q)\|_2\ge y\right)
\le
C\,7^{r_2}
\exp\!\left\{
-c\left(\frac{y}{\overline\sigma_F}\right)^{\vartheta_{0f}}
\right\},
\quad y\ge 0,
\]
for some constants $C,c>0$ depending only on the constants in
Assumption~\ref{assum:group_factor_tail_uv}.
Choosing $K>0$ sufficiently large and setting
\(
y=K\,\overline\sigma_F\,r_2^{1/\vartheta_{0f}}x,
\)
we obtain
\begin{equation}
\label{eq:xi_tail}
\sup_{t\ge 1}
\mathbb P\!\left(
\|\xi_t(q)\|_2
\ge
K\,\overline\sigma_F\,r_2^{1/\vartheta_{0f}}x
\right)
\le
2\exp\{-c x^{\vartheta_{0f}}\},
\quad x\ge 0.
\end{equation}

We now return to $Z_t$.
By \eqref{eq:Z_le_xi} and \eqref{eq:xi_tail},
\[
\sup_{t\ge 1}
\mathbb P\!\left(
Z_t
\ge
K^2\overline\sigma_F^2 r_2^{2/\vartheta_{0f}} x
\right)
\le
\sup_{t\ge 1}
\mathbb P\!\left(
\|\xi_t(q)\|_2
\ge
K\overline\sigma_F r_2^{1/\vartheta_{0f}} x^{1/2}
\right)
\le
2\exp\{-c x^{\vartheta_{0f}/2}\},
\]
that is,
\begin{equation}
\label{eq:Z_tail}
\sup_{t\ge 1}
\mathbb P\!\left(
Z_t
\ge
C\,\overline\sigma_F^2 r_2^{2/\vartheta_{0f}} x
\right)
\le
2\exp\{-c x^{\vartheta_{0f}/2}\},
\quad x\ge 0.
\end{equation}

Next, we bound $\mathbb EZ_t$.
Since $Z_t\le \|F_t^\top q\|_2^2$,
\(
\mathbb E Z_t
\le
\mathbb E\|F_t^\top q\|_2^2.
\)
Therefore, \eqref{eq:factor_mode1_second_moment} gives
\begin{equation}
\label{eq:EZ}
\mathbb EZ_t
\le
r_2\,\overline\sigma_F^2
\le
\overline\sigma_F^2 r_2^{2/\vartheta_{0f}},
\end{equation}
since $\vartheta_{0f}\le 2$ and $r_2\ge 1$.

Finally, recalling that
\(
b_t(u)=Z_t-\mathbb EZ_t,
\)
we combine \eqref{eq:Z_tail} and \eqref{eq:EZ} to conclude that
there exist constants $C,c>0$ such that
\begin{equation}
\label{eq:bt_tail}
\sup_{t\ge 1}
\mathbb P\!\left(
|b_t(u)|
\ge
C\,\overline\sigma_F^2 r_2^{2/\vartheta_{0f}} x
\right)
\le
2\exp\{-c x^{\vartheta_{0f}/2}\},
\quad x\ge 0.
\end{equation}

\medskip
\noindent
\textbf{Step 3: Bernstein inequality for a strongly mixing sub-Weibull sequence.}
Set
\[
X_t
:=
\frac{b_t(u)}
{C\,\overline\sigma_F^2 r_2^{2/\vartheta_{0f}}},
\quad t\ge 1.
\]
Then $\{X_t\}_{t\ge1}$ is centered, and by
\eqref{eq:mix_bu}, $\alpha_X(h)\le \exp\{-c_{1}h^{\vartheta_{1f}}\},  h\ge 1$.
Moreover, \eqref{eq:bt_tail} yields
\[
\sup_{t\ge 1}\mathbb P(|X_t|\ge x)\le 2\exp\{-c x^{\vartheta_{0f}/2}\},
\quad x\ge 0.
\]
Since
\[
\frac1{\vartheta_f}
=
\frac1{\vartheta_{1f}}+\frac2{\vartheta_{0f}}
>1,
\]
\(\vartheta_f<1\). After a fixed rescaling of \(X_t\),
\eqref{eq:bt_tail} verifies condition (2.6) of
\citet{merlevede2011bernstein}, while the definition of
\(\vartheta_f\) verifies condition (2.7). By Remark~1 therein,
\eqref{eq:mix_bu} implies condition (2.5), and Remark~3 bounds the
truncated covariance quantity in their equation (1.10). Consequently,
their equation (1.9) yields constants \(\eta,c_1,c_2>0\) such that,
for \(T\ge4\) and \(x\ge C(\log T)^\eta\),
\begin{equation}
\label{eq:scalar_sum}
\mathbb P\!\left(
\left|
\sum_{t=1}^{T} b_t(u)
\right|
\ge
C\,\overline\sigma_F^2 r_2^{2/\vartheta_{0f}} x
\right)
\le
T\exp\{-c_1 x^{\vartheta_f}\}
+
\exp\{-c_2 x^2/T\},
\end{equation}
where
\[
\frac1{\vartheta_f}
=
\frac1{\vartheta_{1f}}+\frac{2}{\vartheta_{0f}}.
\]

\medskip
\noindent
\textbf{Step 4: Covering argument for the operator norm.}
Let $\mathcal N_A$ be a $1/3$-net of $\mathbb S^{s_1-1}$ with
$|\mathcal N_A|\le 7^{s_1}$.
Define
\[
S
:=
\sum_{t=1}^{T}
\Big(
U_A^\top F_t\bar W_R F_t^\top U_A
-
\mathbb E(U_A^\top F_t\bar W_R F_t^\top U_A)
\Big).
\]
Since $S$ is symmetric,
\(
\|S\|_{2}=\sup_{u\in\mathbb S^{s_1-1}} |u^\top S u|.
\)
For any $u\in\mathbb S^{s_1-1}$, choose $\tilde u\in\mathcal N_A$ such that
$\|u-\tilde u\|_2\le 1/3$. Writing $\Delta=u-\tilde u$, we have
\[
u^\top S u
=
\tilde u^\top S\tilde u
+
2\Delta^\top S\tilde u
+
\Delta^\top S\Delta,
\]
and hence
\[
|u^\top S u|
\le
|\tilde u^\top S\tilde u|
+
\left(2\|\Delta\|_2+\|\Delta\|_2^2\right)\|S\|_{2}
\le
|\tilde u^\top S\tilde u|+\frac79\|S\|_{2}.
\]
Taking the supremum over $u\in\mathbb S^{s_1-1}$ gives
\[
\|S\|_{2}
\le
\sup_{\tilde u\in\mathcal N_A} |\tilde u^\top S\tilde u|
+\frac79\|S\|_{2},
\]
so
\begin{equation}
\label{eq:1/3net-9/2}
\|S\|_{2}
\le
\frac{9}{2}\sup_{\tilde u\in\mathcal N_A}
\left|
\sum_{t=1}^{T} b_t(\tilde u)
\right|.
\end{equation}
Therefore, by a union bound over $\mathcal N_A$ with $|\mathcal N_A|\le 7^{s_1}$ and \eqref{eq:scalar_sum},
\[
\mathbb P\!\left(
\|S\|_{2}
>
C\,\overline\sigma_F^2 r_2^{2/\vartheta_{0f}}x
\right)
\le
7^{s_1}
\left[
T\exp\{-c_1x^{\vartheta_f}\}
+
\exp\{-c_2x^2/T\}
\right].
\]
For \(x<C(\log T)^\eta\), the right-hand side of
\eqref{eq:conc_UA_FR} is at least one
after decreasing \(c_2\), because
\(\sup_{T\ge4}(\log T)^{2\eta}/T<\infty\) and \(7^{s_1}\ge7\).
The cases \(2\le T<4\) are absorbed by enlarging \(C\).
Finally, since $W_R=\|W_R\|_{2}\bar W_R$, multiplying the threshold by
$\|W_R\|_{2}$ yields \eqref{eq:conc_UA_FR}.
\end{proof}

\begin{lemma}[Concentration for projected transposed factor quadratic forms]
\label{lem:conc_UB_FL}
Suppose Assumption~\ref{assum:group_factor_tail_uv} holds.
Let $U_B\in\mathbb R^{r_2\times s_2}$ be a fixed orthonormal matrix such that $U_B^\top U_B=I_{s_2}$ for some $1\le s_2\le r_2$.
Let \(W_L\in\mathbb R^{r_1\times r_1}\) be a fixed positive semidefinite matrix, and define
\[
\mathcal S_T^\top(U_B,W_L)
:=
\sum_{t=1}^{T}
\Big(
U_B^\top F_t^\top W_L F_t U_B
-
\mathbb E(U_B^\top F_t^\top W_L F_t U_B)
\Big).
\]
Then there exist constants $C,c_1,c_2>0$, depending only on the constants in Assumption~\ref{assum:group_factor_tail_uv}, such that for all $x\ge 0$,
\begin{equation}
\label{eq:conc_UB_FL}
\mathbb P\!\left(
\|\mathcal S_T^\top(U_B,W_L)\|_{2}
>
C \|W_L\|_{2}\,r_1^{2/\vartheta_{0f}}\,x
\right)
\le
7^{s_2}
\left[
T\exp\{-c_1x^{\vartheta_f}\}
+
\exp\{-c_2x^2/T\}
\right],
\end{equation}
where
\[
\frac1{\vartheta_f}
=
\frac{2}{\vartheta_{0f}}+\frac1{\vartheta_{1f}}.
\]
\end{lemma}

\begin{proof}
Apply Lemma~\ref{lem:conc_UA_FR} to the transposed factor process
\(F_t^\top\), after interchanging $(r_1,s_1,U_A,W_R,r_2)$ with $(r_2,s_2,U_B,W_L,r_1)$.
Transposition preserves stationarity, and $u^\top F_t^\top v=v^\top F_tu$,
$\alpha_{F^\top}(h)=\alpha_F(h)$.
For \(u\in\mathbb R^{r_2}\) and \(v\in\mathbb R^{r_1}\), the mode-1 and
mode-2 quadratic forms of \(F_t^\top\) are
\(\E\|F_tu\|_2^2\) and \(\E\|F_t^\top v\|_2^2\), respectively. Thus
\eqref{eq:factor_mode1_second_moment} is interchanged under transposition,
and the bilinear tail bound in
Assumption~\ref{assum:group_factor_tail_uv} is preserved after exchanging
\(u\) and \(v\). Hence the assumption holds for \(\{F_t^\top\}\) after
interchanging \(r_1\) and \(r_2\).
This gives \eqref{eq:conc_UB_FL}.
\end{proof}

\begin{lemma}[Concentration for projected noise quadratic forms]
\label{lem:conc_noise_cov}
Suppose Assumption~\ref{assum:group_noise_tail_uv} holds.
Let $U_A\in\mathbb R^{p_1\times s_1}$ and $U_B\in\mathbb R^{p_2\times s_2}$ be fixed orthonormal matrices such that $U_A^\top U_A=I_{s_1}$ and $U_B^\top U_B=I_{s_2}$ for some
$1\le s_1\le p_1$ and $1\le s_2\le p_2$.
Let $W_2\in\mathbb R^{p_2\times p_2}$ and $W_1\in\mathbb R^{p_1\times p_1}$ be symmetric
positive semidefinite matrices, and set \(q_2:=\rank(W_2)\) and \(q_1:=\rank(W_1)\). Define
\[
\mathcal S_{T,E}^{(1)}(U_A,W_2)
:=
\sum_{t=1}^{T}
\Big(
U_A^\top E_t W_2 E_t^\top U_A
-
\mathbb E(U_A^\top E_t W_2 E_t^\top U_A)
\Big),
\]
and
\[
\mathcal S_{T,E}^{(2)}(U_B,W_1)
:=
\sum_{t=1}^{T}
\Big(
U_B^\top E_t^\top W_1 E_t U_B
-
\mathbb E(U_B^\top E_t^\top W_1 E_t U_B)
\Big).
\]
Then there exist constants $C,c_1,c_2>0$, depending only on the constants in Assumption~\ref{assum:group_noise_tail_uv}, such that for all $x\ge 0$,
\begin{equation}
\label{eq:conc_noise_cov_1}
\mathbb P\!\left(
\|\mathcal S_{T,E}^{(1)}(U_A,W_2)\|_{2}
>
C \|W_2\|_{2}\,q_2^{2/\vartheta_{0e}}\,x
\right)
\le
7^{s_1}
\left[
T\exp\{-c_1x^{\vartheta_e}\}
+
\exp\{-c_2x^2/T\}
\right],
\end{equation}
and
\begin{equation}
\label{eq:conc_noise_cov_2}
\mathbb P\!\left(
\|\mathcal S_{T,E}^{(2)}(U_B,W_1)\|_{2}
>
C \|W_1\|_{2}\,q_1^{2/\vartheta_{0e}}\,x
\right)
\le
7^{s_2}
\left[
T\exp\{-c_1x^{\vartheta_e}\}
+
\exp\{-c_2x^2/T\}
\right],
\end{equation}
where
\[
\frac1{\vartheta_e}
=
\frac1{\vartheta_{1e}}+\frac2{\vartheta_{0e}}.
\]
\end{lemma}

\begin{proof}
We prove \eqref{eq:conc_noise_cov_1}. The proof of \eqref{eq:conc_noise_cov_2} is identical after
applying the same argument to the transposed process \(E_t^\top\), with $(p_1,s_1,U_A,W_2,q_2)$ replaced by
$(p_2,s_2,U_B,W_1,q_1)$.
Indeed, $\mathbb E E_t^\top=0$, $u^\top E_t^\top v=v^\top E_tu$, $\alpha_{E^\top}(h)=\alpha_E(h)$,
and stationarity is preserved under transposition. Thus the mean, moment,
tail, and mixing conditions used below hold with \(p_1\) and \(p_2\)
interchanged.

The claim is trivial when $W_2=0$, so assume $W_2\neq 0$ throughout.
Write $W_2=\|W_2\|_{2}\,\bar W_2$, $\bar W_2:=W_2/\|W_2\|_{2}$.
Since $W_2$ is positive semidefinite, $\bar W_2\succeq 0$ and
$\|\bar W_2\|_{2}=1$.

\medskip
\noindent
\textbf{Step 1: Reduction to a centered scalar process.}
Fix \(u\in\mathbb S^{s_1-1}\), set \(q:=U_Au\), and note that \(\|q\|_2=1\). Define
\[
b_t(u)
:=
q^\top
\{E_t\bar W_2E_t^\top-\mathbb E(E_t\bar W_2E_t^\top)\}q .
\]
Because $b_t(u)$ is a measurable function of $E_t$, its strong mixing
coefficients satisfy $\alpha_{b(u)}(h)\le \alpha_E(h), h\ge 1$.
By Assumption~\ref{assum:group_noise_tail_uv},
\begin{equation}
\label{eq:mix_bu_noise}
\alpha_{b(u)}(h)\le \exp\{-c_{2}h^{\vartheta_{1e}}\},
\quad h\ge 1.
\end{equation}

\medskip
\noindent
\textbf{Step 2: Tail bound for the scalar quadratic form.}
Since $\operatorname{rank}\left(W_2\right)=q_2$, write the eigendecomposition
$$
\bar W_2=V\bar\Lambda V^\top,\quad
V\in\mathbb R^{p_2\times q_2},\quad
V^\top V=I_{q_2},\quad
0\prec \bar\Lambda\preceq I_{q_2},
$$
and define
$$
\eta_t(q):=V^{\top} E_t^{\top} q \in \mathbb{R}^{q_2}, \quad Z_t:=q^{\top} E_t \bar{W}_2 E_t^{\top} q=\eta_t(q)^{\top} \bar{\Lambda} \eta_t(q) .
$$

Since $0 \preceq \bar{\Lambda} \preceq I_{q_2}$,
\begin{equation}
\label{eq:Z_le_xi_noise}
0 \leq Z_t \leq\left\|\eta_t(q)\right\|_2^2.
\end{equation}

Let \(\mathcal N_{1/3}\) be a \(1/3\)-net of \(\mathbb S^{q_2-1}\) with
\(|\mathcal N_{1/3}|\le 7^{q_2}\). For \(z\in\mathbb R^{q_2}\setminus\{0\}\), let
\(u_z:=z/\|z\|_2\in\mathbb S^{q_2-1}\), and choose
\(\tilde u\in\mathcal N_{1/3}\) such that \(\|u_z-\tilde u\|_2\le 1/3\). Then
\[
\|z\|_2\le \frac32\sup_{v\in\mathcal N_{1/3}}|v^\top z|.
\]
Applying this to \(z=\eta_t(q)\), we get
\[
\mathbb P\!\left(\|\eta_t(q)\|_2\ge y\right)
\le
\sum_{v\in\mathcal N_{1/3}}
\mathbb P\!\left(
|v^\top \eta_t(q)|\ge \frac23 y
\right).
\]
For \(v\in\mathcal N_{1/3}\),
\[
v^\top\eta_t(q)
=
q^\top E_t(Vv),
\quad
\|q\|_2=1,\quad \|Vv\|_2=1.
\]
Therefore Assumption~\ref{assum:group_noise_tail_uv} implies
\[
\sup_{t\ge1}
\mathbb P\!\left(
|v^\top\eta_t(q)|\ge \overline\sigma_E z
\right)
\le
C_{0,E}\exp\{-c_{0,E}z^{\vartheta_{0e}}\},
\quad z\ge0.
\]
Therefore,
\[
\sup_{t\ge 1}
\mathbb P\!\left(\|\eta_t(q)\|_2\ge y\right)
\le
C\,7^{q_2}
\exp\!\left\{
-c\left(\frac{y}{\overline\sigma_E}\right)^{\vartheta_{0e}}
\right\},
\quad y\ge 0,
\]
for some constants $C,c>0$ depending only on the constants in
Assumption~\ref{assum:group_noise_tail_uv}.
Choosing $K>0$ sufficiently large and setting
\(
y=K\,\overline\sigma_E\,q_2^{1/\vartheta_{0e}}x,
\)
we obtain
\begin{equation}
\label{eq:xi_tail_noise}
\sup_{t\ge 1}
\mathbb P\!\left(
\|\eta_t(q)\|_2
\ge
K\,\overline\sigma_E\,q_2^{1/\vartheta_{0e}}x
\right)
\le
2\exp\{-c x^{\vartheta_{0e}}\},
\quad x\ge 0.
\end{equation}

It follows from \eqref{eq:Z_le_xi_noise} and
\eqref{eq:xi_tail_noise} that
\begin{equation}
\label{eq:Z_tail_noise}
\sup_{t\ge 1}
\mathbb P\!\left(
Z_t
\ge
C\,\overline\sigma_E^2 q_2^{2/\vartheta_{0e}}x
\right)
\le
2\exp\{-c x^{\vartheta_{0e}/2}\},
\quad x\ge 0.
\end{equation}

Next, we control $\mathbb EZ_t$.
Since $Z_t\le \|V^{\top}E_t^\top q\|_2^2$,
\[
\mathbb E Z_t
\le
\mathbb E\|V^{\top}E_t^\top q\|_2^2
=
\sum_{j=1}^{q_2}\mathbb E(q^\top E_tV e_j)^2.
\]
By the second-moment upper bound in
Assumption~\ref{assum:group_noise_tail_uv},
\[
\mathbb E(q^\top E_t V e_j)^2\le \overline\sigma_E^2,
\quad j\in[q_2].
\]
Therefore,
\begin{equation}
\label{eq:EZ_noise}
\mathbb E Z_t
\le
q_2\,\overline\sigma_E^2
\le
\overline\sigma_E^2 q_2^{2/\vartheta_{0e}},
\end{equation}
since $\vartheta_{0e}\le 2$ and $q_2\ge 1$.

Recalling that
\(
b_t(u)=Z_t-\mathbb E Z_t,
\)
we combine \eqref{eq:Z_tail_noise} and \eqref{eq:EZ_noise} to obtain
constants $C,c>0$ such that
\begin{equation}
\label{eq:bt_tail_noise}
\sup_{t\ge 1}
\mathbb P\!\left(
|b_t(u)|
\ge
C\,\overline\sigma_E^2 q_2^{2/\vartheta_{0e}}x
\right)
\le
2\exp\{-c x^{\vartheta_{0e}/2}\},
\quad x\ge 0.
\end{equation}

\medskip
\noindent
\textbf{Step 3: Bernstein inequality for a strongly mixing sub-Weibull sequence.}
Set
\[
X_t
:=
\frac{b_t(u)}
{C\,\overline\sigma_E^2 q_2^{2/\vartheta_{0e}}},
\quad t\ge 1.
\]
Then $\{X_t\}_{t\ge 1}$ is centered, and by
\eqref{eq:mix_bu_noise},
\[
\alpha_X(h)\le \exp\{-c_{2}h^{\vartheta_{1e}}\},
\quad h\ge 1.
\]
Moreover, \eqref{eq:bt_tail_noise} yields
\[
\sup_{t\ge 1}\mathbb P(|X_t|\ge x)\le 2\exp\{-c x^{\vartheta_{0e}/2}\},
\quad x\ge 0.
\]
Since
\[
\frac1{\vartheta_e}
=
\frac1{\vartheta_{1e}}+\frac2{\vartheta_{0e}}
>1,
\]
\(\vartheta_e<1\). After a fixed rescaling of \(X_t\),
\eqref{eq:bt_tail_noise} verifies condition (2.6) of
\citet{merlevede2011bernstein}, while the definition of
\(\vartheta_e\) verifies condition (2.7). By Remark~1 therein,
\eqref{eq:mix_bu_noise} implies condition (2.5), and Remark~3 bounds
the truncated covariance quantity in their equation (1.10). Hence
their equation (1.9) gives constants \(\eta,c_1,c_2>0\) such that,
for \(T\ge4\) and \(x\ge C(\log T)^\eta\),
\begin{equation}
\label{eq:scalar_sum_noise}
\mathbb P\!\left(
\left|
\sum_{t=1}^{T} b_t(u)
\right|
\ge
C\,\overline\sigma_E^2 q_2^{2/\vartheta_{0e}}x
\right)
\le
T\exp\{-c_1x^{\vartheta_e}\}
+
\exp\{-c_2x^2/T\},
\end{equation}
where
\[
\frac1{\vartheta_e}
=
\frac1{\vartheta_{1e}}+\frac2{\vartheta_{0e}}.
\]

\medskip
\noindent
\textbf{Step 4: Covering argument for the operator norm.}
Define
\[
S
:=
\sum_{t=1}^{T}
\Big(
U_A^\top E_t\bar W_2 E_t^\top U_A
-
\mathbb E(U_A^\top E_t\bar W_2 E_t^\top U_A)
\Big).
\]
Since $\bar W_2$ is symmetric, $S$ is symmetric as well, and therefore
\(
\|S\|_{2}=\sup_{u\in\mathbb S^{s_1-1}}|u^\top S u|.
\)
Let $\mathcal N_A$ be a \(1/3\)-net of \(\mathbb S^{s_1-1}\) with
\(|\mathcal N_A|\le 7^{s_1}\). By the same \(1/3\)-net argument used to derive
\eqref{eq:1/3net-9/2} in Lemma~\ref{lem:conc_UA_FR},
\[
\|S\|_{2}
\le
\frac92
\sup_{\tilde u\in\mathcal N_A}
\left|
\sum_{t=1}^{T} b_t(\tilde u)
\right|.
\]
Therefore, by a union bound over $\mathcal N_A$ with $|\mathcal N_A|\le 7^{s_1}$ and \eqref{eq:scalar_sum_noise},
\[
\mathbb P\!\left(
\|S\|_{2}
\ge
C\,\overline\sigma_E^2 q_2^{2/\vartheta_{0e}}x
\right)
\le
7^{s_1}
\left[
T\exp\{-c_1x^{\vartheta_e}\}
+
\exp\{-c_2x^2/T\}
\right].
\]
For \(x<C(\log T)^\eta\), the right-hand side of
\eqref{eq:conc_noise_cov_1} is at least one
after decreasing \(c_2\), because
\(\sup_{T\ge4}(\log T)^{2\eta}/T<\infty\) and \(7^{s_1}\ge7\).
The cases \(2\le T<4\) are absorbed into \(C\).
Finally, since $W_2=\|W_2\|_{2}\bar W_2$, multiplying the threshold by
$\|W_2\|_{2}$ yields \eqref{eq:conc_noise_cov_1}.
\end{proof}

\begin{lemma}[Concentration for a projected factor--noise cross term]
\label{lem:cross_LFRtEt}
Suppose Assumptions~\ref{assum:group_noise_tail_uv} and
\ref{assum:group_factor_tail_uv} hold.
Let $U_A\in\mathbb R^{p_1\times s_1}$ be a fixed orthonormal matrix such that $U_A^\top U_A=I_{s_1}$ for some $1\le s_1\le p_1$.
Define
\[
\Phi_{T,A}
:=
\sum_{t=1}^{T} U_A^\top L F_t R^\top E_t^\top U_A
\in\mathbb R^{s_1\times s_1},
\quad
S_{T,A}:=\Phi_{T,A}+\Phi_{T,A}^\top.
\]
Let
\[
\frac1{\vartheta_\times}
=
\frac1{\vartheta_{0e}}+\frac1{\vartheta_{0f}},
\quad
\underline\vartheta_1:=\min\{\vartheta_{1e},\vartheta_{1f}\},
\quad
\frac1{\vartheta_{fe}}
=
\frac1{\underline\vartheta_1}+\frac1{\vartheta_\times}.
\]
Then there exist constants $C,c_1,c_2>0$, depending only on the constants in
Assumptions~\ref{assum:group_noise_tail_uv} and
\ref{assum:group_factor_tail_uv}, such that for all $x\ge 0$,
\begin{equation}
\label{eq:cross_LFRtEt_tail_proj}
\begin{split}
& \mathbb P\!\left(
\|S_{T,A}\|_{2}
\ge
C \|L\|_{2}\|R\|_{2}\,
\sqrt{r_2}\,
(\log r_2)^{1/\vartheta_{0e}}\,
x
\right)
\le
7^{2s_1}
\left[
T\exp\{-c_1x^{\vartheta_{fe}}\}
+
\exp\{-c_2x^2/T\}
\right].
\end{split}
\end{equation}

\end{lemma}

\begin{proof}
Since $\|S_{T,A}\|_{2}\le 2\|\Phi_{T,A}\|_{2}$, it suffices to derive a tail bound for
$\|\Phi_{T,A}\|_{2}$.

\medskip
\noindent
\textbf{Step 1: Scalarization.}
Fix \(u,v\in\mathbb S^{s_1-1}\), and define
\[
s_t(u,v)
:=
u^\top U_A^\top L F_t R^\top E_t^\top U_Av,
\quad t\ge1.
\]
Then $u^\top\Phi_{T,A}v=\sum_{t=1}^T s_t(u,v)$.
Since \(\mathbb E(E_t)=0\) and the noise process is independent of the factor process, $\mathbb E s_t(u,v)=0$.

\medskip
\noindent
\textbf{Step 2: Strong mixing of the scalar process.}
Consider the bivariate process $\{(F_t,E_t)\}_{t\ge 1}$.
Since the factor and noise processes are independent and strongly mixing,
Theorem~5.1(a) of \citet{bradley2005mixing} yields
\[
\alpha_{(F,E)}(h)\le \alpha_F(h)+\alpha_E(h),\quad h\ge 1.
\]
By Assumptions~\ref{assum:group_noise_tail_uv} and \ref{assum:group_factor_tail_uv},
\[
\alpha_F(h)\le \exp\{-c_{1}h^{\vartheta_{1f}}\},
\quad
\alpha_E(h)\le \exp\{-c_{2}h^{\vartheta_{1e}}\},
\quad h\ge 1.
\]
Hence, there exists a constant $c>0$ such that
\begin{equation*}
\alpha_{(F,E)}(h)\le 2\exp\{-c\,h^{\underline\vartheta_1}\},
\quad h\ge 1.
\end{equation*}
Since $s_t(u,v)$ is a measurable function of $(F_t,E_t)$, its strong mixing
coefficients satisfy
\begin{equation}
\label{eq:mix_suv}
\alpha_{s(\cdot;u,v)}(h)\le \alpha_{(F,E)}(h)
\le 2\exp\{-c\,h^{\underline\vartheta_1}\},
\quad h\ge 1.
\end{equation}

\medskip
\noindent
\textbf{Step 3: A sub-Weibull envelope for the scalar cross term.}
Next define
\[
a:=L^\top U_Au\in\mathbb R^{r_1},
\quad
b_t:=R^\top E_t^\top U_Av\in\mathbb R^{r_2}.
\]
Then \(s_t(u,v)=a^\top F_tb_t\), and
\(
\|a\|_2\le \|L\|_2.
\)

For \(j\in[r_2]\), write
\(
b_{t,j}:=e_j^\top b_t=(U_Av)^\top E_t(Re_j),
\)
\(
j\in[r_2].
\)
If \(Re_j=0\), then \(b_{t,j}=0\). Otherwise, applying
Assumption~\ref{assum:group_noise_tail_uv} to
\((U_Av,Re_j/\|Re_j\|_2)\) gives
\[
\|b_{t,j}\|_{\psi_{\vartheta_{0e}}}
\le
C\overline\sigma_E\|Re_j\|_2
\le
C\overline\sigma_E\|R\|_2 .
\]
Hence, for \(y>0\), the union bound gives
\[
\mathbb P\!\left(
\max_{j\in[r_2]} |b_{t,j}|
> C\overline\sigma_E\|R\|_2 y
\right)
\le
2r_2\exp\{-cy^{\vartheta_{0e}}\}.
\]
\begingroup\emergencystretch=2em\relax
Equivalently,
\(\|\max_{j\in[r_2]}|b_{t,j}|\|_{\psi_{\vartheta_{0e}}}\)
\(\le C\overline\sigma_E\|R\|_2(1+\log r_2)^{1/\vartheta_{0e}}\). Since
\(\|b_t\|_2\le \sqrt{r_2}\)
\(\max_{j\in[r_2]}|b_{t,j}|\),
\par\endgroup
\begin{equation}
\label{eq:bt_norm_orlicz_cross}
\|\|b_t\|_2\|_{\psi_{\vartheta_{0e}}}
\le
C\overline\sigma_E\|R\|_2\sqrt{r_2}
(1+\log r_2)^{1/\vartheta_{0e}}.
\end{equation}

We now bound the moments of \(s_t(u,v)\). Conditional on \(E_t\), the vector \(b_t\) is fixed, and
the independence of \(F_t\) and \(E_t\), together with
Assumption~\ref{assum:group_factor_tail_uv}, implies that for all \(p\ge1\),
\[
\left(
\mathbb E\{|a^\top F_tb_t|^p\mid E_t\}
\right)^{1/p}
\le
C\overline\sigma_F\|a\|_2\|b_t\|_2 p^{1/\vartheta_{0f}}.
\]
Taking expectations and using \eqref{eq:bt_norm_orlicz_cross}, we obtain
\begin{equation*}
\begin{aligned}
\left(\mathbb E|s_t(u,v)|^p\right)^{1/p}
&\le
C\,
\overline\sigma_E\overline\sigma_F\,
\|L\|_2\|R\|_2
\sqrt{r_2}(1+\log r_2)^{1/\vartheta_{0e}}
p^{1/\vartheta_{0e}+1/\vartheta_{0f}} .
\end{aligned}
\end{equation*}
Equivalently,
\begin{equation}
\label{eq:orlicz_suv}
\begin{aligned}
\|s_t(u,v)\|_{\psi_{\vartheta_\times}}
&\le
C\,
\overline\sigma_E\overline\sigma_F\,
\|L\|_2\|R\|_2
\sqrt{r_2}(1+\log r_2)^{1/\vartheta_{0e}} .
\end{aligned}
\end{equation}

\medskip
\noindent
\textbf{Step 4: Bernstein inequality for a strongly mixing sub-Weibull sequence.}
Set
\[
K:=
\overline\sigma_E\overline\sigma_F\,
\|L\|_2\|R\|_2
\sqrt{r_2}(1+\log r_2)^{1/\vartheta_{0e}} .
\]
Since
\[
\frac1{\vartheta_{fe}}
=
\frac1{\min\{\vartheta_{1e},\vartheta_{1f}\}}
+\frac1{\vartheta_{0e}}+\frac1{\vartheta_{0f}}
>1,
\]
\(\vartheta_{fe}<1\). For every fixed
\((u,v)\in\mathbb S^{s_1-1}\times\mathbb S^{s_1-1}\), after a fixed
rescaling, \eqref{eq:orlicz_suv} and Remark~2 of
\citet{merlevede2011bernstein} verify condition (2.6) for
\(\{s_t(u,v)/K\}\), while the definition of \(\vartheta_{fe}\)
verifies condition (2.7). By Remark~1 therein, \eqref{eq:mix_suv}
implies condition (2.5), and Remark~3 bounds the truncated covariance
quantity in their equation (1.10). Their equation (1.9) therefore gives
constants \(\eta,c_1,c_2>0\) such that, for \(T\ge4\) and
\(x\ge C(\log T)^\eta\),
\begin{equation}
\label{eq:scalar_tail_proj}
\mathbb P\!\left(
\left|
\sum_{t=1}^{T}s_t(u,v)
\right|
>
C K x
\right)
\le
T\exp\{-c_1x^{\vartheta_{fe}}\}
+
\exp\{-c_2x^2/T\},
\end{equation}

\medskip
\noindent
\textbf{Step 5: Covering argument for $\|\Phi_{T,A}\|_{2}$.}
Let $\mathcal N_A$ be a $1/3$-net of $\mathbb S^{s_1-1}$ with
$|\mathcal N_A|\le 7^{s_1}$.
For any matrix $M\in\mathbb R^{s_1\times s_1}$,
\[
\|M\|_{2}
=
\sup_{u,v\in\mathbb S^{s_1-1}}|u^\top Mv|.
\]
Fix $u,v\in\mathbb S^{s_1-1}$, and choose $u_0,v_0\in\mathcal N_A$ such that
$\|u-u_0\|_2\le 1/3$ and $\|v-v_0\|_2\le 1/3$.
Writing $\Delta_u:=u-u_0$ and $\Delta_v:=v-v_0$, we have
\[
u^\top Mv
=
u_0^\top Mv_0
+
\Delta_u^\top Mv_0
+
u_0^\top M\Delta_v
+
\Delta_u^\top M\Delta_v.
\]
Hence
\[
|u^\top Mv|
\le
|u_0^\top Mv_0|
+
\left(2\cdot\frac13+\frac19\right)\|M\|_{2}
=
|u_0^\top Mv_0|+\frac79\|M\|_{2}.
\]
Taking the supremum over $u,v\in\mathbb S^{s_1-1}$ gives
\[
\|M\|_{2}
\le
\sup_{u_0,v_0\in\mathcal N_A}|u_0^\top Mv_0|
+\frac79\|M\|_{2},
\]
and hence
\[
\|M\|_{2}
\le
\frac92
\sup_{u_0,v_0\in\mathcal N_A}|u_0^\top Mv_0|.
\]
Applying this with $M=\Phi_{T,A}$ and using
\(
u^\top \Phi_{T,A}v=\sum_{t=1}^{T} s_t(u,v),
\)
we obtain
\begin{equation}
\label{eq:1/3net-9/2-uv}
\|\Phi_{T,A}\|_{2}
\le
\frac92
\sup_{u,v\in\mathcal N_A}
\left|
\sum_{t=1}^{T} s_t(u,v)
\right|.
\end{equation}
Therefore, by a union bound over \(\mathcal N_A\times\mathcal N_A\) and \eqref{eq:scalar_tail_proj},
\[
\mathbb P\!\left(
\|\Phi_{T,A}\|_2
>
C K x
\right)
\le
7^{2s_1}
\left[
T\exp\{-c_1x^{\vartheta_{fe}}\}
+
\exp\{-c_2x^2/T\}
\right].
\]
For \(x<C(\log T)^\eta\), the right-hand side of
\eqref{eq:cross_LFRtEt_tail_proj} is at least one
after decreasing \(c_2\), because
\(\sup_{T\ge4}(\log T)^{2\eta}/T<\infty\) and \(7^{2s_1}\ge7\).
The cases \(2\le T<4\) are absorbed into \(C\).
Since \(\|S_{T,A}\|_2\le2\|\Phi_{T,A}\|_2\), absorbing the factor \(2\) into \(C\) proves
\eqref{eq:cross_LFRtEt_tail_proj}.
\end{proof}

\begin{lemma}[Concentration for a projected transposed factor--noise cross term]
\label{lem:cross_RFLE}
Suppose Assumptions~\ref{assum:group_noise_tail_uv} and
\ref{assum:group_factor_tail_uv} hold.
Let $U_B\in\mathbb R^{p_2\times s_2}$ be a fixed orthonormal matrix such that $U_B^\top U_B=I_{s_2}$ for some $1\le s_2\le p_2$.
Define
\[
\Psi_{T,B}
:=
\sum_{t=1}^{T} U_B^\top R F_t^\top L^\top E_t U_B
\in\mathbb R^{s_2\times s_2},
\quad
N_{T,B}:=\Psi_{T,B}+\Psi_{T,B}^\top.
\]
Let
\[
\frac1{\vartheta_\times}
=
\frac1{\vartheta_{0e}}+\frac1{\vartheta_{0f}},
\quad
\underline\vartheta_1:=\min\{\vartheta_{1e},\vartheta_{1f}\},
\quad
\frac1{\vartheta_{fe}}
=
\frac1{\underline\vartheta_1}+\frac1{\vartheta_\times}.
\]
Then there exist constants $C,c_1,c_2>0$, depending only on the constants in
Assumptions~\ref{assum:group_noise_tail_uv} and \ref{assum:group_factor_tail_uv}, such that for all $x\ge 0$,
\begin{equation}
\label{eq:cross_RFLE_tail_proj}
\begin{split}
& \mathbb P\!\left(
\|N_{T,B}\|_{2}
\ge
C \|L\|_{2}\|R\|_{2}\,
\sqrt{r_1}\,
(\log r_1)^{1/\vartheta_{0e}}\,
x
\right)
\le
7^{2s_2}
\left[
T\exp\{-c_1x^{\vartheta_{fe}}\}
+
\exp\{-c_2x^2/T\}
\right].
\end{split}
\end{equation}

\end{lemma}

\begin{proof}
The result follows from Lemma~\ref{lem:cross_LFRtEt} applied to the transposed model $X_t^\top=RF_t^\top L^\top+E_t^\top$.
Indeed, interchange $(p_1,L,r_1,U_A)$ and $(p_2,R,r_2,U_B)$,
and replace \(F_t\) by \(F_t^\top\) and \(E_t\) by \(E_t^\top\).
Transposition preserves stationarity, and
$\mathbb E E_t^\top=0, \alpha_{E^\top}(h)=\alpha_E(h), \alpha_{F^\top}(h)=\alpha_F(h), \{E_t^\top\}\perp\{F_t^\top\}$.
Together with $u^\top E_t^\top v=v^\top E_tu$, $a^\top F_t^\top b=b^\top F_ta$,
the modewise second-moment relations established in the proof of
Lemma~\ref{lem:conc_UB_FL} verify
Assumptions~\ref{assum:group_noise_tail_uv} and
\ref{assum:group_factor_tail_uv} for the transposed model.
This gives \eqref{eq:cross_RFLE_tail_proj}.
\end{proof}

\subsection{Uniform Concentration Bounds}

\begin{lemma}[Uniform concentration for projected factor quadratic forms over low-rank matrices]
\label{lem:conc_UA_FR_uniform}
Suppose Assumption~\ref{assum:group_factor_tail_uv} holds.
Let $U_A\in\mathbb R^{r_1\times s_1}$ be a fixed orthonormal matrix such that $U_A^\top U_A=I_{s_1}$ for some $1\le s_1\le r_1$.
For $1\le s_2\le r_2$, define
\[
\mathcal T_{r_2,s_2}
:=
\left\{
W\in\mathbb R^{r_2\times r_2}:
W=W^\top,\ \rank(W)\le s_2,\ \|W\|_{2}\le 1
\right\}.
\]
For $W\in\mathcal T_{r_2,s_2}$, define
\[
\mathcal S_T(U_A,W)
:=
\sum_{t=1}^{T}
\Big(
U_A^\top F_t W F_t^\top U_A
-
\mathbb E(U_A^\top F_t W F_t^\top U_A)
\Big).
\]
Then there exist constants $C,c_1,c_2>0$, depending only on the constants in
Assumption~\ref{assum:group_factor_tail_uv}, such that for all $x\ge 0$,
\begin{equation}
\label{eq:conc_UA_FR_uniform}
\mathbb P\!\left(
\sup_{W\in\mathcal T_{r_2,s_2}}
\|\mathcal S_T(U_A,W)\|_{2}
\ge
C r_2^{2/\vartheta_{0f}}\,x
\right)
\le
7^{s_1}\,33^{\,3r_2s_2}
\left[
T\exp\{-c_1x^{\vartheta_f}\}
+
\exp\{-c_2x^2/T\}
\right],
\end{equation}
where
\[
\frac1{\vartheta_f}
=
\frac{2}{\vartheta_{0f}}+\frac1{\vartheta_{1f}}.
\]

\end{lemma}

\begin{proof}
We divide the proof into three steps.

\medskip
\noindent
\textbf{Step 1: Extension from positive semidefinite to symmetric \(W\).}

We first extend Lemma~\ref{lem:conc_UA_FR} from positive semidefinite matrices to fixed
symmetric matrices. Let \(W=W_+-W_-\) be the Jordan decomposition of the symmetric matrix \(W\), where
\(W_+,W_-\succeq 0\), \(W_+W_-=0\), and
$\|W_+\|_{2}\le \|W\|_{2}, \|W_-\|_{2}\le \|W\|_{2}$.
By linearity of \(W\mapsto \mathcal S_T(U_A,W)\),
\[
\mathcal S_T(U_A,W)=\mathcal S_T(U_A,W_+)-\mathcal S_T(U_A,W_-).
\]
Therefore, applying Lemma~\ref{lem:conc_UA_FR} separately to \(W_+\) and \(W_-\), we obtain that for every fixed symmetric \(W\),
\begin{equation}
\label{eq:fixed_symmetric_W_bound}
\mathbb P\!\left(
\|\mathcal S_T(U_A,W)\|_{2}
>
C\,\overline\sigma_F^2\,\|W\|_{2}\,r_2^{2/\vartheta_{0f}}\,x
\right)
\le
7^{s_1}
\left[
T\exp\{-c_1x^{\vartheta_f}\}
+
\exp\{-c_2x^2/T\}
\right].
\end{equation}

\medskip
\noindent
\textbf{Step 2: An \(\varepsilon\)-net for the low-rank symmetric class.}

Next apply Lemma~\ref{lem:covering_lowrank_symmetric} with
\((d,r)=(r_2,s_2)\) and \(\varepsilon=1/4\). There exists a finite
\(1/4\)-net \(\mathcal N_{r_2,s_2}\subset\mathcal T_{r_2,s_2}\) such that
\(
|\mathcal N_{r_2,s_2}|
\le
33^{3r_2s_2}.
\)

Define
\[
M_{s_2}
:=
\sup_{W\in\mathcal T_{r_2,s_2}}
\|\mathcal S_T(U_A,W)\|_{2}.
\]
Since \(W\mapsto\mathcal S_T(U_A,W)\) is linear, the
supremum-to-net conclusion in
Lemma~\ref{lem:covering_lowrank_symmetric} gives
\begin{equation}
\label{eq:net_reduction_uniform_W}
M_{s_2}
\le
2\max_{W^{(j)}\in\mathcal N_{r_2,s_2}}
\|\mathcal S_T(U_A,W^{(j)})\|_{2}.
\end{equation}

\medskip
\noindent
\textbf{Step 3: Union bound over the net.}

By \eqref{eq:net_reduction_uniform_W},
\[
\mathbb P\!\left(
M_{s_2}\ge 2t
\right)
\le
\sum_{W^{(j)}\in\mathcal N_{r_2,s_2}}
\mathbb P\!\left(
\|\mathcal S_T(U_A,W^{(j)})\|_{2}\ge t
\right).
\]
Since every \(W^{(j)}\in\mathcal T_{r_2,s_2}\) is symmetric and satisfies \(\|W^{(j)}\|_{2}\le 1\),
we may apply \eqref{eq:fixed_symmetric_W_bound} to each \(W^{(j)}\). Thus, for every \(x\ge 0\),
\[
\mathbb P\!\left(
\|\mathcal S_T(U_A,W^{(j)})\|_{2}
\ge
C\,\overline\sigma_F^2\,r_2^{2/\vartheta_{0f}}\,x
\right)
\le
7^{s_1}
\left[
T\exp\{-c_1x^{\vartheta_f}\}
+
\exp\{-c_2x^2/T\}
\right].
\]
Therefore
\[
\mathbb P\!\left(
M_{s_2}
\ge
2C\,\overline\sigma_F^2\,r_2^{2/\vartheta_{0f}}\,x
\right)
\le
|\mathcal N_{r_2,s_2}|\,
7^{s_1}
\left[
T\exp\{-c_1x^{\vartheta_f}\}
+
\exp\{-c_2x^2/T\}
\right].
\]
Using \(|\mathcal N_{r_2,s_2}|\le 33^{\,3r_2s_2}\) and absorbing the factor \(2\) into the leading
constant \(C\), we obtain
\[
\mathbb P\!\left(
\sup_{W\in\mathcal T_{r_2,s_2}}
\|\mathcal S_T(U_A,W)\|_{2}
\ge
C\,\overline\sigma_F^2\,r_2^{2/\vartheta_{0f}}\,x
\right)
\le
7^{s_1}\,33^{\,3r_2s_2}
\left[
T\exp\{-c_1x^{\vartheta_f}\}
+
\exp\{-c_2x^2/T\}
\right].
\]
This proves \eqref{eq:conc_UA_FR_uniform}.
\end{proof}

\begin{lemma}[Uniform concentration for projected transposed factor quadratic forms over low-rank matrices]
\label{lem:conc_UB_FL_uniform}
Suppose Assumption~\ref{assum:group_factor_tail_uv} holds.
Let $U_B\in\mathbb R^{r_2\times s_2}$ be a fixed orthonormal matrix such that $U_B^\top U_B=I_{s_2}$ for some $1\le s_2\le r_2$.
For $1\le s_1\le r_1$, define
\[
\mathcal T_{r_1,s_1}
:=
\left\{
W\in\mathbb R^{r_1\times r_1}:
W=W^\top,\ \rank(W)\le s_1,\ \|W\|_{2}\le 1
\right\}.
\]
For $W\in\mathcal T_{r_1,s_1}$, define
\[
\mathcal S_T^\top(U_B,W)
:=
\sum_{t=1}^{T}
\Big(
U_B^\top F_t^\top W F_t U_B
-
\mathbb E(U_B^\top F_t^\top W F_t U_B)
\Big).
\]
Then there exist constants $C,c_1,c_2>0$, depending only on the constants in
Assumption~\ref{assum:group_factor_tail_uv}, such that for all $x\ge 0$,
\begin{equation}
\label{eq:conc_UB_FL_uniform}
\begin{aligned}
&\mathbb P\!\left(
\sup_{W\in\mathcal T_{r_1,s_1}}
\|\mathcal S_T^\top(U_B,W)\|_{2}\ge
C r_1^{2/\vartheta_{0f}}\,x \right)
\le
7^{s_2}\,33^{\,3r_1s_1}
\left[
T\exp\{-c_1x^{\vartheta_f}\}
+
\exp\{-c_2x^2/T\}
\right],
\end{aligned}
\end{equation}
where
\[
\frac1{\vartheta_f}
=
\frac{2}{\vartheta_{0f}}+\frac1{\vartheta_{1f}}.
\]

\end{lemma}

\begin{proof}
By the transposition argument in the proof of
Lemma~\ref{lem:conc_UB_FL}, \(\{F_t^\top\}\) satisfies
Assumption~\ref{assum:group_factor_tail_uv} after interchanging the two modes.
Apply Lemma~\ref{lem:conc_UA_FR_uniform} to \(F_t^\top\), with $(r_1,s_1,U_A,r_2,s_2,W)$ replaced by $(r_2,s_2,U_B,r_1,s_1,W)$.
The low-rank symmetric covering lemma is dimension-free apart from replacing
\((r_2,s_2)\) by \((r_1,s_1)\). Therefore the entropy factor becomes
\(33^{\,3r_1s_1}\), and the scale \(r_2^{2/\vartheta_{0f}}\) becomes
\(r_1^{2/\vartheta_{0f}}\). This proves \eqref{eq:conc_UB_FL_uniform}.
\end{proof}

\begin{lemma}[Uniform concentration for projected noise quadratic forms over low-rank matrices]
\label{lem:conc_noise_cov_uniform}
Suppose Assumption~\ref{assum:group_noise_tail_uv} holds.
Let \(U_A\in\mathbb R^{p_1\times s_1}\) and \(U_B\in\mathbb R^{p_2\times s_2}\) be fixed orthonormal matrices such that
\(
U_A^\top U_A=I_{s_1}
\),
\(
U_B^\top U_B=I_{s_2},
\)
for some \(1\le s_1\le p_1\) and \(1\le s_2\le p_2\).

Define
\[
\mathcal T_{p_2,s_2}
:=
\left\{
W\in\mathbb R^{p_2\times p_2}:
W=W^\top,\ \rank(W)\le s_2,\ \|W\|_{2}\le 1
\right\},
\]
and
\[
\mathcal T_{p_1,s_1}
:=
\left\{
W\in\mathbb R^{p_1\times p_1}:
W=W^\top,\ \rank(W)\le s_1,\ \|W\|_{2}\le 1
\right\}.
\]
For \(W\in\mathcal T_{p_2,s_2}\) and \(V\in\mathcal T_{p_1,s_1}\), define
\[
\mathcal S_{T,E}^{(1)}(U_A,W)
:=
\sum_{t=1}^{T}
\Big(
U_A^\top E_t W E_t^\top U_A
-
\mathbb E\!\left[
U_A^\top E_t W E_t^\top U_A
\right]
\Big),
\]
and
\[
\mathcal S_{T,E}^{(2)}(U_B,V)
:=
\sum_{t=1}^{T}
\Big(
U_B^\top E_t^\top V E_t U_B
-
\mathbb E\!\left[
U_B^\top E_t^\top V E_t U_B
\right]
\Big).
\]
Then there exist constants \(C,c_1,c_2>0\), depending only on the constants in
Assumption~\ref{assum:group_noise_tail_uv}, such that for all \(x\ge 0\),
\begin{equation}
\label{eq:conc_noise_cov_uniform_1}
\begin{split}
& \mathbb P\!\left(
\sup_{W\in\mathcal T_{p_2,s_2}}
\|\mathcal S_{T,E}^{(1)}(U_A,W)\|_{2}
\ge
C s_2^{2/\vartheta_{0e}}\,x
\right)
\le
7^{s_1}\,33^{\,3p_2s_2}
\left[
T\exp\{-c_1x^{\vartheta_e}\}
+
\exp\{-c_2x^2/T\}
\right],
\end{split}
\end{equation}
and
\begin{equation}
\label{eq:conc_noise_cov_uniform_2}
\begin{split}
&
\mathbb P\!\left(
\sup_{V\in\mathcal T_{p_1,s_1}}
\|\mathcal S_{T,E}^{(2)}(U_B,V)\|_{2}
\ge
C s_1^{2/\vartheta_{0e}}\,x
\right)
\le
7^{s_2}\,33^{\,3p_1s_1}
\left[
T\exp\{-c_1x^{\vartheta_e}\}
+
\exp\{-c_2x^2/T\}
\right],
\end{split}
\end{equation}
where
\[
\frac1{\vartheta_e}
=
\frac1{\vartheta_{1e}}+\frac2{\vartheta_{0e}}.
\]

\end{lemma}

\begin{proof}
We prove \eqref{eq:conc_noise_cov_uniform_1}. The proof of
\eqref{eq:conc_noise_cov_uniform_2} is identical after applying the argument to \(E_t^\top\), with $(p_1,s_1,U_A,p_2,s_2,W)$ replaced by $(p_2,s_2,U_B,p_1,s_1,V)$.
The transposition identities verified in the proof of
Lemma~\ref{lem:conc_noise_cov} show that the required mean, moment, tail,
stationarity, and mixing conditions hold with the two modes interchanged.

\medskip
\noindent
\textbf{Step 1: Extension from fixed positive-semidefinite \(W\) to fixed symmetric \(W\).}

The proof of
Lemma~\ref{lem:conc_noise_cov}, with the rank parameter replaced by \(\rank(W)\), gives that for
every fixed positive semidefinite \(W\),
\[
\mathbb P\!\left(
\|\mathcal S_{T,E}^{(1)}(U_A,W)\|_{2}
>
C\,\overline\sigma_E^2\,\|W\|_2\,\rank(W)^{2/\vartheta_{0e}}\,x
\right)
\le
7^{s_1}
\left[
T\exp\{-c_1x^{\vartheta_e}\}
+
\exp\{-c_2x^2/T\}
\right].
\]

For a fixed symmetric \(W\), write its Jordan decomposition as
\[
W=W_+-W_-,
\quad
W_+,W_-\succeq0,
\quad
W_+W_-=0.
\]
Then
\[
\|W_\pm\|_2\le \|W\|_2,
\quad
\rank(W_\pm)\le \rank(W).
\]
By linearity of \(W\mapsto \mathcal S_{T,E}^{(1)}(U_A,W)\),
\[
\mathcal S_{T,E}^{(1)}(U_A,W)
=
\mathcal S_{T,E}^{(1)}(U_A,W_+)
-
\mathcal S_{T,E}^{(1)}(U_A,W_-).
\]
Hence
\[
\|\mathcal S_{T,E}^{(1)}(U_A,W)\|_{2}
\le
\|\mathcal S_{T,E}^{(1)}(U_A,W_+)\|_{2}
+
\|\mathcal S_{T,E}^{(1)}(U_A,W_-)\|_{2}.
\]
Applying the positive-semidefinite bound to \(W_+\) and \(W_-\) yields
\begin{equation}
\label{eq:fixed_symmetric_noise_bound}
\mathbb P\!\left(
\|\mathcal S_{T,E}^{(1)}(U_A,W)\|_{2}
>
C\,\overline\sigma_E^2\,\|W\|_2\,\rank(W)^{2/\vartheta_{0e}}\,x
\right)
\le
7^{s_1}
\left[
T\exp\{-c_1x^{\vartheta_e}\}
+
\exp\{-c_2x^2/T\}
\right].
\end{equation}

\medskip
\noindent
\textbf{Step 2: Net reduction over \(\mathcal T_{p_2,s_2}\).}

Define
\[
M_{s_2}^{(1)}
:=
\sup_{W\in\mathcal T_{p_2,s_2}}
\|\mathcal S_{T,E}^{(1)}(U_A,W)\|_{2}.
\]
By Lemma~\ref{lem:covering_lowrank_symmetric}, there exists a \(1/4\)-net
\(
\mathcal N_{p_2,s_2}\subset\mathcal T_{p_2,s_2}
\)
such that
\(
|\mathcal N_{p_2,s_2}|
\le
33^{\,3p_2s_2},
\)
and, since \(W\mapsto \mathcal S_{T,E}^{(1)}(U_A,W)\) is linear,
\[
M_{s_2}^{(1)}
\le
2\max_{W^{(j)}\in\mathcal N_{p_2,s_2}}
\|\mathcal S_{T,E}^{(1)}(U_A,W^{(j)})\|_{2}.
\]

\medskip
\noindent
\textbf{Step 3: Union bound over the net.}

Apply \eqref{eq:fixed_symmetric_noise_bound} to each
\(W^{(j)}\in\mathcal N_{p_2,s_2}\). Since \(\|W^{(j)}\|_{2}\le 1\), we obtain
\[
\mathbb P\!\left(
\|\mathcal S_{T,E}^{(1)}(U_A,W^{(j)})\|_{2}
\ge
C\,\overline\sigma_E^2\,s_2^{2/\vartheta_{0e}}\,x
\right)
\le
7^{s_1}
\left[
T\exp\{-c_1x^{\vartheta_e}\}
+
\exp\{-c_2x^2/T\}
\right].
\]
Therefore, by a union bound,
\[
\mathbb P\!\left(
M_{s_2}^{(1)}
\ge
C\,\overline\sigma_E^2\,s_2^{2/\vartheta_{0e}}\,x
\right)
\le
7^{s_1}\,33^{\,3p_2s_2}
\left[
T\exp\{-c_1x^{\vartheta_e}\}
+
\exp\{-c_2x^2/T\}
\right].
\]
This proves \eqref{eq:conc_noise_cov_uniform_1}.
\end{proof}

\begin{lemma}[Uniform concentration for projected factor--noise cross terms over low-rank matrices]
\label{lem:cross_LFRtEt_uniform}
Suppose Assumptions~\ref{assum:group_noise_tail_uv} and \ref{assum:group_factor_tail_uv} hold.
Let \(U_A\in\mathbb R^{p_1\times s_1}\) be a fixed orthonormal matrix such that
\(
U_A^\top U_A=I_{s_1}\),
\(
1\le s_1\le p_1\).
For \(1\le s_2\le p_2\), define
\[
\mathcal T_{p_2,s_2}
:=
\left\{
W\in\mathbb R^{p_2\times p_2}:
W=W^\top,\ \rank(W)\le s_2,\ \|W\|_{2}\le 1
\right\}.
\]
For \(W\in\mathcal T_{p_2,s_2}\), define
\[
\Phi_{T,A}(W)
:=
\sum_{t=1}^{T} U_A^\top L F_t R^\top W E_t^\top U_A
\in\mathbb R^{s_1\times s_1},
\quad
S_{T,A}(W):=\Phi_{T,A}(W)+\Phi_{T,A}(W)^\top.
\]
Let
\[
\frac1{\vartheta_\times}
=
\frac1{\vartheta_{0e}}+\frac1{\vartheta_{0f}},
\quad
\underline\vartheta_1:=\min\{\vartheta_{1e},\vartheta_{1f}\},
\quad
\frac1{\vartheta_{fe}}
=
\frac1{\underline\vartheta_1}+\frac1{\vartheta_\times}.
\]
Then there exist constants \(C,c_1,c_2>0\), depending only on the constants in
Assumptions~\ref{assum:group_noise_tail_uv} and \ref{assum:group_factor_tail_uv}, such that for all \(x\ge 0\),
\begin{equation}
\label{eq:cross_LFRtEt_uniform}
\begin{split}
& \mathbb P\!\left(
\sup_{W\in\mathcal T_{p_2,s_2}}
\|S_{T,A}(W)\|_{2}
\ge
C \|L\|_{2}\|R\|_{2}\,
\sqrt{r_2}\,
(\log r_2)^{1/\vartheta_{0e}}\,
x
\right) \\
\le &
7^{2s_1}\,33^{\,3p_2s_2}
\left[
T\exp\{-c_1x^{\vartheta_{fe}}\}
+
\exp\{-c_2x^2/T\}
\right].
\end{split}
\end{equation}

\end{lemma}

\begin{proof}
Since
\[
\sup_{W\in\mathcal T_{p_2,s_2}}\|S_{T,A}(W)\|_2
\le
2\sup_{W\in\mathcal T_{p_2,s_2}}\|\Phi_{T,A}(W)\|_2,
\]
it suffices to derive a uniform tail bound for \(\|\Phi_{T,A}(W)\|_{2}\).

\medskip
\noindent
\textbf{Step 1: Fixed-\(W\) concentration bound.}
First fix a symmetric \(W\in\mathbb R^{p_2\times p_2}\) with \(\|W\|_2\le1\). Since
\(W=W^\top\),
\(
R^\top W=(WR)^\top .
\)
Thus the fixed-\(W\) argument in Lemma~\ref{lem:cross_LFRtEt} applies verbatim with the second loading matrix \(R\) replaced by \(WR\). This fixed-\(W\) bound does not use the rank of \(W\);
it only uses
\[
\|WR\|_2\le \|W\|_2\|R\|_2\le \|R\|_2 .
\]
Therefore we obtain
\begin{equation}
\label{eq:fixed_W_cross_bound_uniform}
\begin{split}
&\mathbb P\!\left(
\|\Phi_{T,A}(W)\|_{2}
\ge
C\,
\overline\sigma_E\overline\sigma_F\,
\|L\|_{2}\|R\|_{2}\,
\sqrt{r_2}\,
(1+\log r_2)^{1/\vartheta_{0e}}\,
x
\right)\\
\le &
7^{2s_1}
\left[
T\exp\{-c_1x^{\vartheta_{fe}}\}
+
\exp\{-c_2x^2/T\}
\right].
\end{split}
\end{equation}

\medskip
\noindent
\textbf{Step 2: Net reduction over \(\mathcal T_{p_2,s_2}\).}
Define
\[
M_{s_2}^{\times}
:=
\sup_{W\in\mathcal T_{p_2,s_2}}
\|\Phi_{T,A}(W)\|_{2}.
\]
Since \(W\mapsto \Phi_{T,A}(W)\) is linear, Lemma~\ref{lem:covering_lowrank_symmetric} yields a
\(1/4\)-net \(\mathcal N_{p_2,s_2}\subset\mathcal T_{p_2,s_2}\) such that $|\mathcal N_{p_2,s_2}| \le 33^{\,3p_2s_2}$,
and
\[
M_{s_2}^{\times}
\le
2\max_{W^{(j)}\in\mathcal N_{p_2,s_2}}
\|\Phi_{T,A}(W^{(j)})\|_{2}.
\]

\medskip
\noindent
\textbf{Step 3: Union bound over the net.}
Applying \eqref{eq:fixed_W_cross_bound_uniform} to each
\(W^{(j)}\in\mathcal N_{p_2,s_2}\), and using \(\|W^{(j)}\|_{2}\le 1\), we obtain
\[
\begin{aligned}
& \mathbb P\!\left(
\|\Phi_{T,A}(W^{(j)})\|_{2}
\ge
C\,
\overline\sigma_E\overline\sigma_F\,
\|L\|_{2}\|R\|_{2}\,
\sqrt{r_2}(1+\log r_2)^{1/\vartheta_{0e}}\,x
\right) \\
\le &
7^{2s_1}
\left[
T\exp\{-c_1x^{\vartheta_{fe}}\}
+
\exp\{-c_2x^2/T\}
\right].
\end{aligned}
\]
Hence, by a union bound,
\[
\begin{aligned}
& \mathbb P\!\left(
M_{s_2}^{\times}
\ge
C\,
\overline\sigma_E\overline\sigma_F\,
\|L\|_{2}\|R\|_{2}\,
\sqrt{r_2}(1+\log r_2)^{1/\vartheta_{0e}}\,x
\right) \\
\le &
7^{2s_1}\,33^{\,3p_2s_2}
\left[
T\exp\{-c_1x^{\vartheta_{fe}}\}
+
\exp\{-c_2x^2/T\}
\right].
\end{aligned}
\]

Finally, we obtain \eqref{eq:cross_LFRtEt_uniform} since
\[
\sup_{W\in\mathcal T_{p_2,s_2}}
\|S_{T,A}(W)\|_{2}
\le
2\sup_{W\in\mathcal T_{p_2,s_2}}
\|\Phi_{T,A}(W)\|_{2}.
\]
\end{proof}

\begin{lemma}[Uniform concentration for projected transposed factor--noise cross terms over low-rank matrices]
\label{lem:cross_RFLE_uniform}
Suppose Assumptions~\ref{assum:group_noise_tail_uv} and
\ref{assum:group_factor_tail_uv} hold.
Let \(U_B\in\mathbb R^{p_2\times s_2}\) be a fixed orthonormal matrix such that
\(
U_B^\top U_B=I_{s_2}
\),
\(1\le s_2\le p_2\).
For \(1\le s_1\le p_1\), define
\[
\mathcal T_{p_1,s_1}
:=
\left\{
V\in\mathbb R^{p_1\times p_1}:
V=V^\top,\ \rank(V)\le s_1,\ \|V\|_{2}\le 1
\right\}.
\]
For \(V\in\mathcal T_{p_1,s_1}\), define
\[
\Psi_{T,B}(V)
:=
\sum_{t=1}^{T} U_B^\top R F_t^\top L^\top V E_t U_B
\in\mathbb R^{s_2\times s_2},
\quad
N_{T,B}(V):=\Psi_{T,B}(V)+\Psi_{T,B}(V)^\top.
\]
Let
\[
\frac1{\vartheta_\times}
=
\frac1{\vartheta_{0e}}+\frac1{\vartheta_{0f}},
\quad
\underline\vartheta_1:=\min\{\vartheta_{1e},\vartheta_{1f}\},
\quad
\frac1{\vartheta_{fe}}
=
\frac1{\underline\vartheta_1}+\frac1{\vartheta_\times}.
\]
Then there exist constants \(C,c_1,c_2>0\), depending only on the constants in
Assumptions~\ref{assum:group_noise_tail_uv} and \ref{assum:group_factor_tail_uv}, such that for all \(x\ge 0\),
\begin{equation}
\label{eq:cross_RFLE_uniform}
\begin{split}
& \mathbb P\!\left(
\sup_{V\in\mathcal T_{p_1,s_1}}
\|N_{T,B}(V)\|_{2}
\ge
C \|L\|_{2}\|R\|_{2}\,
\sqrt{r_1}\,
(\log r_1)^{1/\vartheta_{0e}}\,
x
\right) \\
\le &
7^{2s_2}\,33^{\,3p_1s_1}
\left[
T\exp\{-c_1x^{\vartheta_{fe}}\}
+
\exp\{-c_2x^2/T\}
\right].
\end{split}
\end{equation}

\end{lemma}

\begin{proof}
Apply Lemma~\ref{lem:cross_LFRtEt_uniform} to the transposed model
\(X_t^\top=RF_t^\top L^\top+E_t^\top\) under the substitution
\begin{equation}
\label{eq:cross_uniform_transpose_mapping}
(p_1,p_2,L,R,F_t,E_t,U_A,W,s_1,s_2)
\mapsto
(p_2,p_1,R,L,F_t^\top,E_t^\top,U_B,V,s_2,s_1).
\end{equation}
Under \eqref{eq:cross_uniform_transpose_mapping},
\begin{equation}
\label{eq:cross_uniform_transpose_inheritance}
u^\top E_t^\top v=v^\top E_tu,
\quad
a^\top F_t^\top b=b^\top F_ta,
\quad
\alpha_{E^\top}(h)=\alpha_E(h),
\quad
\alpha_{F^\top}(h)=\alpha_F(h),
\quad
\{E_t^\top\}\perp\{F_t^\top\}
\end{equation}
hold.
By \eqref{eq:cross_uniform_transpose_inheritance} and the modewise
second-moment relations in the proof of Lemma~\ref{lem:conc_UB_FL},
Assumptions~\ref{assum:group_noise_tail_uv} and
\ref{assum:group_factor_tail_uv} hold for the transposed processes with
the same tail and mixing exponents and the same scale constants.
Moreover, \eqref{eq:cross_uniform_transpose_mapping} gives
\begin{equation}
\label{eq:cross_uniform_transpose_objects}
\mathcal T_{p_2,s_2}\mapsto\mathcal T_{p_1,s_1},
\qquad
S_{T,A}(W)\mapsto N_{T,B}(V),
\end{equation}
while the threshold factor and covering factor in
\eqref{eq:cross_LFRtEt_uniform} become, respectively,
\[
\sqrt{r_1}(1+\log r_1)^{1/\vartheta_{0e}}
\quad\text{and}\quad
7^{2s_2}33^{\,3p_1s_1}.
\]
Applying \eqref{eq:cross_LFRtEt_uniform} under
\eqref{eq:cross_uniform_transpose_mapping} and
\eqref{eq:cross_uniform_transpose_objects} yields
\eqref{eq:cross_RFLE_uniform}.

\end{proof}

{
\begin{lemma}[Entrywise concentration for projected factor--noise cross terms]
\label{lem:cross_LFRtEt_entrywise_uniform}
Suppose Assumptions~\ref{assum:group_noise_tail_uv} and
\ref{assum:group_factor_tail_uv} hold.
Let \(U_A\in\mathbb R^{p_1\times s_1}\) be a fixed orthonormal matrix such that
\(U_A^\top U_A=I_{s_1}\).
Let
\[
\mathcal W_{p_2}:=\{W\in\mathbb R^{p_2\times p_2}:W=W^\top,\ \|W\|_2\le1\}.
\]
For \(W\in\mathcal W_{p_2}\), define
\[
\Phi_{T,A}(W):=
\sum_{t=1}^T U_A^\top L F_tR^\top W E_t^\top U_A,
\quad
S_{T,A}(W):=\Phi_{T,A}(W)+\Phi_{T,A}(W)^\top .
\]
The exponent \(\vartheta_{fe}\) below is as in
\eqref{eq:effective_tail_exponents}.
Then there exist constants \(C,c>0\), depending only on the constants in
Assumptions~\ref{assum:group_noise_tail_uv} and
\ref{assum:group_factor_tail_uv}, such that, for every \(x\ge0\), with
probability at least \(1-Ce^{-cx}\),
\[
\begin{aligned}
&\frac1T\sup_{W\in\mathcal W_{p_2}}\|S_{T,A}(W)\|_2\\
&\quad\le
C \|L\|_2\|R\|_2
r_2\sqrt{r_1s_1p_2}
 \cdot
\left[
\sqrt{\frac{x+\log(Tr_1s_1p_2)}{T}}
+
\frac{\{x+\log(Tr_1s_1p_2)\}^{1/\vartheta_{fe}}}{T}
\right].
\end{aligned}
\]
\end{lemma}

\begin{proof}
Let \(Q_R\in\mathbb R^{p_2\times r_R}\) be an orthonormal basis for
\(\operatorname{col}(R)\), where \(r_R\le r_2\). Write
\[
\Phi_{T,A}(W)=U_A^\top L\,G_T(W),
\quad
G_T(W):=\sum_{t=1}^T F_tR^\top W E_t^\top U_A .
\]
Hence
\begin{equation}
\label{eq:cross_entry_phi_reduction}
\|\Phi_{T,A}(W)\|_2
\le
\|L\|_2\|G_T(W)\|_{\F}.
\end{equation}
For \(a\in[r_1]\) and \(b\in[s_1]\), define
\[
z_{t,b}:=E_t^\top U_Ae_b\in\mathbb R^{p_2},
\quad
h_{t,a}:=Q_R^\top RF_t^\top e_a\in\mathbb R^{r_R},
\quad
M_{ab}:=\sum_{t=1}^T z_{t,b}h_{t,a}^\top .
\]
For each \(W\in\mathcal W_{p_2}\),
\[
e_a^\top G_T(W)e_b
=
\left\langle WQ_R,M_{ab}\right\rangle .
\]
Since \(\|WQ_R\|_2\le1\) and \(\rank(WQ_R)\le r_R\), Ky Fan duality gives
\[
|e_a^\top G_T(W)e_b|
\le
\sum_{\ell\le r_R}\sigma_\ell(M_{ab})
\le
\sqrt{r_R}\|M_{ab}\|_{\F}.
\]
Therefore
\begin{equation}
\label{eq:cross_entry_G_reduction}
\sup_{W\in\mathcal W_{p_2}}\|G_T(W)\|_{\F}
\le
\sqrt{r_R}\left(\sum_{a=1}^{r_1}\sum_{b=1}^{s_1}\|M_{ab}\|_{\F}^2\right)^{1/2}.
\end{equation}

For fixed \((a,b,k,\ell)\), the \((k,\ell)\) entry of \(M_{ab}\) is
\[
M_{ab,k\ell}
=
\sum_{t=1}^T
(e_k^\top E_t^\top U_Ae_b)(e_\ell^\top Q_R^\top RF_t^\top e_a).
\]
The summand is centered because \(E_t\) is mean zero and independent of \(F_t\).
The argument in \eqref{eq:mix_suv} gives strong \(\alpha\)-mixing exponent
\(\min\{\vartheta_{1e},\vartheta_{1f}\}\), while the calculation in
\eqref{eq:orlicz_suv} gives sub-Weibull exponent
\((1/\vartheta_{0e}+1/\vartheta_{0f})^{-1}\) and scale
\(C\overline\sigma_E\overline\sigma_F\|R\|_2\).
Applying the argument leading to \eqref{eq:scalar_tail_proj} and taking
a union bound over
\([r_1]\times[s_1]\times[p_2]\times[r_R]\), we obtain, with probability at least
\(1-Ce^{-cx}\),
\begin{equation}
\label{eq:cross_entry_M_max_bound}
\max_{a,b,k,\ell}\frac{|M_{ab,k\ell}|}{T}
\le
C\overline\sigma_E\overline\sigma_F\|R\|_2
\left[
\sqrt{\frac{x+\log(eTr_1s_1p_2r_2)}{T}}
+
\frac{\{x+\log(eTr_1s_1p_2r_2)\}^{1/\vartheta_{fe}}}{T}
\right].
\end{equation}
Moreover,
\[
\sqrt{T\{x+\log(eTr_1s_1p_2r_2)\}}
\ge
\sqrt{T\log(eT)}.
\]
Thus the deviation level in \eqref{eq:cross_entry_M_max_bound} satisfies
the lower-deviation condition in \eqref{eq:scalar_tail_proj}; the
remaining finite values of \(T\) are absorbed into \(C\).
Combining \eqref{eq:cross_entry_phi_reduction},
\eqref{eq:cross_entry_G_reduction}, and
\eqref{eq:cross_entry_M_max_bound} gives the asserted bound for
\(\Phi_{T,A}(W)\), uniformly over
\(\mathcal W_{p_2}\). The symmetrized bound follows from
\(\|S_{T,A}(W)\|_2\le2\|\Phi_{T,A}(W)\|_2\).
\end{proof}

\begin{lemma}[Fixed-projector concentration for factor--noise cross terms]
\label{lem:fixed_projector_factor_noise_concentration}
Suppose Assumptions~\ref{assum:group_noise_tail_uv} and
\ref{assum:group_factor_tail_uv} hold, and let
\(P_j=U_jU_j^\top\), \(j=1,2\), with \(\vartheta_{fe}\) as in
\eqref{eq:effective_tail_exponents}. There exist constants \(C,c>0\),
depending only on the constants in these assumptions, such that,
with probability at least \(1-CT^{-c}\),
\begin{align}
\label{eq:fixed_projector_factor_noise_mode1}
&\left\|
\frac1T\sum_{t=1}^T
\left(
LF_tR^\top P_2E_t^\top
+
E_tP_2RF_t^\top L^\top
\right)
\right\|_2 \notag\\
&\qquad\le
C r_2\sqrt{r_1p_1}\,
\|L\|_2\|R\|_2
\left[
\sqrt{\frac{\log\{T(p_1+p_2)\}}{T}}
+
\frac{\{\log\{T(p_1+p_2)\}\}^{1/\vartheta_{fe}}}{T}
\right],
\\
\label{eq:fixed_projector_factor_noise_mode2}
&\left\|
\frac1T\sum_{t=1}^T
\left(
RF_t^\top L^\top P_1E_t
+
E_t^\top P_1LF_tR^\top
\right)
\right\|_2 \notag\\
&\qquad\le
C r_1\sqrt{r_2p_2}\,
\|L\|_2\|R\|_2
\left[
\sqrt{\frac{\log\{T(p_1+p_2)\}}{T}}
+
\frac{\{\log\{T(p_1+p_2)\}\}^{1/\vartheta_{fe}}}{T}
\right].
\end{align}
\end{lemma}

\begin{proof}
We prove \eqref{eq:fixed_projector_factor_noise_mode1}. Let $R=Q_RD_RV_R^\top$, $D_R=\diag(d_{R,1},\ldots,d_{R,r_2})$, where \(Q_R=(q_{R,1},\ldots,q_{R,r_2})\) and
\(V_R=(v_{R,1},\ldots,v_{R,r_2})\) have orthonormal columns. Since
\(\operatorname{col}(R)=\operatorname{col}(U_2)\), $P_2R=R$.
Set
\[
\mathcal A_{1,T}
:=
\frac1T\sum_{t=1}^T F_tR^\top E_t^\top
\in\mathbb R^{r_1\times p_1}.
\]
For \(a\in[r_1]\) and \(i\in[p_1]\),
\begin{equation}
\label{eq:fixed_factor_noise_entry_decomposition}
e_a^\top\mathcal A_{1,T}e_i
=
\sum_{k=1}^{r_2}d_{R,k}
\frac1T\sum_{t=1}^T
\big(e_a^\top F_tv_{R,k}\big)
\big(e_i^\top E_tq_{R,k}\big).
\end{equation}
For fixed \((a,i,k)\), define
\[
\xi_{t,aik}
:=
\big(e_a^\top F_tv_{R,k}\big)
\big(e_i^\top E_tq_{R,k}\big).
\]
Independence of the factor and noise processes and
\(\mathbb E(E_t)=0\) give \(\mathbb E(\xi_{t,aik})=0\). The joint process
\(\{(F_t,E_t)\}_{t\in\mathbb Z}\) is strongly mixing with coefficients bounded
by
\[
\alpha_{(F,E)}(h)
\le
\alpha_F(h)+\alpha_E(h)
\le
2\exp\{-c h^{\min(\vartheta_{1f},\vartheta_{1e})}\}.
\]
Moreover, the product rule for sub-Weibull random variables and
Assumptions~\ref{assum:group_noise_tail_uv} and
\ref{assum:group_factor_tail_uv} yield
\[
\sup_t
\|\xi_{t,aik}\|_{\psi_{\vartheta_\times}}
\le
C\overline\sigma_E\overline\sigma_F,
\qquad
\frac1{\vartheta_\times}
=
\frac1{\vartheta_{0e}}+\frac1{\vartheta_{0f}}.
\]
Let
\[
y_{1,T}:=a_0\log\{T(p_1+p_2)\},
\qquad
z_{1,T}:=\sqrt{Ty_{1,T}}+y_{1,T}^{1/\vartheta_{fe}},
\]
where \(a_0>0\) is sufficiently large. The scalar Bernstein inequality
underlying \eqref{eq:scalar_tail_proj} yields, for every fixed \((a,i,k)\),
\begin{align*}
&\mathbb P\left(
\left|\sum_{t=1}^T\xi_{t,aik}\right|
>
C\overline\sigma_E\overline\sigma_F z_{1,T}
\right)
\le
T\exp\{-c z_{1,T}^{\vartheta_{fe}}\}
+
\exp\{-c z_{1,T}^2/T\}
\le
CT^{-c}\{r_1p_1r_2\}^{-1}.
\end{align*}
Here \(z_{1,T}\ge C(\log T)^\eta\), where \(\eta\) is the fixed
lower-deviation exponent in \eqref{eq:scalar_tail_proj}, for all sufficiently
large \(T\); the remaining values of \(T\) are absorbed into \(C\).
A union bound over
\((a,i,k)\in[r_1]\times[p_1]\times[r_2]\) therefore gives an event
\(\mathcal E_{FE,1}^{\mathrm{fix}}\) with
\(\mathbb P\{(\mathcal E_{FE,1}^{\mathrm{fix}})^c\}\le CT^{-c}\) on which
\begin{align}
\label{eq:fixed_factor_noise_scalar_bound}
&\max_{\substack{a\in[r_1],\,i\in[p_1]\\ k\in[r_2]}}
\left|
\frac1T\sum_{t=1}^T\xi_{t,aik}
\right|
\le
C\overline\sigma_E\overline\sigma_F
\left[
\sqrt{\frac{\log\{T(p_1+p_2)\}}{T}}
+
\frac{\{\log\{T(p_1+p_2)\}\}^{1/\vartheta_{fe}}}{T}
\right].
\end{align}
By \eqref{eq:fixed_factor_noise_entry_decomposition},
\eqref{eq:fixed_factor_noise_scalar_bound}, and
\(\sum_{k=1}^{r_2}d_{R,k}\le r_2\|R\|_2\),
\[
\|\mathcal A_{1,T}\|_{\max}
\le
C\overline\sigma_E\overline\sigma_F r_2\|R\|_2
\left[
\sqrt{\frac{\log\{T(p_1+p_2)\}}{T}}
+
\frac{\{\log\{T(p_1+p_2)\}\}^{1/\vartheta_{fe}}}{T}
\right].
\]
Consequently,
\[
\|\mathcal A_{1,T}\|_2
\le
\|\mathcal A_{1,T}\|_{\F}
\le
\sqrt{r_1p_1}\,\|\mathcal A_{1,T}\|_{\max}.
\]
Since the matrix on the left-hand side of
\eqref{eq:fixed_projector_factor_noise_mode1} equals
\(L\mathcal A_{1,T}+\mathcal A_{1,T}^\top L^\top\),
\[
\|L\mathcal A_{1,T}+\mathcal A_{1,T}^\top L^\top\|_2
\le
2\|L\|_2\|\mathcal A_{1,T}\|_2,
\]
which proves \eqref{eq:fixed_projector_factor_noise_mode1}. Applying the same
argument to \(X_t^\top=RF_t^\top L^\top+E_t^\top\) proves
\eqref{eq:fixed_projector_factor_noise_mode2}. A union bound gives both
inequalities on the stated event.
\end{proof}

\begin{lemma}[Entrywise concentration for noise quadratic forms]
\label{lem:conc_noise_cov_entrywise_identity_lowrank}
Suppose Assumption~\ref{assum:group_noise_tail_uv} holds, with \(\vartheta_e\)
as in \eqref{eq:effective_tail_exponents}.
Let
\[
S_T(W):=\sum_{t=1}^T\{E_tWE_t^\top-\mathbb E(E_tWE_t^\top)\}.
\]
Then there exist constants \(C,c>0\), depending only on the constants in
Assumption~\ref{assum:group_noise_tail_uv}, such that, for every \(x\ge0\), with
probability at least \(1-Ce^{-cx}\),
\[
\frac1T\|S_T(I_{p_2})\|_2
\le
C p_1p_2
\left[
\sqrt{\frac{x+\log(eTp_1^2p_2)}{T}}
+
\frac{\{x+\log(eTp_1^2p_2)\}^{1/\vartheta_e}}{T}
\right].
\]
Moreover, for
\[
\mathcal T_{p_2,s}:=\{W\in\mathbb R^{p_2\times p_2}:W=W^\top,\ \rank(W)\le s,\ \|W\|_2\le1\},
\]
with probability at least \(1-Ce^{-cx}\),
\[
\frac1T\sup_{W\in\mathcal T_{p_2,s}}\|S_T(W)\|_2
\le
C \sqrt{s}\,p_1p_2
\left[
\sqrt{\frac{x+\log(eTp_1^2p_2^2)}{T}}
+
\frac{\{x+\log(eTp_1^2p_2^2)\}^{1/\vartheta_e}}{T}
\right].
\]
\end{lemma}

\begin{proof}
For the bound with \(W=I_{p_2}\), set
\[
Z_{ij,k}
:=
\frac1T\sum_{t=1}^T
\{E_{t,ik}E_{t,jk}-\mathbb E(E_{t,ik}E_{t,jk})\}.
\]
Each process $\{E_{t,ik}E_{t,jk}-\mathbb E(E_{t,ik}E_{t,jk})\}_{t\ge1}$ is centered, strongly \(\alpha\)-mixing, and sub-Weibull with exponent
\(\vartheta_{0e}/2\) and scale \(C\overline\sigma_E^2\).
The argument leading to \eqref{eq:scalar_sum_noise}, followed by a union
bound over
\((i,j,k)\in[p_1]^2\times[p_2]\) gives, with probability at least
\(1-Ce^{-cx}\),
\[
\max_{i,j,k}|Z_{ij,k}|
\le
C\overline\sigma_E^2
\left[
\sqrt{\frac{x+\log(eTp_1^2p_2)}{T}}
+
\frac{\{x+\log(eTp_1^2p_2)\}^{1/\vartheta_e}}{T}
\right].
\]
Since
\[
\sqrt{T\{x+\log(eTp_1^2p_2)\}}
\ge
\sqrt{T\log(eT)},
\]
the lower-deviation condition in \eqref{eq:scalar_sum_noise} holds for
all sufficiently large \(T\); the remaining finite values of \(T\) are
absorbed into \(C\).
Since
\[
\frac1T e_i^\top S_T(I_{p_2})e_j
=
\sum_{k=1}^{p_2}Z_{ij,k},
\]
it follows that
\[
\frac1T\|S_T(I_{p_2})\|_2
\le
p_1p_2\max_{i,j,k}|Z_{ij,k}|,
\]
which proves the first bound.

For the low-rank bound, define
\[
M_{ij}:=\sum_{t=1}^T
\{E_t^\top e_ie_j^\top E_t-\mathbb E(E_t^\top e_ie_j^\top E_t)\}.
\]
Then \(e_i^\top S_T(W)e_j=\langle W,M_{ij}\rangle\). Ky Fan duality gives
\[
\sup_{W\in\mathcal T_{p_2,s}}|e_i^\top S_T(W)e_j|
\le
\sqrt{s}\|M_{ij}\|_{\F}.
\]
Applying the argument leading to \eqref{eq:scalar_sum_noise} and a union
bound over
\((i,j,k,\ell)\in[p_1]^2\times[p_2]^2\) gives, with probability at least
\(1-Ce^{-cx}\),
\[
\max_{i,j,k,\ell}\frac{|(M_{ij})_{k\ell}|}{T}
\le
C\overline\sigma_E^2
\left[
\sqrt{\frac{x+\log(eTp_1^2p_2^2)}{T}}
+
\frac{\{x+\log(eTp_1^2p_2^2)\}^{1/\vartheta_e}}{T}
\right].
\]
Consequently,
\[
\frac1T\max_{i,j}\|M_{ij}\|_{\F}
\le
p_2\max_{i,j,k,\ell}\frac{|(M_{ij})_{k\ell}|}{T}.
\]
Combining this inequality with the Ky Fan bound and
\(\|A\|_2\le p_1\|A\|_{\max}\) proves the second bound.
\end{proof}

\begin{lemma}[Fixed-projector concentration for noise quadratic forms]
\label{lem:fixed_projector_noise_quadratic_concentration}
Suppose Assumption~\ref{assum:group_noise_tail_uv} holds, and let
\(P_j=U_jU_j^\top\), \(j=1,2\), with \(\vartheta_e\) as in
\eqref{eq:effective_tail_exponents}. There exist constants \(C,c>0\),
depending only on the constants in this assumption, such that,
with probability at least \(1-CT^{-c}\),
\begin{align}
\label{eq:fixed_projector_noise_quadratic_mode1}
&\left\|
\frac1T\sum_{t=1}^T
\left\{
E_tP_2E_t^\top-\mathbb E(E_tP_2E_t^\top)
\right\}
\right\|_2
\le
C r_2p_1
\left[
\sqrt{\frac{\log\{T(p_1+p_2)\}}{T}}
+
\frac{\{\log\{T(p_1+p_2)\}\}^{1/\vartheta_e}}{T}
\right],
\\
\label{eq:fixed_projector_noise_quadratic_mode2}
&\left\|
\frac1T\sum_{t=1}^T
\left\{
E_t^\top P_1E_t-\mathbb E(E_t^\top P_1E_t)
\right\}
\right\|_2
\le
C r_1p_2
\left[
\sqrt{\frac{\log\{T(p_1+p_2)\}}{T}}
+
\frac{\{\log\{T(p_1+p_2)\}\}^{1/\vartheta_e}}{T}
\right].
\end{align}
\end{lemma}

\begin{proof}
We prove \eqref{eq:fixed_projector_noise_quadratic_mode1}. Write $P_2=\sum_{k=1}^{r_2}u_{2k}u_{2k}^\top$, where \(u_{21},\ldots,u_{2r_2}\) are orthonormal. For
\((i,j,k)\in[p_1]\times[p_1]\times[r_2]\), define
\[
\zeta_{t,ijk}
:=
\big(e_i^\top E_tu_{2k}\big)\big(e_j^\top E_tu_{2k}\big)
-
\mathbb E\!\left[
\big(e_i^\top E_tu_{2k}\big)\big(e_j^\top E_tu_{2k}\big)
\right].
\]
The process \(\{\zeta_{t,ijk}\}_{t\in\mathbb Z}\) is centered and strongly
mixing with coefficients bounded by \(\alpha_E(h)\). By the product rule for
sub-Weibull random variables, $\sup_t\|\zeta_{t,ijk}\|_{\psi_{\vartheta_{0e}/2}} \le C\overline\sigma_E^2$.
Let
\[
y_{2,T}:=a_0\log\{T(p_1+p_2)\},
\qquad
z_{2,T}:=\sqrt{Ty_{2,T}}+y_{2,T}^{1/\vartheta_e},
\]
where \(a_0>0\) is sufficiently large. The scalar Bernstein inequality
underlying \eqref{eq:scalar_sum_noise} gives, for every fixed \((i,j,k)\),
\begin{align*}
&\mathbb P\left(
\left|\sum_{t=1}^T\zeta_{t,ijk}\right|
>
C\overline\sigma_E^2z_{2,T}
\right)
\le
T\exp\{-c z_{2,T}^{\vartheta_e}\}
+
\exp\{-c z_{2,T}^2/T\}
\le
CT^{-c}\{p_1^2r_2\}^{-1}.
\end{align*}
As in the proof of
Lemma~\ref{lem:fixed_projector_factor_noise_concentration},
\(z_{2,T}\) satisfies the lower-deviation condition in
\eqref{eq:scalar_sum_noise} for all sufficiently large \(T\).
A union bound over
\((i,j,k)\in[p_1]\times[p_1]\times[r_2]\) gives an event
\(\mathcal E_{E,1}^{\mathrm{fix}}\) with
\(\mathbb P\{(\mathcal E_{E,1}^{\mathrm{fix}})^c\}\le CT^{-c}\) on which
\begin{align}
\label{eq:fixed_noise_quadratic_scalar_bound}
&\max_{\substack{i,j\in[p_1]\\k\in[r_2]}}
\left|
\frac1T\sum_{t=1}^T\zeta_{t,ijk}
\right|
\le
C\overline\sigma_E^2
\left[
\sqrt{\frac{\log\{T(p_1+p_2)\}}{T}}
+
\frac{\{\log\{T(p_1+p_2)\}\}^{1/\vartheta_e}}{T}
\right].
\end{align}
Let
\[
\mathcal Q_{1,T}
:=
\frac1T\sum_{t=1}^T
\left\{
E_tP_2E_t^\top-\mathbb E(E_tP_2E_t^\top)
\right\}.
\]
Since
\[
e_i^\top\mathcal Q_{1,T}e_j
=
\sum_{k=1}^{r_2}\frac1T\sum_{t=1}^T\zeta_{t,ijk},
\]
\eqref{eq:fixed_noise_quadratic_scalar_bound} implies
\[
\|\mathcal Q_{1,T}\|_{\max}
\le
C\overline\sigma_E^2r_2
\left[
\sqrt{\frac{\log\{T(p_1+p_2)\}}{T}}
+
\frac{\{\log\{T(p_1+p_2)\}\}^{1/\vartheta_e}}{T}
\right].
\]
Therefore
\[
\|\mathcal Q_{1,T}\|_2
\le
p_1\|\mathcal Q_{1,T}\|_{\max},
\]
which proves \eqref{eq:fixed_projector_noise_quadratic_mode1}. Applying the
same argument to \(E_t^\top\), with \(P_1\) in place of \(P_2\), proves
\eqref{eq:fixed_projector_noise_quadratic_mode2}. The two bounds hold
simultaneously after a union bound.
\end{proof}
}

\subsection{Bounds for Spectral Clustering Error}

\begin{proposition}[Deterministic \(k\)-means misclassification bound]
\label{prop:deterministic_kmeans_poly}
Let \(\theta_i\in[g]\), \(i\in[p]\), be true labels with group sizes at least
\(n_{\min}\). Let \(\mu_1,\ldots,\mu_g\in\mathbb R^r\) satisfy
\[
\Delta:=\min_{a\ne b}\|\mu_a-\mu_b\|_2>0.
\]
Let \(\hat u_1,\ldots,\hat u_p\in\mathbb R^r\) be arbitrary estimated embeddings and \(\hat\theta\) be any global minimizer of the \(k\)-means objective with \(g\) clusters.
If \(\sum_{i=1}^p\|\hat u_i-\mu_{\theta_i}\|_2^2 \le c\,n_{\min}\Delta^2/g\) for a sufficiently small constant \(c>0\),
then there exists a permutation \(\pi:[g]\to[g]\) such that
\[
|\{i:\hat\theta_i\ne \pi(\theta_i)\}|
\le
C\,\frac{g}{\Delta^2} \sum_{i=1}^p\|\hat u_i-\mu_{\theta_i}\|_2^2.
\]
\end{proposition}

\begin{proof}
Let \(\widehat C_a:=\{i:\hat\theta_i=a\}\) and \(N_a:=|\widehat C_a|\). Let \(\hat c_1,\ldots,\hat c_g\) be the \(k\)-means centers associated with \(\hat\theta\). In addition, write
\[
W:=\sum_{a=1}^g\sum_{i\in\widehat C_a}\|\hat u_i-\hat c_a\|_2^2
\]
for the optimal \(k\)-means objective value. Since $\hat c_a$ optimizes the \(k\)-means objective value,
\begin{equation}
\label{eq:kmeans_objective_upper}
W
\le
\sum_{i=1}^p\|\hat u_i-\mu_{\theta_i}\|_2^2.
\end{equation}

For any nonempty finite
set \(C\) (empty estimated clusters
can be ignored) and vectors \(\{x_i:i\in C\}\), write \(m:=|C|\) and
\[
\bar x_C:=\frac{1}{m}\sum_{i\in C}x_i .
\]
For any \(c\in\mathbb R^r\),
\[
\begin{aligned}
\sum_{i\in C}\|x_i-c\|_2^2
&=
\sum_{i\in C}\|x_i-\bar x_C+\bar x_C-c\|_2^2 \\
&=
\sum_{i\in C}\|x_i-\bar x_C\|_2^2
+
m\|\bar x_C-c\|_2^2
+
2(\bar x_C-c)^\top\sum_{i\in C}(x_i-\bar x_C).
\end{aligned}
\]
Since \(\sum_{i\in C}(x_i-\bar x_C)=0\),
\(
\sum_{i\in C}\|x_i-c\|_2^2
=
\sum_{i\in C}\|x_i-\bar x_C\|_2^2
+
m\|\bar x_C-c\|_2^2.
\)
Therefore the minimum is attained at \(c=\bar x_C\), and
\[
\min_{c\in\mathbb R^r}\sum_{i\in C}\|x_i-c\|_2^2
=
\sum_{i\in C}\|x_i-\bar x_C\|_2^2.
\]
Since
\(x_i-x_{i'}=(x_i-\bar x_C)-(x_{i'}-\bar x_C)\),
\[
\begin{aligned}
\sum_{i\in C}\sum_{i'\in C}\|x_i-x_{i'}\|_2^2
&=
\sum_{i\in C}\sum_{i'\in C}
\|(x_i-\bar x_C)-(x_{i'}-\bar x_C)\|_2^2 \\
&=
\sum_{i\in C}\sum_{i'\in C}
\Big(
\|x_i-\bar x_C\|_2^2
+
\|x_{i'}-\bar x_C\|_2^2
-
2(x_i-\bar x_C)^\top(x_{i'}-\bar x_C)
\Big) \\
&=
2m\sum_{i\in C}\|x_i-\bar x_C\|_2^2
-
2\left\|\sum_{i\in C}(x_i-\bar x_C)\right\|_2^2 \\
&=
2m\sum_{i\in C}\|x_i-\bar x_C\|_2^2.
\end{aligned}
\]
Thus
\[
\sum_{i\in C}\|x_i-\bar x_C\|_2^2
=
\frac{1}{2m}
\sum_{i\in C}\sum_{i'\in C}\|x_i-x_{i'}\|_2^2.
\]
Since \(m=|C|\), we obtain
\begin{equation}
\label{eq:pairwise_kmeans_identity}
\min_{c\in\mathbb R^r}\sum_{i\in C}\|x_i-c\|_2^2
=
\frac{1}{2|C|}\sum_{i\in C}\sum_{i'\in C}\|x_i-x_{i'}\|_2^2.
\end{equation}

For each estimated cluster \(a\), define
\[
\widehat C_{a,k}:=\{i:\hat\theta_i=a,\ \theta_i=k\},
\quad
N_{a,k}:=|\widehat C_{a,k}|.
\]
Let \(k_a\in\arg\max_{k\in[g]}N_{a,k}\) be a majority true label in estimated cluster \(a\), and set
\[
m_a:=\sum_{k\ne k_a}N_{a,k}=N_a-N_{a,k_a}.
\]
Since \(k_a\) is a majority label among \(g\) possible labels, \(N_{a,k_a}\ge N_a/g\).

Let \(e_i:=\|\hat u_i-\mu_{\theta_i}\|_2\). If
\(i\in\widehat C_{a,k_a}\) and \(i'\in\widehat C_{a,k}\) with \(k\ne k_a\), then
\[
\Delta
\le \|\mu_{k_a}-\mu_k\|_2
\le \|\hat u_i-\hat u_{i'}\|_2+e_i+e_{i'}.
\]
Using \((x+y+z)^2\le 3(x^2+y^2+z^2)\), we obtain
\begin{equation}
\|\hat u_i-\hat u_{i'}\|_2^2
\ge
\frac{\Delta^2}{3}-e_i^2-e_{i'}^2.
\end{equation}
Applying \eqref{eq:pairwise_kmeans_identity} to the estimated cluster \(a\), and keeping only
pairs with one observation in the majority true group \(k_a\) and the other in a non-majority true
group, gives
\begin{align}
W_a
:=\sum_{i\in\widehat C_a}\|\hat u_i-\hat c_a\|_2^2
&=
\frac{1}{2N_a}\sum_{i\in\widehat C_a}\sum_{i'\in\widehat C_a}
\|\hat u_i-\hat u_{i'}\|_2^2 \nonumber\\
&\ge
\frac{1}{N_a}
\sum_{i\in\widehat C_{a,k_a}}\sum_{i'\in\widehat C_a\setminus\widehat C_{a,k_a}}
\|\hat u_i-\hat u_{i'}\|_2^2 \nonumber\\
&\ge
\frac{N_{a,k_a}m_a}{N_a}\frac{\Delta^2}{3}
-
\frac{1}{N_a}
\sum_{i\in\widehat C_{a,k_a}}\sum_{i'\in\widehat C_a\setminus\widehat C_{a,k_a}}
(e_i^2+e_{i'}^2) \nonumber\\
&\ge
\frac{m_a\Delta^2}{3g}
-
\sum_{i\in\widehat C_a}e_i^2 .
\label{eq:cluster_cost_lower}
\end{align}
Summing \eqref{eq:cluster_cost_lower} over \(a=1,\ldots,g\) yields
\begin{equation}
\label{eq:minority_count_bound_before_objective}
W
\ge
\frac{\Delta^2}{3g}\sum_{a=1}^g m_a- \sum_{i=1}^p\|\hat u_i-\mu_{\theta_i}\|_2^2.
\end{equation}
Combining \eqref{eq:minority_count_bound_before_objective} with
\eqref{eq:kmeans_objective_upper} gives
\begin{equation}
\label{eq:minority_count_bound}
\sum_{a=1}^g m_a
\le
\frac{6g}{\Delta^2} \sum_{i=1}^p\|\hat u_i-\mu_{\theta_i}\|_2^2.
\end{equation}

It remains to convert the majority labels into a label permutation. Let
\(\mathcal A:=\{a:N_a>0\}\) be the set of nonempty estimated clusters. Under the
condition
\(\sum_{i=1}^p\|\hat u_i-\mu_{\theta_i}\|_2^2\le c n_{\min}\Delta^2/g\) with
\(c\le 1/12\), \eqref{eq:minority_count_bound} implies
\[
\sum_{a\in\mathcal A}m_a<n_{\min}/2.
\]
Every true group must appear as the majority label of at least one nonempty
estimated cluster; otherwise all observations from that true group would be
counted in \(\sum_{a\in\mathcal A}m_a\), contradicting the last display.
Hence \(|\mathcal A|\ge g\). Since there are at most \(g\) estimated clusters,
\(|\mathcal A|=g\), and all estimated clusters are nonempty. The map
\(a\mapsto k_a\) is therefore bijective. Let \(\pi:[g]\to[g]\) be its inverse so that
\[
k_{\pi(k)}=k,\quad k\in[g].
\]
Then the observations misclassified after applying \(\pi\) are exactly the non-majority observations:
\begin{equation}
\label{eq:misclassified_equals_minority}
|\{i:\hat\theta_i\ne \pi(\theta_i)\}|
=
\sum_{a=1}^g m_a.
\end{equation}
By combining \eqref{eq:misclassified_equals_minority} with
\eqref{eq:minority_count_bound}, we have
$$
\left|\left\{i: \hat{\theta}_i \neq \pi\left(\theta_i\right)\right\}\right| \leq  \frac{6g}{\Delta^2} \sum_{i=1}^p\|\hat u_i-\mu_{\theta_i}\|_2^2.
$$
\end{proof}

\subsection{Other Technical Lemmas}

\begin{lemma}[Covering of the low-rank symmetric matrix class]
\label{lem:covering_lowrank_symmetric}
For integers \(d\ge 1\) and \(1\le r\le d\), define
\[
\mathcal T_{d,r}
:=
\left\{
W\in\mathbb R^{d\times d}:
W=W^\top,\ \rank(W)\le r,\ \|W\|_{2}\le 1
\right\}.
\]
Then, for every \(\varepsilon\in(0,1]\), there exists a finite subset
\(\mathcal N_{d,r}(\varepsilon)\subset\mathcal T_{d,r}\) such that
\begin{equation}
\label{eq:covering_lowrank_symmetric}
\sup_{W\in\mathcal T_{d,r}}
\min_{\widetilde W\in\mathcal N_{d,r}(\varepsilon)}
\|W-\widetilde W\|_{2}
\le \varepsilon,
\end{equation}
and
\begin{equation}
\label{eq:covering_number_lowrank_symmetric}
|\mathcal N_{d,r}(\varepsilon)|
\le
\left(1+\frac{8}{\varepsilon}\right)^{3dr}.
\end{equation}

Moreover, let \((\mathbb B,\|\cdot\|_{\mathbb B})\) be a normed linear space, and let
\(f\) be a linear mapping from the space of symmetric \(d\times d\) matrices into \(\mathbb B\).
Then
\begin{equation}
\label{eq:net_reduction_lowrank_symmetric}
\sup_{W\in\mathcal T_{d,r}}\|f(W)\|_{\mathbb B}
\le
2\max_{\widetilde W\in\mathcal N_{d,r}(1/4)}\|f(\widetilde W)\|_{\mathbb B}.
\end{equation}
\end{lemma}

\begin{proof}
We divide the proof into two steps.

\medskip
\noindent
\textbf{Step 1: Construction of an \(\varepsilon\)-net.}

We first construct the covering net.  Fix \(W\in\mathcal T_{d,r}\), and let
\(k=\rank(W)\).  If \(k=0\), then \(W=0\).  Otherwise write
\(
W=U\Lambda U^\top,
\)
where \(U\in\mathbb R^{d\times k}\), \(U^\top U=I_k\), and
\(\Lambda=\diag(\lambda_1,\ldots,\lambda_k)\) with \(|\lambda_j|\le1\).

For each \(k\in\{0,1,\dots,r\}\), let
\[
\mathbb V_{d,k}:=\{U\in\mathbb R^{d\times k}:U^\top U=I_k\}
\]
be the Stiefel manifold, and let
\[
\mathcal D_k:=\{\diag(\lambda_1,\dots,\lambda_k): |\lambda_j|\le 1,\ 1\le j\le k\}.
\]
By Lemma 7 of \cite{zhang2018tensor},  \(\mathbb V_{d,k}\) admits an \(\varepsilon/4\)-net in operator norm of cardinality at most \((1+8/\varepsilon)^{dk}\). Likewise, by Corollary 4.2.13 of \cite{vershynin2018high}, \(\mathcal D_k\) admits an \(\varepsilon/2\)-net in operator norm of cardinality at most
\((1+4/\varepsilon)^k\).

Let \(\mathcal N_{U,k}\subset\mathbb V_{d,k}\) be such an \(\varepsilon/4\)-net, and
\(\mathcal N_{\Lambda,k}\subset\mathcal D_k\) such an \(\varepsilon/2\)-net. Define
\[
\mathcal N_k(\varepsilon)
:=
\{U_0\Lambda_0 U_0^\top: U_0\in\mathcal N_{U,k},\ \Lambda_0\in\mathcal N_{\Lambda,k}\}.
\]
Then
\[
|\mathcal N_k(\varepsilon)|
\le
\left(1+\frac{8}{\varepsilon}\right)^{dk}
\left(1+\frac{4}{\varepsilon}\right)^k
\le
\left(1+\frac{8}{\varepsilon}\right)^{2dk}.
\]
Now define
\[
\mathcal N_{d,r}(\varepsilon):=\bigcup_{k=0}^r \mathcal N_k(\varepsilon).
\]
Since \(k\le r\), we have
\[
|\mathcal N_{d,r}(\varepsilon)|
\le
\sum_{k=0}^r \left(1+\frac{8}{\varepsilon}\right)^{2dk}
\le
(r+1)\left(1+\frac{8}{\varepsilon}\right)^{2dr}
\le
\left(1+\frac{8}{\varepsilon}\right)^{3dr}.
\]
Absorbing the factor \(r+1\) into the exponent bound, we obtain
\eqref{eq:covering_number_lowrank_symmetric}.

Choose \(U_0\in\mathcal N_{U,k}\) and \(\Lambda_0\in\mathcal N_{\Lambda,k}\) such that
\[
\|U-U_0\|_{2}\le \frac{\varepsilon}{4},
\quad
\|\Lambda-\Lambda_0\|_{2}\le \frac{\varepsilon}{2}.
\]
With \(\widetilde W:=U_0\Lambda_0U_0^\top\), we have
\[
W-\widetilde W
=
(U-U_0)\Lambda U^\top
+
U_0(\Lambda-\Lambda_0)U^\top
+
U_0\Lambda_0(U-U_0)^\top .
\]
Using \(\|U\|_2=\|U_0\|_2=1\), \(\|\Lambda\|_2\le1\), and
\(\|\Lambda_0\|_2\le1\), this gives
\[
\|W-\widetilde W\|_2
\le
\varepsilon/4+\varepsilon/2+\varepsilon/4
=
\varepsilon.
\]
This proves \eqref{eq:covering_lowrank_symmetric}.

\medskip
\noindent
\textbf{Step 2: Reduction of a supremum to the net.}

Let
\(
M_r:=\sup_{W\in\mathcal T_{d,r}}\|f(W)\|_{\mathbb B}.
\)
Fix \(W\in\mathcal T_{d,r}\), and choose \(\widetilde W\in\mathcal N_{d,r}(1/4)\) such that
\[
\|W-\widetilde W\|_{2}\le \frac14.
\]
Then, by linearity of \(f\),
\(
\|f(W)\|_{\mathbb B}
\le
\|f(\widetilde W)\|_{\mathbb B}
+
\|f(W-\widetilde W)\|_{\mathbb B}.
\)
Now \(W-\widetilde W\) is symmetric and satisfies
\[
\rank(W-\widetilde W)\le \rank(W)+\rank(\widetilde W)\le 2r,
\quad
\|W-\widetilde W\|_{2}\le \frac14.
\]
Hence
\[
\|f(W-\widetilde W)\|_{\mathbb B}
\le
\frac14
\sup_{A=A^\top,\ \rank(A)\le 2r,\ \|A\|_{2}\le 1}
\|f(A)\|_{\mathbb B}.
\]
Define
\(
M_{2r}:=
\sup_{A=A^\top,\ \rank(A)\le 2r,\ \|A\|_{2}\le 1}
\|f(A)\|_{\mathbb B}.
\)
Then
\[
M_r
\le
\max_{\widetilde W\in\mathcal N_{d,r}(1/4)}\|f(\widetilde W)\|_{\mathbb B}
+\frac14 M_{2r}.
\]

To compare \(M_{2r}\) and \(M_r\), for any symmetric \(A\) with
\(\rank(A)\le2r\) and \(\|A\|_2\le1\), write
\(
A=\sum_{\ell=1}^m\lambda_\ell v_\ell v_\ell^\top,
\) where  \(m\le2r
\) and \(|\lambda_\ell|\le1\). Split \(\{1,\ldots,m\}\) into two sets \(I_1,I_2\), each of cardinality at most \(r\), and define
\(
A_j:=\sum_{\ell\in I_j}\lambda_\ell v_\ell v_\ell^\top,
\)
\(j=1,2\).
Then \(A=A_1+A_2\), and each \(A_j\in\mathcal T_{d,r}\).  Therefore
\[
\|f(A)\|_{\mathbb B}
\le
\|f(A_1)\|_{\mathbb B}+\|f(A_2)\|_{\mathbb B}
\le 2M_r.
\]
Thus \(M_{2r}\le2M_r\), and consequently
\(
M_r
\le
\max_{\widetilde W\in\mathcal N_{d,r}(1/4)}
\|f(\widetilde W)\|_{\mathbb B}
+\frac12M_r.
\)
Rearranging proves
\[
M_r
\le
2\max_{\widetilde W\in\mathcal N_{d,r}(1/4)}
\|f(\widetilde W)\|_{\mathbb B},
\]
which is \eqref{eq:net_reduction_lowrank_symmetric}.
\end{proof}

\end{document}